\documentclass{article} % For LaTeX2e
\usepackage{iclr2027_conference,times}

\usepackage{amsmath,amsfonts,bm}

\def\eqref#1{equation~\ref{#1}}
\def\1{\bm{1}}

\DeclareMathAlphabet{\mathsfit}{\encodingdefault}{\sfdefault}{m}{sl}
\SetMathAlphabet{\mathsfit}{bold}{\encodingdefault}{\sfdefault}{bx}{n}

\usepackage{hyperref}
\usepackage{url}

\usepackage{xspace} % Add this in your preamble
\usepackage{times}
\usepackage{latexsym}
\usepackage{longtable}
\usepackage{microtype}
\usepackage{titletoc}
\usepackage{hyperref}
\usepackage{url}
\usepackage{hyperref}
\usepackage{booktabs}
\usepackage{graphicx}
\graphicspath{{./imgs/}}
\usepackage{footmisc}
\usepackage{microtype}
\usepackage{arydshln}
\usepackage{subcaption}
\usepackage{array, makecell} %
\usepackage{footmisc}
\usepackage{alltt}
\usepackage{floatrow}
\usepackage{pifont}% http://ctan.org/pkg/pifont

\usepackage{tabularx}
\usepackage{adjustbox}
\usepackage{multirow}
\usepackage{amssymb}
\usepackage{multirow, colortbl}
\definecolor{lightblue}{RGB}{232, 244, 248}
\definecolor{lightpink}{RGB}{254, 238, 237}

\definecolor{bluelink}{RGB}{0,113,188}
\definecolor{greenlink}{RGB}{0,188,113}

\usepackage{collcell}
\usepackage{lipsum}
\usepackage{etoolbox}

\usepackage{floatrow}
\usepackage{enumitem}
  \usepackage{booktabs}
  \usepackage{multirow}
\usepackage{xcolor}

\definecolor{bggray}{HTML}{F5F5F5}      % light gray background
\definecolor{borderblue}{HTML}{1F4E79}  % dark blue border
\definecolor{headerblue}{HTML}{2E75B6}  % header blue
  \usepackage{colortbl}
  \usepackage{rotating}   % for \rotatebox in narrow tables
  \usepackage{siunitx}    % optional but recommended for number alignment

\usepackage{tcolorbox}
\tcbuselibrary{listings,breakable}

\newcommand{\benchmarkname}{\textsc{FrontierSpatial}}
\title{\benchmarkname{}: Holistic Evaluation of Spatial Reasoning in Large Multimodal Models}

\author{%
  {\normalfont
  \textbf{Wahid Faisal}\textsuperscript{1,2,*}\quad
  \textbf{Azmine Toushik Wasi}\textsuperscript{1,3,*}\quad
  \textbf{Mohammed Eunus Ali}\textsuperscript{4}\quad
  \textbf{Md Rizwan Parvez}\textsuperscript{5}}\\[5pt]
  {\normalfont\small\textsuperscript{1}Computational Intelligence and Operations Laboratory (CIOL), Bangladesh}\\
  {\normalfont\small\textsuperscript{2}Shahjalal University of Science and Technology, Bangladesh}\\
  {\normalfont\small\textsuperscript{3}Surrey Institute for People-Centred AI, University of Surrey, UK}\\
  {\normalfont\small\textsuperscript{4}Monash University, Australia}\\
  {\normalfont\small\textsuperscript{5}Qatar Computing Research Institute (QCRI), Qatar}\\[3pt]
  {\normalfont\small\textsuperscript{*}\emph{Equal contribution.}}%
}

\iclrfinalcopy 

\begin{document}

\maketitle

\begin{abstract}
Spatial reasoning is foundational to intelligent systems, yet its evaluation in multimodal large language models (MLLMs) remains fragmented across narrow benchmarks that test isolated skills. We introduce \benchmarkname{}, a unified benchmark and evaluation framework for large-scale spatial reasoning. We consolidate 22 existing datasets into \textbf{7,838 questions paired with 11,825 images}, organized into 7 categories, 19 sub-categories, and 65 fine-grained tasks spanning physical, geometric, knowledge-grounded, relational/causal, temporal, quantitative, and perceptual reasoning. Beyond the benchmark, we provide (1) an automated curation pipeline that distills over 60,000 source instances (50,000 admitted to the pipeline) into a balanced dataset and generalizes to other domains, (2) an automated evaluation harness for reproducible assessment of 16 state-of-the-art MLLMs, and (3) an automated error-analysis harness for fine-grained diagnosis across the task hierarchy. Our evaluation reveals large and uneven performance gaps across spatial skills (best model 45.20\% vs.\ human 91.22\%), with model rankings that shift across reasoning families, exposing systematic weaknesses that remain hidden in isolated benchmarks. \benchmarkname{} provides a rigorous foundation for systematic, fine-grained evaluation and deeper understanding of multimodal spatial reasoning.

\end{abstract}

\definecolor{titlebar}{RGB}{224, 224, 220}
\definecolor{closed_models}{RGB}{255, 245, 170}
\definecolor{open_models_small}{RGB}{195, 255, 194}
\definecolor{open_models_large}{RGB}{177, 252, 226}
\definecolor{reasoning_models-c}{RGB}{234, 193, 245}
\definecolor{reasoning_models-o}{RGB}{192, 168, 237}
\definecolor{spatial_specific_models}{RGB}{171, 229, 247}
\definecolor{human_baseline}{RGB}{255, 190, 168}

\section{Introduction}
Spatial reasoning is central to human cognition, supporting geometric understanding, depth and occlusion inference, motion tracking, navigation, and mental manipulation of physical space, with applications spanning robotics, autonomous driving, augmented reality, geospatial analytics, medical imaging, and education~\citep{ReKep24, ShapeLLM24, sofar25,wasi2026spatialab}. It requires multimodal agents to integrate visual cues, scene structure, and multi-step inference across noisy, geometrically complex viewpoints~\citep{association06, cai2025gpt5achievedspatialintelligence, construal10, encoding18}. Despite rapid progress in vision--language models (VLMs), their spatial reasoning remains fragile and poorly understood~\citep{WhySpatialReasoningHard25, Decoupling25, CAPTURe25,wasi2026spatialab}. A major barrier is fragmented evaluation: existing benchmarks typically target narrow skills such as positional relations~\citep{whatsup23, embspatial24}, depth estimation~\citep{SpatialRGPT24}, navigation~\citep{robospatial24}, or domain-specific perception~\citep{rsgpt, earthvqa}, often in synthetic or simplified settings that mask distribution shifts and reduce perceptual diversity~\citep{OmniSpatial, space3d24, spatialmm24, SpatialBot24, thinking24, sofar25}. As a result, critical abilities such as occlusion inference, scale-consistent reasoning across viewpoints, planning under partial observability, and causal spatial understanding remain under-tested~\citep{Decoupling25, CAPTURe25, WhySpatialReasoningHard25}, while strong performance on individual benchmarks often fails to translate to integrated, multi-step spatial reasoning~\citep{wasi2026spatialab, mmiq, marvel}. Recent efforts broaden coverage, including SpatialScore~\citep{wu2025spatialscore}, OmniSpatial~\citep{OmniSpatial}, Spatial-DISE~\citep{spatialdise}, MMSI-Bench~\citep{mmsibench}, and SPAR-Bench~\citep{zhang2025spar}; each targets a particular slice (3D perception, cognitive quadrants, multi-image or indoor-scene reasoning) under its own protocol, so model strengths cannot be compared across reasoning families. \benchmarkname{} complements these efforts and incorporates curated subsets of MMSI-Bench and Spatial-DISE within a single protocol (Appendix~\ref{sec:rw_positioning_new}).

Current benchmarks cover only a narrow subset of the 22 spatial reasoning dimensions we identify (Table~\ref{tab:benchmark_comparison}). Benchmarks such as \textsc{Spatial457}~\citep{spatial457}, \textsc{MMSI-Bench}~\citep{mmsibench}, and \textsc{SpatiaLab}~\citep{wasi2026spatialab} address several spatial sub-skills but remain confined to 4–6 dimensions each. Even broad multimodal benchmarks such as \textsc{MMMU}~\citep{mmmu} and \textsc{MM-Vet}~\citep{mmvet} provide only incidental coverage of spatial tasks. No existing benchmark achieves simultaneous coverage across all core axes of spatial reasoning: physical interaction, temporal dynamics, geometric and 3D structure, logical and causal inference, quantitative comparison, knowledge-grounded understanding, and perceptual recognition, leaving the community without a holistic view of VLM spatial intelligence.

\begin{figure*}
    \centering
    \includegraphics[width=\linewidth]{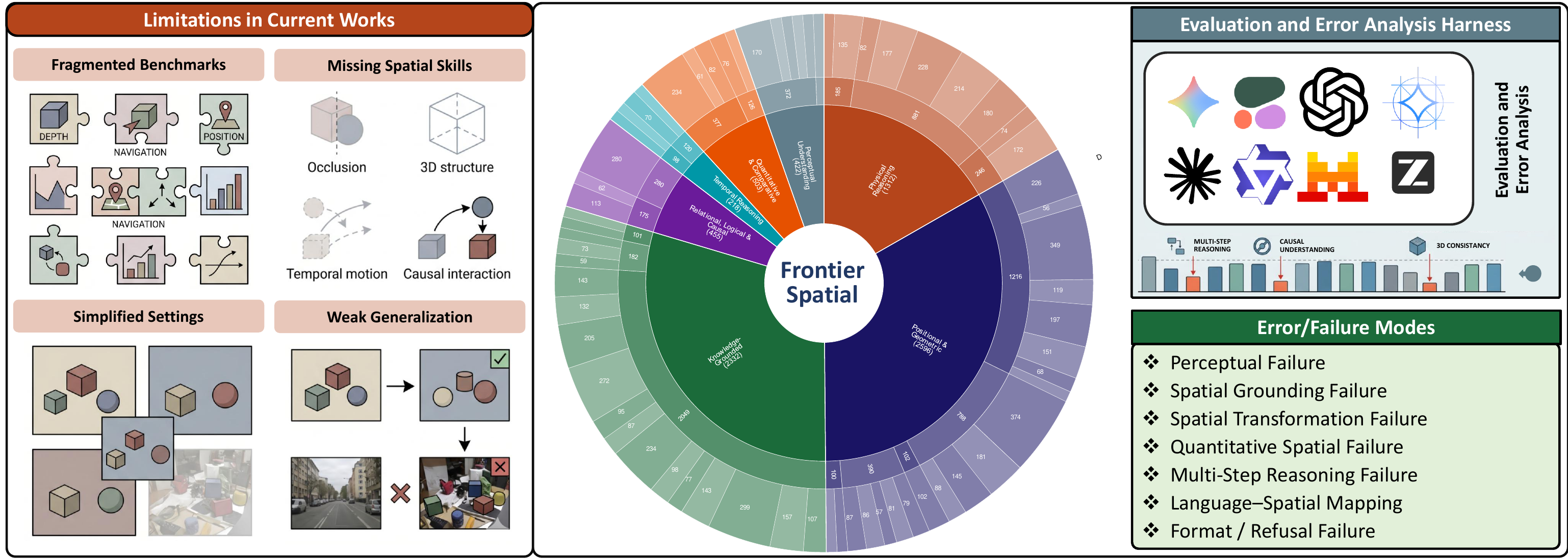}
    \caption{\textbf{Overview of \benchmarkname{}.} The figure contrasts limitations of existing benchmarks (left), including fragmentation, simplified settings, missing spatial skills, and weak generalization, with the proposed unified taxonomy (center), spanning 7 categories, 19 sub-categories, and 65 tasks across diverse spatial dimensions. On the right, the evaluation and error analysis harness, inspired by HAL~\citep{kapoor2026holistic}, enables systematic assessment across models with standardized metrics and human baselines, while providing fine-grained diagnostic insights into failure modes such as perceptual errors, spatial grounding issues, and multi-step reasoning breakdowns.
    }
    \label{fig:Overall}
\end{figure*}

To close this gap, we introduce \benchmarkname{}, a holistic benchmark and evaluation framework for spatial reasoning in multimodal language models. Drawing from 22 existing datasets and using an automated curation pipeline, \benchmarkname{} assembles \textbf{7,838 questions paired with 11,825 images} in a four-level hierarchy of \textbf{7 categories}, \textbf{19 sub-categories}, and \textbf{65 fine-grained tasks}. The taxonomy covers Physical, Positional and Geometric, Knowledge-Grounded, Relational/Logical and Causal, Temporal and Dynamic, Quantitative and Comparative, and Perceptual reasoning. We further provide automated evaluation and error-analysis harnesses for reproducible assessment of current VLMs and fine-grained diagnosis of their failures. Importantly, the benchmark serves as an evaluation vehicle rather than the core scientific contribution of \benchmarkname{}. We contribute the following methodological frameworks and empirical findings for systematically evaluating and understanding multimodal spatial reasoning:
\begin{enumerate}[itemsep=0.3pt, topsep=0.3pt, parsep=0pt, partopsep=0pt,leftmargin=16pt]
\item \textbf{Holistic Taxonomy of Visual Spatial Reasoning.} We introduce a unified taxonomy spanning 7 categories, 19 sub-categories, and 65 tasks, enabling systematic evaluation across the major dimensions of spatial cognition.
\item \textbf{Automated Curation Pipeline and Dataset.} We develop a scalable pipeline that distills over 60,000 source instances (50,000 admitted to the pipeline) into a balanced, high-quality benchmark through taxonomic coverage, quality filtering, cross-source visual deduplication, and blind no-image filtering. The resulting dataset contains 7,838 QA pairs across 11,825 images from 22 existing datasets, and the pipeline can be extended to other reasoning domains.
\item \textbf{Automated Evaluation and Error Analysis.} We provide a reproducible evaluation harness for 16 state-of-the-art open- and closed-source VLMs, including reasoning-focused and spatially specialized models, together with human baselines. An accompanying error-analysis harness produces structured diagnostics across the task hierarchy, exposing systematic failure modes.
\item \textbf{Agent-Based Hard Case Evaluation.} We further study the hardest instances using two agentic setups: \textit{SpatioXolver}, a multi-agent system, and a \textit{Claude Code}-based agent. Both solve a subset of problems missed by all evaluated VLMs, suggesting that decomposition and tool-assisted reasoning can help on difficult spatial tasks.
\end{enumerate}

Our evaluation shows that current VLMs remain far from reliable spatial reasoning. Performance varies sharply across skills, with several sub-skills approaching chance despite strong human performance. The human--model gap is substantial: humans achieve \textbf{91.22\%}, compared with \textbf{45.20\%} for the best model. Some capabilities remain particularly weak; for example, Quantitative \& Comparative reasoning is the lowest-scoring category for all 16 models (7.75--17.30\%). Even strong proprietary models, including \textsc{Gemini-3.1-Flash-Lite} and \textsc{GPT-5-mini}, struggle on several reasoning axes. Errors are especially common in compositional multi-step inference, causal spatial reasoning, and perspective-consistent 3D reasoning. These results show that strong performance on individual spatial benchmarks does not imply robust spatial reasoning across tasks, and motivate more comprehensive evaluation of multimodal reasoning systems.

\section{Preliminaries}
\label{sec:preliminaries}
\textbf{Formal Definition.}
Visual--spatial reasoning is the cognitive capacity to perceive, represent, and 
manipulate geometric and relational structures among entities in a scene,  
a faculty central to human intelligence and indispensable for embodied agents 
operating in dynamic, unstructured environments~\citep{palmer1999vision, 
spatial06, working92, neuropsychology98}. Formally, let a visual scene be 
represented as a set of entities $\mathcal{O} = \{o_1, \dots, o_n\}$, where 
each entity $o_i$ carries a tuple of spatial attributes:
$o_i = (\mathbf{p}_i,\; \mathbf{r}_i,\; s_i,\; \mathbf{v}_i)$
denoting position $\mathbf{p}_i \in \mathbb{R}^3$, orientation 
$\mathbf{r}_i \in SO(3)$, scale $s_i \in \mathbb{R}_{+}$, and velocity 
$\mathbf{v}_i \in \mathbb{R}^3$ (for dynamic scenes), all defined within a 
world coordinate frame $\mathcal{W}$. The observer introduces an additional 
egocentric frame $\mathcal{E}$, governed by a viewpoint transform 
$\mathbf{T} \in SE(3)$, such that agent-centric spatial predicates 
(e.g., \textit{in-front-of}, \textit{to-the-left}) must be resolved relative 
to $\mathcal{E}$ rather than $\mathcal{W}$~\citep{construal10, encoding18}.

A spatial relation between two entities is a predicate 
$r(o_i, o_j) \in \mathcal{R}$, where $\mathcal{R}$ is a structured relation 
vocabulary encompassing categories such as \textit{positional} 
(e.g., \textit{above}, \textit{behind}), \textit{geometric} 
(e.g., \textit{parallel-to}, \textit{intersects}), \textit{physical} 
(e.g., \textit{supports}, \textit{occludes}), \textit{causal} 
(e.g., \textit{causes-motion}, \textit{blocks}), and \textit{temporal} 
(e.g., \textit{precedes}, \textit{co-occurs-with}). The full relational 
structure of a scene is then a typed graph:
$\mathcal{G} = \bigl(\mathcal{O},\; 
  \{(o_i, r_k, o_j) \mid o_i, o_j \in \mathcal{O},\; r_k \in \mathcal{R}\}
\bigr)$.
Visual--spatial reasoning in a vision--language model (VLM) seeks to learn 
a mapping:
$f_\theta:\; (I,\; Q) \;\longmapsto\; A$
where $I \in \mathcal{I}$ is an image or image sequence, $Q \in \mathcal{Q}$ 
is a natural language query, and $A$ is either a structured relational answer 
drawn from $\mathcal{G}$ or a free-form linguistic response. Learning $f_\theta$ 
is fundamentally difficult because it requires the simultaneous satisfaction of 
three constraints: \textit{perceptual grounding} (extracting $\mathcal{O}$ 
and their attributes from $I$ under noise, occlusion, and viewpoint change), 
\textit{relational inference} (composing predicates in $\mathcal{R}$ across 
multiple entities), and \textit{linguistic alignment} (mapping 
$\mathcal{G}$-structured answers to and from natural language under 
referential ambiguity)~\citep{Flamingo22, GPT4Vision23, 
WhySpatialReasoningHard25}.

\begin{figure*}
    \centering
    \includegraphics[width=\linewidth]{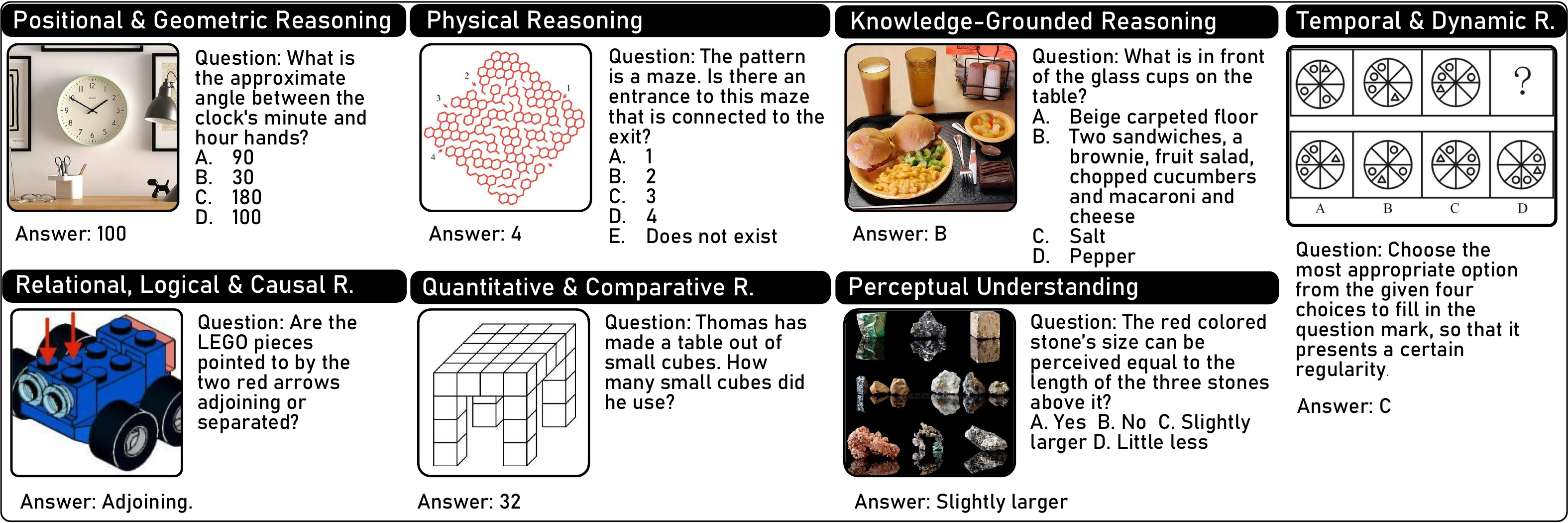}
    \caption{Representative examples from \benchmarkname{}.}
    \label{fig:DatasetExample}
\end{figure*}

\textbf{The Holistic Argument: Why Partial Evaluation is Insufficient.}
Prior work typically decomposes spatial reasoning into isolated sub-tasks, 
e.g., binary positional relations~\citep{whatsup23, embspatial24}, metric depth
estimation~\citep{spatialrgpt, SpatialRGPT24}, object counting~\citep{tbbench},
or navigation-centric grounding~\citep{robospatial24}. While such decomposition
enables controlled evaluation, it misrepresents the nature of spatial cognition.
Human spatial reasoning is inherently \emph{integrative}: resolving queries such
as \textit{“which object would fall first if the shelf were removed?”} requires
joint reasoning over perception (object detection), geometry (support relations),
physics (gravity and contact), and causality, all under a consistent
viewpoint~\citep{frames11, neuropsychology98, association06}.

Formally, we define a \emph{holistic spatial query} as one whose resolution
requires composition of predicates drawn from at least two distinct
sub-vocabularies of $\mathcal{R}$. 
Let $\mathcal{R} = \mathcal{R}_\text{pos+geo} \cup \mathcal{R}_\text{phys} \cup \mathcal{R}_\text{know} \cup \mathcal{R}_\text{caus} \cup \mathcal{R}_\text{temp} \cup \mathcal{R}_\text{quant} \cup \mathcal{R}_\text{percep}$ denote the partition of relations corresponding to our seven taxonomy categories ($\S$\ref{sec:benchmark}), where $\mathcal{R}_\text{pos+geo} = \mathcal{R}_\text{pos}  \cup \mathcal{R}_\text{geo}$  merges positional predicates (above, behind, left-of) with geometric predicates (parallel-to, intersects, congruent-to) because both are resolved through frame-of-reference management; $\mathcal{R}_\text{know}$ contains predicates whose resolution requires conditioning on world knowledge in addition to perceptual evidence, such as located-in-region $(o, r)$, functionally-adjacent-to $(o_i , o_j)$, and conforms-to-convention $(o, c)$.
A benchmark $\mathcal{B}$ is \emph{holistic} at precision $\epsilon$ and composition level $\rho$ if (i) every category has sufficient queries to estimate its accuracy with a worst-case 95\% confidence half-width of at most $\epsilon$, i.e.,
$
\forall k \in \{1,\ldots,7\},\qquad
\left|\{q\in\mathcal{B}\mid \mathcal{R}_k\text{ is required}\}\right|
\geq
\tau(\epsilon)
=
\left\lceil\left(\frac{0.98}{\epsilon}\right)^2\right\rceil,
$
and (ii) at least a fraction $\rho$ of queries require predicates from two or more distinct sub-vocabularies of $\mathcal{R}$. We set $\epsilon=0.07$, yielding $\tau=196$, and require $\rho=0.25$. \benchmarkname{} satisfies condition (i), with 218 queries in the smallest category (Temporal \& Dynamic Reasoning), corresponding to a worst-case 95\% half-width of $\pm6.64$ percentage points. For condition (ii), operationalized at the task level from the task definitions in Appendix~\ref{sec:task-design-desc}, 2,024 of 7,838 queries (25.8\%) belong to tasks requiring two or more sub-vocabularies, or 3,524 (45.0\%) when geometry-based mathematical tasks are counted as combining formal knowledge with geometric relations (Table~\ref{tab:composition_rho}).

The consequence is practical. Strong performance on a benchmark $\mathcal{B}_k$
covering only $\mathcal{R}_k$ does not imply competence on $\mathcal{R}_{k'}$
for $k' \neq k$, nor on queries requiring compositional reasoning across
$\mathcal{R}_k \times \mathcal{R}_{k'}$~\citep{Decoupling25, CAPTURe25}. Since
real-world applications, e.g., robotics, autonomous driving, and augmented
reality, require such composition~\citep{ReKep24, OpenXEmbodiment24, sofar25},
narrow benchmarks are poor predictors of deployment readiness. This gap
motivates \benchmarkname{}.

\textbf{A Taxonomy of Spatial Reasoning.}
To operationalize holistic evaluation, we organize spatial reasoning into a 
four-level hierarchy. At the top level, we identify seven \textit{categories} 
corresponding to the sub-vocabularies of $\mathcal{R}$ defined above, each 
grounded in a distinct cognitive faculty documented in the spatial cognition 
literature~\citep{working92, neuropsychology98, palmer1999vision} (Table \ref{tab:task_taxonomy}):
\begin{enumerate}[itemsep=0.3pt, topsep=0.3pt, parsep=0pt, partopsep=0pt,leftmargin=16pt]
  \item \textbf{Physical Reasoning} ($\mathcal{R}_\text{phys}$, 
    $n=1{,}312$): Inference about forces, stability, support, contact, and 
    material properties. Requires integrating visual appearance with 
    intuitive physics.
  \item \textbf{Positional \& Geometric Reasoning} 
    ($\mathcal{R}_\text{pos} \cup \mathcal{R}_\text{geo}$, $n=2{,}596$): 
    Resolution of spatial predicates such as \textit{left-of}, 
    \textit{above}, \textit{parallel}, and metric distance, requiring 
    consistent frame-of-reference management under viewpoint 
    change~\citep{construal10, encoding18}.
  \item \textbf{Knowledge-Grounded Reasoning} 
    ($\mathcal{R}_\text{know}$, $n=2{,}332$): Spatial inference that 
    must be conditioned on domain knowledge,  geographic, architectural, or 
    functional,  linking perceptual cues to learned world 
    models~\citep{mmmu, cragmm}.
  \item \textbf{Relational, Logical \& Causal Reasoning} 
    ($\mathcal{R}_\text{caus}$, $n=455$): Multi-step inference over 
    entity relations, including counterfactual and causal queries 
    (e.g., \textit{``what would move if X were removed?''})~\citep{causalspatial, 
    marvel}.
  \item \textbf{Temporal \& Dynamic Reasoning} 
    ($\mathcal{R}_\text{temp}$, $n=218$): Tracking spatial configurations 
    across time, inferring motion trajectories, and predicting future 
    states~\citep{tbbench}.
  \item \textbf{Quantitative \& Comparative Reasoning} 
    ($\mathcal{R}_\text{quant}$, $n=503$): Metric and ordinal judgments 
    over spatial properties, distance, count, and angle,  requiring 
    calibrated visual measurement.
  \item \textbf{Perceptual Understanding} 
    ($\mathcal{R}_\text{percep}$, $n=422$): Low-level spatial perception,  
    object localization, scene-level layout recognition, and textual 
    spatial cues,  forming the perceptual substrate upon which higher-order 
    reasoning operates~\citep{mmvet, rsgpt}.
\end{enumerate}
Each category is further decomposed into \textit{sub-categories} (19 total) 
and \textit{tasks} (65 total), forming a four-level hierarchy (Table \ref{tab:task_taxonomy}): 
Category $\to$ Sub-category $\to$ Task $\to$ Instance. This granularity 
enables targeted diagnostics: a model may achieve strong aggregate accuracy 
while exhibiting categorical failure in, say, temporal reasoning or 
occlusion-conditioned physical inference,  a pattern that flat benchmarks 
cannot expose.

\textbf{Evaluation Framework.}
Let $\mathcal{B} = \{(I_i, Q_i, A_i^*)\}_{i=1}^{N}$ denote the benchmark, 
where $A_i^*$ is the ground-truth answer. The model generates a free-form response 
$\hat{A}_i = f_\theta(I_i, Q_i)$, evaluated against $A_i^*$ using 
an automated judge ($\S$\ref{sec:eval_harness},\ref{sec:harness_appendix}). This format 
demands genuine generative spatial reasoning and compositional description, 
exposing weaknesses masked by multiple-choice 
formats~\citep{mmvet, wasi2026spatialab, liu2025reevaluating}.
Together, these protocols reflect the dual demands of real-world spatial 
reasoning,  recognition under constraint and generation under 
ambiguity,  and form the basis of the automated evaluation and error 
analysis harnesses described in $\S$\ref{sec:error_analysis_main} and \ref{app:error_analysis}.

\section{\benchmarkname{}}
\label{sec:benchmark}
\benchmarkname{} is a large-scale, holistic benchmark for evaluating spatial 
reasoning in vision--language models (VLMs), constructed by consolidating and 
curating instances from 22 existing datasets through a four-stage automated 
pipeline ($\S$\ref{app:curation_pipeline}). The benchmark comprises 
\textbf{7,838 visual question--answer pairs} paired with \textbf{11,825 images}, 
organized under a principled four-level task hierarchy of \textbf{7 categories}, 
\textbf{19 sub-categories}, and \textbf{65 fine-grained tasks} 
($\S$\ref{sec:task-design-desc}, Table \ref{tab:task_taxonomy}). Unlike prior spatial benchmarks that target narrow 
slices of the problem space~\citep{whatsup23, embspatial24, spatialrgpt, 
robospatial24}, \benchmarkname{} achieves simultaneous coverage across all major 
dimensions of spatial cognition, from physical interaction and 3D geometry to 
temporal dynamics, causal inference, and knowledge-grounded spatial 
understanding. Both multiple-choice and open-ended evaluation formats are 
supported, enabling assessment of discriminative accuracy alongside generative 
spatial reasoning. Table~\ref{tab:benchmark_comparison} illustrates that 
\benchmarkname{} is the only benchmark achieving full coverage across all 22 
spatial reasoning dimensions identified in our taxonomy. Some examples are given in Figure \ref{fig:DatasetExample}, more examples with model responses and evaluations are available in $\S$\ref{sec:examples}.

\begin{figure*}
    \centering
    \includegraphics[width=\linewidth]{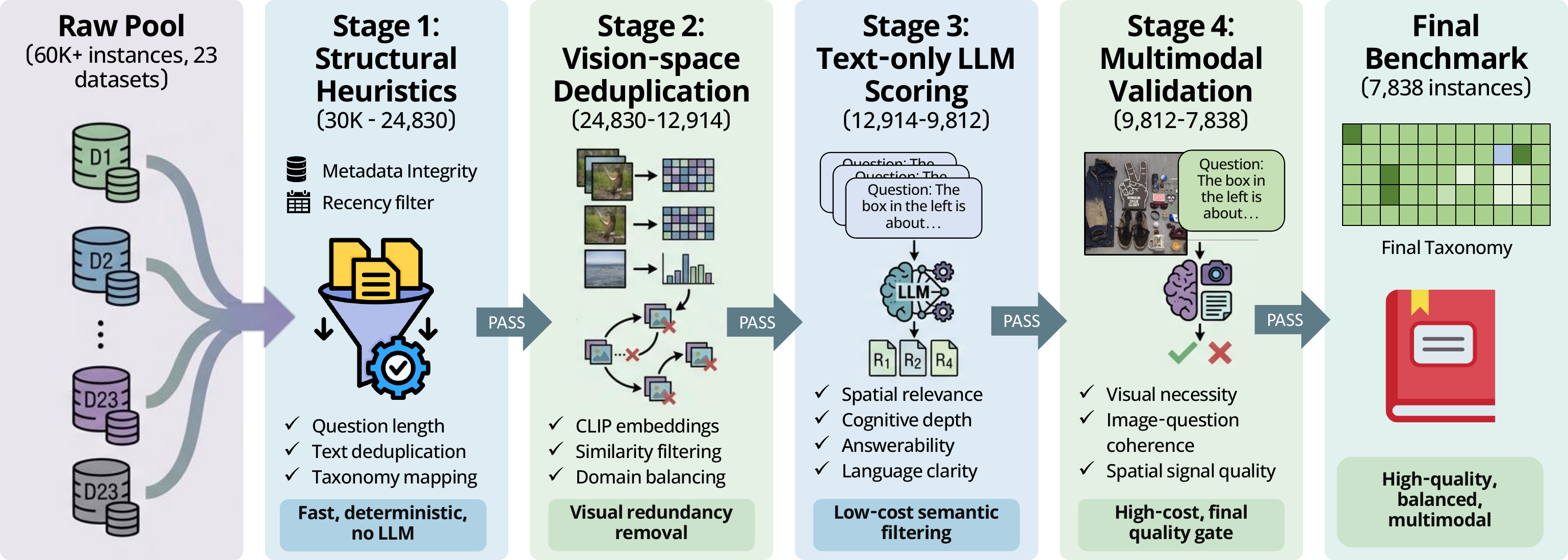}
    \caption{\textbf{Automated dataset curation pipeline.} The pipeline reduces 50,000 admitted instances (from $\sim$60K source instances across 22 datasets) to 7,838 through four stages: structural filtering, vision-space deduplication, text-only LLM scoring, and multimodal validation. Each stage removes low-quality or redundant data while increasing computational cost, resulting in a balanced and high-quality benchmark.}
    \label{fig:data-prep}
\end{figure*}

\subsection{Data Curation Pipeline}
\label{sec:curation_overview}
The benchmark was constructed using a four-stage automated curation pipeline (Figure~\ref{fig:data-prep}, Table~\ref{tab:pipeline_stats}) designed to be principled, reproducible, and transferable to other reasoning domains. From over 60,000 source instances across 22 datasets, 50,000 are admitted into the unified image--question--answer schema; the pipeline then applies progressively stricter quality criteria to obtain 7,838 instances (15.7\% retained; per-stage removals in Table~\ref{tab:per_stage_contribution}). Further details are provided in \S\ref{app:curation_pipeline}.

\textbf{Stage 1: Structural heuristics (50,000 $\to$ 24,830).}
Five deterministic, LLM-free filters are applied in sequence: metadata 
integrity validation (ensuring all image paths resolve and answer fields 
are non-empty), publication recency filtering (removing pre-2020 annotation 
artifacts), question length filtering ($[10, 200]$ tokens), SHA-256-based 
exact-text deduplication across source boundaries, and taxonomy remapping 
with non-spatial pruning. The last step operationalizes the \benchmarkname{} 
taxonomy as a quality gate, any instance that cannot be mapped to the 
65-task hierarchy is removed. Stage 1 eliminates $\sim$50\% of the raw pool 
at zero LLM cost.

\textbf{Stage 2: Vision-space deduplication (24,830 $\to$ 12,914).}
All images are encoded with a CLIP ViT-L/14 encoder and indexed in a FAISS 
flat index. Near-duplicate pairs (cosine similarity $> 0.97$) are clustered 
and deduplicated, retaining the instance with the highest text-quality 
signal per cluster. Subsequently, $K$-means clustering ($K=25$) over image 
embeddings identifies visual domain clusters; over-represented domains 
($>15\%$ of pool) are stratified-downsampled to ensure visual balance. 
This stage reveals that 36.4\% of Stage 1 survivors contain near-duplicate 
visual content across source boundaries, a cross-dataset redundancy 
undetectable by text-level filtering alone.

\textbf{Stage 3: Text-only LLM scoring (12,914 $\to$ 9,816).}
Each surviving instance is scored on four criteria via a single structured 
LLM call operating on text only: \textbf{R1} spatial relevance 
(threshold $\geq 3$), \textbf{R2} cognitive depth (threshold $\geq 2$), 
\textbf{R3} answerability from visual information alone (threshold $\geq 3$), 
and \textbf{R4} language clarity (threshold $\geq 3$). All four thresholds 
must be simultaneously satisfied; the four criteria flag 2,772, 2,432, 2,710, and 4 instances, removing their union of 3,098. Operating on text only reduces cost to 
approximately one-tenth of full multimodal evaluation, while R1 and R3 
together eliminate instances with language shortcuts or knowledge 
dependencies that circumvent genuine visual spatial reasoning.

\textbf{Stage 4: Multimodal LLM final pass (9,816 $\to$ 7,838).}
Three multimodal criteria are applied to the surviving pool. \textbf{R5} 
(visual necessity) presents the model with question and choices \textit{without} 
the image: instances answered correctly with high confidence from text alone (405) are discarded as 
harbouring language bias~\citep{goyal2017making, Decoupling25}. \textbf{R6} 
(image-question coherence) verifies that the referenced spatial scene and 
objects are present in the image. \textbf{R7} (spatial signal quality) scores 
the richness of spatial structure in the image on a 1--4 scale; instances 
scoring $\leq 2$ are removed, and R7 serves as the final ranking signal 
within taxonomy cells when quota constraints apply.

\noindent \textbf{Benchmark Statistics and Coverage.}
Table~\ref{tab:category_dist} reports the category distribution, determined by the availability of items from the 22 source datasets after filtering and the applied per-category and per-task coverage thresholds. Thus, the distribution reflects benchmark composition rather than the prevalence of spatial skills in any natural population. Since the overall score is instance-weighted (the mean of all 7,838 per-instance scores), we also report the unweighted macro-average across seven categories (Table~\ref{tab:main-open-accuracy-new}, column \textit{Macro}). The resulting rankings are highly consistent with the weighted scores (Kendall's $\tau=0.933$), with at most a two-position shift and the top four and bottom two models unchanged. See $\S$\ref{sec:task-design-desc} for details.

\subsection{Automated Evaluation Harness}
\label{sec:eval_harness}
To enable reproducible, large-scale scoring across different models and thousands of
spatial reasoning tasks, we developed \textsc{HarnessEvaluator}, a three-stage
automated pipeline for structured signal extraction, error taxonomy induction,
and cross-model statistical synthesis.
At first, each model response is passed to an LLM judge under a
zero-shot structured prompt that produces four binary scores per instance:
\textit{accuracy}, \textit{spatial
elements}, \textit{spatial relations}, and \textit{spatial reasoning}.
The decomposition is intentional: overall accuracy conflates distinct
competencies, whereas the three stage scores are \emph{output-level
annotations} of the content a response commits to: whether the entities it
names are those the question requires (elements), whether the relations it
states are correct (relations), and whether its stated inference reaches the
gold answer (reasoning). They are dissociable from correctness by design
($\S$\ref{subsubsec:s3_reasoning}) and agree with three human annotators who
see the image at Cohen's $\kappa = 0.84$--$0.91$, matching inter-annotator
agreement ($\S$\ref{sec:stage_validation}). More details are available in
$\S$\ref{sec:harness_appendix}.
The code and instructions for reproducing the experiments are provided in the supplementary materials.

\subsection{Error Analysis Pipeline}
\label{sec:error_analysis_main}

Standard evaluation in visual reasoning benchmarks reports aggregate or category-level accuracy, capturing \emph{what} models get wrong but not \emph{why}. This obscures heterogeneous failure mechanisms and limits diagnostic insight. To address this, we introduce an \emph{Automated Error Analysis Pipeline} for fine-grained, reproducible analysis of spatial reasoning failures.

The pipeline comprises three stages: \textbf{(1) structured signal extraction}, \textbf{(2) inductive error taxonomy induction}, and \textbf{(3) cross-model diagnostic synthesis}, transforming raw predictions into interpretable, statistically grounded insights.
\\
\textbf{Stage 1: Structured Signal Extraction.}
Each prediction is mapped to a multi-attribute representation capturing correctness and failure characteristics, including answer validity, and reasoning coherence. This separates qualitatively distinct failure modes (e.g., formatting, reasoning, perceptual errors) and partitions incorrect predictions into disjoint error pools for homogeneous analysis.
\\
\textbf{Stage 2: Error Taxonomy Induction.}
We adopt a bottom-up approach, deriving error types directly from failures. Each incorrect instance (question, gold answer, prediction) is embedded into a failure-aware semantic space capturing \emph{patterns of mistakes}. Density-based clustering (HDBSCAN) identifies recurring failure modes, which are automatically labeled via an LLM using representative examples. These clusters are then mapped to a fixed reference taxonomy (e.g., perceptual, grounding, transformation, multi-step reasoning) for consistent cross-model comparison.
\\
\textbf{Stage 3: Cross-Model Diagnostic Synthesis.}
Error labels are aggregated into per-model \emph{error profiles} and \emph{skill vectors}, capturing both failure patterns and spatial competencies. We apply McNemar tests for paired accuracy differences, bootstrap confidence intervals, and effect sizes with Bonferroni correction. An LLM-based synthesis module generates structured, evidence-backed diagnostic reports.

This pipeline yields insights beyond standard evaluation: error types transcend benchmark categories, models with similar accuracy exhibit distinct error profiles, and key bottlenecks (e.g., spatial transformation, quantitative reasoning) persist across models with large human--model gaps. Further details are available in $\S$\ref{app:error_analysis}. The code and instructions for reproducing the experiments are provided via the Code URL in the submission form.

\begin{table*}[t]
\centering
\caption{Open-ended evaluation accuracy (\%)($\uparrow$) across spatial reasoning categories. \textit{Overall} is the mean of all 7,838 per-instance scores; \textit{Macro} is the unweighted mean of the seven category accuracies. Best value per model group is \underline{\textbf{bold and underlined}}. Every instance is scored for every model (no missing responses).}
\label{tab:main-open-accuracy-new}
\vspace{-2mm}
\resizebox{\textwidth}{!}{%
\begin{tabular}{l|ccccccc|cc}
\toprule
\multirow{2}{*}{\textbf{Model}}
& \textbf{Phys.} & \textbf{Pos.Geo.} & \textbf{Knowledge} & \textbf{Re.Lo.Ca.} & \textbf{Temporal} & \textbf{Quant.} & \textbf{Percept.} & \textbf{Overall} & \textbf{Macro} \\
& (\#1312) & (\#2596) & (\#2332) & (\#455) & (\#218) & (\#503) & (\#422) & (\#7838) & (7 cat.) \\
\midrule
\multicolumn{10}{l}{\textbf{\textit{Proprietary Models}}} \\
\rowcolor{closed_models!50}
Claude 4.5 Haiku           & 31.48 & 29.75 & 49.23 & 47.91 & 53.21 & \underline{\textbf{17.30}} & 42.89 & 37.45 & 38.82 \\
\rowcolor{closed_models!50}
Gemini-2.5-Flash           & 35.90 & 35.68 & 40.93 & 49.45 & 41.74 & 11.55 & 45.02 & 36.99 & 37.18 \\
\rowcolor{closed_models!50}
Gemini-3.1-Flash-Lite      & \underline{\textbf{46.49}} & \underline{\textbf{42.22}} & \underline{\textbf{52.62}} & 49.89 & 50.92 & 15.51 & \underline{\textbf{49.76}} & \underline{\textbf{45.20}} & \underline{\textbf{43.92}} \\
\rowcolor{closed_models!50}
GPT-4o-mini                & 26.37 & 24.10 & 23.28 & 42.86 & 23.39 & 13.52 & 41.23 & 25.42 & 27.82 \\
\rowcolor{closed_models!50}
GPT-5-mini                 & 38.87 & 35.17 & 52.60 & 55.60 & 54.13 & 16.10 & 46.92 & 41.95 & 42.77 \\
\rowcolor{closed_models!50}
o4-mini                    & 37.50 & 35.09 & 47.83 & \underline{\textbf{55.82}} & \underline{\textbf{55.50}} & 16.10 & 45.50 & 40.32 & 41.91 \\
\midrule
\multicolumn{10}{l}{\textbf{\textit{Open-Source Models}}} \\
\rowcolor{open_models_large!60}
Gemma-3-4B-it              & 23.70 & 23.04 & 11.54 & 32.53 & 10.09 &  8.15 & 36.26 & 19.66 & 20.76 \\
\rowcolor{open_models_large!60}
Qwen3-VL-8B-Instruct       & 34.53 & 34.78 & 31.40 & 44.62 & 45.41 & 15.11 & 40.28 & 33.45 & 35.16 \\
\rowcolor{open_models_large!60}
Qwen3.5-9B                 & 23.34 & 23.42 & 21.83 & 31.87 & 35.32 &  7.75 & 36.73 & 23.10 & 25.75 \\
\rowcolor{open_models_large!60}
Llama-3.2-11B-Vision-Ins.  & 23.78 & 24.85 & 17.58 & 37.14 & 23.39 &  8.75 & 34.60 & 22.54 & 24.30 \\
\rowcolor{open_models_large!60}
Gemma-4-31B-it             & \underline{\textbf{44.59}} & 33.20 & 25.56 & 43.74 & 48.17 & \underline{\textbf{15.31}} & \underline{\textbf{49.53}} & 33.50 & 37.16 \\
\rowcolor{open_models_large!60}
Aya-Vision-32B             & 24.07 & 21.93 & 16.90 & 35.46 & 26.61 & \underline{\textbf{15.31}} & 40.52 & 22.89 & 25.83 \\
\rowcolor{open_models_large!60}
Qwen3.6-35B-A3B            & 35.31 & 33.22 & \underline{\textbf{39.38}} & 45.81 & 31.13 & 11.33 & 40.67 & 34.84 & 33.84 \\
\rowcolor{open_models_large!60}
Kimi K2.5                  & 33.08 & 31.97 & 34.32 & 39.07 & 36.70 & 10.54 & 42.18 & 32.45 & 32.55 \\
\rowcolor{open_models_large!60}
GLM-4.5V                   & 30.95 & \underline{\textbf{37.30}} & 34.06 & \underline{\textbf{50.77}} & 44.50 & \underline{\textbf{15.31}} & 47.74 & \underline{\textbf{35.29}} & \underline{\textbf{37.23}} \\
\rowcolor{open_models_large!60}
Mistral Small 2603         & 26.07 & 24.50 & 29.42 & 36.48 & \underline{\textbf{50.92}} & 14.31 & 32.70 & 27.32 & 30.63 \\
\midrule
\rowcolor{human_baseline!70}
\textbf{\textit{Human Baseline}} & 87.35 & 89.10 & 94.17 & 94.51 & 91.28 & 95.23 & 91.71 & 91.22 & 91.91 \\
\bottomrule
\end{tabular}
}
\end{table*}

\section{Experiments and Evaluation}
We evaluate a diverse set of 16 open- and closed-source models on \benchmarkname{}.% to quantify spatial reasoning across all 07 task categories.

\textbf{Models.} 
We categorize the 16 evaluated models into two groups. \textbf{Proprietary models} include 
Claude 4.5 Haiku \citep{anthropic2025haiku45},
Gemini-2.5-Flash \citep{geminiteam2025geminifamilyhighlycapable},
Gemini-3.1-Flash-Lite \citep{gemini32025},
GPT-4o-mini \citep{openai2024gpt4ocard}, 
GPT-5-mini \citep{GPT5_26},
and o4-mini \citep{openai_o3_o4mini_2025}.
\textbf{Open-source models} comprise 
Gemma-3-4B-it \citep{gemma3_2025},
Qwen3-VL-8B-Instruct \citep{Bai2025Qwen3VLTR},
Qwen3.5-9B \citep{qwen3.5},
Llama-3.2-11B-Vision-Instruct \citep{grattafiori2024llama3herdmodels},
Gemma-4-31B-it \citep{gemma4_2026},
Aya-Vision-32B \citep{Dash2025AyaVA},
Qwen3.6-35B-A3B \citep{qwen36_35b_a3b},
Kimi K2.5 \citep{kimiteam2025kimi2.5},
GLM-4.5V \citep{vteam2025glm45vglm41vthinkingversatilemultimodal}, and
Mistral Small 2603 \citep{Liu2026Ministral3}.

We also report a \textbf{human baseline} ($\S$\ref{sec:human_eval}): three annotators answered all 7,838 items in open form ($\sim$150 hours each; 23,514 responses), scored by the same judge, with an item counted correct when at least two of three annotators are correct.

\textbf{Evaluation Process and Metrics.}
Models see the answer choices as context and generate free-form responses, which an LLM judge scores for semantic equivalence to the gold answer using the question, gold answer, and full response text (no image); this single mode is used for all reported results. Full prompt details and evaluation protocols are provided in $\S$\ref{sec:apx-more-Evaluation}. 
To validate the reliability of the LLM judge, we conduct an LLM--human agreement analysis ($\S$\ref{sec:apx-more-Evaluation}), comparing model judgments against human annotations using accuracy and Cohen’s $\kappa$. Table~\ref{tab:judge_human_tasktype} shows that the judge achieves perfect agreement with the human majority vote ($\kappa = 1.0$, accuracy $= 1.0$), while human annotators exhibit substantial but imperfect agreement (average pairwise $\kappa = 0.81$). 
These results indicate that the LLM judge reliably reproduces the aggregated human decision boundary, supporting its use for scalable evaluation. The stage-wise annotations are validated separately: on 140 responses per dimension, the judge agrees with three annotators who see the image at $\kappa = 0.914$ (elements), $0.871$ (relations), and $0.843$ (reasoning), within 0.05 of inter-annotator agreement (Table~\ref{tab:stage_audit}). Additional experimental details, including generation settings and evaluation procedures, are provided in $\S$\ref{sec:apx-more-Evaluation}. Prompts are available in Appendix \ref{sec:prompts}.

\textbf{Hard-Case Construction and Agent-Based Evaluation Setup.}
We construct a hard-case evaluation set consisting of instances that remain unsolved by all evaluated frontier VLMs. For each task category, we sample 25 such cases, resulting in a balanced and adversarial subset that explicitly targets current model failure modes. This design ensures that improvements measured on this set reflect genuine progress on previously intractable problems rather than overlap with standard benchmark capabilities.
We evaluate two agentic systems ($\S$\ref{sec:agents}): (i) \textbf{SpatioXolver} \cite{wasi2026spatialab}, a multi-agent framework that decomposes spatial reasoning into specialized roles, and (ii) a \textbf{Claude Code-based agent} \citep{anthropic2026claudecode}, which performs sequential reasoning with programmatic and tool-assisted execution. Both systems receive identical inputs under the same evaluation constraints to ensure fair comparison, with reported default setup. The primary difference lies in their reasoning strategy, with \textbf{SpatioXolver} emphasizing parallel decomposition while the Claude-based agent relies on iterative, code-driven reasoning.

\section{Findings and Analysis}
\subsection{Overall Results}

Table~\ref{tab:main-open-accuracy-new} shows a substantial human--model gap: humans achieve 91.22\% overall accuracy, compared with 45.20\% for the best model, \textsc{Gemini-3.1-Flash-Lite}. The gap persists across categories, indicating broad rather than isolated weaknesses. \textsc{Gemini-3.1-Flash-Lite} and \textsc{GPT-5-mini} lead among proprietary models, while \textsc{GLM-4.5V} is the strongest open model and surpasses several proprietary systems. \textit{Quantitative \& Comparative} reasoning is the clearest bottleneck and the lowest-scoring category for all 16 models (7.75--17.30\%), while \textit{Positional \& Geometric} reasoning also remains challenging despite its central role in spatial cognition. Open models show greater variation, with larger models such as \textsc{Gemma-4-31B-it} and \textsc{Qwen3.6-35B-A3B} narrowing the gap in several categories but remaining weaker on knowledge-intensive tasks. Overall, no model performs consistently well across all spatial dimensions: the Kendall $\tau$ between category-level model rankings averages 0.54 (0.36--0.68), and 6 of 16 models shift by five or more rank positions between their overall rank and at least one category rank (e.g., \textsc{Gemma-4-31B-it} is 2nd in Physical but 11th in Knowledge; Table~\ref{tab:rank_instability}). Single-family evaluation would therefore mis-rank these models, highlighting limited cross-category generalization and persistent weaknesses in visual grounding and multi-step spatial reasoning.

\begin{figure}[t]
    \centering
    \includegraphics[width=\linewidth]{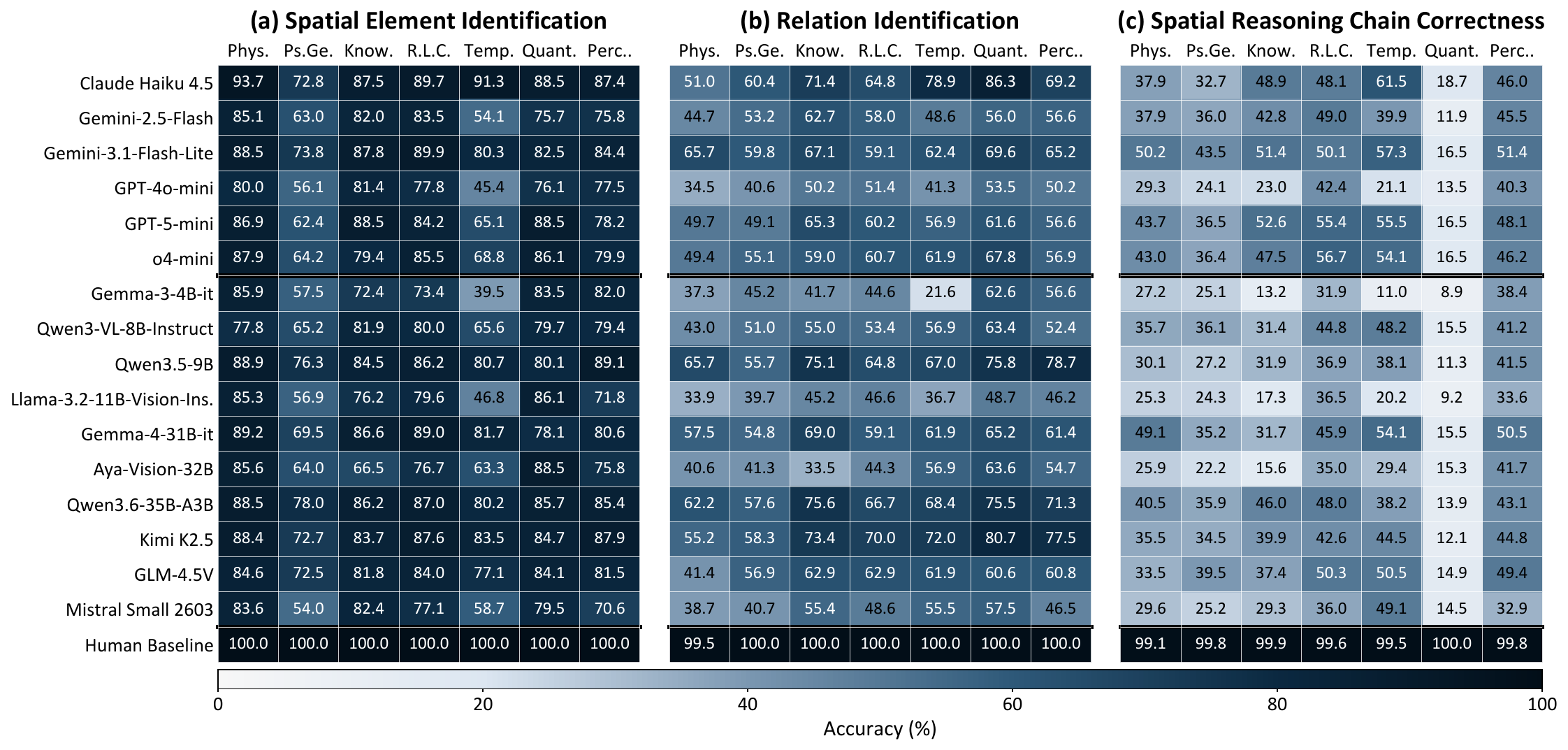}

\caption{\textbf{Category-wise performance across three spatial reasoning steps: element identification, relation identification, and reasoning-chain correctness.} Each cell reports open-ended evaluation accuracy (\%), with darker shading indicating higher accuracy. Columns correspond to seven spatial categories, while rows group proprietary and open-source models.}
    \label{fig:three-stage-performance}
\end{figure}

\subsection{From Spatial Perception to Multi-Step Reasoning}
\label{sec:three-stage-analysis}
Figure~\ref{fig:three-stage-performance} decomposes spatial reasoning into three stages: \emph{Spatial Element Identification}, \emph{Relation Identification}, and \emph{Spatial Reasoning Chains}, measuring entity recognition, relation determination, and multi-step reasoning, respectively. This decomposition reveals a consistent gap between recognizing spatial information and reasoning over it.

\textbf{A sharp perception-to-reasoning collapse.}
Across models and categories, accuracy generally decreases from element identification to relation identification and then to reasoning-chain correctness. The contrast is especially pronounced in \textit{Quantitative} reasoning: models achieve 75.7--88.5\% in Step 1 and 48.7--86.3\% in Step 2, but only 8.9--18.7\% in Step 3. Even Claude Haiku 4.5, the strongest model in this category, falls from 88.5\% and 86.3\% in the first two stages to 18.7\% in the reasoning chain. A similar pattern appears in \textit{Physical} reasoning, where Claude Haiku 4.5 reaches 93.7\% in Step 1 but only 37.9\% in Step 3. In contrast, human performance remains nearly unchanged across the three stages (100.0\%, 99.9\%, and 99.7\%), indicating that the degradation is primarily associated with compositional reasoning rather than basic visual ambiguity.

\textbf{The reasoning bottleneck is category dependent.}
The magnitude of this degradation varies substantially across spatial dimensions. \textit{Relational, Logical \& Causal Reasoning} (\textit{R.L.C.}) retains the strongest reasoning-chain performance, with o4-mini, GPT-5-mini, GLM-4.5V, and Gemini-3.1-Flash-Lite reaching 56.7\%, 55.4\%, 50.3\%, and 50.1\%, respectively. In contrast, \textit{Positional \& Geometric Reasoning} (\textit{Ps.Ge.}) is a major perceptual bottleneck: four models fall below 60\% even at Step 1, including Mistral Small 2603 (54.0\%), GPT-4o-mini (56.1\%), Llama-3.2-11B-Vision (56.9\%), and Gemma-3-4B-it (57.5\%). \textit{Temporal} reasoning is difficult at both stages, with smaller models showing particularly severe degradation; Gemma-3-4B-it drops from 39.5\% in Step 1 to 11.0\% in Step 3, whereas Claude Haiku 4.5 maintains 91.3\% to 61.5\%. Thus, different spatial dimensions impose different bottlenecks: some primarily challenge perception, while others expose failures in multi-step composition.

\textbf{Reasoning ability, rather than perception alone, separates stronger models.}
The stage-wise breakdown also reveals capabilities that aggregate accuracy can obscure. Open-weight models can be highly competitive in relation identification: Qwen3.5-9B reaches 75.1\% in \textit{Knowledge} and 78.7\% in \textit{Perceptual} reasoning, while Kimi K2.5 reaches 80.7\% and 77.5\% in \textit{Quantitative} and \textit{Perceptual} reasoning, respectively. Yet these gains do not consistently translate into reasoning-chain accuracy. Conversely, reasoning-tuned models show their largest advantage precisely at Step 3. In \textit{Knowledge} reasoning, GPT-4o-mini achieves 23.0\% at Step 3, compared with 47.5\% for o4-mini and 52.6\% for GPT-5-mini; in \textit{Temporal} reasoning, the corresponding scores are 21.1\%, 54.1\%, and 55.5\%. This asymmetric improvement suggests that stronger reasoning capabilities primarily help models compose and manipulate already identified spatial information rather than visual recognition.

\textbf{Persistent strengths and failure modes.}
\textit{Perceptual} reasoning is comparatively uniform across models, with Step 1 accuracy ranging from 70.6\% to 89.1\% and Step 3 accuracy from 32.9\% to 51.4\%. In contrast, \textit{Knowledge}-grounded reasoning exposes a pronounced gap in multi-step inference: open-weight models such as Gemma-3-4B-it and Llama-3.2-11B fall to 13.2\% and 17.3\% at Step 3, while GPT-5-mini and Gemini-3.1-Flash-Lite reach 52.6\% and 51.4\. Taken together, these results show that current VLMs are substantially better at \emph{identifying} spatial information than at \emph{composing} it into a correct reasoning chain. The stage-wise decomposition therefore exposes failure patterns that a single end-to-end accuracy score would conceal.
More detailed breakdowns are provided in $\S$~\ref{app:ModelPerformanceBreakdown}

\subsection{Error Analysis}
\label{sec:error_analysis_main}
To localize failures beyond aggregate accuracy, we analyze model errors using our automated pipeline ($\S$\ref{sec:eval_harness}), which assigns each error to the earliest verifiable failure stage in a two-level taxonomy of 7 categories and 38 subcategories ($\S$\ref{sec:error_taxonomy}). It separates proximate causes from downstream effects.
\\
A clear scaling pattern emerges: smaller models are dominated by \emph{perceptual} (E1) and \emph{spatial grounding} (E2) errors, whereas larger models shift toward \emph{spatial transformation} (E3) and \emph{multi-step reasoning} (E5). Thus, improved perception and grounding reduce early-stage failures, but compositional reasoning remains a persistent bottleneck. \emph{Format and refusal} errors (E7), however, persist across model scales, indicating failures that are not directly tied to spatial capability.
\\
E1 and E3 provide the clearest evidence of these limitations. Perceptual errors, including object recognition and scene understanding, remain across scales, while E3 errors in 2D folding and 3D rotation remain substantial even for larger models such as \textsc{GPT-5-mini} and \textsc{Gemini-2.5-Flash}. In particular, 3D rotation errors occur across nearly all models, suggesting that stronger scaling alone does not reliably produce spatial transformation ability or viewpoint-consistent reasoning.
\\
Three broader patterns emerge. First, early perception and grounding errors propagate into downstream reasoning failures (E5, E6). Second, E7 errors remain common on constrained-output tasks, revealing a gap between general instruction following and task-specific output requirements. Third, \emph{language--spatial mapping} errors (E6) are concentrated in egocentric settings, pointing to persistent difficulties with reference-frame alignment. These patterns motivate 3D-aware supervision for spatial transformations, stronger calibration for constrained outputs, and explicit training for perspective and reference-frame alignment. Full taxonomy and per-model analyses are provided in $\S$\ref{sec:error_taxonomy} and $\S$\ref{app:error_analysis}.

\subsection{Agent-Based Hard Case Evaluation}

Agent-based decomposition recovers some instances unsolved by standalone VLMs, but gains vary by reasoning type. The Claude Code Agent performs better on knowledge-grounded and quantitative tasks, indicating stronger symbolic and retrieval capabilities. In contrast, \textsc{SpatioXolver} \cite{wasi2026spatialab} shows clear advantages in relational and temporal reasoning, likely due to step-wise multi-agent decomposition. Both systems perform identically on perceptual tasks, suggesting limited impact on low-level visual interpretation, and both fail on physical and geometric reasoning, exposing persistent gaps. Overall, \textsc{SpatioXolver} achieves higher aggregate performance, while complementary strengths indicate potential for hybrid designs.

\definecolor{ash_color}{RGB}{230,230,230}
\definecolor{cell_color_1}{RGB}{248,250,253}

\begin{table}[h]
\centering
\caption{Agent-based performance on hard-case evaluation (25 hard tasks per category).}
\label{tab:agent_hardcase}
\resizebox{\linewidth}{!}{
\begin{tabular}{l|c|c|c}
\toprule
\rowcolor{ash_color!90}
\textbf{Category} & \textbf{Claude Code Agent} & \textbf{\textsc{SpatioXolver}} & \textbf{Gap} (\textsc{SpatioXolver} $-$ Claude Code) \\
\midrule
\cellcolor{cell_color_1!25}Knowledge-Grounded Reasoning & 16.00\% & 12.00\% & -4.00 \\
\cellcolor{cell_color_1!20}Perceptual Understanding & 20.00\% & 20.00\% & 0.00 \\
\cellcolor{cell_color_1!15}Physical Reasoning & 0.00\% & 0.00\% & 0.00 \\
\cellcolor{cell_color_1!10}Positional \& Geometric Reasoning & 0.00\% & 0.00\% & 0.00 \\
\cellcolor{cell_color_1!20}Quantitative \& Comparative Reasoning & 8.00\% & 0.00\% & -8.00 \\
\cellcolor{cell_color_1!25}Relational, Logical \& Causal Reasoning & 12.00\% & 28.00\% & +16.00 \\
\cellcolor{cell_color_1!15}Temporal \& Dynamic Reasoning & 4.00\% & 24.00\% & +20.00 \\
\midrule
\rowcolor{ash_color!50}
\textbf{Overall} & 8.57\% & 12.00\% & +3.43 \\
\bottomrule
\end{tabular}}
\end{table}
\vspace{-2mm}
\section{Concluding Remarks}
\vspace{-2mm}
In this work, we introduced \benchmarkname{}, a large-scale benchmark for holistic spatial reasoning in multimodal models. By unifying 22 existing datasets into 7,838 question--image pairs and organizing them into 7 categories, 19 sub-categories, and 65 tasks, \benchmarkname{} provides a unified view of spatial reasoning beyond narrow, task-specific evaluations.
We also developed automated evaluation and error-analysis tools for reproducible benchmarking and fine-grained diagnosis. Our results reveal large and uneven gaps across spatial skills, especially in compositional, causal, and 3D perspective reasoning, which are often missed by existing benchmarks. Overall, \benchmarkname{} provides a practical foundation for more systematic evaluation and development of multimodal spatial reasoning.

\subsection*{AI Use Statement}
We used generative AI tools for several research and writing tasks. An LLM-as-a-judge was used as part of the evaluation pipeline, with its reliability assessed through human--AI agreement analysis before deployment for verification. We also used generative AI tools for proofreading, improving manuscript readability, debugging code, and formatting tables and figures. After preparing the initial draft, we used Stanford Agentic Reviewer, developed by the Stanford ML Group, to obtain an initial review of the manuscript, identify potential issues in the methodology, experiments, and presentation, and suggest related work for further consideration. All AI-assisted outputs were reviewed and verified by the authors. We take full responsibility for the final content of this work, including its claims, analyses, code, and released artifacts.

% (This section is \textbf{required} and does not count toward the page limit.)

% In this work, we used generative AI tools for [tasks with required disclosure].
% We have not used generative AI tools for [other tasks with required disclosure],
% and [the rest of the required disclosure tasks] are not applicable to this work.
% Additionally, we used generative AI tools for [tasks with recommended
% disclosure]. We have reviewed all AI-assisted work. [Elaborate. For example, “we
% checked LLM-generated research ideas for potential plagiarism through a manual
% literature survey”, “LLM-generated code was verified and tested for correctness
% by 2 authors”, etc.]. We take responsibility for the final content of this work,
% including text, claims or artifacts produced with the aid of generative AI.

% See the ICLR 2027 AI Policy for Authors for more details. This statement should
% not be more than 1 page.

\subsection*{Ethics statement}
We have taken multiple steps to ensure ethical compliance throughout the development of this work. All images used in this benchmark are sourced from previously published or publicly available datasets, ensuring adherence to established usage and licensing norms. Where applicable, associated metadata was removed to protect privacy, and personally identifiable features (e.g., human faces or license plates) were minimized or excluded.
The dataset was carefully curated with attention to copyright and licensing considerations, though minor oversights may occur despite best efforts. The benchmark construction process emphasizes transparency and fairness, with care taken to avoid disproportionate or harmful representation of any demographic group. We adhere to the ICLR Code of Ethics and confirm that no human subjects or sensitive personal data were collected or introduced as part of this work.

\subsection*{Reproducibility statement}
All relevant implementation details, including hyperparameters, prompts, temperature settings, token limits, and evaluation protocols, are documented in the appropriate sections of the paper. These details are sufficient to reproduce our reported results on the benchmark. Upon acceptance, we will release the complete codebase with full data and evaluation scripts.

% (This section is \textbf{recommended} and does not count toward the page limit.)

% It is important that the work published in ICLR is reproducible. Authors are
% strongly encouraged to include a paragraph-long Reproducibility Statement at the
% end of the main text (before references) to discuss the efforts that have been
% made to ensure reproducibility. This paragraph should not itself describe
% details needed for reproducing the results, but rather reference the parts of
% the main paper, appendix, and supplemental materials that will help with
% reproducibility. For example, for novel models or algorithms, a link to an
% anonymous downloadable source code can be submitted as supplementary materials;
% for theoretical results, clear explanations of any assumptions and a complete
% proof of the claims can be included in the appendix; for any datasets used in
% the experiments, a complete description of the data processing steps can be
% provided in the supplementary materials. Each of the above are examples of
% things that can be referenced in the reproducibility statement.

% \subsubsection*{Author Contributions}
% If you'd like to, you may include  a section for author contributions as is done
% in many journals. This is optional and at the discretion of the authors.

% \subsubsection*{Acknowledgments}
% Use unnumbered third level headings for the acknowledgments. All
% acknowledgments, including those to funding agencies, go at the end of the paper.

\bibliography{work}

@misc{omnibench,
  title={ OmniBench: Towards The Future of Universal Omni-Language Models },
  author={ Yizhi Li and Yinghao Ma and Ge Zhang and Ruibin Yuan and Kang Zhu and Hangyu Guo and Yiming Liang and Jiaheng Liu and Zekun Wang and Jian Yang and Siwei Wu and Xingwei Qu and Jinjie Shi and Xinyue Zhang and Zhenzhu Yang and Yidan Wen and Yanghai Wang and Shihao Li and Zhaoxiang Zhang and Zachary Liu and Emmanouil Benetos and Wenhao Huang and Chenghua Lin },
  year={ 2024 },
  eprint={ 2409.15272 },
  archivePrefix={arXiv},
  primaryClass={ cs.CL },
  url={ https://arxiv.org/abs/2409.15272 }
}

@inbook{campello2013density,
  title = {Density-Based Clustering Based on Hierarchical Density Estimates},
  ISBN = {9783642374562},
  ISSN = {1611-3349},
  url = {http://dx.doi.org/10.1007/978-3-642-37456-2_14},
  DOI = {10.1007/978-3-642-37456-2_14},
  booktitle = {Advances in Knowledge Discovery and Data Mining},
  publisher = {Springer Berlin Heidelberg},
  author = {Campello,  Ricardo J. G. B. and Moulavi,  Davoud and Sander,  Joerg},
  year = {2013},
  pages = {160–172}
}

@misc{spatial457,
  title={ Spatial457: A Diagnostic Benchmark for 6D Spatial Reasoning of Large Multimodal Models },
  author={ Xingrui Wang and Wufei Ma and Tiezheng Zhang and Celso M de Melo and Jieneng Chen and Alan Yuille },
  year={ 2025 },
  eprint={ 2502.08636 },
  archivePrefix={arXiv},
  primaryClass={ cs.CV },
  url={ https://arxiv.org/abs/2502.08636 }
}

@misc{mathvision,
  title={ Measuring Multimodal Mathematical Reasoning with MATH-Vision Dataset },
  author={ Ke Wang and Junting Pan and Weikang Shi and Zimu Lu and Mingjie Zhan and Hongsheng Li },
  year={ 2024 },
  eprint={ 2402.14804 },
  archivePrefix={arXiv},
  primaryClass={ cs.CV },
  url={ https://arxiv.org/abs/2402.14804 }
}

@misc{babyvision,
  title={ BabyVision: Visual Reasoning Beyond Language },
  author={ Liang Chen and Weichu Xie and Yiyan Liang and Hongfeng He and Hans Zhao and Zhibo Yang and Zhiqi Huang and Haoning Wu and Haoyu Lu and Y. charles and Yiping Bao and Yuantao Fan and Guopeng Li and Haiyang Shen and Xuanzhong Chen and Wendong Xu and Shuzheng Si and Zefan Cai and Wenhao Chai and Ziqi Huang and Fangfu Liu and Tianyu Liu and Baobao Chang and Xiaobo Hu and Kaiyuan Chen and Yixin Ren and Yang Liu and Yuan Gong and Kuan Li },
  year={ 2026 },
  eprint={ 2601.06521 },
  archivePrefix={arXiv},
  primaryClass={ cs.CV },
  url={ https://arxiv.org/pdf/2601.06521 }
}

@misc{spatialdise,
  title={ Spatial-DISE: A Unified Benchmark for Evaluating Spatial Reasoning in Vision-Language Models },
  author={ Xinmiao Huang and Qisong He and Zhenglin Huang and Boxuan Wang and Zhuoyun Li and Guangliang Cheng and Yi Dong and Xiaowei Huang },
  year={ 2025 },
  eprint={ 2510.13394 },
  archivePrefix={arXiv},
  primaryClass={ cs.CV },
  url={ https://arxiv.org/abs/2510.13394 }
}

@misc{mmiq,
  title={ MM-IQ: Benchmarking Human-Like Abstraction and Reasoning in Multimodal Models },
  author={ Huanqia Cai and Yijun Yang and Winston Hu },
  year={ 2025 },
  eprint={ 2502.00698 },
  archivePrefix={arXiv},
  primaryClass={ cs.AI },
  url={ https://arxiv.org/abs/2502.00698 }
}

@misc{mmsibench,
  title={ MMSI-Bench: A Benchmark for Multi-Image Spatial Intelligence },
  author={ Sihan Yang and Runsen Xu and Yiman Xie and Sizhe Yang and Mo Li and Jingli Lin and Chenming Zhu and Xiaochen Chen and Haodong Duan and Xiangyu Yue and Dahua Lin and Tai Wang and Jiangmiao Pang },
  year={ 2025 },
  eprint={ 2505.23764 },
  archivePrefix={arXiv},
  primaryClass={ cs.CV },
  url={ https://arxiv.org/pdf/2505.23764 }
}

@misc{tbbench,
  title={ TB-Bench: Training and Testing Multi-Modal AI for Understanding Spatio-Temporal Traffic Behaviors from Dashcam Images/Videos },
  author={ Korawat Charoenpitaks and Van-Quang Nguyen and Masanori Suganuma and Kentaro Arai and Seiji Totsuka and Hiroshi Ino and Takayuki Okatani },
  year={ 2025 },
  eprint={ 2501.05733 },
  archivePrefix={arXiv},
  primaryClass={ cs.CV },
  url={ https://arxiv.org/abs/2501.05733 }
}

@misc{rsgpt,
  title={ RSGPT: A Remote Sensing Vision Language Model and Benchmark },
  author={ Yuan Hu and Jianlong Yuan and Congcong Wen and Xiaonan Lu and Xiang Li },
  year={ 2023 },
  eprint={ 2307.15266 },
  archivePrefix={arXiv},
  primaryClass={ cs.CV },
  url={ https://arxiv.org/abs/2307.15266 }
}

@misc{geobenchvlm,
  title={ GEOBench-VLM: Benchmarking Vision-Language Models for Geospatial Tasks },
  author={ Muhammad Sohail Danish and Muhammad Akhtar Munir and Syed Roshaan Ali Shah and Kartik Kuckreja and Fahad Shahbaz Khan and Paolo Fraccaro and Alexandre Lacoste and Salman Khan },
  year={ 2024 },
  eprint={ 2411.19325 },
  archivePrefix={arXiv},
  primaryClass={ cs.CV },
  url={ https://arxiv.org/abs/2411.19325 }
}

@misc{mcbench,
  title={ MC-Bench: A Benchmark for Multi-Context Visual Grounding in the Era of MLLMs },
  author={ Yunqiu Xu and Linchao Zhu and Yi Yang },
  year={ 2024 },
  eprint={ 2410.12332 },
  archivePrefix={arXiv},
  primaryClass={ cs.CV },
  url={ https://arxiv.org/abs/2410.12332 }
}

@misc{wearvqa,
  title={ WearVQA: A Visual Question Answering Benchmark for Wearables in Egocentric Authentic Real-world scenarios },
  author={ Eun Chang and Zhuangqun Huang and Yiwei Liao and Sagar Ravi Bhavsar and Amogh Param and Tammy Stark and Adel Ahmadyan and Xiao Yang and Jiaqi Wang and Ahsan Abdullah and Giang Nguyen and Akil Iyer and David Hall and Elissa Li and Shane Moon and Nicolas Scheffer and Kirmani Ahmed and Babak Damavandi and Rakesh Wanga and Anuj Kumar and Rohit Patel and Xin Luna Dong },
  year={ 2025 },
  eprint={ 2511.22154 },
  archivePrefix={arXiv},
  primaryClass={ cs.AI },
  url={ https://arxiv.org/abs/2511.22154 }
}

@misc{mmmu,
  title={ MMMU: A Massive Multi-discipline Multimodal Understanding and Reasoning Benchmark for Expert AGI },
  author={ Xiang Yue and Yuansheng Ni and Kai Zhang and Tianyu Zheng and Ruoqi Liu and Ge Zhang and Samuel Stevens and Dongfu Jiang and Weiming Ren and Yuxuan Sun and Cong Wei and Botao Yu and Ruibin Yuan and Renliang Sun and Ming Yin and Boyuan Zheng and Zhenzhu Yang and Yibo Liu and Wenhao Huang and Huan Sun and Yu Su and Wenhu Chen },
  year={ 2023 },
  eprint={ 2311.16502 },
  archivePrefix={arXiv},
  primaryClass={ cs.CL },
  url={ https://arxiv.org/abs/2311.16502 }
}

@misc{zerobench,
  title={ ZeroBench: An Impossible Visual Benchmark for Contemporary Large Multimodal Models },
  author={ Jonathan Roberts and Mohammad Reza Taesiri and Ansh Sharma and Akash Gupta and Samuel Roberts and Ioana Croitoru and Simion-Vlad Bogolin and Jialu Tang and Florian Langer and Vyas Raina and Vatsal Raina and Hanyi Xiong and Vishaal Udandarao and Jingyi Lu and Shiyang Chen and Sam Purkis and Tianshuo Yan and Wenye Lin and Gyungin Shin and Qiaochu Yang and Anh Totti Nguyen and David I. Atkinson and Aaditya Baranwal and Alexandru Coca and Mikah Dang and Sebastian Dziadzio and Jakob D. Kunz and Kaiqu Liang and Alexander Lo and Brian Pulfer and Steven Walton and Charig Yang and Kai Han and Samuel Albanie },
  year={ 2025 },
  eprint={ 2502.09696 },
  archivePrefix={arXiv},
  primaryClass={ cs.CV },
  url={ https://arxiv.org/abs/2502.09696 }
}

@misc{mmvet,
  title={ MM-Vet: Evaluating Large Multimodal Models for Integrated Capabilities },
  author={ Weihao Yu and Zhengyuan Yang and Linjie Li and Jianfeng Wang and Kevin Lin and Zicheng Liu and Xinchao Wang and Lijuan Wang },
  year={ 2023 },
  eprint={ 2308.02490 },
  archivePrefix={arXiv},
  primaryClass={ cs.AI },
  url={ https://arxiv.org/abs/2308.02490 }
}

@misc{legopuzzles,
  title={ LEGO-Puzzles: How Good Are MLLMs at Multi-Step Spatial Reasoning? },
  author={ Kexian Tang and Junyao Gao and Yanhong Zeng and Haodong Duan and Yanan Sun and Zhening Xing and Wenran Liu and Kaifeng Lyu and Kai Chen },
  year={ 2025 },
  eprint={ 2503.19990 },
  archivePrefix={arXiv},
  primaryClass={ cs.AI },
  url={ https://arxiv.org/abs/2503.19990 }
}

@misc{spatialrgpt,
  title={ SpatialRGPT: Grounded Spatial Reasoning in Vision Language Models },
  author={ An-Chieh Cheng and Hongxu Yin and Yang Fu and Qiushan Guo and Ruihan Yang and Jan Kautz and Xiaolong Wang and Sifei Liu },
  year={ 2024 },
  eprint={ 2406.01584 },
  archivePrefix={arXiv},
  primaryClass={ cs.CV },
  url={ https://arxiv.org/abs/2406.01584 }
}

@misc{causalspatial,
  title={ CausalSpatial: A Benchmark for Object-Centric Causal Spatial Reasoning },
  author={ Wenxin Ma and Chenlong Wang and Ruisheng Yuan and Hao Chen and Nanru Dai and S. Kevin Zhou and Yijun Yang and Alan Yuille and Jieneng Chen },
  year={ 2026 },
  eprint={ 2601.13304 },
  archivePrefix={arXiv},
  primaryClass={ cs.CV },
  url={ https://arxiv.org/abs/2601.13304 }
}

@misc{cragmm,
  title={ CRAG-MM: Multi-modal Multi-turn Comprehensive RAG Benchmark },
  author={ Jiaqi Wang and Xiao Yang and Kai Sun and Parth Suresh and Sanat Sharma and Adam Czyzewski and Derek Andersen and Surya Appini and Arkav Banerjee and Sajal Choudhary and Shervin Ghasemlou and Ziqiang Guan and Akil Iyer and Haidar Khan and Lingkun Kong and Roy Luo and Tiffany Ma and Zhen Qiao and David Tran and Wenfang Xu and Skyler Yeatman and Chen Zhou and Gunveer Gujral and Yinglong Xia and Shane Moon and Nicolas Scheffer and Nirav Shah and Eun Chang and Yue Liu and Florian Metze and Tammy Stark and Zhaleh Feizollahi and Andrea Jessee and Mangesh Pujari and Ahmed Aly and Babak Damavandi and Rakesh Wanga and Anuj Kumar and Rohit Patel and Wen-tau Yih and Xin Luna Dong },
  year={ 2025 },
  eprint={ 2510.26160 },
  archivePrefix={arXiv},
  primaryClass={ cs.CV },
  url={ https://arxiv.org/abs/2510.26160 }
}

@misc{earthvqa,
  title={ EarthVQA: Towards Queryable Earth via Relational Reasoning-Based Remote Sensing Visual Question Answering },
  author={ Junjue Wang and Zhuo Zheng and Zihang Chen and Ailong Ma and Yanfei Zhong },
  year={ 2023 },
  eprint={ 2312.12222 },
  archivePrefix={arXiv},
  primaryClass={ cs.CV },
  url={ https://arxiv.org/abs/2312.12222 }
}

@misc{marvel,
  title={ MARVEL: Multidimensional Abstraction and Reasoning through Visual Evaluation and Learning },
  author={ Yifan Jiang and Jiarui Zhang and Kexuan Sun and Zhivar Sourati and Kian Ahrabian and Kaixin Ma and Filip Ilievski and Jay Pujara },
  year={ 2024 },
  eprint={ 2404.13591 },
  archivePrefix={arXiv},
  primaryClass={ cs.CV },
  url={ https://arxiv.org/abs/2404.13591 }
}

@misc{livevkb,
  title={ Seeking and Updating with Live Visual Knowledge },
  author={ Mingyang Fu and Yuyang Peng and Dongping Chen and Zetong Zhou and Benlin Liu and Yao Wan and Zhou Zhao and Philip S. Yu and Ranjay Krishna },
  year={ 2025 },
  eprint={ 2504.05288 },
  archivePrefix={arXiv},
  primaryClass={ cs.CV },
  url={ https://arxiv.org/abs/2504.05288 }
}

@misc{vlm4bio,
  title={ VLM4Bio: A Benchmark Dataset to Evaluate Pretrained Vision-Language Models for Trait Discovery from Biological Images },
  author={ M. Maruf and Arka Daw and Kazi Sajeed Mehrab and Harish Babu Manogaran and Abhilash Neog and Medha Sawhney and Mridul Khurana and James P. Balhoff and Yasin Bakis and Bahadir Altintas and Matthew J. Thompson and Elizabeth G. Campolongo and Josef C. Uyeda and Hilmar Lapp and Henry L. Bart and Paula M. Mabee and Yu Su and Wei-Lun Chao and Charles Stewart and Tanya Berger-Wolf and Wasila Dahdul and Anuj Karpatne },
  year={ 2024 },
  eprint={ 2408.16176 },
  archivePrefix={arXiv},
  primaryClass={ cs.CV },
  url={ https://arxiv.org/abs/2408.16176 }
}

@misc{scienceqa,
  title={ Learn to Explain: Multimodal Reasoning via Thought Chains for Science Question Answering },
  author={ Pan Lu and Swaroop Mishra and Tony Xia and Liang Qiu and Kai-Wei Chang and Song-Chun Zhu and Oyvind Tafjord and Peter Clark and Ashwin Kalyan },
  year={ 2022 },
  eprint={ 2209.09513 },
  archivePrefix={arXiv},
  primaryClass={ cs.CL },
  url={ https://arxiv.org/abs/2209.09513 }
}

@misc{simplevqa,
  title={ SimpleVQA: Multimodal Factuality Evaluation for Multimodal Large Language Models },
  author={ Xianfu Cheng and Wei Zhang and Shiwei Zhang and Jian Yang and Xiangyuan Guan and Xianjie Wu and Xiang Li and Ge Zhang and Jiaheng Liu and Yuying Mai and Yutao Zeng and Zhoufutu Wen and Ke Jin and Baorui Wang and Weixiao Zhou and Yunhong Lu and Tongliang Li and Wenhao Huang and Zhoujun Li },
  year={ 2025 },
  eprint={ 2502.13059 },
  archivePrefix={arXiv},
  primaryClass={ cs.CL },
  url={ https://arxiv.org/abs/2502.13059 }
}

@misc{dare,
  title={ DARE: Diverse Visual Question Answering with Robustness Evaluation },
  author={ Hannah Sterz and Jonas Pfeiffer and Ivan Vulić },
  year={ 2024 },
  eprint={ 2409.18023 },
  archivePrefix={arXiv},
  primaryClass={ cs.CL },
  url={ https://arxiv.org/abs/2409.18023 }
}

@misc{openai2024gpt4ocard,
      title={GPT-4o System Card}, 
      author={OpenAI},
      year={2024},
      eprint={2410.21276},
      archivePrefix={arXiv},
      primaryClass={cs.CL},
      url={https://arxiv.org/abs/2410.21276}, 
}

@misc{openai_o3_o4mini_2025,
  title        = {OpenAI o3 and o4-mini System Card},
  author       = {{OpenAI}},
  year         = {2025},
  month        = apr,
  day          = {16},
  url = {{https://openai.com/index/o3-o4-mini-system-card/}},
  note         = {System Cards. Accessed: 2025-09-11}
}

@misc{geminiteam2025geminifamilyhighlycapable,
      title={Gemini: A Family of Highly Capable Multimodal Models}, 
      author={Gemini Team},
      year={2025},
      eprint={2312.11805},
      archivePrefix={arXiv},
      primaryClass={cs.CL},
      url={https://arxiv.org/abs/2312.11805}, 
}

@misc{anthropic2025haiku45,
  author       = {Anthropic},
  title        = {Claude Haiku 4.5},
  year         = {2025},
  month        = {October},
  howpublished = {\url{https://www.anthropic.com/news/claude-haiku-4-5}}
}

@misc{grattafiori2024llama3herdmodels,
      title={The Llama 3 Herd of Models}, 
      author={Aaron Grattafiori and Abhimanyu Dubey and Abhinav Jauhri and Abhinav Pandey and Abhishek Kadian and Ahmad Al-Dahle and Aiesha Letman and Akhil Mathur and Alan Schelten and Alex Vaughan and Amy Yang and Angela Fan and Anirudh Goyal and Anthony Hartshorn and Aobo Yang and Archi Mitra and Archie Sravankumar and Artem Korenev and Arthur Hinsvark and Arun Rao and Aston Zhang and Aurelien Rodriguez and Austen Gregerson and Ava Spataru and Baptiste Roziere and Bethany Biron and Binh Tang and Bobbie Chern and Charlotte Caucheteux and Chaya Nayak and Chloe Bi and Chris Marra and Chris McConnell and Christian Keller and Christophe Touret and Chunyang Wu and Corinne Wong and Cristian Canton Ferrer and Cyrus Nikolaidis and Damien Allonsius and Daniel Song and Danielle Pintz and Danny Livshits and Danny Wyatt and David Esiobu and Dhruv Choudhary and Dhruv Mahajan and Diego Garcia-Olano and Diego Perino and Dieuwke Hupkes and Egor Lakomkin and Ehab AlBadawy and Elina Lobanova and Emily Dinan and Eric Michael Smith and Filip Radenovic and Francisco Guzmán and Frank Zhang and Gabriel Synnaeve and Gabrielle Lee and Georgia Lewis Anderson and Govind Thattai and Graeme Nail and Gregoire Mialon and Guan Pang and Guillem Cucurell and Hailey Nguyen and Hannah Korevaar and Hu Xu and Hugo Touvron and Iliyan Zarov and Imanol Arrieta Ibarra and Isabel Kloumann and Ishan Misra and Ivan Evtimov and Jack Zhang and Jade Copet and Jaewon Lee and Jan Geffert and Jana Vranes and Jason Park and Jay Mahadeokar and Jeet Shah and Jelmer van der Linde and Jennifer Billock and Jenny Hong and Jenya Lee and Jeremy Fu and Jianfeng Chi and Jianyu Huang and Jiawen Liu and Jie Wang and Jiecao Yu and Joanna Bitton and Joe Spisak and Jongsoo Park and Joseph Rocca and Joshua Johnstun and Joshua Saxe and Junteng Jia and Kalyan Vasuden Alwala and Karthik Prasad and Kartikeya Upasani and Kate Plawiak and Ke Li and Kenneth Heafield and Kevin Stone and Khalid El-Arini and Krithika Iyer and Kshitiz Malik and Kuenley Chiu and Kunal Bhalla and Kushal Lakhotia and Lauren Rantala-Yeary and Laurens van der Maaten and Lawrence Chen and Liang Tan and Liz Jenkins and Louis Martin and Lovish Madaan and Lubo Malo and Lukas Blecher and Lukas Landzaat and Luke de Oliveira and Madeline Muzzi and Mahesh Pasupuleti and Mannat Singh and Manohar Paluri and Marcin Kardas and Maria Tsimpoukelli and Mathew Oldham and Mathieu Rita and Maya Pavlova and Melanie Kambadur and Mike Lewis and Min Si and Mitesh Kumar Singh and Mona Hassan and Naman Goyal and Narjes Torabi and Nikolay Bashlykov and Nikolay Bogoychev and Niladri Chatterji and Ning Zhang and Olivier Duchenne and Onur Çelebi and Patrick Alrassy and Pengchuan Zhang and Pengwei Li and Petar Vasic and Peter Weng and Prajjwal Bhargava and Pratik Dubal and Praveen Krishnan and Punit Singh Koura and Puxin Xu and Qing He and Qingxiao Dong and Ragavan Srinivasan and Raj Ganapathy and Ramon Calderer and Ricardo Silveira Cabral and Robert Stojnic and Roberta Raileanu and Rohan Maheswari and Rohit Girdhar and Rohit Patel and Romain Sauvestre and Ronnie Polidoro and Roshan Sumbaly and Ross Taylor and Ruan Silva and Rui Hou and Rui Wang and Saghar Hosseini and Sahana Chennabasappa and Sanjay Singh and Sean Bell and Seohyun Sonia Kim and Sergey Edunov and Shaoliang Nie and Sharan Narang and Sharath Raparthy and Sheng Shen and Shengye Wan and Shruti Bhosale and Shun Zhang and Simon Vandenhende and Soumya Batra and Spencer Whitman and Sten Sootla and Stephane Collot and Suchin Gururangan and Sydney Borodinsky and Tamar Herman and Tara Fowler and Tarek Sheasha and Thomas Georgiou and Thomas Scialom and Tobias Speckbacher and Todor Mihaylov and Tong Xiao and Ujjwal Karn and Vedanuj Goswami and Vibhor Gupta and Vignesh Ramanathan and Viktor Kerkez and Vincent Gonguet and Virginie Do and Vish Vogeti and Vítor Albiero and Vladan Petrovic and Weiwei Chu and Wenhan Xiong and Wenyin Fu and Whitney Meers and Xavier Martinet and Xiaodong Wang and Xiaofang Wang and Xiaoqing Ellen Tan and Xide Xia and Xinfeng Xie and Xuchao Jia and Xuewei Wang and Yaelle Goldschlag and Yashesh Gaur and Yasmine Babaei and Yi Wen and Yiwen Song and Yuchen Zhang and Yue Li and Yuning Mao and Zacharie Delpierre Coudert and Zheng Yan and Zhengxing Chen and Zoe Papakipos and Aaditya Singh and Aayushi Srivastava and Abha Jain and Adam Kelsey and Adam Shajnfeld and Adithya Gangidi and Adolfo Victoria and Ahuva Goldstand and Ajay Menon and Ajay Sharma and Alex Boesenberg and Alexei Baevski and Allie Feinstein and Amanda Kallet and Amit Sangani and Amos Teo and Anam Yunus and Andrei Lupu and Andres Alvarado and Andrew Caples and Andrew Gu and Andrew Ho and Andrew Poulton and Andrew Ryan and Ankit Ramchandani and Annie Dong and Annie Franco and Anuj Goyal and Aparajita Saraf and Arkabandhu Chowdhury and Ashley Gabriel and Ashwin Bharambe and Assaf Eisenman and Azadeh Yazdan and Beau James and Ben Maurer and Benjamin Leonhardi and Bernie Huang and Beth Loyd and Beto De Paola and Bhargavi Paranjape and Bing Liu and Bo Wu and Boyu Ni and Braden Hancock and Bram Wasti and Brandon Spence and Brani Stojkovic and Brian Gamido and Britt Montalvo and Carl Parker and Carly Burton and Catalina Mejia and Ce Liu and Changhan Wang and Changkyu Kim and Chao Zhou and Chester Hu and Ching-Hsiang Chu and Chris Cai and Chris Tindal and Christoph Feichtenhofer and Cynthia Gao and Damon Civin and Dana Beaty and Daniel Kreymer and Daniel Li and David Adkins and David Xu and Davide Testuggine and Delia David and Devi Parikh and Diana Liskovich and Didem Foss and Dingkang Wang and Duc Le and Dustin Holland and Edward Dowling and Eissa Jamil and Elaine Montgomery and Eleonora Presani and Emily Hahn and Emily Wood and Eric-Tuan Le and Erik Brinkman and Esteban Arcaute and Evan Dunbar and Evan Smothers and Fei Sun and Felix Kreuk and Feng Tian and Filippos Kokkinos and Firat Ozgenel and Francesco Caggioni and Frank Kanayet and Frank Seide and Gabriela Medina Florez and Gabriella Schwarz and Gada Badeer and Georgia Swee and Gil Halpern and Grant Herman and Grigory Sizov and Guangyi and Zhang and Guna Lakshminarayanan and Hakan Inan and Hamid Shojanazeri and Han Zou and Hannah Wang and Hanwen Zha and Haroun Habeeb and Harrison Rudolph and Helen Suk and Henry Aspegren and Hunter Goldman and Hongyuan Zhan and Ibrahim Damlaj and Igor Molybog and Igor Tufanov and Ilias Leontiadis and Irina-Elena Veliche and Itai Gat and Jake Weissman and James Geboski and James Kohli and Janice Lam and Japhet Asher and Jean-Baptiste Gaya and Jeff Marcus and Jeff Tang and Jennifer Chan and Jenny Zhen and Jeremy Reizenstein and Jeremy Teboul and Jessica Zhong and Jian Jin and Jingyi Yang and Joe Cummings and Jon Carvill and Jon Shepard and Jonathan McPhie and Jonathan Torres and Josh Ginsburg and Junjie Wang and Kai Wu and Kam Hou U and Karan Saxena and Kartikay Khandelwal and Katayoun Zand and Kathy Matosich and Kaushik Veeraraghavan and Kelly Michelena and Keqian Li and Kiran Jagadeesh and Kun Huang and Kunal Chawla and Kyle Huang and Lailin Chen and Lakshya Garg and Lavender A and Leandro Silva and Lee Bell and Lei Zhang and Liangpeng Guo and Licheng Yu and Liron Moshkovich and Luca Wehrstedt and Madian Khabsa and Manav Avalani and Manish Bhatt and Martynas Mankus and Matan Hasson and Matthew Lennie and Matthias Reso and Maxim Groshev and Maxim Naumov and Maya Lathi and Meghan Keneally and Miao Liu and Michael L. Seltzer and Michal Valko and Michelle Restrepo and Mihir Patel and Mik Vyatskov and Mikayel Samvelyan and Mike Clark and Mike Macey and Mike Wang and Miquel Jubert Hermoso and Mo Metanat and Mohammad Rastegari and Munish Bansal and Nandhini Santhanam and Natascha Parks and Natasha White and Navyata Bawa and Nayan Singhal and Nick Egebo and Nicolas Usunier and Nikhil Mehta and Nikolay Pavlovich Laptev and Ning Dong and Norman Cheng and Oleg Chernoguz and Olivia Hart and Omkar Salpekar and Ozlem Kalinli and Parkin Kent and Parth Parekh and Paul Saab and Pavan Balaji and Pedro Rittner and Philip Bontrager and Pierre Roux and Piotr Dollar and Polina Zvyagina and Prashant Ratanchandani and Pritish Yuvraj and Qian Liang and Rachad Alao and Rachel Rodriguez and Rafi Ayub and Raghotham Murthy and Raghu Nayani and Rahul Mitra and Rangaprabhu Parthasarathy and Raymond Li and Rebekkah Hogan and Robin Battey and Rocky Wang and Russ Howes and Ruty Rinott and Sachin Mehta and Sachin Siby and Sai Jayesh Bondu and Samyak Datta and Sara Chugh and Sara Hunt and Sargun Dhillon and Sasha Sidorov and Satadru Pan and Saurabh Mahajan and Saurabh Verma and Seiji Yamamoto and Sharadh Ramaswamy and Shaun Lindsay and Shaun Lindsay and Sheng Feng and Shenghao Lin and Shengxin Cindy Zha and Shishir Patil and Shiva Shankar and Shuqiang Zhang and Shuqiang Zhang and Sinong Wang and Sneha Agarwal and Soji Sajuyigbe and Soumith Chintala and Stephanie Max and Stephen Chen and Steve Kehoe and Steve Satterfield and Sudarshan Govindaprasad and Sumit Gupta and Summer Deng and Sungmin Cho and Sunny Virk and Suraj Subramanian and Sy Choudhury and Sydney Goldman and Tal Remez and Tamar Glaser and Tamara Best and Thilo Koehler and Thomas Robinson and Tianhe Li and Tianjun Zhang and Tim Matthews and Timothy Chou and Tzook Shaked and Varun Vontimitta and Victoria Ajayi and Victoria Montanez and Vijai Mohan and Vinay Satish Kumar and Vishal Mangla and Vlad Ionescu and Vlad Poenaru and Vlad Tiberiu Mihailescu and Vladimir Ivanov and Wei Li and Wenchen Wang and Wenwen Jiang and Wes Bouaziz and Will Constable and Xiaocheng Tang and Xiaojian Wu and Xiaolan Wang and Xilun Wu and Xinbo Gao and Yaniv Kleinman and Yanjun Chen and Ye Hu and Ye Jia and Ye Qi and Yenda Li and Yilin Zhang and Ying Zhang and Yossi Adi and Youngjin Nam and Yu and Wang and Yu Zhao and Yuchen Hao and Yundi Qian and Yunlu Li and Yuzi He and Zach Rait and Zachary DeVito and Zef Rosnbrick and Zhaoduo Wen and Zhenyu Yang and Zhiwei Zhao and Zhiyu Ma},
      year={2024},
      eprint={2407.21783},
      archivePrefix={arXiv},
      primaryClass={cs.AI},
      url={https://arxiv.org/abs/2407.21783}, 
}

@misc{gemma3_2025,
  title       = {Gemma 3 Technical Report},
  author      = {{Gemma Team, Google DeepMind}},
  year        = {2025},
  url         = {https://storage.googleapis.com/deepmind-media/gemma/Gemma3Report.pdf},
  note        = {Accessed: 2025-09-11}
}

@misc{gemma4_2026,
  title       = {Gemma 4 model card },
  author      = {{Gemma Team, Google DeepMind}},
  year        = {2026},
  url         = {https://ai.google.dev/gemma/docs/core/model_card_4},
  note        = {Accessed: 2026-05-05}
}

@misc{vteam2025glm45vglm41vthinkingversatilemultimodal,
      title={GLM-4.5V and GLM-4.1V-Thinking: Towards Versatile Multimodal Reasoning with Scalable Reinforcement Learning}, 
      author={V Team and Wenyi Hong and Wenmeng Yu and Xiaotao Gu and Guo Wang and Guobing Gan and Haomiao Tang and Jiale Cheng and Ji Qi and Junhui Ji and Lihang Pan and Shuaiqi Duan and Weihan Wang and Yan Wang and Yean Cheng and Zehai He and Zhe Su and Zhen Yang and Ziyang Pan and Aohan Zeng and Baoxu Wang and Bin Chen and Boyan Shi and Changyu Pang and Chenhui Zhang and Da Yin and Fan Yang and Guoqing Chen and Jiazheng Xu and Jiale Zhu and Jiali Chen and Jing Chen and Jinhao Chen and Jinghao Lin and Jinjiang Wang and Junjie Chen and Leqi Lei and Letian Gong and Leyi Pan and Mingdao Liu and Mingde Xu and Mingzhi Zhang and Qinkai Zheng and Sheng Yang and Shi Zhong and Shiyu Huang and Shuyuan Zhao and Siyan Xue and Shangqin Tu and Shengbiao Meng and Tianshu Zhang and Tianwei Luo and Tianxiang Hao and Tianyu Tong and Wenkai Li and Wei Jia and Xiao Liu and Xiaohan Zhang and Xin Lyu and Xinyue Fan and Xuancheng Huang and Yanling Wang and Yadong Xue and Yanfeng Wang and Yanzi Wang and Yifan An and Yifan Du and Yiming Shi and Yiheng Huang and Yilin Niu and Yuan Wang and Yuanchang Yue and Yuchen Li and Yutao Zhang and Yuting Wang and Yu Wang and Yuxuan Zhang and Zhao Xue and Zhenyu Hou and Zhengxiao Du and Zihan Wang and Peng Zhang and Debing Liu and Bin Xu and Juanzi Li and Minlie Huang and Yuxiao Dong and Jie Tang},
      year={2025},
      eprint={2507.01006},
      archivePrefix={arXiv},
      primaryClass={cs.CV},
      url={https://arxiv.org/abs/2507.01006}, 
}

@book{palmer1999vision,
author = {Palmer, Stephen},
year = {1999},
month = {01},
pages = {},
title = {Vision Science: From Photons to Phenomenology},
volume = {1},
publisher={{MIT} Press}
}

@misc{OmniSpatial,
      title={OmniSpatial: Towards Comprehensive Spatial Reasoning Benchmark for Vision Language Models}, 
      author={Mengdi Jia and Zekun Qi and Shaochen Zhang and Wenyao Zhang and Xinqiang Yu and Jiawei He and He Wang and Li Yi},
      year={2025},
      eprint={2506.03135},
      archivePrefix={arXiv},
      primaryClass={cs.CV},
      url={https://arxiv.org/abs/2506.03135}, 
}

@inproceedings{Flamingo22,
  author    = {Jean{-}Baptiste Alayrac and
               Jeff Donahue and
               Pauline Luc and
               Antoine Miech and
               Iain Barr and
               Yana Hasson and
               Karel Lenc and
               Arthur Mensch and
               Katie Millican and
               Malcolm Reynolds and
               Roman Ring and
               Eliza Rutherford and
               Serkan Cabi and
               Tengda Han and
               Zhitao Gong and
               Sina Samangooei and
               Marianne Monteiro and
               Jacob Menick and
               Sebastian Borgeaud and
               Andrew Brock and
               Aida Nematzadeh and
               Sahand Sharifzadeh and
               Mikolaj Binkowski and
               Ricardo Barreira and
               Oriol Vinyals and
               Andrew Zisserman and
               Karen Simonyan},
  title     = {Flamingo: a Visual Language Model for Few-Shot Learning},
  booktitle = {NeurIPS},
  year      = {2022},
}

@article{BLIP223,
  author       = {Junnan Li and
                  Dongxu Li and
                  Silvio Savarese and
                  Steven C. H. Hoi},
  title        = {{BLIP-2:} Bootstrapping Language-Image Pre-training with Frozen Image
                  Encoders and Large Language Models},
  journal      = {CoRR},
  volume       = {abs/2301.12597},
  year         = {2023},
  eprinttype   = {arXiv},
  eprint       = {2301.12597},
}

@inproceedings{ShapeLLM24,
  author       = {Zekun Qi and
                  Runpei Dong and
                  Shaochen Zhang and
                  Haoran Geng and
                  Chunrui Han and
                  Zheng Ge and
                  Li Yi and
                  Kaisheng Ma},
  title        = {ShapeLLM: Universal 3D Object Understanding for Embodied Interaction},
  booktitle    = {Computer Vision - {ECCV} 2024 - 18th European Conference, Milan, Italy,
                  September 29-October 4, 2024, Proceedings, Part {XLIII}},
  series       = {Lecture Notes in Computer Science},
  volume       = {15101},
  pages        = {214--238},
  publisher    = {Springer},
  year         = {2024},
}

@misc{cai2025gpt5achievedspatialintelligence,
      title={Has GPT-5 Achieved Spatial Intelligence? An Empirical Study}, 
      author={Zhongang Cai and Yubo Wang and Qingping Sun and Ruisi Wang and Chenyang Gu and Wanqi Yin and Zhiqian Lin and Zhitao Yang and Chen Wei and Xuanke Shi and Kewang Deng and Xiaoyang Han and Zukai Chen and Jiaqi Li and Xiangyu Fan and Hanming Deng and Lewei Lu and Bo Li and Ziwei Liu and Quan Wang and Dahua Lin and Lei Yang},
      year={2025},
      eprint={2508.13142},
      archivePrefix={arXiv},
      primaryClass={cs.CV},
      url={https://arxiv.org/abs/2508.13142}, 
}

@misc{GPT4Vision23,
  author    = {OpenAI},
  title     = {GPT-4V(ision) System Card},
  year      = {2023},
  journal   = {OpenAI blog},
  url       = {https://openai.com/research/gpt-4v-system-card}
}

@inproceedings{SpatialVLM24,
  author       = {Boyuan Chen and
                  Zhuo Xu and
                  Sean Kirmani and
                  Brian Ichter and
                  Dorsa Sadigh and
                  Leonidas J. Guibas and
                  Fei Xia},
  title        = {SpatialVLM: Endowing Vision-Language Models with Spatial Reasoning
                  Capabilities},
  booktitle    = {{IEEE/CVF} Conference on Computer Vision and Pattern Recognition,
                  {CVPR} 2024, Seattle, WA, USA, June 16-22, 2024},
  pages        = {14455--14465},
  publisher    = {{IEEE}},
  year         = {2024},
}

@inproceedings{
liu2025reevaluating,
title={Re-evaluating Open-ended Evaluation of Large Language Models},
author={Siqi Liu and Ian Gemp and Luke Marris and Georgios Piliouras and Nicolas Heess and Marc Lanctot},
booktitle={The Thirteenth International Conference on Learning Representations},
year={2025},
url={https://openreview.net/forum?id=kbOAIXKWgx}
}

@inproceedings{SpatialRGPT24,
  author       = {An{-}Chieh Cheng and
                  Hongxu Yin and
                  Yang Fu and
                  Qiushan Guo and
                  Ruihan Yang and
                  Jan Kautz and
                  Xiaolong Wang and
                  Sifei Liu},
  editor       = {Amir Globersons and
                  Lester Mackey and
                  Danielle Belgrave and
                  Angela Fan and
                  Ulrich Paquet and
                  Jakub M. Tomczak and
                  Cheng Zhang},
  title        = {SpatialRGPT: Grounded Spatial Reasoning in Vision-Language Models},
  booktitle    = {Advances in Neural Information Processing Systems 38: Annual Conference
                  on Neural Information Processing Systems 2024, NeurIPS 2024, Vancouver,
                  BC, Canada, December 10 - 15, 2024},
  year         = {2024},
}

@article{SpatialBot24,
  author       = {Wenxiao Cai and
                  Yaroslav Ponomarenko and
                  Jianhao Yuan and
                  Xiaoqi Li and
                  Wankou Yang and
                  Hao Dong and
                  Bo Zhao},
  title        = {SpatialBot: Precise Spatial Understanding with Vision Language Models},
  journal      = {CoRR},
  volume       = {abs/2406.13642},
  year         = {2024},
  eprinttype    = {arXiv},
  eprint       = {2406.13642},
}

@article{OpenXEmbodiment24,
  author       = {Open X.{-}Embodiment Collaboration and
                  Abhishek Padalkar and
                  Acorn Pooley and
                  Ajinkya Jain and
                  Alex Bewley and
                  Alexander Herzog and
                  Alex Irpan and
                  Alexander Khazatsky and
                  Anant Raj and
                  Anikait Singh and
                  Anthony Brohan and
                  Antonin Raffin and
                  Ayzaan Wahid and
                  Ben Burgess{-}Limerick and
                  Beomjoon Kim and
                  Bernhard Sch{\"{o}}lkopf and
                  Brian Ichter and
                  Cewu Lu and
                  Charles Xu and
                  Chelsea Finn and
                  Chenfeng Xu and
                  Cheng Chi and
                  Chenguang Huang and
                  Christine Chan and
                  Chuer Pan and
                  Chuyuan Fu and
                  Coline Devin and
                  Danny Driess and
                  Deepak Pathak and
                  Dhruv Shah and
                  Dieter B{\"{u}}chler and
                  Dmitry Kalashnikov and
                  Dorsa Sadigh and
                  Edward Johns and
                  Federico Ceola and
                  Fei Xia and
                  Freek Stulp and
                  Gaoyue Zhou and
                  Gaurav S. Sukhatme and
                  Gautam Salhotra and
                  Ge Yan and
                  Giulio Schiavi and
                  Gregory Kahn and
                  Hao Su and
                  Haoshu Fang and
                  Haochen Shi and
                  Heni Ben Amor and
                  Henrik I. Christensen and
                  Hiroki Furuta and
                  Homer Walke and
                  Hongjie Fang and
                  Igor Mordatch and
                  Ilija Radosavovic and
                  et al.},
  title        = {Open X-Embodiment: Robotic Learning Datasets and {RT-X} Models},
  journal      = {CoRR},
  volume       = {abs/2310.08864},
  year         = {2023},
  eprinttype    = {arXiv},
  eprint       = {2310.08864},
}

@misc{clevr17,
      title={CLEVR: A Diagnostic Dataset for Compositional Language and Elementary Visual Reasoning}, 
      author={Justin Johnson and Bharath Hariharan and Laurens van der Maaten and Li Fei-Fei and C. Lawrence Zitnick and Ross Girshick},
      year={2016},
      eprint={1612.06890},
      archivePrefix={arXiv},
      primaryClass={cs.CV},
      url={https://arxiv.org/abs/1612.06890}, 
}

@inproceedings{ReKep24,
  author       = {Wenlong Huang and
                  Chen Wang and
                  Yunzhu Li and
                  Ruohan Zhang and
                  Li Fei{-}Fei},
  title        = {ReKep: Spatio-Temporal Reasoning of Relational Keypoint Constraints
                  for Robotic Manipulation},
  booktitle      = {CoRL},
  year         = {2024},
}

@article{mcnemar1947note,
  title   = {Note on the Sampling Error of the Difference between Correlated Proportions or Percentages},
  author  = {McNemar, Quinn},
  journal = {Psychometrika},
  volume  = {12},
  number  = {2},
  pages   = {153--157},
  year    = {1947}
}

@inproceedings{embspatial24,
  author       = {Mengfei Du and
                  Binhao Wu and
                  Zejun Li and
                  Xuanjing Huang and
                  Zhongyu Wei},
  editor       = {Lun{-}Wei Ku and
                  Andre Martins and
                  Vivek Srikumar},
  title        = {EmbSpatial-Bench: Benchmarking Spatial Understanding for Embodied
                  Tasks with Large Vision-Language Models},
  booktitle    = {Proceedings of the 62nd Annual Meeting of the Association for Computational
                  Linguistics, {ACL} 2024 - Short Papers, Bangkok, Thailand, August
                  11-16, 2024},
  pages        = {346--355},
  publisher    = {Association for Computational Linguistics},
  year         = {2024},
}

@article{space3d24,
  author       = {Emilia Szymanska and
                  Mihai Dusmanu and
                  Jan{-}Willem Buurlage and
                  Mahdi Rad and
                  Marc Pollefeys},
  title        = {Space3D-Bench: Spatial 3D Question Answering Benchmark},
  journal      = {CoRR},
  volume       = {abs/2408.16662},
  year         = {2024},
  eprinttype    = {arXiv},
  eprint       = {2408.16662},
}

@article{thinking24,
  author       = {Jihan Yang and
                  Shusheng Yang and
                  Anjali W. Gupta and
                  Rilyn Han and
                  Li Fei{-}Fei and
                  Saining Xie},
  title        = {Thinking in Space: How Multimodal Large Language Models See, Remember,
                  and Recall Spaces},
  journal      = {CoRR},
  volume       = {abs/2412.14171},
  year         = {2024},
  eprinttype    = {arXiv},
  eprint       = {2412.14171},
}

@article{visual_spatial23,
  author       = {Fangyu Liu and
                  Guy Emerson and
                  Nigel Collier},
  title        = {Visual Spatial Reasoning},
  journal      = {Trans. Assoc. Comput. Linguistics},
  volume       = {11},
  pages        = {635--651},
  year         = {2023},
}

@inproceedings{blink24,
  author       = {Xingyu Fu and
                  Yushi Hu and
                  Bangzheng Li and
                  Yu Feng and
                  Haoyu Wang and
                  Xudong Lin and
                  Dan Roth and
                  Noah A. Smith and
                  Wei{-}Chiu Ma and
                  Ranjay Krishna},
  editor       = {Ales Leonardis and
                  Elisa Ricci and
                  Stefan Roth and
                  Olga Russakovsky and
                  Torsten Sattler and
                  G{\"{u}}l Varol},
  title        = {{BLINK:} Multimodal Large Language Models Can See but Not Perceive},
  booktitle    = {Computer Vision - {ECCV} 2024 - 18th European Conference, Milan, Italy,
                  September 29-October 4, 2024, Proceedings, Part {XXIII}},
  series       = {Lecture Notes in Computer Science},
  volume       = {15081},
  pages        = {148--166},
  publisher    = {Springer},
  year         = {2024},
}

@inproceedings{whatsup23,
  author       = {Amita Kamath and
                  Jack Hessel and
                  Kai{-}Wei Chang},
  editor       = {Houda Bouamor and
                  Juan Pino and
                  Kalika Bali},
  title        = {What's "up" with vision-language models? Investigating their struggle
                  with spatial reasoning},
  booktitle    = {Proceedings of the 2023 Conference on Empirical Methods in Natural
                  Language Processing, {EMNLP} 2023, Singapore, December 6-10, 2023},
  pages        = {9161--9175},
  publisher    = {Association for Computational Linguistics},
  year         = {2023},
}

@inproceedings{spatialmm24,
  author       = {Fatemeh Shiri and
                  Xiao{-}Yu Guo and
                  Mona Far and
                  Xin Yu and
                  Reza Haf and
                  Yuan{-}Fang Li},
  editor       = {Yaser Al{-}Onaizan and
                  Mohit Bansal and
                  Yun{-}Nung Chen},
  title        = {An Empirical Analysis on Spatial Reasoning Capabilities of Large Multimodal
                  Models},
  booktitle    = {Proceedings of the 2024 Conference on Empirical Methods in Natural
                  Language Processing, {EMNLP} 2024, Miami, FL, USA, November 12-16,
                  2024},
  pages        = {21440--21455},
  publisher    = {Association for Computational Linguistics},
  year         = {2024},
}

@article{robospatial24,
  author       = {Chan Hee Song and
                  Valts Blukis and
                  Jonathan Tremblay and
                  Stephen Tyree and
                  Yu Su and
                  Stan Birchfield},
  title        = {RoboSpatial: Teaching Spatial Understanding to 2D and 3D Vision-Language
                  Models for Robotics},
  journal      = {CoRR},
  volume       = {abs/2411.16537},
  year         = {2024},
  eprinttype    = {arXiv},
  eprint       = {2411.16537},
}

@article{sofar25,
  author       = {Zekun Qi and
                  Wenyao Zhang and
                  Yufei Ding and
                  Runpei Dong and
                  Xinqiang Yu and
                  Jingwen Li and
                  Lingyun Xu and
                  Baoyu Li and
                  Xialin He and
                  Guofan Fan and
                  Jiazhao Zhang and
                  Jiawei He and
                  Jiayuan Gu and
                  Xin Jin and
                  Kaisheng Ma and
                  Zhizheng Zhang and
                  He Wang and
                  Li Yi},
  title        = {SoFar: Language-Grounded Orientation Bridges Spatial Reasoning and
                  Object Manipulation},
  journal      = {CoRR},
  volume       = {abs/2502.13143},
  year         = {2025},
  eprinttype    = {arXiv},
  eprint       = {2502.13143},
}

@book{frames11,
  title={Frames of mind: The theory of multiple intelligences},
  author={Gardner, Howard E},
  year={2011},
  publisher={Basic books}
}

@article{neuropsychology98,
  title={The neuropsychology of 3-D space.},
  author={Previc, Fred H},
  journal={Psychological bulletin},
  volume={124},
  number={2},
  pages={123},
  year={1998},
  publisher={American Psychological Association}
}

@article{association06,
  title={The association between psychological distance and construal level: evidence from an implicit association test.},
  author={Bar-Anan, Yoav and Liberman, Nira and Trope, Yaacov},
  journal={Journal of experimental psychology: General},
  volume={135},
  number={4},
  pages={609},
  year={2006},
  publisher={American Psychological Association}
}

@article{construal10,
  title={Construal-level theory of psychological distance.},
  author={Trope, Yaacov and Liberman, Nira},
  journal={Psychological review},
  volume={117},
  number={2},
  pages={440},
  year={2010},
  publisher={American Psychological Association}
}

@article{encoding18,
  author       = {Tiago Ramalho and
                  Tom{\'{a}}s Kocisk{\'{y}} and
                  Frederic Besse and
                  S. M. Ali Eslami and
                  G{\'{a}}bor Melis and
                  Fabio Viola and
                  Phil Blunsom and
                  Karl Moritz Hermann},
  title        = {Encoding Spatial Relations from Natural Language},
  journal      = {CoRR},
  volume       = {abs/1807.01670},
  year         = {2018},
  eprinttype    = {arXiv},
  eprint       = {1807.01670},
}

@article{spatial06,
  title={Spatial and object visualization cognitive styles: Validation studies in 3800 individuals},
  author={Chabris, Christopher F and Jerde, Thomas E and Woolley, Anita W and Gerbasi, Margaret E and Schuldt, Jonathon P and Bennett, Sean L and Hackman, J Richard and Kosslyn, Stephen M},
  journal={Group brain technical report},
  volume={2},
  number={1-20},
  pages={2},
  year={2006}
}

@article{working92,
  title={Working memory},
  author={Baddeley, Alan},
  journal={Comptes Rendus de l'Acad{\'e}mie des Sciences-Series III-Sciences de la Vie},
  volume={321},
  number={2-3},
  pages={167--173},
  year={1998},
  publisher={Elsevier}
}

@inproceedings{azuma2022scanqa,
  title={Scanqa: 3d question answering for spatial scene understanding},
  author={Azuma, Daichi and Miyanishi, Taiki and Kurita, Shuhei and Kawanabe, Motoaki},
  booktitle={proceedings of the IEEE/CVF conference on computer vision and pattern recognition},
  pages={19129--19139},
year={2022}
}

@inproceedings{gqa19,
  author       = {Drew A. Hudson and
                  Christopher D. Manning},
  title        = {{GQA:} {A} New Dataset for Real-World Visual Reasoning and Compositional
                  Question Answering},
  booktitle    = {{IEEE} Conference on Computer Vision and Pattern Recognition, {CVPR}
                  2019, Long Beach, CA, USA, June 16-20, 2019},
  pages        = {6700--6709},
  publisher    = {Computer Vision Foundation / {IEEE}},
  year         = {2019},
}

@article{Decoupling25,
  author       = {Eliza Kosoy and
                  Annya Dahmani and
                  Andrew K. Lampinen and
                  Iulia M. Comsa and
                  Soojin Jeong and
                  Ishita Dasgupta and
                  Kelsey Allen},
  title        = {Decoupling the components of geometric understanding in Vision Language
                  Models},
  journal      = {CoRR},
  volume       = {abs/2503.03840},
  year         = {2025},
  eprinttype    = {arXiv},
  eprint       = {2503.03840}
}

@article{WhySpatialReasoningHard25,
  author       = {Shiqi Chen and
                  Tongyao Zhu and
                  Ruochen Zhou and
                  Jinghan Zhang and
                  Siyang Gao and
                  Juan Carlos Niebles and
                  Mor Geva and
                  Junxian He and
                  Jiajun Wu and
                  Manling Li},
  title        = {Why Is Spatial Reasoning Hard for VLMs? An Attention Mechanism Perspective
                  on Focus Areas},
  journal      = {CoRR},
  volume       = {abs/2503.01773},
  year         = {2025},
  eprinttype    = {arXiv},
  eprint       = {2503.01773},
}

@article{CAPTURe25,
  title={CAPTURe: Evaluating Spatial Reasoning in Vision Language Models via Occluded Object Counting},
  author       = {Pothiraj, Atin and 
                  Stengel-Eskin, Elias and 
                  Cho, Jaemin and 
                  Bansal, Mohit},
  journal      = {CoRR},
  volume       = {abs/2504.15485},
  year         = {2025},
  eprinttype    = {arXiv},
  eprint       = {2504.15485},
}

@misc{hosain2025xolvermultiagentreasoningholistic,
      title={Xolver: Multi-Agent Reasoning with Holistic Experience Learning Just Like an Olympiad Team}, 
      author={Md Tanzib Hosain and Salman Rahman and Md Kishor Morol and Md Rizwan Parvez},
      year={2025},
      eprint={2506.14234},
      archivePrefix={arXiv},
      primaryClass={cs.CL},
      url={https://arxiv.org/abs/2506.14234}, 
}

@inproceedings{
kapoor2026holistic,
title={Holistic Agent Leaderboard: The Missing Infrastructure for {AI} Agent Evaluation},
author={Sayash Kapoor and Benedikt Stroebl and Peter Kirgis and Nitya Nadgir and Zachary S Siegel and Boyi Wei and Tianci Xue and Ziru Chen and Felix Chen and Saiteja Utpala and Franck Ndzomga and Dheeraj Oruganty and Sophie Luskin and Kangheng Liu and Botao Yu and Amit Arora and Dongyoon Hahm and Harsh Trivedi and Huan Sun and Juyong Lee and Tengjun Jin and Yifan Mai and Yifei Zhou and Yuxuan Zhu and Rishi Bommasani and Daniel Kang and Dawn Song and Peter Henderson and Yu Su and Percy Liang and Arvind Narayanan},
booktitle={The Fourteenth International Conference on Learning Representations},
year={2026},
url={https://openreview.net/forum?id=vUaY1t64ZZ}
}

@inproceedings{
gu2025knowing,
title={Knowing Your Target: Target-Aware Transformer Makes Better Spatio-Temporal Video Grounding},
author={Xin Gu and Yaojie Shen and Chenxi Luo and Tiejian Luo and Yan Huang and Yuewei Lin and Heng Fan and Libo Zhang},
booktitle={The Thirteenth International Conference on Learning Representations},
year={2025},
url={https://openreview.net/forum?id=WOzffPgVjF}
}

@inproceedings{
wang2026spatial,
title={Spatial Mental Modeling from Limited Views},
author={Qineng Wang and Baiqiao Yin and Pingyue Zhang and Jianshu Zhang and Kangrui Wang and Zihan Wang and Jieyu Zhang and Keshigeyan Chandrasegaran and Han Liu and Ranjay Krishna and Saining Xie and Jiajun Wu and Li Fei-Fei and Manling Li},
booktitle={The Fourteenth International Conference on Learning Representations},
year={2026},
url={https://openreview.net/forum?id=0FhrtdKLtD}
}

@inproceedings{
yang2026cambrians,
title={Cambrian-S: Towards Spatial Supersensing in Video},
author={Shusheng Yang and Jihan Yang and Pinzhi Huang and Ellis L Brown II and Zihao Yang and Yue Yu and Shengbang Tong and Zihan Zheng and Yifan Xu and Muhan Wang and Rob Fergus and Yann LeCun and Li Fei-Fei and Saining Xie},
booktitle={The Fourteenth International Conference on Learning Representations},
year={2026},
url={https://openreview.net/forum?id=rBFDvZu6pb}
}

@inproceedings{
li2026hippoformer,
title={Hippoformer: Integrating Hippocampus-inspired Spatial Memory with Transformers},
author={Tiantian Li and Xingxing Cao and Yifei Wang and Xiaojiao Yang and Xiaolong Zou and Bo Hong},
booktitle={The Fourteenth International Conference on Learning Representations},
year={2026},
url={https://openreview.net/forum?id=hxwV5EubAw}
}

@inproceedings{
lee2026d,
title={3D Scene Prompting for Scene-Consistent Camera-Controllable Video Generation},
author={JoungBin Lee and Jaewoo Jung and Jisang Han and Takuya Narihira and Kazumi Fukuda and Junyoung Seo and Sunghwan Hong and Yuki Mitsufuji and Seungryong Kim},
booktitle={The Fourteenth International Conference on Learning Representations},
year={2026},
url={https://openreview.net/forum?id=3XxoBwMusJ}
}

@inproceedings{
li2026spatialladder,
title={SpatialLadder: Progressive Training for Spatial Reasoning in Vision-Language Models},
author={Hongxing Li and Dingming Li and Zixuan Wang and Yuchen Yan and Hang Wu and Wenqi Zhang and Yongliang Shen and Weiming Lu and Jun Xiao and Yueting Zhuang},
booktitle={The Fourteenth International Conference on Learning Representations},
year={2026},
url={https://openreview.net/forum?id=KtrFXlvgrK}
}

@inproceedings{
li2026unfolding,
title={Unfolding Spatial Cognition: Evaluating Multimodal Models on Visual Simulations},
author={Linjie Li and Mahtab Bigverdi and Jiawei Gu and Zixian Ma and Yinuo Yang and Ziang Li and Yejin Choi and Ranjay Krishna},
booktitle={The Fourteenth International Conference on Learning Representations},
year={2026},
url={https://openreview.net/forum?id=fbGmSV6tUw}
}

@inproceedings{
zhang2026spinbench,
title={SpinBench: Perspective and Rotation as a Lens on Spatial Reasoning in {VLM}s},
author={Yuyou Zhang and Radu Corcodel and Chiori Hori and Anoop Cherian and Ding Zhao},
booktitle={The Fourteenth International Conference on Learning Representations},
year={2026},
url={https://openreview.net/forum?id=r7rUDgGYC4}
}

@inproceedings{
gholami2026spatial,
title={Spatial Reasoning with Vision-Language Models in Ego-Centric Multi-View Scenes},
author={Mohsen Gholami and Ahmad Rezaei and Zhou Weimin and Sitong Mao and Shunbo Zhou and Yong Zhang and Mohammad Akbari},
booktitle={The Fourteenth International Conference on Learning Representations},
year={2026},
url={https://openreview.net/forum?id=fqehqG4WvL}
}

@inproceedings{
ma2026do,
title={Do 3D Large Language Models Really Understand 3D Spatial Relationships?},
author={Xianzheng Ma and TAO SUN and Shuai Chen and Yash Sanjay Bhalgat and Jindong Gu and Angel X Chang and Iro Armeni and Iro Laina and Songyou Peng and Victor Adrian Prisacariu},
booktitle={The Fourteenth International Conference on Learning Representations},
year={2026},
url={https://openreview.net/forum?id=3vlMiJwo8b}
}

@inproceedings{
shen2026efficient,
title={Efficient Multimodal Spatial Reasoning via Dynamic and Asymmetric Routing},
author={Yixian Shen and Qi Bi and Zihan Wang and Zhiheng Yang and Changshuo Wang and Zhi Zhang and Prayag Tiwari and Andy D. Pimentel and Anuj Pathania},
booktitle={The Fourteenth International Conference on Learning Representations},
year={2026},
url={https://openreview.net/forum?id=BQASoLmREU}
}

@inproceedings{
wang2026spatialvizbench,
title={SpatialViz-Bench: A Cognitively-Grounded Benchmark for Diagnosing Spatial Visualization in {MLLM}s},
author={Siting Wang and Minnan Pei and Luoyang Sun and Cheng Deng and Yuchen Li and Kun Shao and Zheng Tian and Haifeng Zhang and Jun Wang},
booktitle={The Fourteenth International Conference on Learning Representations},
year={2026},
url={https://openreview.net/forum?id=OqZ7bm28Xx}
}

@inproceedings{
luo2026pyspatial,
title={pySpatial: Generating 3D Visual Programs for Zero-Shot Spatial Reasoning},
author={Zhanpeng Luo and Ce Zhang and Silong Yong and Cunxi Dai and Qianwei Wang and Haoxi Ran and Guanya Shi and Katia P. Sycara and Yaqi Xie},
booktitle={The Fourteenth International Conference on Learning Representations},
year={2026},
url={https://openreview.net/forum?id=yv15C8ql24}
}

@inproceedings{
wasi2026spatialab,
title={SpatiaLab: Can Vision{\textendash}Language Models Perform Spatial Reasoning in the Wild?},
author={Azmine Toushik Wasi and Wahid Faisal and Abdur Rahman and Mahfuz Ahmed Anik and Munem Shahriar and Mohsin Mahmud Topu and Sadia Tasnim Meem and Rahatun Nesa Priti and Sabrina Afroz Mitu and Md. Iqramul Hoque and Shahriyar Zaman Ridoy and Mohammed Eunus Ali and Majd Hawasly and Mohammad Raza and Md Rizwan Parvez},
booktitle={The Fourteenth International Conference on Learning Representations},
year={2026},
url={https://openreview.net/forum?id=fWWUPOb0CT}
}

@inproceedings{
liu2026stepaware,
title={Step-Aware Residual-Guided Diffusion for {EEG} Spatial Super-Resolution},
author={Hongjun Liu and Leyu Zhou and Zijianghao Yang and Chao Yao},
booktitle={The Fourteenth International Conference on Learning Representations},
year={2026},
url={https://openreview.net/forum?id=2vN2GlfV6T}
}

@inproceedings{
chen2026sage,
title={{SAGE}: Spatial-visual Adaptive Graph Exploration for Efficient Visual Place Recognition},
author={Shunpeng Chen and Changwei Wang and Rongtao Xu and Peixingtian and yukun Song and Jinzhou Lin and Wenhao Xu and jingyizhang and Li Guo and Shibiao Xu},
booktitle={The Fourteenth International Conference on Learning Representations},
year={2026},
url={https://openreview.net/forum?id=DCpbEXqPvS}
}

@inproceedings{
gong2026space,
title={Spa{CE}-10: A Comprehensive Benchmark for Multimodal Large Language Models in Compositional Spatial Intelligence},
author={Ziyang Gong and Wenhao Li and Xianzheng Ma and Songyuan Li and Zhaokai Wang and Songze Li and Jiayi Ji and Xue Yang and Gen Luo and Junchi Yan and Rongrong Ji},
booktitle={The Fourteenth International Conference on Learning Representations},
year={2026},
url={https://openreview.net/forum?id=Df7UjwEgIx}
}

@inproceedings{
zhang2025do,
title={Do Vision-Language Models Represent Space and How? Evaluating Spatial Frame of Reference under Ambiguities},
author={Zheyuan Zhang and Fengyuan Hu and Jayjun Lee and Freda Shi and Parisa Kordjamshidi and Joyce Chai and Ziqiao Ma},
booktitle={The Thirteenth International Conference on Learning Representations},
year={2025},
url={https://openreview.net/forum?id=84pDoCD4lH}
}

@inproceedings{
wang2025highdynamic,
title={High-Dynamic Radar Sequence Prediction for Weather Nowcasting Using Spatiotemporal Coherent Gaussian Representation},
author={Ziye Wang and Yiran Qin and Lin Zeng and Ruimao Zhang},
booktitle={The Thirteenth International Conference on Learning Representations},
year={2025},
url={https://openreview.net/forum?id=Cjz9Xhm7sI}
}

@inproceedings{
li2026scot,
title={{SC}oT: Teaching 3D-{LLM}s to Think Spatially with Million-scale CoT Annotations},
author={Jinpeng Li and Haiping Wang and Jiabin chen and Yuan Liu and Zhen Dong and Bisheng Yang},
booktitle={The Fourteenth International Conference on Learning Representations},
year={2026},
url={https://openreview.net/forum?id=5Tph6wFMOm}
}

@inproceedings{
han2026fusing,
title={Fusing Pixels and Genes: Spatially-Aware Learning in Computational Pathology},
author={Minghao Han and Dingkang Yang and Linhao Qu and Zizhi Chen and Gang Li and Han Wang and Jiacong Wang and Lihua Zhang},
booktitle={The Fourteenth International Conference on Learning Representations},
year={2026},
url={https://openreview.net/forum?id=uVXO6gzVzj}
}

@inproceedings{
ye2026spatially,
title={Spatially Guided Training for Vision-Language-Action Model},
author={Jinhui Ye and Fangjing Wang and Ning Gao and Junqiu Yu and Zhu Yangkun and Bin Wang and Jinyu Zhang and Weiyang Jin and Yanwei Fu and Feng Zheng and Yilun Chen and Jiangmiao Pang},
booktitle={The Fourteenth International Conference on Learning Representations},
year={2026},
url={https://openreview.net/forum?id=eKhOrQWAVJ}
}

@inproceedings{
sturm2026spatially,
title={Spatially Informed Autoencoders for Interpretable Visual Representation Learning},
author={Dominik Sturm and Hiba Bensalem and Ivo F. Sbalzarini},
booktitle={The Fourteenth International Conference on Learning Representations},
year={2026},
url={https://openreview.net/forum?id=09YSBymX6O}
}

@inproceedings{
pan2026metaspatial,
title={MetaSpatial: Reinforcing 3D Spatial Reasoning in {VLM}s for the Metaverse},
author={Zhenyu Pan and Han Liu},
booktitle={The Fourteenth International Conference on Learning Representations},
year={2026},
url={https://openreview.net/forum?id=EdQzLC0Zra}
}

@inproceedings{
yuan2026from,
title={From Seeing to Doing: Bridging Reasoning and Decision for Robotic Manipulation},
author={Yifu Yuan and Haiqin Cui and Yibin Chen and Zibin Dong and Fei Ni and Longxin Kou and Jinyi Liu and Pengyi Li and YAN ZHENG and Jianye HAO},
booktitle={The Fourteenth International Conference on Learning Representations},
year={2026},
url={https://openreview.net/forum?id=yngvAamNQi}
}

@inproceedings{
deng2026internspatial,
title={InternSpatial: A Comprehensive Dataset for Spatial Reasoning in Vision-Language Models},
author={Nianchen Deng and Lixin Gu and Shenglong Ye and Yinan He and Zhe Chen and Songze Li and Haomin Wang and Jinhui Yin and Qi Wei and Tianshuo Yang and Min Dou and Tong He and Wenqi Shao and Kaipeng Zhang and Yi Wang and Botian Shi and Yanting Zhang and Jifeng Dai and Yu Qiao and Wenhai Wang and Hongjie Zhang},
booktitle={The Fourteenth International Conference on Learning Representations},
year={2026},
url={https://openreview.net/forum?id=L6bEitSMeu}
}

@inproceedings{
zeng2026janusvln,
title={Janus{VLN}: Decoupling Semantics and Spatiality with Dual Implicit Memory for Vision-Language Navigation},
author={Shuang Zeng and Dekang Qi and Xinyuan Chang and Feng Xiong and Xie Shichao and Xiaolong Wu and Shiyi Liang and Mu Xu and Xing Wei},
booktitle={The Fourteenth International Conference on Learning Representations},
year={2026},
url={https://openreview.net/forum?id=RnuB0Nlbd5}
}

@inproceedings{
biswas2026owl,
title={{OWL} : Geometry-Aware Spatial Reasoning for Audio Large Language Models},
author={Subrata Biswas and Mohammad Nur Hossain Khan and Bashima Islam},
booktitle={The Fourteenth International Conference on Learning Representations},
year={2026},
url={https://openreview.net/forum?id=zPv46YKv3w}
}

@inproceedings{
feng2026seeing,
title={Seeing Across Views: Benchmarking Spatial Reasoning of Vision-Language Models in Robotic Scenes},
author={ZhiYuan Feng and Zhaolu Kang and Qijie Wang and Zhiying Du and Jiongrui Yan and Shi Shubin and Chengbo Yuan and Huizhi Liang and Yu Deng and Qixiu Li and Rushuai Yang and Ruichuan An and Leqi Zheng and Weijie Wang and Shuang Chen and Sicheng Xu and Yaobo Liang and Jiaolong Yang and Baining Guo},
booktitle={The Fourteenth International Conference on Learning Representations},
year={2026},
url={https://openreview.net/forum?id=jXDZJAfRZB}
}

@inproceedings{
wang2026cityseeker,
title={CitySeeker: How Do {VLM}s Explore Embodied Urban Navigation with Implicit Human Needs?},
author={Siqi Wang and Chao Liang and Yunfan Gao and Erxin Yu and Sen Li and Jing Li and Haofen Wang},
booktitle={The Fourteenth International Conference on Learning Representations},
year={2026},
url={https://openreview.net/forum?id=hzf23XSDcs}
}

@inproceedings{
kharlamova2026spatial,
title={Spatial {CAPTCHA}: Generatively Benchmarking Spatial Reasoning for Human-Machine Differentiation},
author={Arina Kharlamova and Bowei He and Chen Ma and Xue Liu},
booktitle={The Fourteenth International Conference on Learning Representations},
year={2026},
url={https://openreview.net/forum?id=8LAc5kzjhz}
}

@inproceedings{
zhang2026from,
title={From Spatial to Actions: Grounding Vision-Language-Action Model in Spatial Foundation Priors},
author={Zhengshen Zhang and Hao Li and Yalun Dai and Zhengbang Zhu and Lei Zhou and Chenchen Liu and Dong Wang and Francis E. H. Tay and Sijin Chen and Ziwei Liu and Yuxiao Liu and Xinghang Li and Pan Zhou},
booktitle={The Fourteenth International Conference on Learning Representations},
year={2026},
url={https://openreview.net/forum?id=fzmittHfq3}
}

@inproceedings{
li2026spatial,
title={Spatial Forcing: Implicit Spatial Representation Alignment for Vision-language-action Model},
author={Fuhao Li and Wenxuan Song and Han Zhao and Jingbo Wang and Pengxiang Ding and Donglin Wang and Long ZENG and Haoang Li},
booktitle={The Fourteenth International Conference on Learning Representations},
year={2026},
url={https://openreview.net/forum?id=euMVC1DO4k}
}

@inproceedings{
zhu2026saint,
title={{SAINT}: Sequence-Aware Integration for Spatial Transcriptomics Multi-View Clustering},
author={Zeyu Zhu and KE LIANG and Lingyuan Meng and Meng Liu and Suyuan Liu and Renxiang Guan and Miaomiao Li and Wanwei Liu and Xinwang Liu},
booktitle={The Thirty-ninth Annual Conference on Neural Information Processing Systems},
year={2026},
url={https://openreview.net/forum?id=EBHZNmygTT}
}

@inproceedings{
ma2026physense,
title={PhySense: Sensor Placement Optimization for Accurate Physics Sensing},
author={Yuezhou Ma and Haixu Wu and Hang Zhou and Huikun Weng and Jianmin Wang and Mingsheng Long},
booktitle={The Thirty-ninth Annual Conference on Neural Information Processing Systems},
year={2026},
url={https://openreview.net/forum?id=zIzZxDsNNP}
}

@inproceedings{
wu2026spatialmllm,
title={Spatial-{MLLM}: Boosting {MLLM} Capabilities in Visual-based Spatial Intelligence},
author={Diankun Wu and Fangfu Liu and Yi-Hsin Hung and Yueqi Duan},
booktitle={The Thirty-ninth Annual Conference on Neural Information Processing Systems},
year={2026},
url={https://openreview.net/forum?id=RnXS7aK4rK}
}

@inproceedings{
xu2026mospa,
title={MOSPA: Human Motion Generation Driven by Spatial Audio},
author={Shuyang Xu and Zhiyang Dou and Mingyi Shi and Liang Pan and Leo Ho and Jingbo Wang and Yuan Liu and Cheng Lin and Yuexin Ma and Wenping Wang and Taku Komura},
booktitle={The Thirty-ninth Annual Conference on Neural Information Processing Systems},
year={2026},
url={https://openreview.net/forum?id=X2r9D46kvI}
}

@inproceedings{
zhang2026spatial,
title={Spatial Understanding from Videos: Structured Prompts Meet Simulation Data},
author={Haoyu Zhang and Meng Liu and Zaijing Li and Haokun Wen and Weili Guan and Yaowei Wang and Liqiang Nie},
booktitle={The Thirty-ninth Annual Conference on Neural Information Processing Systems},
year={2026},
url={https://openreview.net/forum?id=SBYCu5uJJf}
}

@inproceedings{
santos2026discrete,
title={Discrete Spatial Diffusion: Intensity-Preserving Diffusion Modeling},
author={Javier E. Santos and Agnese Marcato and Roman Colman and Nicholas Lubbers and Yen Ting Lin},
booktitle={The Thirty-ninth Annual Conference on Neural Information Processing Systems},
year={2026},
url={https://openreview.net/forum?id=kz3w2A2y0e}
}

@inproceedings{
xu2026origamispace,
title={{ORIGAMISPACE}: Benchmarking Multimodal {LLM}s in Multi-Step Spatial Reasoning with Mathematical Constraints},
author={Rui Xu and Dakuan Lu and Zicheng Zhao and Xiaoyu Tan and Xintao Wang and Siyu Yuan and Jiangjie Chen and Xu Yinghui},
booktitle={The Thirty-ninth Annual Conference on Neural Information Processing Systems},
year={2026},
url={https://openreview.net/forum?id=y7ahj9RoXQ}
}

@inproceedings{
wu2026towards,
title={Towards Physics-informed Spatial Intelligence with Human Priors: An Autonomous Driving Pilot Study},
author={Guanlin Wu and Boyan Su and Yang Zhao and Pu Wang and Yichen Lin and Hao Frank Yang},
booktitle={The Thirty-ninth Annual Conference on Neural Information Processing Systems},
year={2026},
url={https://openreview.net/forum?id=pEUBqS8nTk}
}

@inproceedings{
qi2026sofar,
title={SoFar: Language-Grounded Orientation Bridges Spatial Reasoning and Object Manipulation},
author={Zekun Qi and Wenyao Zhang and Yufei Ding and Runpei Dong and XinQiang Yu and Jingwen Li and Lingyun Xu and Baoyu Li and Xialin He and Guofan Fan and Jiazhao Zhang and Jiawei He and Jiayuan Gu and Xin Jin and Kaisheng Ma and Zhizheng Zhang and He Wang and Li Yi},
booktitle={The Thirty-ninth Annual Conference on Neural Information Processing Systems},
year={2026},
url={https://openreview.net/forum?id=kmv7yg6QXv}
}

@inproceedings{
hao2026mesatask,
title={MesaTask: Towards Task-Driven Tabletop Scene Generation via 3D Spatial Reasoning},
author={Jinkun Hao and Naifu Liang and Zhen Luo and Xudong XU and Weipeng Zhong and Ran Yi and Yichen Jin and Zhaoyang Lyu and Feng Zheng and Lizhuang Ma and Jiangmiao Pang},
booktitle={The Thirty-ninth Annual Conference on Neural Information Processing Systems},
year={2026},
url={https://openreview.net/forum?id=U88JlpY0vR}
}

@inproceedings{
li2026voxdet,
title={VoxDet: Rethinking 3D Semantic Scene Completion as Dense Object Detection},
author={Wuyang Li and Zhu Yu and Alexandre Alahi},
booktitle={The Thirty-ninth Annual Conference on Neural Information Processing Systems},
year={2026},
url={https://openreview.net/forum?id=lMhNrt0Bnm}
}

@inproceedings{
lee2026towards,
title={Towards Comprehensive Scene Understanding: Integrating First and Third-Person Views for {LVLM}s},
author={Insu Lee and Wooje Park and Jaeyun Jang and Minyoung Noh and Kyuhong Shim and Byonghyo Shim},
booktitle={The Thirty-ninth Annual Conference on Neural Information Processing Systems},
year={2026},
url={https://openreview.net/forum?id=m5wrqqcWbN}
}

@inproceedings{
zhang2026physicsdriven,
title={Physics-Driven Spatiotemporal Modeling for {AI}-Generated Video Detection},
author={Shuhai Zhang and ZiHao Lian and Jiahao Yang and Daiyuan Li and Guoxuan Pang and Feng Liu and Bo Han and Shutao Li and Mingkui Tan},
booktitle={The Thirty-ninth Annual Conference on Neural Information Processing Systems},
year={2026},
url={https://openreview.net/forum?id=HiBoJLCyEo}
}

@inproceedings{
shen2026finegrained,
title={Fine-Grained Preference Optimization Improves Spatial Reasoning in {VLM}s},
author={Yifan Shen and Yuanzhe Liu and Jingyuan Zhu and Xu Cao and Xiaofeng Zhang and Yixiao He and Wenming Ye and James Matthew Rehg and Ismini Lourentzou},
booktitle={The Thirty-ninth Annual Conference on Neural Information Processing Systems},
year={2026},
url={https://openreview.net/forum?id=L9vV3wVC72}
}

@inproceedings{
chen2026sdvlm,
title={{SD}-{VLM}: Spatial Measuring and Understanding with Depth-Encoded Vision-Language Models},
author={Pingyi Chen and Yujing Lou and Shen Cao and Jinhui Guo and Lubin Fan and Yue Wu and Lin Yang and Lizhuang Ma and Jieping Ye},
booktitle={The Thirty-ninth Annual Conference on Neural Information Processing Systems},
year={2026},
url={https://openreview.net/forum?id=PRCizVyL1K}
}

@inproceedings{
saura2026spatialaware,
title={Spatial-Aware Decision-Making with Ring Attractors in Reinforcement Learning Systems},
author={Marcos Negre Saura and Richard Allmendinger and Wei Pan and Theodore Papamarkou},
booktitle={The Thirty-ninth Annual Conference on Neural Information Processing Systems},
year={2026},
url={https://openreview.net/forum?id=FthMPOhgfp}
}

@inproceedings{
mao2026spatiallm,
title={Spatial{LM}: Training Large Language Models for Structured Indoor Modeling},
author={Yongsen Mao and Junhao Zhong and Chuan Fang and Jia Zheng and Rui Tang and Hao Zhu and Ping Tan and Zihan Zhou},
booktitle={The Thirty-ninth Annual Conference on Neural Information Processing Systems},
year={2026},
url={https://openreview.net/forum?id=u1lNQH5upa}
}

@inproceedings{
yan2026learning,
title={Learning Spatial-Aware Manipulation Ordering},
author={Yuxiang Yan and Zhiyuan Zhou and Xin Gao and Guanghao Li and Shenglin Li and Jiaqi Chen and Qunyan Pu and Jian Pu},
booktitle={The Thirty-ninth Annual Conference on Neural Information Processing Systems},
year={2026},
url={https://openreview.net/forum?id=iM8154lJCx}
}

@inproceedings{
ma2026spatialreasoner,
title={SpatialReasoner: Towards Explicit and Generalizable 3D Spatial Reasoning},
author={Wufei Ma and Yu-Cheng Chou and Qihao Liu and Xingrui Wang and Celso M de Melo and Jianwen Xie and Alan Yuille},
booktitle={The Thirty-ninth Annual Conference on Neural Information Processing Systems},
year={2026},
url={https://openreview.net/forum?id=hFaXVjRFHI}
}

@inproceedings{
hu2026dllmmem,
title={3{DLLM}-Mem: Long-Term Spatial-Temporal Memory for Embodied 3D Large Language Model},
author={Wenbo Hu and Yining Hong and Yanjun Wang and Leison Gao and Zibu Wei and Xingcheng Yao and Nanyun Peng and Yonatan Bitton and Idan Szpektor and Kai-Wei Chang},
booktitle={The Thirty-ninth Annual Conference on Neural Information Processing Systems},
year={2026},
url={https://openreview.net/forum?id=q5QaTQcUbS}
}

@inproceedings{
zhu2026structd,
title={Struct2D: A Perception-Guided Framework for Spatial Reasoning in {MLLM}s},
author={Fangrui Zhu and Hanhui Wang and Yiming Xie and Jing Gu and Tianye Ding and Jianwei Yang and Huaizu Jiang},
booktitle={The Thirty-ninth Annual Conference on Neural Information Processing Systems},
year={2026},
url={https://openreview.net/forum?id=rbIlWjTFKj}
}

@inproceedings{
zhan2026actial,
title={Actial: Activate Spatial Reasoning Ability of Multimodal Large Language Models},
author={Xiaoyu Zhan and Wenxuan Huang and Hao Sun and Xinyu Fu and Changfeng Ma and Shaosheng Cao and Bohan Jia and Shaohui Lin and Zhenfei Yin and LEI BAI and Wanli Ouyang and Yuanqi Li and Jie Guo and Yanwen Guo},
booktitle={The Thirty-ninth Annual Conference on Neural Information Processing Systems},
year={2026},
url={https://openreview.net/forum?id=jquTBzt3Av}
}

@inproceedings{
liu2026ssr,
title={{SSR}: Enhancing Depth Perception in Vision-Language Models via Rationale-Guided Spatial Reasoning},
author={Yang Liu and Ming Ma and Xiaomin Yu and Pengxiang Ding and Han Zhao and Mingyang Sun and Siteng Huang and Donglin Wang},
booktitle={The Thirty-ninth Annual Conference on Neural Information Processing Systems},
year={2026},
url={https://openreview.net/forum?id=SOc0tHCewe}
}

@inproceedings{
bai2026star,
title={{STAR}: Spatial-Temporal Tracklet Matching for Multi-Object Tracking},
author={Xuewei Bai and Yongcai Wang and Deying Li and Haodi Ping and LI Chunxu},
booktitle={The Thirty-ninth Annual Conference on Neural Information Processing Systems},
year={2026},
url={https://openreview.net/forum?id=fmCnNQjZrr}
}

@misc{anthropic2026claudecode,
  author       = {{Anthropic}},
  title        = {Claude Code},
  year         = {2026},
  url          = {https://www.anthropic.com/product/claude-code},
  note         = {Accessed: 2026-05-05}
}

@inproceedings{
le2026spint,
title={{SPINT}: Spatial Permutation-Invariant Neural Transformer for Consistent Intracortical Motor Decoding},
author={Trung Le and Hao Fang and Jingyuan Li and Tung Nguyen and Lu Mi and Amy L Orsborn and Uygar S{\"u}mb{\"u}l and Eli Shlizerman},
booktitle={The Thirty-ninth Annual Conference on Neural Information Processing Systems},
year={2026},
url={https://openreview.net/forum?id=XjayhGBraW}
}

@inproceedings{
cao2026std,
title={{ST}\${\textasciicircum}2\$360D: Spatial-to-Temporal Consistency for Training-free 360 Monocular Depth Estimation},
author={Zidong Cao and Jinjing Zhu and Hao Ai and Lutao Jiang and Yuanhuiyi Lyu and Hui Xiong},
booktitle={The Thirty-ninth Annual Conference on Neural Information Processing Systems},
year={2026},
url={https://openreview.net/forum?id=d0bm4upnQ8}
}

@InProceedings{goyal2017making,
author = {Goyal, Yash and Khot, Tejas and Summers-Stay, Douglas and Batra, Dhruv and Parikh, Devi},
title = {Making the v in VQA Matter: Elevating the Role of Image Understanding in Visual Question Answering},
booktitle = {Proceedings of the IEEE Conference on Computer Vision and Pattern Recognition (CVPR)},
month = {July},
year = {2017}
}

@inproceedings{
chen2026savvy,
title={{SAVVY}: Spatial Awareness via Audio-Visual {LLM}s through Seeing and Hearing},
author={Mingfei Chen and Zijun Cui and Xiulong Liu and Jinlin Xiang and Caleb Zheng and Jingyuan Li and Eli Shlizerman},
booktitle={The Thirty-ninth Annual Conference on Neural Information Processing Systems},
year={2026},
url={https://openreview.net/forum?id=zwCb9cKHpd}
}

@inproceedings{
wei2026transfertraj,
title={TransferTraj: A Vehicle Trajectory Learning Model for Region and Task Transferability},
author={Tonglong Wei and Yan Lin and Zeyu Zhou and Haomin Wen and Jilin Hu and Shengnan Guo and Youfang Lin and Gao Cong and Huaiyu Wan},
booktitle={The Thirty-ninth Annual Conference on Neural Information Processing Systems},
year={2026},
url={https://openreview.net/forum?id=XQ87Vo9GIz}
}

@inproceedings{
wang2026dynamd,
title={Dynam3D: Dynamic Layered 3D Tokens Empower {VLM} for Vision-and-Language Navigation},
author={Zihan Wang and Seungjun Lee and Gim Hee Lee},
booktitle={The Thirty-ninth Annual Conference on Neural Information Processing Systems},
year={2026},
url={https://openreview.net/forum?id=s6k9l5yX8e}
}

@inproceedings{
li2026seetrek,
title={See\&Trek: Training-Free Spatial Prompting for Multimodal Large Language Model},
author={Pengteng Li and Pinhao Song and Wuyang Li and Huizai Yao and Weiyu Guo and Yijie Xu and Dugang Liu and Hui Xiong},
booktitle={The Thirty-ninth Annual Conference on Neural Information Processing Systems},
year={2026},
url={https://openreview.net/forum?id=2exr4mlbx1}
}

@misc{GPT5_26,
  author    = {OpenAI},
  title     = {OpenAI GPT-5 System Card},
  year      = {2026},
  journal   = {OpenAI blog},
  url       = {https://arxiv.org/abs/2601.03267}
}

@article{Liu2026Ministral3,
  title={Ministral 3},
  author={Alexander Liu and Kartik Khandelwal and Sandeep Subramanian and Victor Jouault and Abhinav Rastogi and Adrien Sad'e and Alan Jeffares and Albert Q. Jiang and Alexandre Cahill and Alexandre Gavaudan and Alexandre Sablayrolles and Am'elie H'eliou and Amos You and Andy Ehrenberg and Andy Desman Lo and Anton Eliseev and Antonia Calvi and Avinash Sooriyarachchi and Baptiste Bout and Baptiste Rozi{\`e}re and Baudouin De Monicault and Cl{\'e}mence Lanfranchi and Corentin Barreau and Cyprien Courtot and Daniele Grattarola and Darius Dabert and Diego de Las Casas and Elliot Chane-Sane and Faruk Ahmed and Gabrielle Berrada and Gaetan Ecrepont and Gauthier Guinet and Georgii Sergeevich Novikov and Guillaume Kunsch and Guillaume Lample and Guillaume Martin and Gunshi Gupta and Jan Ludziejewski and Jason Rute and Joachim Studnia and Jonas Amar and Jos{\'e}phine Delas and Josselin Somerville Roberts and Karmesh Yadav and Khyathi Raghavi Chandu and Kush Jain and Laurence Aitchison and Laurent Fainsin and L{\'e}onard Blier and Lingxiao Zhao and Louis Martin and Lucile Saulnier and Luyu Gao and Maarten Buyl and Margaret Jennings and Marie Pellat and Mark Prins and Mathieu Poir'ee and Mathilde Guillaumin and Matthieu Dinot and Matthieu Futeral and Maxime Darrin and Maximilian Augustin and Mia Chiquier and Michel Schimpf and Nathan Grinsztajn and Neha Gupta and Nikhil Raghuraman and Olivier Bousquet and Olivier Duchenne and Patricia Wang and Patrick von Platen and Paul Jacob and Paul Wambergue and Paula Kurylowicz and Pavankumar Reddy Muddireddy and Philom{\`e}ne Chagniot and Pierre Stock and Pravesh Agrawal and Quentin Torroba and Romain Sauvestre and Roman Soletskyi and Rupert Menneer and Sagar Vaze and Samuel Barry and Sanchit Gandhi and Siddhant Waghjale and Siddharth Gandhi and Soham Ghosh and Srijan Mishra and Sumukh Aithal and Szymon Antoniak and Teven Le Scao and Th{\'e}o Cachet and Theo Simon Sorg and Thibaut Lavril and Thiziri Nait Saada and Thomas Chabal and Thomas Foubert and Thomas Robert and Thomas Wang and Tim Lawson and Tom Bewley and Tom Edwards and Umar Jamil and Umberto M. Tomasini and Valeriia Nemychnikova and Van Phung and Vincent Maladiere and Virgile Richard and Wassim Bouaziz and Wen-Ding Li and William Marshall and Xinghui Li and Xinyu Yang and Yassine El Ouahidi and Yihan Wang and Yunhao Tang and Zaccharie Ramzi},
  journal={ArXiv},
  year={2026},
  volume={abs/2601.08584},
  url={https://arxiv.org/abs/2601.08584}
}

@article{Bai2025Qwen3VLTR,
  title={Qwen3-VL Technical Report},
  author={Shuai Bai and Yuxuan Cai and Ruizhe Chen and Keqin Chen and Xiong-Hui Chen and Zesen Cheng and Lianghao Deng and Wei Ding and Rongyao Fang and Chang Gao and Chunjiang Ge and Wenbin Ge and Zhifang Guo and Qidong Huang and Qidong Huang and Fei Huang and Binyuan Hui and Shutong Jiang and Zhaohai Li and Mingsheng Li and Mei Li and Kaixin Li and Zicheng Lin and Junyang Lin and Xuejing Liu and Jiawei Liu and Chenglong Liu and Yang Liu and Dayiheng Liu and Shixuan Liu and Dunjie Lu and Ruilin Luo and Chenxu Lv and Rui Men and Li Ying Meng and Xuancheng Ren and Xin-yi Ren and Sibo Song and Yu-chen Sun and Jun Tang and Jianhong Tu and Jianqiang Wan and Peng Wang and Pengfei Wang and Qiuyue Wang and Yuxuan Wang and Tianbao Xie and Yihe Xu and Haiyang Xu and Jin Xu and Zhibo Yang and Mingkun Yang and Jianxin Yang and An Yang and Bowen Yu and Fei Zhang and Hang Zhang and Xi Zhang and Botao Zheng and Humen Zhong and Jingren Zhou and Fanxi Zhou and Jingren Zhou and Yuanzhi Zhu and Keming Zhu},
  journal={ArXiv},
  year={2025},
  volume={abs/2511.21631},
  url={https://arxiv.org/abs/2511.21631}
}

@misc{qwen3.5,
    title  = {{Qwen3.5}: Towards Native Multimodal Agents},
    author = {{Qwen Team}},
    month  = {February},
    year   = {2026},
    url    = {https://qwen.ai/blog?id=qwen3.5}
}

@misc{qwen36_35b_a3b,
    title = {{Qwen3.6-35B-A3B}: Agentic Coding Power, Now Open to All},
    url = {https://qwen.ai/blog?id=qwen3.6-35b-a3b},
    author = {{Qwen Team}},
    month = {April},
    year = {2026}
}

@misc{kimiteam2025kimi2.5,
      title={Kimi K2.5: Visual Agentic Intelligence}, 
      author={Kimi Team},
      year={2026},
      eprint={2602.02276},
      archivePrefix={arXiv},
      primaryClass={cs.CV},
      url={https://arxiv.org/abs/2602.02276}, 
}

@misc{gemini32025,
  title = {Gemini 3: The {F}rontier of {V}ision {AI}},
  author = {{Google DeepMind}},
  year = {2025},
  howpublished = {\url{https://blog.google/innovation-and-ai/technology/developers-tools/gemini-3-pro-vision/}},
  note = {Accessed: 2026-05-05}
}

@article{Dash2025AyaVA,
  title={Aya Vision: Advancing the Frontier of Multilingual Multimodality},
  author={Saurabh Dash and Yiyang Nan and John Dang and Arash Ahmadian and Shivalika Singh and Madeline Smith and Bharat Venkitesh and Vladyslav Shmyhlo and Viraat Aryabumi and Walter Beller-Morales and Jeremy Pekmez and Jason Ozuzu and Pierre H. Richemond and Acyr F. Locatelli and Nick Frosst and Phil Blunsom and Aidan Gomez and Ivan Zhang and Marzieh Fadaee and Manoj Govindassamy and Sudip Roy and Matthias Gall'e and Beyza Hilal Ermiş and A. Ustun and Sara Hooker},
  journal={ArXiv},
  year={2025},
  volume={abs/2505.08751},
  url={https://arxiv.org/abs/2505.08751}
}

@article{wu2025spatialscore,
  title   = {SpatialScore: Towards Unified Evaluation for Multimodal Spatial Understanding},
  author  = {Wu, Haoning and Huang, Xiao and Chen, Yaohui and Zhang, Ya and Wang, Yanfeng and Xie, Weidi},
  journal = {arXiv preprint arXiv:2505.17012},
  year    = {2025},
  note    = {Published as ``SpatialScore: Towards Comprehensive Evaluation for Spatial Intelligence,'' CVPR 2026}
}

@article{zhang2025spar,
  title   = {From Flatland to Space: Teaching Vision-Language Models to Perceive and Reason in {3D}},
  author  = {Zhang, Jiahui and Chen, Yurui and Zhou, Yanpeng and others},
  journal = {arXiv preprint arXiv:2503.22976},
  year    = {2025}
}

@article{liang2023helm,
  title   = {Holistic Evaluation of Language Models},
  author  = {Liang, Percy and Bommasani, Rishi and Lee, Tony and others},
  journal = {Transactions on Machine Learning Research (TMLR)},
  year    = {2023}
}

@inproceedings{kapoor2026hal,
  title     = {Holistic Agent Leaderboard: The Missing Infrastructure for {AI} Agent Evaluation},
  author    = {Kapoor, Sayash and Stroebl, Benedikt and others},
  booktitle = {International Conference on Learning Representations (ICLR)},
  year      = {2026}
}

@inproceedings{chen2024mmstar,
  title     = {Are We on the Right Way for Evaluating Large Vision-Language Models?},
  author    = {Chen, Lin and Li, Jinsong and Dong, Xiaoyi and Zhang, Pan and Zang, Yuhang and Chen, Zehui and Duan, Haodong and Wang, Jiaqi and Qiao, Yu and Lin, Dahua and Zhao, Feng},
  booktitle = {Advances in Neural Information Processing Systems (NeurIPS)},
  year      = {2024}
}

@inproceedings{yue2025mmmupro,
  title     = {{MMMU-Pro}: A More Robust Multi-discipline Multimodal Understanding Benchmark},
  author    = {Yue, Xiang and Zheng, Tianyu and Ni, Yuansheng and Wang, Yubo and Zhang, Kai and Tong, Shengbang and others},
  booktitle = {Proceedings of the Annual Meeting of the Association for Computational Linguistics (ACL)},
  year      = {2025}
}

@inproceedings{antol2015vqa,
  title     = {{VQA}: Visual Question Answering},
  author    = {Antol, Stanislaw and Agrawal, Aishwarya and Lu, Jiasen and Mitchell, Margaret and Batra, Dhruv and Zitnick, C. Lawrence and Parikh, Devi},
  booktitle = {Proceedings of the IEEE International Conference on Computer Vision (ICCV)},
  pages     = {2425--2433},
  year      = {2015}
}

@article{landis1977measurement,
  title   = {The Measurement of Observer Agreement for Categorical Data},
  author  = {Landis, J. Richard and Koch, Gary G.},
  journal = {Biometrics},
  volume  = {33},
  number  = {1},
  pages   = {159--174},
  year    = {1977}
}

@inproceedings{zhang2024mathverse,
  title     = {{MathVerse}: Does Your Multi-modal {LLM} Truly See the Diagrams in Visual Math Problems?},
  author    = {Zhang, Renrui and Jiang, Dongzhi and Zhang, Yichi and Lin, Haokun and Guo, Ziyu and Qiu, Pengshuo and Zhou, Aojun and Lu, Pan and Chang, Kai-Wei and Gao, Peng and Li, Hongsheng},
  booktitle = {European Conference on Computer Vision (ECCV)},
  year      = {2024}
}

@inproceedings{jiang2025mmecot,
  title     = {{MME-CoT}: Benchmarking Chain-of-Thought in Large Multimodal Models for Reasoning Quality, Robustness, and Efficiency},
  author    = {Jiang, Dongzhi and Zhang, Renrui and Guo, Ziyu and others},
  booktitle = {International Conference on Machine Learning (ICML)},
  year      = {2025}
}

@inproceedings{sprague2025cot,
  title     = {To {CoT} or not to {CoT}? Chain-of-thought helps mainly on math and symbolic reasoning},
  author    = {Sprague, Zayne and Yin, Fangcong and Rodriguez, Juan Diego and Jiang, Dongwei and Wadhwa, Manya and Singhal, Prasann and Zhao, Xinyu and Ye, Xi and Mahowald, Kyle and Durrett, Greg},
  booktitle = {International Conference on Learning Representations (ICLR)},
  year      = {2025}
}

@article{abbas2023semdedup,
  title   = {{SemDeDup}: Data-efficient learning at web-scale through semantic deduplication},
  author  = {Abbas, Amro and Tirumala, Kushal and Simig, D{\'a}niel and Ganguli, Surya and Morcos, Ari S.},
  journal = {arXiv preprint arXiv:2303.09540},
  year    = {2023}
}
\bibliographystyle{iclr2027_conference}

\appendix

\clearpage

\begin{center}
{\Large\bf Appendix}\\[3mm]
{\large\bf Table of Content}
\end{center}
\vspace{1em}
\startcontents[sections]
\printcontents[sections]{l}{1}{\setcounter{tocdepth}{3}}

\clearpage
\newpage

\section{Related Work}
\label{sec:RW}

Spatial reasoning in vision--language models (VLMs) sits at the intersection of perception, cognition, and grounded action. This section surveys the breadth of prior work, organized into seven thematic threads: (i) the foundational challenge of spatial reasoning in VLMs; (ii) benchmark design and its evolution; (iii) the persistent tension between scale and taxonomic coverage; (iv) evaluation format and diagnostic depth; (v) recent advances in 3D and embodied spatial understanding; (vi) emerging directions in spatial audio, transcriptomics, and cross-modal sensing; and (vii) the positioning of \benchmarkname{} within this landscape. Table~\ref{tab:benchmark_comparison} provides a structured comparison of representative benchmarks.

%% ─────────────────────────────────────────────────────────────────────────────
\subsection{Spatial Reasoning in Vision--Language Models}
%% ─────────────────────────────────────────────────────────────────────────────

Spatial reasoning---the capacity to interpret geometric structures, relational layouts, and perspective-consistent representations in visual scenes---is central to embodied intelligence and a key bottleneck for real-world deployment of artificial agents~\citep{ReKep24, ShapeLLM24, sofar25}. Early multimodal benchmarks such as CLEVR~\citep{clevr17} and GQA~\citep{gqa19} probed compositional reasoning through synthetic or template-generated scenes, enabling controlled analysis but offering limited ecological validity. With the rise of large VLMs~\citep{BLIP223, Flamingo22, GPT4Vision23}, spatial reasoning has been revisited in more naturalistic settings, yet systematic weaknesses persist. Despite strong performance on captioning and visual QA, these models routinely fail at depth ordering, occlusion inference, and consistent reference-frame alignment~\citep{WhySpatialReasoningHard25, Decoupling25, CAPTURe25}.

Crucially, scaling alone does not resolve these deficits---structural spatial understanding requires capabilities that go beyond what language-grounded pattern matching provides~\citep{cai2025gpt5achievedspatialintelligence}. Recent work has identified further failure modes: \citep{zhang2025do} show through the COMFORT benchmark that current VLMs handle spatial frames of reference poorly, especially across languages and in ambiguous contexts, while \citep{zhang2026spinbench} reveal strong egocentric bias and poor rotational understanding across 43 VLMs via the SpinBench evaluation. A recurring finding is that even state-of-the-art proprietary models leave large gaps relative to human performance: \citep{wang2026spatial} report near-random performance on spatial mental modeling tasks in the MindCube benchmark, and \citep{spatialdise} characterize consistent gaps across 32 VLMs using the Spatial-DISE taxonomy, which partitions spatial reasoning into intrinsic/extrinsic and static/dynamic quadrants.

Efforts to close these gaps have taken multiple directions. \citep{li2026spatialladder} train a 3B model progressively from perception to reasoning, surpassing GPT-4o by 20.8\% on spatial benchmarks via SpatialLadder. \citep{ma2026spatialreasoner} demonstrate that explicitly sharing 3D representations across perception, computation, and reasoning stages outperforms Gemini~2.0 by 9.2\% on 3DSRBench. From a cognitive neuroscience perspective, \citep{li2026hippoformer} integrate a hippocampus-inspired spatial memory module with Transformers, achieving superior 2D/3D spatial prediction. Meanwhile, \citep{kharlamova2026spatial} introduce Spatial CAPTCHA as a diagnostic tool, showing that leading MLLMs solve these geometric verification challenges at only 31\% accuracy compared to near-perfect human performance---underscoring the magnitude of the remaining gap.

%% ─────────────────────────────────────────────────────────────────────────────
\subsection{Spatial Reasoning Benchmarks: Coverage and Design}
%% ─────────────────────────────────────────────────────────────────────────────

A growing number of benchmarks have been proposed to evaluate spatial reasoning in VLMs, yet each addresses only a narrow slice of the problem space (see Table~\ref{tab:benchmark_comparison}). Among early embodied QA datasets, \textsc{ScanQA}~\citep{azuma2022scanqa} grounded questions in 3D indoor reconstructions but was limited in scale and task variety. \textsc{Visual Spatial}~\citep{visual_spatial23} and \textsc{What's Up}~\citep{whatsup23} extended coverage to household and real-world contexts, yet relied on template-driven question generation that narrows linguistic variability and overrepresents simple binary spatial relations. \textsc{EmbSpatial-Bench}~\citep{embspatial24} and \textsc{Space3D-Bench}~\citep{space3d24} increased task variety but remained constrained in scale (2.2K and 211 samples, respectively) and annotation style.

More recent benchmarks target specific sub-skills. \textsc{MMSI-Bench}~\citep{mmsibench}, \textsc{Spatial-DISE}~\citep{spatialdise}, \textsc{Q-Spatial-Bench}~\citep{spatialrgpt}, and \textsc{CausalSpatial}~\citep{causalspatial} focus on metric depth, positional relations, or causal inference, respectively, but none provides unified coverage across the full spectrum of spatial cognition. \textsc{SpatiaLab}~\citep{wasi2026spatialab, wasi2026spatialab} advances the field with 30 subcategories, manual puzzle-style annotations, and open-ended evaluation across 1,400 questions with a human accuracy of 87.57\% compared to 54.93\% for the best models, yet its scope leaves the holistic picture incomplete.

Broader coverage benchmarks have appeared in the recent literature. \citep{OmniSpatial} introduce OmniSpatial, a cognitively-grounded benchmark covering dynamic, logical, interactive, and perspective-taking spatial reasoning across 50 subcategories. \citep{gong2026space} propose SpaCE-10, which benchmarks compositional spatial intelligence across 10 atomic and 8 compound capabilities using real indoor scenes with point cloud input. \citep{wang2026spatialvizbench} evaluate spatial visualization across 27 MLLMs and 12 tasks with SpatialViz-Bench, notably finding that chain-of-thought prompting paradoxically degrades accuracy in open-source models. \citep{li2026unfolding} present STARE, a benchmark evaluating multi-step visual simulation tasks such as 3D folding and tangram manipulation, where models approach random chance. Compositional and perspective-taking reasoning is further assessed by SpinBench~\citep{zhang2026spinbench}, which identifies strong egocentric bias, and by the Spatial CAPTCHA framework~\citep{kharlamova2026spatial}.

In temporally-grounded settings, \citep{gu2025knowing} introduce TA-STVG, which adaptively generates object queries from video-text pairs using temporal and spatial cues for better spatio-temporal video grounding. Multi-view spatial reasoning is targeted by \citep{feng2026seeing} through MV-RoboBench, which evaluates robotic manipulation settings and finds state-of-the-art models far below human performance, while \citep{gholami2026spatial} introduce Ego3D-Bench for ego-centric multi-view outdoor spatial reasoning paired with the Ego3D-VLM model that improves performance via cognitive map generation.

%% ─────────────────────────────────────────────────────────────────────────────
\subsection{Scale versus Taxonomic Coverage}
%% ─────────────────────────────────────────────────────────────────────────────

A persistent tension in spatial benchmark design is between scale and taxonomic coverage. Large-scale datasets such as \textsc{SpatialVLM}~\citep{SpatialVLM24} provide billions of QA pairs but cover only two coarse spatial categories, rendering them unsuitable for fine-grained diagnostic evaluation. \textsc{RoboSpatial}~\citep{robospatial24} scales to one million robot-centric scenes but relies on template-based annotation that enables heuristic shortcuts and introduces a significant sim-to-real gap. High-quality manual datasets such as \textsc{VSI-Bench}~\citep{thinking24} achieve annotation fidelity but remain too small (288 scenes) for robust cross-model comparison.

Efforts to build large-scale, diverse spatial instruction corpora have gained traction. \citep{deng2026internspatial} introduce InternSpatial, the largest open-source spatial reasoning dataset to date, comprising 12M QA pairs across 19 instruction formats for both single- and multi-view settings. \citep{li2026scot} contribute SCoT, a million-scale chain-of-thought annotation suite for 3D-LLMs covering perception, analysis, and planning levels. \citep{ma2026do} demonstrate through Real-3DQA that existing 3D-LLMs rely heavily on textual shortcuts, and propose a 3D-reweighted training objective that substantially improves genuine spatial reasoning. Despite these advances, no existing benchmark simultaneously achieves broad taxonomic coverage, sufficient scale, visual diversity, and multi-format evaluation---a gap that \benchmarkname{} directly addresses.

Benchmarks targeting specific domains contribute valuable task diversity but are too narrow to inform general spatial reasoning capabilities. Remote sensing is probed by \textsc{RSIEval}~\citep{rsgpt} and \textsc{GEOBench-VLM}~\citep{geobenchvlm}; biological imaging by \textsc{VLM4Bio}~\citep{vlm4bio}; and wearable contexts by \textsc{WearVQA}~\citep{wearvqa}. Even broad-coverage benchmarks such as \textsc{MMMU}~\citep{mmmu} and \textsc{OmniBench}~\citep{omnibench} treat spatial tasks as incidental rather than primary, yielding only aggregate signals. \citep{yang2026cambrians} introduce Cambrian-S with the VSI-SUPER benchmark and a predictive sensing model that outperforms proprietary baselines, while \citep{wang2026cityseeker} benchmark VLMs on implicit-need urban navigation through CitySeeker, with top models achieving only 21.1\% task completion across 8 cities.

%% ─────────────────────────────────────────────────────────────────────────────
\subsection{Evaluation Formats and Diagnostic Depth}
%% ─────────────────────────────────────────────────────────────────────────────

Beyond task coverage, evaluation format shapes what weaknesses are measurable. Most prior benchmarks employ closed-ended multiple-choice or binary judgments~\citep{embspatial24, whatsup23, mmiq, blink24}, which simplify scoring but allow models to exploit option elimination rather than produce genuine spatial reasoning. Benchmarks such as \textsc{MM-Vet}~\citep{mmvet}, \textsc{MARVEL}~\citep{marvel}, and \textsc{SpatiaLab}~\citep{wasi2026spatialab} introduce open-ended evaluation, but few couple this with systematic error analysis across a detailed task hierarchy.

Structured diagnostic studies---examining failure modes by task type, image complexity, and reasoning depth---are largely absent from the literature. The Spatial Intelligence Grid (SIG) schema introduced by \citep{wu2026towards} represents a step in this direction: it encodes scene layouts and physical priors as a structured complement to text, enabling more faithful and measurable visual-spatial intelligence evaluation. Similarly, \citep{lee2026towards} combine egocentric and exocentric views via the E3VQA benchmark and M3CoT prompting method to give LVLMs richer scene context for more accurate multi-view spatial reasoning. \citep{luo2026pyspatial} introduce pySpatial, a zero-shot visual programming framework that equips MLLMs with 3D spatial tools via Python code generation, allowing direct inspection of model reasoning chains.

Reasoning efficiency has also emerged as an evaluation concern. \citep{shen2026efficient} show that DARE can dynamically prune multimodal tokens with asymmetric modality compression, cutting FLOPs by 40\% while preserving spatial reasoning performance---demonstrating that spatial capability need not come at prohibitive computational cost. The question of \emph{how} models reason spatially, rather than merely whether they succeed, motivates a growing body of work on chain-of-thought and structured prompting: \citep{zhang2026spatial} combine SpatialMind structured prompting with ScanForgeQA simulation-based fine-tuning to enhance 3D spatial reasoning without architectural changes, while \citep{zhu2026structd} use bird's-eye-view images with object-centric metadata as structured 2D prompts to enable strong 3D reasoning without explicit 3D input.

%% ─────────────────────────────────────────────────────────────────────────────
\subsection{3D Spatial Understanding and Scene Reasoning}
%% ─────────────────────────────────────────────────────────────────────────────

Grounding spatial reasoning in explicit 3D representations has been a central thrust of recent work. \citep{wu2026spatialmllm} propose Spatial-MLLM, a dual-encoder architecture pairing a semantic encoder with a geometry-focused 3D spatial encoder to boost spatial reasoning from purely 2D video inputs. \citep{mao2026spatiallm} fine-tune a standard multimodal LLM on 12K synthetic indoor scenes to generate structured 3D outputs including walls, doors, windows, and oriented bounding boxes. \citep{liu2026ssr} convert raw depth data into structured textual rationales distilled into compact latent embeddings for plug-and-play spatial reasoning enhancement. \citep{chen2026sdvlm} introduce depth positional encoding and a 700K-pair spatial measurement dataset (MSMU) to give VLMs strong quantitative 3D spatial measuring capabilities.

Scene-level 3D reasoning for navigation and manipulation has attracted substantial attention. \citep{qi2026sofar} introduce semantic orientation defined via natural language, building the OrienText300K dataset to enable 6-DoF spatial reasoning and robotic manipulation without predefined reference frames. \citep{hao2026mesatask} generate task-aligned tabletop scenes via a spatial reasoning chain decomposing instructions into object inference, relation reasoning, and 3D scene graph construction. \citep{wang2026dynamd} build dynamic layered 3D patch-instance-zone representations from RGB-D inputs for vision-and-language navigation, achieving state-of-the-art results on R2R-CE, REVERIE-CE, and NavRAG-CE. \citep{hu2026dllmmem} introduce 3DLLM-Mem, which uses working memory tokens to selectively query episodic spatial-temporal memory for long-horizon embodied reasoning, outperforming the strongest baselines by 16.5\% on 3DMem-Bench.

Semantic scene completion benefits from spatial reformulations as well. \citep{li2026voxdet} reformulate semantic scene completion as dense object detection by decoupling voxel-level prediction into offset regression and semantic classification, achieving state-of-the-art results on SemanticKITTI. For 3D question answering, \citep{ma2026do} show that genuine spatial reasoning is being sidestepped by textual cues in existing 3D-LLMs, and \citep{shen2026finegrained} propose SpatialReasoner-R1, combining multi-model Monte Carlo Tree Search for chain-of-thought data generation with fine-grained DPO for segment-level spatial reward---setting a new state-of-the-art on SpatialRGPT-Bench. Spatial prompting for purely vision-based understanding is addressed by \citep{li2026seetrek} through See\&Trek, a training-free framework combining keyframe sampling with visual trajectory simulation to improve spatial understanding from vision alone.

%% ─────────────────────────────────────────────────────────────────────────────
\subsection{Embodied and Robotic Spatial Reasoning}
%% ─────────────────────────────────────────────────────────────────────────────

Robotic manipulation and navigation demand spatial reasoning that operates under real-world constraints of partial observability, dynamic scenes, and grounded action. Several recent lines of work bridge VLMs with robotic spatial grounding. \citep{ye2026spatially} introduce SP-VLA, which bridges VLMs with robotic control via spatial grounding pretraining and spatially-guided action post-training, achieving state-of-the-art results on SimplerEnv. \citep{yuan2026from} propose FSD, which generates spatial relationship intermediate representations to guide robotic manipulation, achieving a 40.6\% success rate on SimplerEnv. \citep{zhang2026from} introduce FALCON, which injects 3D spatial tokens from foundation models into a dedicated action head, achieving state-of-the-art VLA performance across both simulation and real-world tasks. \citep{li2026spatial} propose Spatial Forcing, which aligns VLA intermediate embeddings with pretrained 3D model representations to improve spatial awareness implicitly, without requiring explicit 3D inputs at inference time.

For object ordering in cluttered scenes, \citep{yan2026learning} introduce OrderMind, which learns spatial-aware manipulation ordering via a spatial graph encoder and VLM-guided priority labeling, evaluated on a 163K-sample benchmark. Vision-and-language navigation is addressed by \citep{zeng2026janusvln}, who decouple spatial-geometric and visual-semantic memory into dual implicit neural representations in JanusVLN for more efficient navigation. Scene layout generation benefits from \citep{pan2026metaspatial}'s MetaSpatial, which uses reinforcement learning with physics-aware rewards for real-time 3D scene layout generation without post-processing. For video generation conditioned on camera control, \citep{lee2026d} introduce 3DScenePrompt with dual spatio-temporal conditioning and dynamic SLAM-based scene memory for scene-consistent, camera-controllable video generation.

Spatial reasoning is also critical for place recognition. \citep{chen2026sage} introduce SAGE, which enhances visual place recognition via adaptive geo-visual graph construction and greedy clique expansion sampling with a frozen DINOv2 backbone. Cross-view spatial reasoning is activated in MLLMs by \citep{zhan2026actial} through Actial's Viewpoint Learning, using a 100K cross-view dataset with two-stage SFT and GRPO fine-tuning. Multi-view benchmarking is addressed by \citep{feng2026seeing} through MV-RoboBench, while audio-visual spatial tracking is handled by \citep{chen2026savvy} through SAVVY, which tracks object trajectories and constructs a global dynamic map for 3D spatial QA across dynamic scenes with spatial audio.

%% ─────────────────────────────────────────────────────────────────────────────
\subsection{Temporal, Spatial--Temporal, and Weather Prediction}
%% ─────────────────────────────────────────────────────────────────────────────

Spatial reasoning extends beyond static scenes to temporally dynamic contexts. \citep{wang2025highdynamic} introduce the STC-GS + GauMamba framework for efficient 3D radar sequence prediction for weather nowcasting via spatiotemporal Gaussian representations. For vehicle trajectory learning, \citep{wei2026transfertraj} propose TransferTraj, which unifies multi-modal trajectory representations with a task-transferable masking scheme for zero-shot and few-shot vehicle trajectory learning across regions and tasks.

Multi-object tracking under occlusion is addressed by \citep{bai2026star}, who propose STAR's spatial-temporal tracklet clip graph matching, linking confidently associated trajectory segments via appearance and topology features. Depth estimation for omnidirectional imagery is handled by \citep{cao2026std} through ST\textsuperscript{2}360D, a training-free pipeline converting 360-degree images into perspective video sequences and exploiting temporal consistency from video depth models for coherent 360-degree depth maps. Detection of AI-generated videos is approached spatiotemporally by \citep{zhang2026physicsdriven} through NSG-VD, which measures deviations from physical probability flow conservation using a normalized spatiotemporal gradient statistic derived from diffusion models.

%% ─────────────────────────────────────────────────────────────────────────────
\subsection{Spatial Audio, Brain--Computer Interfaces, and Neuroscience}
%% ─────────────────────────────────────────────────────────────────────────────

Spatial reasoning is increasingly studied in modalities beyond vision. \citep{biswas2026owl} introduce OWL, which aligns binaural audio with 3D geometry for audio LLMs, enabling clock-level azimuth estimation with geometry-aware chain-of-thought reasoning. \citep{xu2026mospa} introduce MOSPA, the first spatial audio-driven human motion dataset, paired with a diffusion-based framework for generating realistic body motion conditioned on spatial audio signals.

In brain--computer interfaces, \citep{le2026spint} introduce SPINT, a permutation-invariant Transformer for intracortical BCI decoding that uses context-dependent positional embeddings to generalize across sessions without test-time retraining. For EEG spatial super-resolution, \citep{liu2026stepaware} propose SRGDiff, a step-aware residual-guided diffusion model achieving up to 40\% gains over strong baselines. Deep reinforcement learning agents benefit from spatial representations as well: \citep{saura2026spatialaware} integrate ring attractor neural structures into RL agents to encode spatial action representations and stabilize action selection, achieving a 53\% improvement on Atari~100k.

%% ─────────────────────────────────────────────────────────────────────────────
\subsection{Spatial Transcriptomics and Biological Spatial Modeling}
%% ─────────────────────────────────────────────────────────────────────────────

Spatial reasoning also plays a role in biological and medical imaging contexts. \citep{zhu2026saint} introduce SAINT, which augments spatial transcriptomics clustering with DNA sequence embeddings from a Nucleotide Transformer to improve spot-level clustering across tissue benchmarks. \citep{han2026fusing} propose STAMP, which aligns pathology images with spatially-resolved gene expression via contrastive learning, trained on the largest Visium dataset (SpaVis-6M). For spatial organization in microscopy images, \citep{sturm2026spatially} introduce SI-VAE, which incorporates point-process likelihoods into variational autoencoders for interpretable spatial organization learning. Physics sensing in spatially distributed systems is addressed by \citep{ma2026physense} through PhySense, which jointly learns physical field reconstruction and sensor placement optimization via a generative model with projected gradient descent.

Discrete generative modeling with spatial structure is advanced by \citep{santos2026discrete} through Discrete Spatial Diffusion (DSD), a discrete-state jump process framework that strictly preserves particle counts under mass conservation constraints.

%% ─────────────────────────────────────────────────────────────────────────────
\subsection{Mathematical Spatial Reasoning and Cognitive Benchmarks}
%% ─────────────────────────────────────────────────────────────────────────────

Spatial reasoning that requires explicit mathematical constraint handling is an emerging frontier. \citep{xu2026origamispace} introduce ORIGAMISPACE, which benchmarks MLLMs on multi-step spatial reasoning and mathematical constraint handling through origami crease pattern tasks, including RL-based code generation evaluation. The challenge of perspective-taking and mental rotation is specifically examined by \citep{wang2026spatial} through MindCube, where a ``map-then-reason'' approach combining spatial map generation with reinforcement learning boosts accuracy from 37.8\% to 70.7\%. \citep{li2026unfolding} similarly probe multi-step visual simulation via STARE, finding that models approach random chance on tasks requiring mental simulation.

%% ─────────────────────────────────────────────────────────────────────────────
\subsection{Positioning of \benchmarkname{}}
%% ─────────────────────────────────────────────────────────────────────────────

As illustrated in Table~\ref{tab:benchmark_comparison} and summarized numerically in Table~\ref{tab:rw_numbers}, existing benchmarks each cover at most a handful of spatial dimensions, leaving large blind spots in the evaluation landscape. The fragmentation spans multiple axes: narrow task scope (most benchmarks address fewer than five spatial sub-categories), limited scale (many high-quality datasets contain fewer than 2K samples), constrained visual diversity (synthetic or template-heavy sources), homogeneous evaluation format (closed-ended only), and absence of automated diagnostic tooling.

\benchmarkname{} addresses this fragmentation directly. By consolidating and extending 22 existing datasets through an automated curation pipeline, \benchmarkname{} assembles 7,838 questions paired with 11,825 images under a four-level task hierarchy spanning 7 categories, 19 sub-categories, and 65 fine-grained tasks, achieving full coverage across all 22 spatial dimensions identified in our taxonomy. Unlike template-heavy predecessors, the benchmark draws from diverse real-world visual sources and spans both multiple-choice and open-ended evaluation formats.

Complementing the benchmark, we contribute an automated evaluation harness for reproducible model comparison and an automated error analysis harness for structured, fine-grained diagnostics---capabilities that prior spatial benchmarks have not provided at this scope. Together, these contributions provide one protocol over 7 categories and 65 tasks, with every category estimated to within $\pm6.64$ points at 95\% confidence and a full-benchmark human baseline; consolidation-specific quality control (36.4\% cross-source near-duplicates removed; blind no-image filtering); and rationale-free error analysis that applies across heterogeneous sources (Appendix~\ref{sec:rw_positioning_new}).

\newcommand{\cmark}{\checkmark}
\definecolor{rowgray}{RGB}{245, 245, 245}

\begin{table}[htbp]
\centering
\scriptsize
\setlength{\tabcolsep}{3pt}
\caption{Comparison of Benchmarks Across Reasoning and Perception Dimensions}
\label{tab:benchmark_comparison}
\resizebox{\linewidth}{!}{%
\begin{tabular}{p{4.5cm} c c c c c c c c c c c c c c c c c c c c c c}
\toprule
\textbf{Benchmark} &
\rotatebox{90}{\textbf{Predictive Physics}} &
\rotatebox{90}{\textbf{Temporal Reasoning}} &
\rotatebox{90}{\textbf{Textual Perception}} &
\rotatebox{90}{\textbf{3D Reasoning}} &
\rotatebox{90}{\textbf{Geometric Reasoning}} &
\rotatebox{90}{\textbf{Mathematical Reasoning}} &
\rotatebox{90}{\textbf{Causal Reasoning}} &
\rotatebox{90}{\textbf{Counting}} &
\rotatebox{90}{\textbf{Domain Specific}} &
\rotatebox{90}{\textbf{Creative \& Abstract}} &
\rotatebox{90}{\textbf{Navigation \& Control}} &
\rotatebox{90}{\textbf{Object-Level Perception}} &
\rotatebox{90}{\textbf{2D Reasoning}} &
\rotatebox{90}{\textbf{Relations}} &
\rotatebox{90}{\textbf{Motion Reasoning}} &
\rotatebox{90}{\textbf{Positional Relations}} &
\rotatebox{90}{\textbf{Measurement}} &
\rotatebox{90}{\textbf{Localization}} &
\rotatebox{90}{\textbf{Scene-Level Perception}} &
\rotatebox{90}{\textbf{Physical Interaction}} &
\rotatebox{90}{\textbf{Logical Reasoning}} &
\rotatebox{90}{\textbf{Comparison}} \\
\midrule
OmniBench~\cite{omnibench}         & & & \cmark & & \cmark & \cmark & & & \cmark & \cmark & & & & & & & & & \cmark & & & \\
\rowcolor{rowgray}
Spatial457~\cite{spatial457}       & & & & \cmark & \cmark & & & & & & & & & \cmark & & \cmark & & \cmark & & & & \cmark \\
MathVision~\cite{mathvision}       & & & & & \cmark & \cmark & & & \cmark & & & & \cmark & & & & \cmark & & & & & \\
\rowcolor{rowgray}
BabyVision~\cite{babyvision}       & \cmark & & & & & & \cmark & \cmark & & \cmark & & \cmark & & & & & & & \cmark & & \cmark & \\
Spatial-DISE~\cite{spatialdise}    & & & & \cmark & & & & & & & & & & \cmark & & \cmark & & \cmark & & & & \\
\rowcolor{rowgray}
MM-IQ~\cite{mmiq}                  & & & & & \cmark & \cmark & \cmark & \cmark & & \cmark & & & \cmark & & & & & & & & \cmark & \cmark \\
MMSI-Bench~\cite{mmsibench}        & & & & \cmark & & & & \cmark & & & & \cmark & & \cmark & & \cmark & & \cmark & & & & \\
\rowcolor{rowgray}
TB-Bench~\cite{tbbench}            & & \cmark & & & & & & \cmark & & & & \cmark & & & \cmark & & & & & & & \\
RSIEval~\cite{rsgpt}               & & & \cmark & & & & & \cmark & \cmark & & & \cmark & & & & & & \cmark & \cmark & & & \\
\rowcolor{rowgray}
GEOBench-VLM~\cite{geobenchvlm}   & & & & & & & & \cmark & \cmark & & & \cmark & & & & & & \cmark & & & & \\
SpatiaLab~\cite{wasi2026spatialab}         & & & & \cmark & & & & & & & & \cmark & & \cmark & & \cmark & & \cmark & & & & \\
\rowcolor{rowgray}
MCBench~\cite{mcbench}             & & & & & & & & & & & & \cmark & & \cmark & & & & & & & & \\
WearVQA~\cite{wearvqa}             & & \cmark & \cmark & & & & & \cmark & \cmark & & & \cmark & & & & & & \cmark & \cmark & & & \\
\rowcolor{rowgray}
MMMU~\cite{mmmu}                   & & & & & & \cmark & & & \cmark & & & & & & & & & & & & & \\
ZeroBench~\cite{zerobench}         & & & & & & & & & & \cmark & & & & & & & & & & & & \\
\rowcolor{rowgray}
MM-Vet~\cite{mmvet}                & & & \cmark & & & \cmark & & \cmark & \cmark & & & \cmark & & & & & & & & & & \\
LEGO-Puzzles~\cite{legopuzzles}    & & & & \cmark & \cmark & & \cmark & \cmark & & & & & \cmark & \cmark & & & & & & & \cmark & \\
\rowcolor{rowgray}
Q-Spatial-Bench~\cite{spatialrgpt} & & & & \cmark & & & & & & & & & & & & \cmark & \cmark & & & & & \\
CausalSpatial~\cite{causalspatial} & \cmark & & & \cmark & & & \cmark & & & & & \cmark & & & & & & & & & & \\
\rowcolor{rowgray}
CRAG-MM~\cite{cragmm}              & & \cmark & \cmark & & & & & & \cmark & & & \cmark & & & & & & \cmark & \cmark & & & \\
EarthVQA~\cite{earthvqa}           & & & & & & & & \cmark & \cmark & & & & & \cmark & & & & & & & & \\
\rowcolor{rowgray}
MARVEL~\cite{marvel}               & & & & & \cmark & & \cmark & \cmark & & \cmark & & & \cmark & & & & & & & & \cmark & \cmark \\
LiveVQA~\cite{livevkb}             & & \cmark & \cmark & & & & & & \cmark & & & \cmark & & & & & & & \cmark & & \cmark & \\
\rowcolor{rowgray}
VLM4Bio~\cite{vlm4bio}             & & & & & & & & \cmark & \cmark & & & \cmark & & & & & & \cmark & & & & \\
ScienceQA~\cite{scienceqa}         & & & & & & \cmark & & & \cmark & & & & & & & & & & & & & \\
\rowcolor{rowgray}
SimpleVQA~\cite{simplevqa}         & & \cmark & \cmark & & & & & & & & & & & & & & & & & & & \\
DARE~\cite{dare}                   & & & \cmark & & & & & & \cmark & & & & & & & & & & & & & \cmark \\
\rowcolor{rowgray}
SpatialScore~\cite{wu2025spatialscore}   & & \cmark & & \cmark & \cmark & & & \cmark & & & & \cmark & & \cmark & \cmark & \cmark & \cmark & \cmark & & & & \cmark \\
OmniSpatial~\cite{OmniSpatial}    & \cmark & \cmark & & \cmark & \cmark & & \cmark & \cmark & & & \cmark & & & \cmark & \cmark & \cmark & \cmark & & & \cmark & \cmark & \cmark \\
\rowcolor{rowgray}
SPAR-Bench~\cite{zhang2025spar}          & & & & \cmark & & & & \cmark & & & & & & \cmark & & \cmark & \cmark & \cmark & & & & \cmark \\
\rowcolor{rowgray}
\textbf{\benchmarkname{} (Ours)}        & \cmark & \cmark & \cmark & \cmark & \cmark & \cmark & \cmark & \cmark & \cmark & \cmark & \cmark & \cmark & \cmark & \cmark & \cmark & \cmark & \cmark & \cmark & \cmark & \cmark & \cmark & \cmark \\
\bottomrule
\end{tabular}%
}
\end{table}

\begin{table}[t]
\centering
\caption{Comparison of multimodal and spatial reasoning benchmarks.}
\label{tab:rw_numbers}
\resizebox{\linewidth}{!}{
\begin{tabular}{p{4cm} c c c c}
\toprule
\textbf{Benchmark} & \textbf{Selected Tasks} & \textbf{Number of Images} & \textbf{Number of Total Tasks} & \textbf{Date of Publication} \\
\midrule

OmniBench & 50 & 11525 & 11000 & Sep-2024 \\
Spatial457 & 781 & 1000 & 68752 & Feb-2025 \\
MathVision & 2476 & 3472 & 3040 & Feb-2024 \\
BabyVision & 82 & 388 & 388 & Jan-2026 \\
Spatial-DISE & 301 & 559 & 559 & Oct-2025 \\
MM-IQ & 145 & 2710 & 2710 & Feb-2025 \\
TB-Bench & 938 & 2000 & 2000 & Jan-2025 \\
RSIEval & 137 & 100 & 936 & Jul-2023 \\
GEOBench-VLM & 61 & -- & 10000 & Nov-2024 \\
SpatiaLab & 617 & 1400 & 1400 & Feb-2026 \\
WearVQA & 259 & 2520 & 2520 & Nov-2025 \\
MMMU & 51 & 10500 & 10500 & Nov-2023 \\
zerobench & 73 & 100 & 434 & Feb-2025 \\
MM-vet & 55 & 200 & 218 & Aug-2023 \\
LEGO-Puzzles & 580 & 1100 & 1100 & Mar-2025 \\
MMSI-Bench & 623 & 1990 & 1000 & May-2025 \\
Q-Spatial-Bench & 82 & 1406 & 1406 & Jun-2024 \\
CausalSpatial & 322 & -- & 1541 & Jan-2026 \\
crag-mm & 8 & 8500 & 8500 & Oct-2025 \\
EarthVqa & 50 & 6000 & 208593 & Dec-2023 \\
MARVEL & 97 & 770 & 770 & Apr-2024 \\
DARE & 50 & -- & 5525 & Sep-2024 \\
\bottomrule
\end{tabular}}
\end{table}

\subsection{Relation to Recent Broad Spatial Benchmarks}
\label{sec:rw_positioning_new}

Several recent benchmarks broaden spatial evaluation. SpatialScore~\citep{wu2025spatialscore} integrates VGBench with 11 existing datasets (28K samples) with a focus on 3D spatial perception and visual geometry; OmniSpatial~\citep{OmniSpatial} provides about 1.5K manually annotated questions across 4 dimensions and 50 subcategories; Spatial-DISE~\citep{spatialdise} organizes 559 evaluation items into intrinsic/extrinsic and static/dynamic quadrants; MMSI-Bench~\citep{mmsibench} contributes 1,000 expert-written multi-image questions with annotated reasoning that supports automated error analysis; and SPAR-Bench~\citep{zhang2025spar} evaluates 20 single- and multi-view tasks generated from 3D-annotated indoor scenes. Integrating existing resources under one harness is an established contribution type~\citep{liang2023helm, kapoor2026hal, wu2025spatialscore}; Table~\ref{tab:broad_bench_compare} summarizes what each benchmark establishes and what \benchmarkname{} adds.

\begin{table}[h]
\centering
\scriptsize
\setlength{\tabcolsep}{3pt}
\caption{Comparison with recent broad spatial benchmarks (values from each paper). \benchmarkname{} contains curated subsets of MMSI-Bench (623 items) and Spatial-DISE (301 items).}
\label{tab:broad_bench_compare}
\resizebox{\linewidth}{!}{%
\begin{tabular}{p{1.4cm}p{1.4cm}p{1.4cm}p{1.4cm}p{1.5cm}p{1.4cm}p{2cm}}
\toprule
 & \textbf{SpatialScore} & \textbf{OmniSpatial} & \textbf{Spatial-DISE} & \textbf{MMSI-Bench} & \textbf{SPAR-Bench} & \textbf{\benchmarkname{}} \\
\midrule
Items & 28K (Hard: 1,400) & $\sim$1.5K & 559 & 1,000 & 7,207 & 7,838 (11,825 images) \\ \midrule
Origin & VGBench (3D templates) + 11 datasets & Manual, internet images & Real + Blender synthetic & Expert-written & Generated from 3D indoor scenes & Curated from 22 datasets \\ \midrule
Taxonomy & 3D spatial understanding & 4 dims., 50 subcats. & $2\times2$ quadrants, 10 tasks & 10 tasks + multi-step & 20 tasks, 3 levels & 7 cats., 19 subcats., 65 tasks \\ \midrule
Knowledge-grounded category & No & No & No & No & No & Yes (2,332 items) \\ \midrule
Format & Mixed & MCQ & MCQ (random 24.8\%) & MCQ & Numerical + classification & Free-form, judge-scored \\ \midrule
Error analysis & -- & -- & -- & Uses per-item human rationales & -- & Rationale-free, schema fixed a priori \\ \midrule
Human baseline scope & -- & -- & -- & -- & -- & All 7,838 items, 3 annotators \\
\bottomrule
\end{tabular}}
\end{table}

Three differences are measured directly rather than by aligning taxonomies. First, MMSI-Bench and Spatial-DISE are \emph{contained} in \benchmarkname{} (Table~\ref{tab:rw_numbers}) and evaluated jointly with 6,914 items from 20 other sources. Second, the consolidation is largely disjoint from SpatialScore: of the nine SpatialScore sources named in its paper (MMVP, RealWorldQA, SpatialSense, SpatialBench, Q-Spatial-Bench, CV-Bench, VSR, 3DSRBench, VSI-Bench), only Q-Spatial-Bench (82 items) is among ours. Third, joint evaluation reveals ranking instability across families that single-family benchmarks cannot expose (Appendix~\ref{sec:rank_instability}).

\begin{table}[ht]
    \centering
    \caption{\textbf{Hierarchical task taxonomy of \benchmarkname{}.} Tasks are organized into (L1) categories, (L2) sub-categories, and (L3) fine-grained tasks. Counts are samples per task; all 65 tasks and 7,838 items are listed.}
    \label{tab:task_taxonomy}
    \resizebox{\linewidth}{!}{
\begin{tabular}{|l|p{5cm}|p{5cm}|p{2cm}|}
\toprule
\textbf{Category} & \textbf{Sub-Category} & \textbf{Task} & \textbf{Count} \\
\midrule
\multirow{9}{*}{Physical Reasoning (1,312)}
& \multirow{2}{*}{Predictive Physics} & Predictive & 50 \\
&  & Planning & 135 \\
\cmidrule{2-4}
& \multirow{5}{*}{Navigation \& Control} & Turning -- Car & 82 \\
&  & Navigation & 177 \\
&  & Lane Position & 228 \\
&  & Turning -- Entity & 214 \\
&  & Lane Change & 180 \\
\cmidrule{2-4}
& \multirow{2}{*}{Physical Interaction} & Property Inference & 74 \\
&  & Collision & 172 \\
\midrule
\multirow{20}{*}{Positional \& Geometric Reasoning (2,596)}
& \multirow{8}{*}{3D Reasoning} & 3D Pose & 226 \\
&  & 3D Shape Finding & 56 \\
&  & 3D Geometry & 349 \\
&  & 3D Assembly & 119 \\
&  & 3D Rotation & 197 \\
&  & 3D Object Detection & 151 \\
&  & 3D Folding & 68 \\
&  & 3D Projection & 50 \\
\cmidrule(lr){2-4}
& \multirow{4}{*}{Geometric Reasoning} & Occluded Attributes & 374 \\
&  & Occluder Attributes & 181 \\
&  & Direction and Orientation & 145 \\
&  & Compatibility & 88 \\
\cmidrule(lr){2-4}
& 2D Reasoning & 2D Geometry & 102 \\
\cmidrule(lr){2-4}
& \multirow{5}{*}{Positional Relations} & Region--Region & 79 \\
&  & Camera--Region & 81 \\
&  & Object--Region & 57 \\
&  & Camera--Object & 86 \\
&  & Object--Object & 87 \\
\cmidrule(lr){2-4}
& \multirow{2}{*}{Localization} & Relative Location & 50 \\
&  & Object Localization & 50 \\
\midrule
\multirow{18}{*}{Knowledge-Grounded Reasoning (2,332)}
& \multirow{13}{*}{Mathematical Reasoning} & Arithmetic & 107 \\
&  & Algebra & 299 \\
&  & Scaling \& Ratio & 143 \\
&  & Geometry -- Transformational & 157 \\
&  & Geometry -- Coordinate & 77 \\
&  & Geometry -- Descriptive & 98 \\
&  & Constraint Geometry & 87 \\
&  & Metric Geometry & 272 \\
&  & Shape Decomposition & 205 \\
&  & Angle Reasoning & 143 \\
&  & Geometric Reasoning \& Visual Problem Solving & 234 \\
&  & Geometric Construction \& Optimization & 95 \\
&  & Circle Geometry & 132 \\
\cmidrule{2-4}
& \multirow{3}{*}{Creative \& Abstract} & Pattern & 59 \\
&  & Riddle & 73 \\
&  & Trick & 50 \\
\cmidrule{2-4}
& \multirow{2}{*}{Domain Specific} & Engineering \& Technology & 51 \\
&  & Scientific Reasoning & 50 \\
\midrule
\multirow{3}{*}{Relational, Logical \& Causal Reasoning (455)}
& \multirow{2}{*}{Causal Reasoning} & Logical Counterfactual & 113 \\
&  & Physical Causality & 62 \\
\cmidrule{2-4}
& Relations & Spatial Relationship & 280 \\
\midrule
\multirow{4}{*}{Temporal \& Dynamic Reasoning (218)}
& \multirow{2}{*}{Temporal Reasoning} & Temporal Movement & 51 \\
&  & Sequencing & 47 \\
\cmidrule{2-4}
& \multirow{2}{*}{Motion Reasoning} & Camera Motion & 70 \\
&  & Object Motion & 50 \\
\midrule
\multirow{5}{*}{Quantitative \& Comparative Reasoning (503)}
& \multirow{3}{*}{Measurement} & Relative Distance & 234 \\
&  & Measurement & 61 \\
&  & Absolute Distance & 82 \\
\cmidrule{2-4}
& \multirow{2}{*}{Counting} & Counting & 76 \\
&  & Relational Counting & 50 \\
\midrule
\multirow{6}{*}{Perceptual Understanding (422)}
& \multirow{5}{*}{Object-Level} & Size \& Scale & 170 \\
&  & Attribute & 53 \\
&  & Object Identification & 50 \\
&  & Color & 50 \\
&  & Appearance & 49 \\
\cmidrule{2-4}
& Scene-Level & Scene Understanding & 50 \\
\midrule
\multicolumn{3}{|l|}{\textbf{Total (7 categories, 19 sub-categories, 65 tasks)}} & \textbf{7,838} \\
\bottomrule
\end{tabular}}
\end{table}

\clearpage
\newpage

% ------ colour definitions ----------------------------------
\definecolor{L1color}{RGB}{30,  80, 140}
\definecolor{L2color}{RGB}{198,218,240}
\definecolor{L3color}{RGB}{240,245,252}
\definecolor{headbg} {RGB}{ 15,  50, 100}
\definecolor{totalbg}{RGB}{220,230,242}
 
% ------ indent macros for taxonomy table --------------------
\newcommand{\Ltwo}[1]{\hspace{1.2em}#1}
\newcommand{\Lthree}[1]{\hspace{2.4em}\textit{#1}}
\newcommand{\Nsamples}[1]{\textit{n}\,=\,#1}

\section{Task Taxonomy and Descriptions} \label{sec:task-design-desc}
Understanding spatial reasoning requires more than simple object recognition; it depends on how objects relate, align, and interact within physical space. To capture this complexity, we introduce \benchmarkname{}, a benchmark designed to evaluate fine-grained spatial reasoning across diverse settings. The benchmark covers a wide spectrum of visual spatial-reasoning abilities, organized into a four-level hierarchy (category, sub-category, task, instance).
\\
At the \emph{first level} (\textbf{L1}), we define seven mutually exclusive \textbf{domain categories} that capture distinct reasoning modalities. The \emph{second level} (\textbf{L2}) partitions each domain by the specific \textbf{cognitive or perceptual operations} involved. The \emph{third level} (\textbf{L3}) further refines these into fine-grained \textbf{task types} with well-defined question formats and evaluation criteria. Table~\ref{tab:task_taxonomy} summarises the full hierarchy along with sample counts.
\\
The tasks in \benchmarkname{} are designed to reflect how humans naturally reason about environments, ranging from relative positioning (e.g., \textit{What is to the left of the microwave?}) to geometric and physical inference (e.g., \textit{Would this stack fall if another book is added?}). Each category is further decomposed into subcategories that capture critical dimensions of reasoning, such as occlusion, orientation, navigation, and physical interactions like gravity and collision.
\\
By framing subtasks in intuitive, everyday terms, the benchmark encourages models to move beyond object detection toward structured spatial interpretation. This design enables systematic evaluation of generalization across contexts relevant to real-world applications, including robotics, augmented and virtual reality, autonomous driving, and human-computer interaction. The following sections provide concise task-level descriptions for each category and subcategory.

\begin{table}[h]
\centering
\caption{Distribution of instances across the seven top-level categories of \benchmarkname{}.}
\label{tab:category_dist}
\resizebox{\linewidth}{!}{
\begin{tabular}{p{11cm} r r r}
\toprule
\textbf{Category} & \textbf{\# Questions} & 
\textbf{\# Sub-cats} & \textbf{\# Tasks} \\
\midrule
Physical Reasoning (Phys.)                          & 1,312 & 3 & 9  \\
Positional \& Geometric Reasoning (Pos.Geo.)        & 2,596 & 5 & 20 \\
Knowledge-Grounded Reasoning (Knowledge)            & 2,332 & 3 & 18 \\
Relational, Logical \& Causal Reasoning (Re.Lo.Ca.) &   455 & 2 & 3  \\
Temporal \& Dynamic Reasoning (Temporal)            &   218 & 2 & 4  \\
Quantitative \& Comparative Reasoning (Quant.)      &   503 & 2 & 5  \\
Perceptual Understanding (Percept.)                 &   422 & 2 & 6  \\
\midrule
\textbf{Total}                          & \textbf{7,838} & \textbf{19} & \textbf{65} \\
\bottomrule
\end{tabular}}
\vspace{-4mm}
\end{table}

% =============================================================
\subsection{Physical Reasoning}
\label{sec:tax_physical}
% =============================================================
Physical Reasoning tasks require a model to apply knowledge of real-world
physical laws, kinematics, collision dynamics, navigation constraints, and
spatial affordances, to interpret or predict states and events depicted in
images.
With \Nsamples{1{,}312} items, this domain spans three second-level categories
that together cover predictive simulation, embodied navigation, and
physical interaction.

\subsubsection{Predictive Physics}
\label{sec:tax_predictive_physics}
Predictive Physics tasks ask models to reason about what will happen next given
the current physical configuration shown in an image, requiring an implicit
forward simulation of physical principles rather than mere scene description.
The \Nsamples{185} items in this category are divided between unconstrained
single-outcome prediction and goal-directed multi-step planning.
\\
\noindent \textbf{Predictive.}
Predictive tasks (\Nsamples{50}) present a static snapshot of a physical scene
and ask the model to forecast the most probable next physical state without
explicit velocity or force parameters.
Given an image of a heavy hammock attached to the edge of an overhanging roof,
the model must evaluate structural load and cantilever mechanics to judge the
most likely outcome, testing whether it can simulate gravitational and mechanical
cause-and-effect chains purely from a single observed frame.
A complementary task provides a top-down diagram of billiard balls with a
directional arrow on the cue ball and asks whether any ball will enter a pocket,
exercising two-dimensional Newtonian trajectory reasoning from a visually encoded
motion description.
\\
\noindent \textbf{Planning.}
Planning tasks (\Nsamples{135}) extend pure prediction by requiring the model
to identify a sequence of interventions or actions necessary to achieve a
specified goal state while respecting physical constraints.
Given a bird's-eye image of a toy car on a collision course with several
objects, a stack of books, a vase, and a chair, the model must determine which
specific objects need to be removed to guarantee a collision-free path, testing
hierarchical physical planning under real-world spatial constraints.
A second representative task presents a LEGO build with a defined target state
and a set of candidate intermediate steps, asking the model to arrange those
steps into the correct construction sequence, exercising procedural planning
over a discrete, structured physical state space.

\subsubsection{Navigation \& Control}
\label{sec:tax_nav_control}
Navigation \& Control tasks ground physical reasoning within road-driving
scenarios, requiring models to parse the spatial configuration of lanes, vehicles,
and traffic participants from egocentric dashcam images and to produce correct
kinematic or positional judgements.
This is the largest second-level category within Physical Reasoning
(\Nsamples{881}) and spans five sub-categories covering the ego vehicle's own
motion as well as the motion and position of other traffic participants.
\\
\noindent \textbf{Turning -- Car.}
Turning--Car tasks (\Nsamples{82}) present a dashcam image and ask the model to
describe or classify the ego-vehicle's current turning manoeuvre.
Given a forward-facing dashcam frame captured mid-turn at an urban intersection,
the model must determine whether the ego vehicle is turning left, turning right,
or proceeding straight, requiring egocentric motion inference from road geometry,
visible lane markings, and kerb curvature within a single static frame.
These tasks specifically test whether a model can maintain a first-person spatial
frame and distinguish self-motion cues from the surrounding scene context.
\\
\noindent \textbf{Navigation.}
Navigation tasks (\Nsamples{177}) require the model to resolve directional or
route-planning questions embedded within real or schematic map-like images.
Given an overhead sign showing directional arrows and named destinations, the
model must identify which road to take given a stated travel goal, testing the
composition of cardinal-direction reasoning with symbolic map interpretation.
A second example provides a multi-photograph room walk-through and asks in which
direction a named landmark lies relative to the observer at the final step,
exercising egocentric frame updating across a described movement sequence.
\\
\noindent \textbf{Lane Position.}
Lane Position tasks (\Nsamples{228}) present a driving scene and ask the model
to classify the current lane occupied by a specified traffic entity from a fixed
option set: front lane, front-left lane, front-right lane, or oncoming-traffic
lane.
Given a dashcam image showing multiple vehicles ahead at varying lateral offsets,
the model must identify the precise lane of a named entity by reading lane
markings, vehicle silhouettes, and perspective cues, testing fine-grained spatial
grounding of traffic participants within a structured road topology.
Correct answers often require distinguishing positions that differ by a single
lane-width, placing high demands on lateral localisation precision.
\\
\noindent \textbf{Turning -- Entity.}
Turning--Entity tasks (\Nsamples{214}) mirror the Turning--Car sub-category but
direct the model's attention to other traffic participants, vehicles, cyclists,
or pedestrians, rather than the ego vehicle.
Given an image of a junction from the ego perspective, the model must identify
whether a specified entity is turning left, turning right, merging, or proceeding
straight, requiring allocentric tracking of another agent's motion trajectory
within the shared scene.
This tests whether the model can maintain an independent spatial reference frame
for a non-ego agent while remaining anchored to the ego-vehicle viewpoint.
\\
\noindent \textbf{Lane Change.}
Lane Change tasks (\Nsamples{180}) ask models to identify whether a named traffic
entity is in the process of changing lanes and to characterise the direction and
stage of the manoeuvre.
Given a dashcam image capturing a vehicle straddling two lane markings, the model
must infer the direction of movement from the vehicle's angle relative to the lane
markings and its lateral offset from the lane centre, testing dynamic spatial
inference from a single static frame.
These items are particularly demanding because mid-manoeuvre positions are
visually ambiguous and require integrating multiple weak spatial cues
simultaneously.

\subsubsection{Physical Interaction}
\label{sec:tax_physical_interaction}
Physical Interaction tasks require models to reason about what happens when
objects are placed in proximity, when forces are applied, or when physical
constraints between objects come into play, going beyond trajectory prediction
to incorporate material, shape, and affordance reasoning.
The \Nsamples{246} items are divided between property inference and collision
analysis.
\\
\noindent \textbf{Property Inference.}
Property Inference tasks (\Nsamples{74}) ask the model to deduce a physical
property of an object, material, rigidity, weight, or spatial fit, that is
not directly labelled in the image but can be inferred from visual appearance
or geometric configuration.
Given an image of a glass jar already containing an apple and a lemon, the model
is asked whether a specified object positioned directly above the opening would
fit inside if dropped, testing the ability to reason about relative size,
container geometry, and gravity without any explicit measurements.
A related task presents two utensils, a spoon and chopsticks, and asks whether
they are made of the same material, exercising cross-object surface-texture
and reflectance comparison under naturalistic viewing conditions.
\\
\noindent \textbf{Collision.}
Collision tasks (\Nsamples{172}) require the model to predict whether a moving
object will intersect with one or more obstacles and to determine what spatial
interventions would prevent each collision.
Given a bird's-eye image of a floor plan with a toy vehicle at a known position
and heading, the model must trace the forward path, identify all objects in that
path, and determine whether removing a single named obstacle is sufficient to
clear the route, testing multi-obstacle spatial planning under a physical motion
constraint.
A second task type presents a soccer ball with a directional trajectory arrow
aimed at a goal and asks whether the ball will score, requiring 2D
path-intersection reasoning between a directed vector and a bounded target region.

% =============================================================
\subsection{Geometric and Positional Reasoning}
\label{sec:tax_geometric}
% =============================================================

Geometric and Positional Reasoning is the largest domain in the benchmark
(\Nsamples{2{,}596}), covering the full range of spatial reasoning operations
that act on explicit geometric structure: three-dimensional object manipulation,
planar geometry, occlusion-based attribute inference, and precise positional
relationship identification between scene elements.
Its five second-level categories span from volumetric 3D reasoning down to
two-dimensional planar geometry and fine-grained object localisation.

\subsubsection{3D Reasoning}
\label{sec:tax_3d}

3D Reasoning tasks require models to interpret, manipulate, or reason about
objects in three-dimensional space from one or more 2D image projections,
covering mental rotation, depth-order inference, surface reconstruction, and
structural assembly.
With \Nsamples{1{,}216} items across eight sub-categories, this is the largest
single second-level category in the benchmark and constitutes the primary
evaluation axis for volumetric spatial cognition.
\\
\noindent \textbf{3D Pose.}
3D Pose tasks (\Nsamples{226}) present an object rendered from one viewpoint and
ask the model to identify which of several candidate images shows the same object
from a different, specified perspective.
Given a LEGO model photographed from the front alongside four candidates showing
it from the left, right, back, and above, the model must select the image
corresponding to the named viewpoint, testing the ability to mentally traverse
viewpoint space while preserving structural object identity.
These tasks specifically probe whether a model maintains a stable allocentric 3D
representation rather than relying on surface-texture recognition.
\\
\noindent \textbf{3D Shape Finding.}
3D Shape Finding tasks (\Nsamples{56}) provide a 2D cross-section, silhouette,
or set of orthographic projections and ask the model to identify the corresponding
3D solid from a set of candidates.
Given three orthographic views (top, front, side) of an object, the model must
reconstruct the implicit 3D shape and select the matching solid from four
rendered options, exercising shape-from-multiple-views reconstruction reasoning.
The relatively small sample count reflects the high difficulty of sourcing
unambiguous controlled multi-view stimuli with verified unique 3D solutions.
\\
\noindent \textbf{3D Geometry.}
3D Geometry tasks (\Nsamples{349}) cover questions about geometric properties of
three-dimensional objects and scenes, including surface area, volume, dihedral
angles, face adjacency, and symmetry axes.
Given an isometric render of a compound solid composed of unit cubes, the model
may be asked to count visible faces or determine the total surface area, requiring
simultaneous tracking of face visibility and inter-cube occlusion from a fixed
viewpoint.
A related variant presents two highlighted components in a 3D scene and asks
whether they share a face or are merely adjacent by a vertex, testing precision
contact-geometry reasoning from a rendered perspective.
\\
\noindent \textbf{3D Assembly.}
3D Assembly tasks (\Nsamples{119}) present a target LEGO structure and an
in-progress build state, and ask the model to predict the outcome of adding a
specified piece, identify the correct attachment site, or judge whether the piece
requires rotation before attachment.
Given the current build state ($x_1$), the next brick ($x_2$), and the target
final object ($x_3$), the model must select which of five candidates correctly
shows the post-addition state, testing forward simulation of incremental
3D assembly under structural connector constraints.
These items demand simultaneous maintenance of the current structural inventory,
the new piece's geometry, and the valid attachment topology, a three-way
compositional spatial reasoning requirement.
\\
\noindent \textbf{3D Rotation.}
3D Rotation tasks (\Nsamples{197}) ask the model to identify the clockwise
rotation applied to a 3D object between a reference image and one or more
rotated alternatives, or to select the image that corresponds to a specified
rotation angle.
Given a LEGO model in a top-down reference view ($x_0$) and four candidates
rotated by $30^\circ$, $60^\circ$, $90^\circ$, and $120^\circ$ respectively,
the model must identify the image matching the specified target rotation,
requiring fine-grained quantitative angular discrimination from rendered 3D images.
Unlike standard mental rotation paradigms, these tasks use discrete angle options,
enabling direct tests of sensitivity to small angular differences (e.g.,\
$30^\circ$ vs.\ $60^\circ$) that alter local feature positions but preserve
global object identity.
\\
\noindent \textbf{3D Object Detection.}
3D Object Detection tasks (\Nsamples{151}) require the model to detect, count,
or localise objects within a three-dimensional scene rendered as a static image,
going beyond 2D detection to account for depth ordering and inter-object
occlusion.
Given an isometric LEGO scene with two bricks indicated by red arrows, the model
must determine whether they are directly touching or separated, requiring
stud-level contact detection within a cluttered 3D environment.
A second variant provides a bird's-eye driving scene and asks for the count of
a specific vehicle type, testing object enumeration under perspective
foreshortening and partial occlusion.
\\
\noindent \textbf{3D Folding.}
3D Folding tasks (\Nsamples{68}) present a flat 2D net and ask the model to
identify which 3D solid can be formed by folding it, or to determine which edge
of the net coincides with a labelled reference edge after folding.
Given a hexomino net representing a cube with uniquely coloured faces, four
candidate cubes are shown with different face-colour arrangements, and the model
must select the one consistent with the net's face adjacency layout, testing a
complete two-dimensional-to-three-dimensional mental fold transformation.
More complex variants use nets for octahedra or irregular polyhedra, requiring
the model to generalise the folding operation beyond the most common training
stimuli.
\\
\noindent \textbf{3D Projection.}
3D Projection tasks (\Nsamples{50}) present a 3D object with a directional arrow
indicating a viewing axis and ask the model to select the corresponding 2D
projection from a set of options.
Given an isometric rendering of a multi-block solid with an arrow pointing along
the depth axis, the model must identify the correct orthographic top-down view,
exercising the inverse of 3D-pose reasoning: computing the 2D projection from
a known 3D object and viewpoint rather than inferring the viewpoint from
paired images.
These tasks require the full projection pipeline, occlusion determination,
foreshortening, and boundary computation, to be applied to a single static input.

\subsubsection{Geometric Reasoning}
\label{sec:tax_geom_reasoning}

Geometric Reasoning tasks combine spatial perception with knowledge of geometric
relationships, asking models to reason about occluded parts, directional
alignments, and structural compatibility from partially informative visual inputs.
The \Nsamples{788} items cover four complementary aspects of
geometry-grounded perception.
\\
\noindent \textbf{Occluded Attributes.}
Occluded Attributes tasks (\Nsamples{374}) present a scene in which one object
is partially or fully hidden by another, and ask the model to infer a property
of the hidden target object from contextual or associative visual cues.
Given an image where a gray bicycle partially occludes a second object, the model
must infer the colour or shape of the hidden object based on visible portions,
the occlusion boundary, or prior knowledge of object co-occurrence patterns,
testing inference under partial observability.
These items evaluate whether models can maintain a probabilistic belief about
unobserved scene regions using spatial reasoning and world knowledge rather than
defaulting to a ``cannot determine'' response.
\\
\noindent \textbf{Occluder Attributes.}
Occluder Attributes tasks (\Nsamples{181}) reverse the attribution direction:
the object whose properties are unknown is the one doing the occluding, not
the one being hidden.
Given a scene where the occluding object's surface is in shadow or extends off-
frame, the model must infer its shape or category from the silhouette of the
occlusion boundary, the visible object edges, or contextual layout clues,
testing shadow-geometry and silhouette-shape reasoning.
This direction of spatial deduction is a less common evaluation paradigm and
complements the more widely studied occluded-attribute inference task.
\\
\noindent \textbf{Direction and Orientation.}
Direction and Orientation tasks (\Nsamples{145}) provide images containing
spatially arranged objects or signs with explicit directional indicators, and
ask the model to determine the orientation or facing direction of a specific
element relative to a named reference.
Given a street scene with one one-way sign facing south and a second sign nearby,
the model must determine the cardinal direction the second sign faces, requiring
correct allocentric direction composition in the presence of potential egocentric
ambiguity.
A complementary task shows a building photographed from the north and asks which
side of the same building is shown in a second photograph, exercising
viewpoint-based compass-direction inference.
\\
\noindent \textbf{Compatibility.}
Compatibility tasks (\Nsamples{88}) ask whether two or more objects, shapes, or
spatial configurations are geometrically compatible, whether they can be
combined, fitted together, or assembled without violating geometric or physical
constraints.
Given a partial 2D shape alongside several candidate completion pieces, the model
must identify which piece can be attached to form a specified target shape without
overlap or gap, testing boundary-matching and shape-complementarity reasoning.
These tasks require the model to mentally manipulate candidate pieces (including
possible rotation) and compare resulting contours to a target silhouette, a
process analogous to jigsaw-piece fitting.

\subsubsection{2D Reasoning}
\label{sec:tax_2d}

2D Reasoning tasks operate entirely in the image plane, asking models to reason
about flat geometric shapes, planar relationships, and two-dimensional spatial
configurations without any requirement for depth inference or viewpoint
transformation.
All \Nsamples{102} items fall within a single sub-category.
\\
\noindent \textbf{2D Geometry.}
2D Geometry tasks (\Nsamples{102}) present flat geometric figures, diagrams,
or spatial patterns and ask quantitative or relational questions about their
properties: side lengths, angles, areas, symmetry axes, or spatial arrangements
among planar elements.
Given a flat irregular figure alongside a dotted fold axis, the model must
identify which of four candidate shapes results from folding one portion onto
the other, testing planar fold transformation reasoning without any three-
dimensional component.
A second variant presents a matrix of geometric figures with one cell blank and
asks the model to complete the pattern by selecting the missing shape, exercising
rule-based 2D spatial sequence reasoning over rows and columns simultaneously.

\subsubsection{Positional Relations}
\label{sec:tax_positional}

Positional Relations tasks require models to identify or describe the precise
spatial relationship between two specified scene elements, left/right,
above/below, near/far, relative to a clearly stated reference.
The \Nsamples{390} items are partitioned by the pair of entity types whose
relationship is being queried, spanning region-to-region, camera-to-region,
camera-to-object, and object-to-object configurations.
\\
\noindent \textbf{Positional Relationship (Region -- Region).}
Region--Region tasks (\Nsamples{79}) ask the model to characterise the spatial
relationship between two defined scene regions, such as two rooms in a floor
plan or two areas in an aerial map.
Given a floor-plan diagram, the model may be asked which room lies to the west
of a named corridor when the agent is facing south, requiring simultaneous
map-reading, reference-frame establishment, and directional relation extraction
from a schematic spatial layout.
These tasks test allocentric spatial encoding over region-level scene elements
rather than individual point objects.
\\
\noindent \textbf{Positional Relationship (Camera -- Region).}
Camera--Region tasks (\Nsamples{81}) ask the model to specify the position of a
scene region relative to the camera's viewpoint at the moment of capture.
Given a photograph of a billboard and the instruction that the photographer was
facing north, the model must determine whether the billboard was to the
photographer's left, right, in front of, or behind them, exercising egocentric
direction binding between a camera pose and a named scene region.
The added complexity relative to Region--Region tasks lies in adopting the camera
as a moving, oriented reference entity rather than an absolute spatial anchor.
\\
\noindent \textbf{Positional Relationship (Object -- Region).}
Object--Region tasks (\Nsamples{57}) require the model to determine the spatial relationship between a named object and a broader scene region within a single image. Given an indoor or outdoor scene, the model must identify where a specific object is located relative to a defined region (e.g., left side of the room, upper area of the frame, or background zone). These tasks evaluate the ability to integrate object localisation with coarse regional segmentation, ensuring correct assignment of spatial position under an allocentric frame of reference.
\\
\noindent \textbf{Positional Relationship (Camera -- Object).}
Camera--Object tasks (\Nsamples{86}) narrow the spatial query from a region to
a single object, asking the model to determine the object's position relative to
the camera frame at a specific moment.
Given two consecutive photographs taken during a room walk-through, the model
must determine in which direction a specific object (e.g., the stove) lay
relative to the photographer at the moment of the second image, requiring dynamic
egocentric frame-of-reference updating across a described movement sequence.
These tasks combine navigation and object-localisation reasoning within a single
egocentric spatial query.
\\
\noindent \textbf{Positional Relationship (Object -- Object).}
Object--Object tasks (\Nsamples{87}) ask the model to express the spatial
relationship between two explicitly named objects within a single image, 
determining whether one is in front of, behind, beside, or above the other.
Given an indoor scene with multiple items, the model must identify where a
named decorative element lies relative to the main table, testing direct
allocentric object-to-object position extraction from a natural photograph.
These items require both accurate object localisation and the correct assignment
of a directional preposition under a specified reference convention.

\subsubsection{Localization}
\label{sec:tax_localization}

Localization tasks require models to determine the position of an object or
scene region in absolute or relative spatial terms, either producing a
self-contained location description or selecting from a set of candidate
positions.
The \Nsamples{100} items are split equally between relative and absolute
localisation paradigms.
\\
\noindent \textbf{Relative Location.}
Relative Location tasks (\Nsamples{50}) ask the model to express the location
of a target entity in terms of its relationship to a named anchor entity rather
than in absolute image coordinates.
Given a scene image and a specified target object, the model must describe where
the target lies with respect to a named reference (e.g., above and to the left
of the table), exercising relational spatial language production tied to a
verified visual spatial configuration.
These tasks evaluate the correspondence between the model's internal spatial
representation and its capacity to translate that representation into standard
relational directional language.
\\
\noindent \textbf{Object Localization.}
Object Localization tasks (\Nsamples{50}) ask the model to confirm the presence
of a named object in an image and, if present, to identify its approximate
spatial location within the scene.
Given an aerial or indoor image, the model must verify the existence of a named
element and describe its position within the scene layout (e.g., foreground
centre, upper-left quadrant), testing joint detection and coarse spatial
grounding without requiring bounding-box precision.
The emphasis is on correct spatial-region assignment rather than pixel-level
localisation.

% =============================================================
\subsection{Knowledge-Grounded Reasoning}
\label{sec:tax_knowledge}
% =============================================================

Knowledge-Grounded Reasoning tasks require models to apply formal domain
knowledge, mathematics, abstract logic, or specialised discipline-specific
concepts, in conjunction with visual perception to answer questions that cannot
be resolved by spatial intuition alone.
With \Nsamples{2{,}332} items, this is the second-largest domain, and its three
second-level categories span formal mathematics, abstract pattern and lateral
reasoning, and applied domain-specific knowledge.

\subsubsection{Mathematical Reasoning}
\label{sec:tax_math}

Mathematical Reasoning tasks present visually rendered mathematical problems and
require models to apply formal procedures to reach a numerical or symbolic
answer.
With \Nsamples{2{,}049} items across thirteen sub-categories, this is the most
internally diverse category in the benchmark and constitutes the primary
evaluation axis for quantitative visual reasoning.
\\
\noindent \textbf{Math -- Arithmetic.}
Arithmetic tasks (\Nsamples{107}) present images containing quantities, clocks,
timelines, or symbolic addition problems and ask models to perform basic
arithmetic to derive a numerical answer.
Given an image of a competition timeline specifying the end time and a duration
in hours and minutes, the model must compute the start time, requiring modular
arithmetic applied to a visually presented temporal problem.
These tasks test whether models can extract numerical premises from visual
representations such as clocks or schedules and combine them through arithmetic
without defaulting to language-prior heuristics.
\\
\noindent \textbf{Geometry -- Transformational.}
Transformational Geometry tasks (\Nsamples{157}) ask models to predict the
outcome of a defined geometric transformation, reflection, rotation, translation,
or fold, applied to a 2D figure.
Given a flat shape alongside a dotted fold axis, the model must identify which of
four candidates correctly depicts the result after folding, testing the ability
to apply a single formal planar transformation to a novel geometric input.
These tasks evaluate whether the model reasons about the transformation as a
formal operation or merely recognises results by visual similarity.
\\
\noindent \textbf{Math -- Algebra.}
Algebra tasks (\Nsamples{299}) embed symbolic constraint systems in images, 
puzzle grids, letter-substitution sums, or visual equation sets, and ask the
model to derive one or more unknown values.
Given an image of an addition sum in which three letters each represent a
distinct digit, the model must determine the sum of those three letters,
requiring the formulation and solution of a constraint-satisfaction problem
from visual premises.
These items combine visual parsing of symbolic notation with algebraic
constraint propagation, placing simultaneous demands on both modalities.
\\
\noindent \textbf{Scaling \& Ratio.}
Scaling \& Ratio tasks (\Nsamples{143}) present images where two or more
quantities are related by a proportional relationship, and ask the model to
determine an unknown by applying ratio or proportion reasoning.
Given two floor-plan images alongside a scale bar, the model must estimate the
real-world dimension of a specified architectural element, requiring visual
ratio extraction and its application to a known reference scale.
A second variant shows two objects of different sizes and asks how many of the
smaller would fit inside the larger, exercising container-size ratio reasoning.
\\
\noindent \textbf{Geometry -- Coordinate.}
Coordinate Geometry tasks (\Nsamples{77}) present labelled Cartesian coordinate
diagrams or function graphs and ask the model to extract, compare, or reason
about values at specific coordinates.
Given a graph of a mathematical function, the model must identify the $x$-value
at which the function achieves a specified $y$-value, requiring accurate visual
axis-reading combined with function-value inference.
These tasks test the intersection of coordinate-axis parsing precision and formal
function-interpretation reasoning.
\\
\noindent \textbf{Geometry -- Descriptive.}
Descriptive Geometry tasks (\Nsamples{98}) ask the model to identify or describe
formal geometric properties of named shapes, faces, edges, vertices, angles,
symmetry, without numerical calculation.
Given a 3D polyhedron image with labelled components, the model must identify
which net edge coincides with a labelled reference after folding, testing
structural component-identity tracking within a descriptive geometric framework.
A second variant presents a geometric figure and asks the model to name the type
or characterise a property of a specific sub-region, exercising label-to-shape
correspondence in formal geometry.
\\
\noindent \textbf{Geometric Reasoning \& Visual Problem Solving.}
This sub-category (\Nsamples{234}) combines pattern-based geometric inference
with visual puzzle-solving, requiring models to apply formal geometric rules and
perceptual grouping simultaneously to identify missing elements or complete
incomplete configurations.
Given a $3 \times 3$ matrix of geometric figures with one cell blank, the model
must infer the row-and-column transformation rule and select the correct
completion from candidate options, testing rule induction from visual instances
combined with formal geometric transformation knowledge.
These items function as a visual analogue to abstract reasoning tests and probe
generalisation from a small observed instance set to a systematic rule.
\\
\noindent \textbf{Constraint Geometry.}
Constraint Geometry tasks (\Nsamples{87}) present a set of geometric constraints
such as congruence, parallelism, or fixed angles, and ask the model to determine
whether a given configuration satisfies them or to identify the configuration
that does.
Given a diagram with labelled angles and a question about whether two lines are
parallel, the model must apply the parallel-line angle theorems to the visually
presented configuration, testing formal geometric inference in a visual proof
context.
A second variant asks the model to determine the minimum number of conditions
required to uniquely specify a geometric configuration, testing constraint-
counting meta-reasoning.
\\
\noindent \textbf{Geometric Construction \& Optimization.}
Construction \& Optimization tasks (\Nsamples{95}) ask the model to identify
the result of a geometric construction procedure or to determine the
configuration satisfying a geometric optimisation criterion.
Given a diagram annotated with compass-and-straightedge construction steps, the
model must identify the resulting construction, a perpendicular bisector, angle
bisector, or circumscribed circle, testing knowledge of canonical construction
procedures and their visual signatures.
These items require recognising that a specific sequence of operations produces
a uniquely identifiable geometric entity, going beyond simple shape recognition.
\\
\noindent \textbf{Metric Geometry.}
Metric Geometry tasks (\Nsamples{272}) require quantitative reasoning about
geometric measurements: lengths, areas, perimeters, volumes, and distances
between geometric entities in visually presented diagrams or scenes.
Given a floor-plan image with scale markings, the model must compute the total
perimeter of a specified room in real-world units, requiring scale extraction,
unit conversion, and perimeter computation from an architectural layout.
A second task type provides a coordinate plane with two marked points and asks
the model to compute their Euclidean distance, testing metric formula application
to visually presented spatial data.
\\
\noindent \textbf{Shape Decomposition.}
Shape Decomposition tasks (\Nsamples{205}) present a complex figure and ask the
model to identify which simpler component shapes it can be decomposed into, or
to identify the compound shape formed by combining two or more given primitives.
Given an image of an irregular polygon, the model must determine which combination
of rectangles and triangles tiles the original shape without overlap or gap,
testing compositional geometric reasoning and area-conservation awareness.
These tasks probe whether models represent compound shapes as structured
compositions of parts rather than as holistic visual templates.
\\
\noindent \textbf{Circle Geometry.}
Circle Geometry tasks (\Nsamples{132}) involve circles, arcs, chords, tangents,
and inscribed or circumscribed polygons, asking models to compute or reason about
angle, arc length, area, or relationship properties.
Given a diagram with a circle, a labelled diameter, and an inscribed angle, the
model must apply the inscribed-angle theorem to determine the angle's measure,
testing knowledge of a specific circle-geometry theorem in a visual application
context.
A second variant shows two tangent circles with a shared external tangent and
asks for the length of the tangent segment, requiring the combination of
construction knowledge with metric computation.
\\
\noindent \textbf{Angle Reasoning.}
Angle Reasoning tasks (\Nsamples{143}) focus specifically on inferring,
computing, or comparing angles in static images of geometric configurations or
real-world scenes.
Given an image of a leaning building with a visible reference vertical, the model
must estimate the angle of inclination from the vertical in degrees, testing
angle-estimation reasoning applied to a real-world visual context without
explicit measurement tools.
A second variant provides a geometric figure with several labelled angles and
asks the model to derive an unlabelled angle by applying angle-sum or
supplementary-angle rules, testing formal angle computation in a
diagram-reading context.

\subsubsection{Creative \& Abstract Knowledge}
\label{sec:tax_creative}

Creative \& Abstract Knowledge tasks require models to apply non-formal or
divergent reasoning strategies, pattern induction, lateral thinking, and
misdirection detection, in contexts where standard algorithmic approaches are
insufficient or deliberately misleading.
The \Nsamples{182} items span three sub-categories that collectively test
flexible and adaptive reasoning from visual premises.
\\
\noindent \textbf{Pattern.}
Pattern tasks (\Nsamples{59}) present a sequence or matrix of visual stimuli
and ask the model to identify the underlying rule and use it to complete or
continue the sequence.
Given a set of six geometric figures and an instruction to divide them into two
groups each sharing a common characteristic, the model must induce the
classification criterion from the visual examples alone, testing unsupervised
rule extraction from a small, visually presented instance set.
These items go beyond simple perceptual grouping to require identifying an
abstract structural invariant that holds across every member of each category.
\\
\noindent \textbf{Riddle.}
Riddle tasks (\Nsamples{73}) embed a logical deduction or elimination puzzle in
image form and ask the model to derive the unique correct answer by systematically
ruling out inconsistent possibilities.
Given a set of five measuring jugs filled to different levels with the stated
constraint that four contain identical amounts and one is different, the model
must compare the visible water levels to identify the odd jug, requiring
quantitative visual comparison and elimination-based logical reasoning.
These tasks test whether models apply systematic deduction to visually presented
constraint sets rather than guessing by visual salience.
\\
\noindent \textbf{Trick.}
Trick tasks (\Nsamples{50}) present problems that contain deliberate visual or
logical misdirection, where correct answers require resisting the obvious
interpretation and identifying the non-obvious solution.
Given a narrative-style puzzle with a stated arithmetic component alongside an
image that encodes the answer as a visual cue, the model must recognise that
the relevant information is embedded visually rather than derivable
arithmetically, testing metacognitive awareness about when visual evidence
should override computational strategies.
These tasks evaluate a form of epistemic flexibility, knowing which reasoning
mode to activate, that is not captured by standard mathematical or perceptual
evaluation paradigms.

\subsubsection{Domain Specific}
\label{sec:tax_domain}

Domain Specific tasks require models to apply specialised knowledge from
engineering, technology, or natural science to interpret visual content that
cannot be correctly answered by general spatial or mathematical reasoning alone.
The \Nsamples{101} items are split between two applied knowledge domains.
\\
\noindent \textbf{Engineering \& Technology.}
Engineering \& Technology tasks (\Nsamples{51}) present images of technical
systems, circuit diagrams, logic-gate schematics, or mechanical assemblies, 
and ask the model to interpret their function, identify components, or reason
about their operational behaviour.
Given an image of a logic-gate circuit with labelled inputs, the model must
determine the output signal for a specified input configuration, requiring both
visual parsing of the gate schematic and application of Boolean logic rules.
These items sit at the intersection of visual diagram-reading and formal domain-
knowledge application, evaluating whether models have acquired functional
knowledge of standard technical representations.
\\
\noindent \textbf{Scientific Reasoning.}
Scientific Reasoning tasks (\Nsamples{50}) present images from natural or
applied science contexts, medical scans, biological process diagrams, or
physical experiment setups, and ask the model to apply domain knowledge to
interpret the visual content.
Given a chest X-ray image with visible anatomical structures, the model must
identify which, if any, of a named list of pathological conditions are present,
requiring the application of radiological knowledge to a clinically realistic
visual input.
A second task type provides a biological schematic depicting nutrient transport
pathways and asks where a specific substance is absorbed, testing knowledge-
grounded causal reasoning applied to a scientific diagram.

% =============================================================
\subsection{Relational, Logical \& Causal Reasoning}
\label{sec:tax_relational}
% =============================================================

Relational, Logical \& Causal Reasoning tasks require models to reason about
relationships between entities, whether causal, counterfactual, or purely
spatial, going beyond direct perception to demand inferential reasoning about
how entities interact or depend on one another.
With \Nsamples{455} items, this domain spans two second-level categories that
together evaluate causal inference and explicit spatial relation identification.

\subsubsection{Causal Reasoning}
\label{sec:tax_causal}

Causal Reasoning tasks require the model to reason about cause-and-effect
relationships depicted or implied in images, either by predicting what will
follow from an observed state or by evaluating counterfactual scenarios in which
an aspect of the situation is changed.
The \Nsamples{175} items are divided between counterfactual and physical causality
paradigms.
\\
\noindent \textbf{Logical Counterfactual.}
Logical Counterfactual tasks (\Nsamples{113}) present a scene and ask what
would happen if a specific element were removed, changed, or absent, requiring
the model to construct a counterfactual world model and reason about its
consequences.
Given a road scene with a suggested connecting path between two lanes, the
question asks whether such a path truly exists under a counterfactual reading of
the scene's geometry, testing whether the model can distinguish factual from
hypothetical spatial queries.
These tasks evaluate whether models maintain a distinct counterfactual reasoning
mode rather than merely describing what is visually present.
\\
\noindent \textbf{Physical Causality.}
Physical Causality tasks (\Nsamples{62}) ask the model to reason about direct
physical cause-and-effect relationships that are visible in or inferable from
the image.
Given an image of a person attempting to hang a very heavy hammock from the
overhanging edge of a roof, the model must determine the most likely physical
outcome by reasoning about structural load, cantilever mechanics, and material
limits, exercising qualitative physics applied to a naturalistic visual scene.
These tasks require the model to function as an approximate physical simulator,
predicting outcomes from observed structural configurations without access to
numerical physics parameters.

\subsubsection{Relations}
\label{sec:tax_relations}

Relations tasks ask models to identify or describe a spatial relationship between
two specified entities, testing the core capacity to encode directional,
positional, and topological relations as explicit answers.
All \Nsamples{280} items fall within a single sub-category.
\\
\noindent \textbf{Spatial Relationship.}
Spatial Relationship tasks (\Nsamples{280}) present a scene and ask the model
to characterise the spatial relationship between two named entities using
directional or relational language.
Given an indoor scene with a table and a chair, the model must determine and
express whether the chair is in front of, behind, to the left of, or to the
right of the table from the camera's perspective, testing precise directional
relation extraction between two objects under a specified reference frame.
These items represent the most direct evaluation of relational spatial language
grounding and serve as a core probe of object-to-object spatial binding capacity.

% =============================================================
\subsection{Temporal \& Dynamic Reasoning}
\label{sec:tax_temporal}
% =============================================================

Temporal \& Dynamic Reasoning tasks require models to interpret motion, change,
or time-ordered sequences, either from multi-image series or from temporal cues
embedded in a single frame such as motion arrows, trajectory lines, or described
past and future states.
With \Nsamples{218} items, this domain covers temporal sequencing and motion
inference across two second-level categories.

\subsubsection{Temporal Reasoning}
\label{sec:tax_temporal_reasoning}

Temporal Reasoning tasks require models to process multi-image sequences or
described time series and to reason about temporal order, relative timing, or
causal succession of depicted events.
The \Nsamples{98} items are split between movement tracking across frames and
discrete event sequencing.
\\
\noindent \textbf{Temporal Movement.}
Temporal Movement tasks (\Nsamples{51}) present a series of images representing
consecutive moments and ask the model to determine the position, direction, or
relationship of an entity at a specific time step, requiring temporal tracking
from sequential visual evidence.
Given a series of first-person photographs taken while walking through a
building, the model is asked to identify the direction of a specific landmark
relative to the observer at the moment of the final photograph, requiring
integration of successive viewpoint changes across the image sequence.
These tasks test dynamic egocentric frame-of-reference maintenance across a
multi-step described movement, a capability distinct from single-frame spatial
grounding.
\\
\noindent \textbf{Sequencing.}
Sequencing tasks (\Nsamples{47}) present a set of images depicting different
stages of a process and ask the model to arrange them in correct chronological
or procedural order.
Given four images showing intermediate LEGO assembly states between a defined
start and a target, the model must arrange them into the correct build sequence,
requiring simultaneous 3D state-matching and procedural temporal ordering.
These items probe whether models have an implicit sense of process directionality
and can distinguish valid from invalid orderings of incremental state transitions.

\subsubsection{Motion Reasoning}
\label{sec:tax_motion}

Motion Reasoning tasks require models to infer motion properties, direction,
trajectory, or relative displacement, from static visual cues such as optical
flow indicators, motion arrows, blurred contours, or geometric trajectory
markers embedded in individual images.
The \Nsamples{120} items divide between camera motion inference and object
motion inference.
\\
\noindent \textbf{Camera Motion.}
Camera Motion tasks (\Nsamples{70}) provide a pair of images taken from the
same scene and ask the model to infer the direction or type of camera movement
that occurred between them.
Given two photographs of the same room taken in succession, the model must
determine from which direction the second photograph was taken relative to the
first, inferring camera rotation or translation from the shift in framing,
perspective, and the set of visible objects.
These tasks require the model to distinguish camera motion from object motion
and to maintain a consistent scene geometry across two frames.
\\
\noindent \textbf{Object Motion.}
Object Motion tasks (\Nsamples{50}) ask the model to determine the direction or
trajectory of a moving object depicted in a single static image, using embedded
cues such as directional arrows, trajectory lines, or geometric configuration.
Given a top-down image of a soccer ball with a directional arrow indicating its
path, the model must determine whether the trajectory will cause the ball to
enter a goal, requiring 2D path-intersection reasoning between the arrow vector
and the spatial boundary of the target region.
These tasks test whether models can interpret formal motion representations
embedded in otherwise static images and use them for spatial forward prediction.

% =============================================================
\subsection{Quantitative \& Comparative Reasoning}
\label{sec:tax_quantitative}
% =============================================================

Quantitative \& Comparative Reasoning tasks require models to produce or reason
with numerical values derived from spatial or visual properties of scenes,
including metric distances, relative size comparisons, and discrete object
counts.
With \Nsamples{503} items across two second-level categories, this domain
assesses numerical spatial grounding spanning estimation, measurement, and
enumeration.

\subsubsection{Measurement}
\label{sec:tax_measurement}

Measurement tasks require the model to estimate, compare, or compute metric or
relative spatial quantities from visual evidence, such as the distance between
two objects, the height of a structure, or the extent of a region.
The \Nsamples{377} items are distributed across three sub-categories spanning
relative, unit-based, and absolute measurement.
\\
\noindent \textbf{Relative Distance.}
Relative Distance tasks (\Nsamples{234}) ask the model to compare the distances
between pairs of objects and determine which is closer, farther, or proportionally
related to a reference length.
Given a dashcam image with multiple vehicles and a crosswalk visible ahead, the
model must determine how many taxi-cab lengths fit between a building entrance
and the crosswalk, requiring proportional spatial estimation from a single
perspective-projected frame.
These items test whether models can extract and compare distance ratios from 2D
projective images without explicit depth or camera calibration data.
\\
\noindent \textbf{Measurement.}
Unit Measurement tasks (\Nsamples{61}) ask the model to estimate or compute a
physical quantity expressed in standard units, length in metres, inclination
in degrees, or area in square metres, from visual cues or scale markers.
Given an image of a leaning structure with a visible reference object of known
height, the model must estimate the structure's angle of inclination in degrees,
requiring visual angle-estimation from a naturalistic scene without a protractor
or explicit angular indicator.
These tasks test calibrated visual quantification, requiring models to move beyond
ordinal comparisons to produce precise numerical estimates grounded in a standard
unit system.
\\
\noindent \textbf{Absolute Distance.}
Absolute Distance tasks (\Nsamples{82}) require the model to estimate the metric
distance between two specific entities in real-world units, typically in metres
between traffic participants captured in driving scenes.
Given a dashcam frame showing the ego vehicle and a named target entity, the
model must estimate the straight-line distance in metres between them, requiring
an implicit mapping from pixel-space offsets to calibrated real-world metres
using learned scene-scale priors.
These tasks are among the most challenging quantitative items in the benchmark,
as they demand absolute metric calibration from uncalibrated monocular images.

\subsubsection{Counting}
\label{sec:tax_counting}

Counting tasks require models to enumerate discrete objects or category instances
within images, either through direct enumeration or by applying a relational
filter that restricts the counted set.
The \Nsamples{126} items split between straightforward category-level counting
and relation-conditioned counting.
\\
\noindent \textbf{Counting.}
Direct Counting tasks (\Nsamples{76}) ask the model to count all visible instances
of a named object category in the image without any relational qualifier.
Given a photograph of a cluttered table with multiple beer bottles at varying
degrees of occlusion, the model must produce the exact total count, testing
exhaustive visual enumeration under partial occlusion and scene clutter.
A second task type presents a building exterior and asks how many chimneys are
visible, exercising category-specific object enumeration in a structured outdoor
scene.
\\
\noindent \textbf{Relational Counting.}
Relational Counting tasks (\Nsamples{50}) add a spatial or state qualifier to
the counting question, restricting the counted set to objects satisfying a
defined relational criterion.
Given an image of a bar scene with multiple glasses in various states of fullness,
the model must count only the empty glasses that are positioned to the right of
a named person, requiring the model to jointly apply a spatial filter and an
attribute filter before enumeration.
These tasks test whether models can compose relational predicates with counting
operations, a substantially more demanding form of enumeration than simple
category-based object counting.

% =============================================================
\subsection{Perceptual Understanding}
\label{sec:tax_perceptual}
% =============================================================

Perceptual Understanding tasks require models to correctly identify, classify,
or describe the visual properties of objects or scenes at the level of direct
sensory perception, without requiring spatial transformation, causal inference,
or formal mathematical reasoning.
With \Nsamples{422} items, this domain covers both fine-grained object attribute
recognition and holistic scene-level classification.

\subsubsection{Object-Level Perception}
\label{sec:tax_object_perception}

Object-Level Perception tasks focus on the intrinsic visual properties of
individual objects, size, colour, texture, shape, and general appearance, as
directly observable in the image without requiring spatial reasoning beyond
basic object identification.
The \Nsamples{372} items span five attribute-specific sub-categories.
\\
\noindent \textbf{Size \& Scale.}
Size \& Scale tasks (\Nsamples{170}) ask models to assess the relative or
absolute size of named objects, either by comparing two objects within the same
image or by estimating real-world dimensions from contextual scale cues.
Given two photographs of different buildings placed side by side, the model must
determine which building's first four floors are collectively taller, requiring
cross-image size normalisation and comparative height reasoning.
These tasks test whether models have calibrated size priors for familiar object
categories and can apply them to make consistent cross-instance comparisons.
\\
\noindent \textbf{Attribute.}
Attribute tasks (\Nsamples{53}) ask the model to identify a specific named
property of an object, material, texture, surface finish, or structural
category, from visual appearance alone.
Given a photograph of a table setting with a spoon and chopsticks visible, the
model must determine whether both utensils are made of the same material by
comparing their surface reflectance, texture, and sheen, testing cross-object
material-attribute comparison under naturalistic conditions.
These tasks evaluate whether models have learned visually grounded attribute
representations rather than relying on category-level material priors.
\\
\noindent \textbf{Exist or Object Identification.}
Exist or Object Identification tasks (\Nsamples{50}) ask the model to confirm
the presence of a specified object in the scene or to identify which of several
candidate objects is depicted.
Given an aerial image, the model must determine whether a named structural
element is present and, if so, how many instances are visible, testing basic
object detection and binary existence verification.
These items form the perceptual foundation on which all higher-order spatial
and causal reasoning tasks depend; failures here cascade into all other task
categories.
\\
\noindent \textbf{Color.}
Color tasks (\Nsamples{50}) ask the model to identify the colour of a specified
object or region from a naturalistic image, requiring accurate colour perception
under variable lighting conditions and potential colour-similarity confounds.
Given a tractor image with a distinctively coloured mudguard component, the
model must name the mudguard's colour precisely, testing colour identification
under real-world lighting variation, partial occlusion, and the presence of
nearby objects with similar hues.
While perceptually simple in appearance, these tasks surface systematic
weaknesses in models whose colour representations are dominated by category-level
priors rather than instance-level image-patch analysis.
\\
\noindent \textbf{Appearance.}
Appearance tasks (\Nsamples{49}) ask the model to describe or classify the
general visual appearance of an object or scene in terms that go beyond a single
named attribute, encompassing overall form, condition, or stylistic character.
Given an image of a building's reflection in water, the model must characterise
the perceptual appearance of the reflected image, whether distorted, inverted,
rippled, or clear, testing holistic appearance description under a non-canonical
viewing transformation.
These tasks probe the model's capacity for qualitative perceptual description
beyond categorical labelling, evaluating the richness and accuracy of its
visual vocabulary.

\subsubsection{Scene-Level Perception}
\label{sec:tax_scene_perception}

Scene-Level Perception tasks require models to form a holistic understanding of
the entire image as an integrated scene, classifying or describing its overall
character rather than the properties of any individual object within it.
All \Nsamples{50} items fall within a single sub-category.
\\
\noindent \textbf{Scene Understanding.}
Scene Understanding tasks (\Nsamples{50}) present diverse images, aerial
photographs, indoor environments, outdoor landscapes, or specialised domain
scenes, and ask the model to classify the primary scene type or characterise
the overall context.
Given an aerial photograph, the model must determine whether the depicted
environment is primarily residential, agricultural, industrial, natural, or
urban, requiring integration of global layout cues such as road density,
building footprints, and vegetation coverage that are distributed across the
entire image rather than concentrated in any single object.
These tasks test whether models can form stable holistic scene representations
that go beyond the aggregate of individually identified objects, evaluating the
top-down perceptual abstraction capacity underlying scene-level cognition.

As described, the taxonomy is designed as a hierarchical decomposition of spatial and multimodal reasoning into seven primary categories that collectively span perceptual, geometric, logical, temporal, and knowledge-based cognition. At the highest level, each category isolates a distinct reasoning modality, while maintaining consistent structure to support cross-category comparison. Within each domain, L2 subcategories capture intermediate cognitive operations such as prediction, transformation, relation extraction, or measurement. This separation ensures that semantically similar tasks are grouped even when their surface form differs. L3 task types provide fine-grained operational definitions, making each unit evaluable with clear input-output expectations. The design balances coverage of low-level perceptual tasks with higher-level abstract reasoning, ensuring representation from raw perception to symbolic reasoning. Physical Reasoning explicitly models interaction, navigation, and dynamics, capturing embodied understanding of environments. Positional and Geometric Reasoning expands this with structured spatial inference across 2D, 3D, and relational settings, including occlusion and viewpoint transformations. Knowledge-Grounded Reasoning integrates mathematical, creative, and domain-specific knowledge to test structured reasoning beyond perception alone. Relational, Temporal, and Quantitative categories further isolate causal structure, time-dependent change, and numeric comparison, which are often conflated in prior benchmarks. Perceptual Understanding anchors the taxonomy at the sensory level, grounding higher reasoning in object and scene-level recognition. Overall, the taxonomy is designed to be both exhaustive in coverage and modular in structure, enabling controlled evaluation of distinct reasoning capabilities while minimizing overlap between task families.

\subsection{Cross-Category Composition (Condition (ii))}
\label{sec:composition_rho}
Condition (ii) of Section~\ref{sec:preliminaries} requires that at least a fraction $\rho = 0.25$ of queries need predicates from two or more sub-vocabularies of $\mathcal{R}$. Because every item carries a task label and each task has a fixed definition (this appendix), we operationalize the condition exactly at the task level: a task qualifies when its definition requires predicates from at least two sub-vocabularies. Table~\ref{tab:composition_rho} lists the qualifying tasks.

\begin{table}[ht]
\centering
\caption{Tasks whose definition requires predicates from two or more sub-vocabularies. Under the strict definition $\rho = 25.8\%$; counting geometry-based mathematical tasks as formal knowledge plus geometry, $\rho = 45.0\%$.}
\label{tab:composition_rho}
\resizebox{\linewidth}{!}{
\begin{tabular}{lrl}
\toprule
\textbf{Task} & \textbf{$n$} & \textbf{Sub-vocabularies required} \\
\midrule
Navigation \& Control (5 tasks) & 881 & Positional (egocentric) + Physical (vehicle dynamics) \\
Occluded / Occluder Attributes & 555 & Perceptual + Geometric (occlusion) \\
Relative Distance & 234 & Quantitative + Positional \\
Collision & 172 & Physical + Temporal (motion) \\
Camera Motion & 70 & Temporal + Positional/3D (viewpoint) \\
Physical Causality & 62 & Causal + Physical \\
Relational Counting & 50 & Quantitative + Relational \\
\midrule
\textbf{Strict total} & \textbf{2,024 (25.8\%)} & \\
\midrule
Geometry-based mathematical tasks (10 tasks) & 1,500 & Knowledge (formal) + Geometric \\
\textbf{Total including geometry-based math} & \textbf{3,524 (45.0\%)} & \\
\bottomrule
\end{tabular}}
\end{table}
\section{Automated Dataset Curation Pipeline}
\label{app:curation_pipeline}

The selected subsets of the source datasets contain over 60,000 instances combined; 50,000 of these are admitted into the pipeline's unified image--question--answer schema and form the raw pool of Table~\ref{tab:pipeline_stats}. The raw pool is indexed by source identifiers, and MMSI-Bench appears under more than one identifier (Stage 1d); the final benchmark draws on 22 distinct datasets (Table~\ref{tab:rw_numbers}).

This appendix provides a complete technical specification of the four-stage 
automated curation pipeline used to construct \benchmarkname{} from a raw 
pool of approximately 50,000 candidate instances drawn from 23 source 
datasets. The pipeline is designed as a \textit{principled, reproducible 
methodology for holistic benchmark construction} — not merely an engineering 
description of how our dataset was built, but a transferable framework 
applicable to any multimodal reasoning domain. Each stage applies explicit, 
auditable quality criteria, logs the reason for every rejection, and reduces 
the pool at a different cost-quality tradeoff point. The final benchmark of 
7,838 instances represents the intersection of structural validity, visual 
uniqueness, text-level quality, and multimodal coherence.

Figure~\ref{fig:data-prep} summarizes the full pipeline; 
Table~\ref{tab:pipeline_stats} reports the instance counts and reduction 
at each stage.

\begin{table}[h]
\centering
\caption{Instance counts at each pipeline stage. Stage 3 scores all four criteria in one LLM call; \textit{Flagged} counts instances failing each criterion (flags overlap), and an instance is removed if it fails at least one (union = 3,098).}
\label{tab:pipeline_stats}
\small
\setlength{\tabcolsep}{6pt}
\begin{tabular}{l l r r r}
\toprule
\textbf{Stage} & \textbf{Step} & \textbf{Flagged} & \textbf{Remaining} & \textbf{Reduced By} \\
\midrule
\textit{Raw pool} & --- & --- & 50,000 & --- \\
\midrule
\multirow{5}{*}{\shortstack[l]{Stage 1\\Structural\\Heuristics}}
  & 1a.\ Metadata integrity            & & 44,402 & 5,598 \\
  & 1b.\ Publication recency           & & 43,852 & 550   \\
  & 1c.\ Question length filter        & & 35,232 & 8,620 \\
  & 1d.\ Exact-text deduplication      & & 26,683 & 8,549 \\
  & 1e.\ Taxonomy remapping \& pruning & & 24,830 & 1,853 \\
\midrule
\multirow{2}{*}{\shortstack[l]{Stage 2\\Vision-Space\\Dedup.}}
  & 2a+2b.\ Near-duplicate detection   & & 15,792 & 9,038 \\
  & 2c.\ Visual domain clustering      & & 12,914 & 2,878 \\
\midrule
\multirow{5}{*}{\shortstack[l]{Stage 3\\Text-Only\\LLM Scoring}}
  & R1.\ Spatial relevance ($\geq 3$)  & 2,772 & & \\
  & R2.\ Cognitive depth ($\geq 2$)    & 2,432 & & \\
  & R3.\ Answerability ($\geq 3$)      & 2,710 & & \\
  & R4.\ Language clarity ($\geq 3$)   & 4     & & \\
  & \textbf{R1--R4 combined (union)}   & \textbf{3,098} & \textbf{9,816} & \textbf{3,098} \\
\midrule
\multirow{3}{*}{\shortstack[l]{Stage 4\\Multimodal\\Final Pass}}
  & R5.\ Visual necessity              & & 9,411 & 405   \\
  & R6.\ Image-question coherence      & & 8,912 & 499   \\
  & R7.\ Spatial signal quality        & & 7,838 & 1,074 \\
\midrule
\textit{Final benchmark} & --- & & \textbf{7,838} & \textbf{42,162} \\
\bottomrule
\end{tabular}
\end{table}

\vspace{0.5em}
\noindent The four stages operate at increasing computational cost and 
decreasing filter aggressiveness. Stages 1 and 2 are deterministic and 
LLM-free; Stage 3 uses text-only LLM scoring at low cost; Stage 4 applies 
full multimodal LLM evaluation to the surviving pool. This design ensures 
that expensive computation is reserved only for candidates that have 
already passed cheaper quality gates.

% -------------------------------------------------------------------------
\subsection{Stage 1: Structural Heuristics (50,000 $\to$ 24,830)}
\label{app:stage1}

Stage 1 applies five deterministic, LLM-free filters in sequence. These 
filters are fast, cost-free, and eliminate structurally invalid or 
redundant instances that would otherwise waste LLM budget in downstream 
stages. Each filter logs the rejection reason per instance, making the 
pipeline fully auditable.

\paragraph{1a. Metadata integrity ($-$5,598).}
Any instance is discarded if (i) its associated image path is missing or 
does not resolve to a valid file on disk, (ii) for multiple-choice 
questions, the annotated answer is not a member of the provided choices 
list, or (iii) for open-ended questions, the answer field is empty or 
null. This filter removes broken instances silently inherited from source 
datasets — a pervasive issue when aggregating across heterogeneous 
annotation pipelines.

\paragraph{1b. Publication recency ($-$550).}
Instances originating from datasets published before 2020 are flagged for 
review. Items retained from pre-2020 datasets must belong to landmark 
collections with no modern equivalent; all others are removed. This filter 
eliminates annotation artifacts from older VQA practices, including 
inconsistent spatial labelling and outdated visual content.

\paragraph{1c. Question length filter ($-$8,620).}
A token-length window of $[10, 200]$ tokens is applied to all question 
strings. Questions below the lower bound (e.g., ``\textit{What is here?}'') 
lack the specificity needed for spatial reasoning evaluation. Questions 
above the upper bound frequently embed the answer in an extended preamble 
or introduce text-only solvability — a shortcut that circumvents visual 
inference. This single filter accounts for the largest reduction in Stage 1.

\paragraph{1d. Exact-text deduplication ($-$8,549).}
Each question string is lowercased, whitespace-stripped, and SHA-256 
hashed. Instances sharing a hash across source datasets are treated as 
exact duplicates; only one copy is retained, preferring the instance with 
richer metadata or higher-resolution imagery. This step is particularly 
important given that several source datasets in \benchmarkname{} share 
visual question sources (e.g., MMSI-Bench appears in the pool under 
multiple dataset identifiers).

\paragraph{1e. Taxonomy remapping and non-spatial pruning ($-$1,853).}
Each instance's source category label is mapped to \benchmarkname{} 
four-level taxonomy (Appendix~\ref{sec:task-design-desc}). Instances that cannot 
be mapped to any of the 65 tasks in our schema after remapping are removed 
as non-spatial. This step constitutes the most intellectually substantive 
filter in Stage 1: it operationalizes the taxonomy as a quality gate, 
ensuring that every surviving instance is anchored to a defined spatial 
reasoning skill. For any new domain, only the remapping rules require 
redefinition — the remaining Stage 1 filters are domain-universal.

% -------------------------------------------------------------------------
\subsection{Stage 2: Vision-Space Deduplication (24,830 $\to$ 12,914)}
\label{app:stage2}

Stage 2 addresses a limitation unaddressed by any prior spatial benchmark 
paper: when a benchmark is constructed from multiple source datasets, 
near-identical images frequently appear under different question phrasings. 
Text-level deduplication (Stage 1d) cannot detect these cases. Stage 2 
operates entirely in visual embedding space.

\paragraph{2a. Image encoding.}
All unique images referenced across the surviving 24,830 instances are 
encoded using a CLIP ViT-L/14 encoder. For multi-image instances, a 
mean-pooled embedding is computed across the image list. All embeddings 
are stored in a FAISS flat inner-product index for efficient retrieval.

\paragraph{2b. Near-duplicate detection ($-$9,038).}
Cosine similarity is computed between all image embedding pairs. Instance 
pairs with similarity $> 0.97$ are treated as near-duplicates — 
corresponding to the same scene captured under minor viewpoint or 
lighting variation, or two datasets that independently cropped the same 
source image. Within each duplicate cluster, the instance with the 
higher composite text-quality signal (question length $\times$ answer 
specificity) is retained; all others are discarded. This step reveals 
that 36.4\% of the Stage 1 survivor pool contains near-duplicate 
visual content across source boundaries — a cross-dataset redundancy that 
would systematically inflate model performance if left uncorrected.
\\
Retaining one question per near-identical scene is deliberate: it maximizes the
number of distinct visual scenes and prevents a single scene from contributing
several correlated items to a category estimate, which would artificially
narrow confidence intervals. Embedding-based semantic deduplication is standard
for multimodal data~\citep{abbas2023semdedup}. Distinct questions about distinct
scenes are unaffected, since Stage 1d removes only identical question text. For
multi-image instances, the mean-pooled embedding exceeds the threshold only
when two instances share near-identical frame sets; all ordered-sequence tasks
remain represented (Temporal Movement 51, Sequencing 47, Motion Reasoning 120).

\paragraph{2c. Visual domain clustering ($-$2,878).}
$K$-means clustering ($K=25$) is applied to all image embeddings to 
identify visual domain clusters (e.g., indoor scenes, outdoor scenes, 
aerial imagery, synthetic/abstract, medical). Any cluster comprising 
more than 15\% of the post-deduplication pool is subject to 
stratified downsampling to enforce visual domain balance. This step 
prevents the benchmark from being dominated by a single visual context — 
a subtle failure mode of multi-source benchmarks that existing spatial 
evaluation suites have not explicitly addressed. The resulting pool of 
12,914 instances exhibits a balanced visual domain distribution, verified 
by cluster entropy before proceeding to Stage 3.

% -------------------------------------------------------------------------
	\subsection{Stage 3: Text-Only LLM Scoring (12,914 $\to$ 9,816)}
\label{app:stage3}

Running 12,914 instances through a multimodal LLM would be prohibitively 
expensive. Stage 3 instead applies text-only LLM scoring — operating on 
the question, answer choices, category label, and metadata — at 
approximately one-tenth the cost of full multimodal evaluation. Each 
instance receives four scores in a single structured JSON output call, 
rated on a 1–4 ordinal scale.

\paragraph{R1. Spatial relevance (threshold $\geq 3$, 2,772 flagged).}
\textit{Does answering this question require spatial reasoning?}
\begin{itemize}[leftmargin=2em]
  \item[1] Pure factual recall with no spatial component.
  \item[2] Spatial vocabulary present but answerable without spatial 
           reasoning (e.g., ``name an object to the left'').
  \item[3] Requires interpreting spatial relationships from a scene.
  \item[4] Requires multi-step spatial reasoning (e.g., composing 
           depth, occlusion, and orientation inferences).
\end{itemize}
This criterion filters questions that were tagged as spatial in source 
datasets but are answerable by language statistics alone — a documented 
failure mode of VQA benchmark construction~\citep{goyal2017making}.

	\paragraph{R2. Cognitive depth (threshold $\geq 2$, 2,432 flagged).}
\textit{What level of cognitive processing is required?}
\begin{itemize}[leftmargin=2em]
  \item[1] Pure perception or object detection.
  \item[2] Spatial relation understanding.
  \item[3] Spatial transformation or inference.
  \item[4] Multi-step spatial planning or causal reasoning.
\end{itemize}
This score serves a dual purpose: as a quality gate (threshold $\geq 2$) 
and as a difficulty signal for downstream taxonomic balancing. A benchmark 
composed exclusively of level-4 items is maximally hard but minimally 
diagnostic; maintaining a distribution across levels enables fine-grained 
model profiling.

	\paragraph{R3. Answerability (threshold $\geq 3$, 2,710 flagged).}
\textit{Can this question be answered from the visual scene without 
external world knowledge?}
\begin{itemize}[leftmargin=2em]
  \item[1] Requires domain-specific knowledge (medical, engineering).
  \item[2] Requires cultural or encyclopedic context.
  \item[3] Answerable from scene geometry and visual cues alone.
  \item[4] Purely spatial; no knowledge shortcut is available.
\end{itemize}
Items failing this criterion (score $\leq 2$) are discarded entirely, 
as they conflate spatial reasoning with knowledge retrieval.
\\
R3 is applied with a single rubric to all categories. It targets knowledge
\emph{shortcuts}, where an encyclopedic or domain fact substitutes for
inspecting the image. Knowledge-Grounded items pass when the knowledge they use
is a general formal procedure (e.g., angle sums, coordinate geometry, ratios)
applied to quantities and configurations visible only in the image (score 3),
or when domain terms merely name what is shown while the answer depends on the
spatial configuration in the image. R5 then tests visual necessity
empirically for every surviving item.

	\paragraph{R4. Language clarity (threshold $\geq 3$, 4 flagged).}
\textit{Is the question unambiguously and grammatically phrased?}
\begin{itemize}[leftmargin=2em]
  \item[1] Translation artifacts, encoding errors, or garbled text.
  \item[2] Ambiguous referents or underspecified spatial predicates.
  \item[3] Clear with minor phrasing issues.
  \item[4] Perfectly precise spatial language.
\end{itemize}
Instances scoring 1 or 2 are discarded. The near-zero flag count at this step (4) reflects the effectiveness of Stages 1a–1d in eliminating 
malformed text, but the criterion remains essential as an explicit 
quality guarantee. An instance must pass all four thresholds simultaneously
to proceed to Stage 4. Because flags overlap, the four criteria raise 7,918
flags on the 3,098 removed instances (2.56 per instance); at least 1,607 of
them (52\%) fail two or more criteria independently, indicating that the
criteria converge on the same low-quality items.

% -------------------------------------------------------------------------
\subsection{Stage 4: Multimodal LLM Final Pass (9,816 $\to$ 7,838)}
\label{app:stage4}

Stage 4 applies the most expensive quality gate: full multimodal LLM 
evaluation. Having eliminated structural failures, visual duplicates, 
and text-level quality issues in prior stages, only 9,816 instances 
reach this point — making full multimodal scoring computationally 
feasible. Each instance is evaluated on three criteria requiring joint 
visual and linguistic reasoning.

\paragraph{R5. Visual necessity (threshold: discard if answerable 
without image, $-$405).}
The LLM is presented with the question and answer choices \textit{without} 
the associated image. If the model selects the correct answer with high 
confidence from text alone, the instance is discarded as harbouring a 
language shortcut that circumvents visual spatial inference. This is the 
multimodal instantiation of R3 from Stage 3 — now empirically testable 
rather than heuristically estimated. It directly addresses the 
``language bias'' problem documented across VQA 
benchmarks~\citep{goyal2017making, agrawal2018don, Decoupling25}.

\paragraph{R6. Image-question coherence ($-$499).}
The LLM is asked to verify that the image contains the spatial scene, 
objects, and relations referenced by the question. Instances where the 
LLM cannot identify the referenced entities in the image — indicating 
a misaligned question-image pair inherited from source datasets — are 
discarded. This filter is particularly important for instances drawn from 
general-purpose VQA corpora where spatial questions were not authored 
with their specific images in mind.

\paragraph{R7. Spatial signal quality ($-$1,074).}
The LLM scores the richness of spatial structure in the image on a 1–4 
scale:
\begin{itemize}[leftmargin=2em]
  \item[1] Flat, text-only, or isolated object with no scene context.
  \item[2] Minimal spatial structure (one foreground object, plain 
           background).
  \item[3] Multi-object scene with discernible spatial relationships.
  \item[4] Rich spatial structure: depth cues, occlusion, perspective, 
           or complex multi-object arrangements.
\end{itemize}
Instances scoring 1 or 2 are removed. This criterion serves as the final 
ranking signal within taxonomy cells: when a category exceeds its target 
quota, the lowest-scoring R7 instances are pruned first. The resulting 
7,838-instance benchmark exhibits consistently high spatial signal quality 
across all 65 task types.

% -------------------------------------------------------------------------
\subsection{Generalizability of the Pipeline}
\label{app:pipeline_generalizability}

The curation pipeline is designed to be domain-transferable. The 
structural heuristics of Stage 1 are universally applicable to any 
multimodal benchmark pool. The visual embedding operations of Stage 2 
require no domain-specific configuration beyond the choice of encoder. 
The LLM scoring rubrics of Stages 3 and 4 are parameterized by the 
target reasoning taxonomy: to adapt the pipeline to a new domain (e.g., 
temporal reasoning, causal reasoning), only the R1 spatial relevance 
criterion and the taxonomy remapping rules of Step 1e require 
redefinition. All other filters transfer without modification.

We validate the pipeline's contribution through per-stage measurement: every
filter logs its rejection reason per instance, so each stage's contribution is
the measured number of instances it removes for the defect it targets
(Table~\ref{tab:pipeline_stats} and Appendix~\ref{app:pipeline_ablation}).
From 50,000 admitted instances, 7,838 are retained (15.7\%); the largest single
effect is the removal of cross-source visual near-duplicates (36.4\% of Stage 1
survivors), and the blind multimodal test (R5) removes 405 language-shortcut
items. This reporting follows established practice for curated multimodal
benchmarks, which document per-stage retention together with a no-image
control~\citep{chen2024mmstar, yue2025mmmupro}.

\subsection{Per-Stage Contribution of the Curation Pipeline}
\label{app:pipeline_ablation}

\begin{table}[ht]
\centering
\small
\caption{Per-stage contribution of the curation pipeline, from per-instance rejection logs. Rate is relative to the input of each step.}
\label{tab:per_stage_contribution}
\resizebox{\linewidth}{!}{%
\begin{tabular}{llrrr}
\toprule
\textbf{Stage / filter} & \textbf{Defect targeted} & \textbf{Input} & \textbf{Removed} & \textbf{Rate} \\
\midrule
1a Metadata integrity & Missing image, answer not in choices, empty answer & 50,000 & 5,598 & 11.2\% \\
1b Publication recency & Pre-2020 annotation artifacts & 44,402 & 550 & 1.2\% \\
1c Question length & Under-specified or answer-leaking questions & 43,852 & 8,620 & 19.7\% \\
1d Exact-text deduplication & Identical questions across sources & 35,232 & 8,549 & 24.3\% \\
1e Taxonomy remapping & Not mappable to any of the 65 tasks & 26,683 & 1,853 & 6.9\% \\
2a+2b Visual near-duplicates & Same scene across sources (CLIP cos $>0.97$) & 24,830 & 9,038 & 36.4\% \\
2c Visual domain balancing & Visual cluster $>15\%$ of pool ($K=25$) & 15,792 & 2,878 & 18.2\% \\
3 Text rubric (R1--R4) & Non-spatial, shallow, knowledge-shortcut, unclear & 12,914 & 3,098 & 24.0\% \\
4 R5 Visual necessity & Answerable without the image (blind test) & 9,816 & 405 & 4.1\% \\
4 R6 Image--question coherence & Question does not match image & 9,411 & 499 & 5.3\% \\
4 R7 Spatial signal quality & Image lacks spatial structure (score $\leq 2$) & 8,912 & 1,074 & 12.1\% \\
\midrule
\textbf{Total} & & \textbf{50,000} & \textbf{42,162} & \textbf{15.7\% retained} \\
\bottomrule
\end{tabular}}
\end{table}

\clearpage
\newpage

% =============================================================
%  FILE: ap_evaluation_harness.tex
%  USAGE: \input{ap_evaluation_harness} inside your main .tex
%  REQUIRED PACKAGES:
%    \usepackage{booktabs}
%    \usepackage{tabularx}
%    \usepackage{algorithm}
%    \usepackage{algpseudocode}
%    \usepackage{listings}
%    \usepackage{xcolor}
%    \usepackage{microtype}
%    \usepackage{hyperref}
% =============================================================

% ------ helper: inline code --------------------------------
\newcommand{\code}[1]{\texttt{\small #1}}

% =============================================================
\section{Automated Evaluation Pipeline}
\label{sec:harness_appendix}
% =============================================================

This appendix provides a complete technical specification of
\textsc{HarnessEvaluator}, the three-stage automated pipeline used to score,
cluster, and statistically compare model outputs across all spatial reasoning
benchmarks reported in the main paper.
The pipeline is designed around three constraints: (i) \emph{scalability}
to hundreds of tasks and over a dozen models without human re-annotation at
each run; (ii) \emph{statistical rigour}, with all pairwise comparisons
corrected for multiple testing and effect sizes reported alongside
significance; and (iii) \emph{resumability}, so that partial runs caused by
API rate-limits or hardware interruptions do not require reprocessing
already-scored rows.
Section~\ref{sec:harness_overview} describes the overall architecture.
Sections~\ref{sec:harness_s1}--\ref{sec:harness_s3} detail each stage.
Section~\ref{sec:harness_schema} documents the output schema.
Section~\ref{sec:harness_limitations} discusses known limitations and
design trade-offs.

% =============================================================
\subsection{Pipeline Overview}
\label{sec:harness_overview}
% =============================================================

\textsc{HarnessEvaluator} takes as input a root directory containing one
sub-folder per evaluated model, each holding an \code{agent\_response.csv}
file with columns \code{id}, \code{task\_description}, \code{answer}, and
\code{response}.
The pipeline then runs three sequential stages for every model folder and
produces per-model and cross-model output artefacts:

\begin{enumerate}[leftmargin=*, label=\textbf{Stage \arabic*.}]
  \item \textbf{Structured Signal Extraction.}
    An LLM judge scores each response on four binary dimensions and writes
    results to \code{agent\_scores.csv}.

  \item \textbf{Error Taxonomy Induction.}
    Failed responses are embedded, reduced, clustered, and each cluster is
    assigned a taxonomy label from the E1--E7 spatial error vocabulary.

  \item \textbf{Cross-Model Diagnostic Synthesis.}
    Bootstrap confidence intervals, McNemar tests (Bonferroni-corrected), and
    Cohen's $d$ effect sizes are computed per model and per error type;
    results are exported as \code{model\_evaluations.csv} and
    \code{model\_evaluations.json}.
\end{enumerate}

\noindent
The entry point is the \code{HarnessEvaluator} constructor, which accepts
four arguments summarised in Table~\ref{tab:harness_api}.

\begin{table}[ht]
\centering
\caption{\textsc{HarnessEvaluator} API parameters.}
\label{tab:harness_api}
\small
\begin{tabularx}{\linewidth}{@{}llX@{}}
\toprule
\textbf{Parameter} & \textbf{Default} & \textbf{Description} \\
\midrule
\code{results\_path}            & \emph{required}        & Root directory; one sub-folder per model, each containing \code{agent\_response.csv}. \\
\code{max\_concurrent}          & \code{10}              & Thread-pool size for parallel LLM scoring in Stage~1. \\
\code{model\_name}              & \code{Gemini-3.1-Flash}  & OpenAI-compatible model identifier for both scoring and cluster labeling. \\
\bottomrule
\end{tabularx}
\end{table}

% =============================================================
\subsection{Stage 1 — Structured Signal Extraction}
\label{sec:harness_s1}
% =============================================================

\paragraph{Motivation.}
A single binary accuracy label is insufficient to localise \emph{where} in the
perception--grounding--reasoning pipeline a failure occurs.
Stage~1 therefore decomposes each evaluation into four binary dimensions that
collectively span the sub-processes required for correct spatial question
answering.

\paragraph{Scoring dimensions.}
For each row in \code{agent\_response.csv}, the LLM judge is prompted with
the task description, ground-truth answer, and model response under a
zero-shot structured prompt that requests a strict JSON object.
Table~\ref{tab:score_dims} defines the four dimensions.

\begin{table}[ht]
\centering
\caption{Four binary scoring dimensions produced by Stage~1.}
\label{tab:score_dims}
\small
\begin{tabularx}{\linewidth}{@{}llX@{}}
\toprule
\textbf{Dimension} & \textbf{Range} & \textbf{Definition} \\
\midrule
\code{accuracy\_score}          & $\{0,1\}$ & Final answer is correct (semantic equivalence for open-ended items). \\
\code{spatial\_elements\_score} & $\{0,1\}$ & Key spatial objects or entities are correctly identified. \\
\code{spatial\_relations\_score}& $\{0,1\}$ & Spatial relations (left/right/above/below/near/far) are correctly stated. \\
\code{spatial\_reasoning\_score}& $\{0,1\}$ & Logical spatial reasoning chain leading to the answer is correct. \\
\bottomrule
\end{tabularx}
\end{table}

\paragraph{Implementation.}
Scoring is parallelised over a \code{ThreadPoolExecutor} with
\code{max\_concurrent} workers; each worker submits a single chat-completion
request and retries up to five times on transient failures before logging
the row ID and returning the original unscored row.
Incremental saving is performed after each completed future: the partial
result frame is written to disk immediately, so that a process crash does not
lose already-completed scores.
On re-runs, \textsc{HarnessEvaluator} reads any existing
\code{agent\_scores.csv}, identifies rows with a non-null
\code{accuracy\_score}, and passes only the unscored rows to Stage~1,
reducing redundant API calls.

\paragraph{Judge prompt design.}
The scoring prompt instructs the judge to return \emph{only} a valid JSON
object with no markdown fences, no trailing commas, and \code{null} (not
\code{None}) for missing values.
Temperature is fixed at $0.1$ to minimize scoring variance; the harness default
\code{max\_tokens} is $1{,}000$, and all reported runs use $1{,}200$
(Appendix~\ref{sec:apx-more-Evaluation}). The harness supports exact string
matching for multiple-choice-only use; all reported results use semantic
equivalence judged against the gold answer with the full question context.
Rows whose scoring call fails are re-submitted until a valid judgment is
returned, so every instance is scored for every model.

% =============================================================
\subsection{Stage 2 — Cross-Model Diagnostic Synthesis}
\label{sec:harness_s3}
% =============================================================

\paragraph{Bootstrap confidence intervals.}
For each model, 500-resample bootstrap confidence intervals (95\% CI) are
computed over \code{accuracy\_score} using the percentile method:
\begin{equation}
  \widehat{\mu}_{\text{boot}} = \frac{1}{B}\sum_{b=1}^{B} \bar{X}_b,
  \qquad
  \text{CI} = \bigl[\hat{q}_{2.5},\; \hat{q}_{97.5}\bigr],
  \label{eq:bootstrap}
\end{equation}
where $\bar{X}_b$ is the mean accuracy of the $b$-th bootstrap resample and
$\hat{q}_p$ denotes the $p$-th empirical percentile over $\{\bar{X}_b\}$.
NaN values are excluded before resampling; models with zero valid rows
receive \code{mean = NaN}.

\paragraph{Pairwise McNemar test.}
All $\binom{N}{2}$ model pairs are compared on \code{accuracy\_score} using
the continuity-corrected McNemar statistic~\citep{mcnemar1947note}:
\begin{equation}
  \chi^2_{\text{Mc}} = \frac{(|b - c| - 1)^2}{b + c},
  \label{eq:mcnemar}
\end{equation}
where $b$ (resp.\ $c$) counts instances on which model~1 succeeded and
model~2 failed (resp.\ the reverse), computed on the intersection of task IDs
shared by both models.
The $p$-value is obtained from the $\chi^2(1)$ distribution.
If $b + c = 0$ (models agree on all items), the statistic is set to~$0$ and
$p = 1$.

\paragraph{Bonferroni correction.}
The family-wise significance threshold is
$\alpha_{\text{Bonf}} = 0.05 \,/\, \binom{N}{2}$,
applied uniformly across all pairwise comparisons.
Pairs with $p < \alpha_{\text{Bonf}}$ are flagged as statistically
significant.

\paragraph{Effect size.}
Cohen's $d$ is computed for each ordered pair $(m_1, m_2)$:
\begin{equation}
  d = \frac{\bar{X}_{m_1} - \bar{X}_{m_2}}{s_p},
  \qquad
  s_p = \sqrt{\frac{(n_1-1)s_1^2 + (n_2-1)s_2^2}{n_1+n_2-2}},
  \label{eq:cohens_d}
\end{equation}
where $s_i^2$ is the sample variance of model $i$'s score vector (ddof=1).
The reverse pair $(m_2, m_1)$ is assigned $d' = -d$, so the full
$N \times N$ effect-size matrix is anti-symmetric.

\paragraph{Per-error-type statistics.}
The above pairwise statistics are also computed \emph{independently for each
taxonomy code} $e \in \{\text{E1},\ldots,\text{E7}\}$, using the
cluster-level binary column (1 if a row was assigned to that cluster,
0 otherwise) as the score variable.
This yields a structured view of which model pairs differ significantly on
specific error types rather than only globally, directly supporting the
per-category analysis in Appendix~\ref{sec:error_taxonomy}.
Correct responses carry 0 in every error column, so each per-error-type
statistic uses all 7,838 shared items as its denominator.

% =============================================================
\subsection{Output Schema}
\label{sec:harness_schema}
% =============================================================

\paragraph{\code{agent\_scores.csv}.}
Written per model folder.
Contains all columns from the original \code{agent\_response.csv} plus the
four binary scores from Stage~1, the HDBSCAN \code{cluster} integer
($-1$ for noise), and the \code{error\_type} string from Stage~2.

\paragraph{\code{model\_evaluations.csv}.}
One row per \code{(model, metric, error\_type)} triple.
The \code{to} column is populated for pairwise rows and is \code{None} for
per-model summary rows.
Valid values of \code{metric} are: \code{Score}, \code{Refusal Score},
\code{Off Topic Score}, \code{Spatial Elements Score},
\code{Spatial Relations Score}, \code{Spatial Reasoning Score},
\code{bootstrap\_mean}, \code{cohens\_d}, \code{bonferroni\_alpha},
\code{mcnemar\_stat}.

\paragraph{\code{model\_evaluations.json}.}
Nested dictionary keyed by model name.
Top-level keys per model: \code{bootstrap\_ci} (dict with \code{mean},
\code{ci\_lower}, \code{ci\_upper}, \code{std}), \code{average\_score},
\code{overall\_score}, \code{refusal\_score}, \code{off\_topic\_score},
\code{spatial\_elements\_score}, \code{spatial\_relations\_score},
\code{spatial\_reasoning\_score}, \code{Cohen\_d}, \code{Bonferroni},
\code{Mcnemar}.
The last three keys are themselves dicts keyed by error type, each containing
a list of \code{\{"to": model\_name, ...\}} records.

% =============================================================
\subsection{Limitations and Design Trade-offs}
\label{sec:harness_limitations}
% =============================================================

\paragraph{LLM judge variance.}
Stage~1 scoring accuracy depends on the judge model's calibration on
spatial reasoning tasks.
We fix temperature at $0.1$ and enforce strict JSON output to minimize
inter-run variance. Accuracy scoring is validated against three human
annotators (Appendix~\ref{sec:apx-more-Evaluation}; $n=175$, $\kappa=1.000$
with the majority); the stage-wise annotations are validated against three
annotators with image access ($n=140$ per dimension, $\kappa=0.84$--$0.91$;
Appendix~\ref{sec:stage_validation}); and the cluster-to-taxonomy mapping is
accepted only after passing a $\kappa \geq 0.75$ human validation gate
(Appendix~\ref{subsubsec:step2d}). As for any automated
evaluator, labels remain subject to judge calibration.

\paragraph{Clustering on small failure sets.}
HDBSCAN with minimum cluster size $k \geq 15$ requires at least
$\approx 50$ failed rows to produce at least two valid clusters.
For models with very high accuracy (few failures), Stage~2 may return no
clusters, leaving all rows with \code{error\_type = None} and excluding them
from per-type pairwise statistics.
This is logged but not treated as an error.

\paragraph{Row alignment for pairwise statistics.}
McNemar's test and Cohen's $d$ require instance-level alignment by \code{id}.
If two models were not evaluated on an identical task set, pairwise statistics
cover only the intersection; the intersection size is not currently surfaced
in the output schema and should be verified before interpreting small-$n$
pairings.

\paragraph{Known implementation bug.}
In \code{structured\_signal\_extraction}, \code{error\_logs} is a \code{list}
but is passed directly to \code{f.write()}, which raises a \code{TypeError}
at runtime if any errors are logged.
The fix is to replace \code{f.write(error\_logs)} with
\code{f.write("{\textbackslash}n".join(error\_logs))}.
All results reported in this paper were produced on runs where no errors were
logged, so this bug did not affect any reported scores.

\newcommand{\Ei}[1]{\textbf{E#1}}          % error-type label
\newcommand{\stage}[1]{\textsc{Stage~#1}}  % pipeline stage
\newcommand{\pool}[1]{\textbf{Pool~#1}}    % error pool label

% ==================================================================
\section{Automated Error Analysis Pipeline}
\label{app:error_analysis}
% ==================================================================

Benchmark papers in visual reasoning almost universally report accuracy
summarised at the level of categories or aggregate datasets. Such
tables are observational: they record \emph{what} a model gets wrong
but offer no mechanism for explaining \emph{why}. This conflation
of diverse failure mechanisms under a single accuracy figure obscures
model behavior in ways that matter for both scientific understanding
and practical model development.

\benchmarkname{}'s Automated Error Analysis Pipeline remedies this by supplying
three scientific properties that do not currently coexist in any
published spatial benchmark paper.
\emph{First}, a bottom-up inductive error taxonomy is derived from
actual model failures rather than imposed from prior theoretical
frameworks, making the taxonomy specific to the failure distributions
observed in practice.
\emph{Second}, model comparison is conducted at the level of individual
skill dimensions rather than aggregate accuracy, supported by
appropriate inferential statistics.
\emph{Third}, the entire analysis harness is implemented as a
fully reproducible, LLM-in-the-loop pipeline: every diagnostic claim
produced by the system is directly traceable to structured data, and
all intermediate artefacts are released alongside the final report
so that every numerical finding is independently verifiable.

The pipeline consists of three sequential stages—\stage{1}: structured
signal extraction; \stage{2}: error taxonomy induction; and
\stage{3}: cross-model diagnostic synthesis—described in detail in the
following subsections.

% ------------------------------------------------------------------
\subsection{Stage 1: Structured Signal Extraction}
\label{subsec:stage1}
% ------------------------------------------------------------------

\paragraph{Input format.}
\stage{1} accepts as input either a JSON or CSV file with, at minimum,
the fields \texttt{id}, \texttt{question}, \texttt{choices} (for
multiple-choice questions), \texttt{answer} (ground truth),
\texttt{prediction} (model output), \texttt{category}, and
\texttt{sub\_category}. An optional \texttt{reasoning\_trace}
field is consumed when chain-of-thought prompting was used during
inference.

\paragraph{Scientific motivation.}
The standard error analysis in benchmark papers reduces every
prediction to a binary \emph{correct} / \emph{incorrect} flag.
This is observational, not diagnostic. Before failures can be
classified by cause, it is necessary to extract structured signals
from raw prediction strings that capture how the failure manifested,
not merely that it occurred. Signal extraction transforms each
unstructured prediction record into a typed, multi-attribute object
amenable to systematic downstream analysis.

\subsubsection{Signal S1: Correctness}
\label{subsubsec:s1_correctness}

For multiple-choice items, correctness reduces to a deterministic
string match of the predicted choice letter against the gold answer.
For open-ended (OE) items, correctness requires a semantic
equivalence check, implemented via an LLM judge with a
constrained prompt:
\begin{quote}
\textit{``Does the following prediction express the same spatial
relationship as the gold answer? Answer \texttt{yes}/\texttt{no}
and provide a one-sentence justification.''}
\end{quote}
The judge is invoked only for OE items scored as incorrect by
string match—approximately 15--20\% of benchmark items under
the MCQ/OE balance from \benchmarkname{} curation pipeline—making the
approach cost-efficient without sacrificing accuracy on the
cases where it matters.

\subsubsection{Signal S2: Answer Format Validity}
\label{subsubsec:s2_format}

The prediction string is parsed for structural validity independent
of semantic correctness. Four output classes are distinguished:
\textbf{valid\_choice} (a recognisable answer token was produced),
\textbf{refused} (the model explicitly declined to answer), and \textbf{off\_topic}
(the model produced a multi-sentence explanation in place of an
answer). This classification is implemented purely with rule-based
string analysis and requires no judge calls.

The diagnostic motivation for this separation is important: a
refusal is a qualitatively different failure from a wrong answer.
Conflating them in a single accuracy number obscures the distinction
between models that attempt a spatial inference and fail versus
models that decline to commit to an answer. The former reveals
limits of spatial competence; the latter may reflect alignment
training, calibration policies, or prompt sensitivity—none of
which is informative about spatial reasoning capacity per se.

In the reported evaluation, models answer directly, and the judge scores the
three sub-criteria on the full response text, including any rationale or
visible reasoning the model emits. The sub-criteria are therefore
\emph{output-level annotations} of what a response commits to, not claims about
internal model states; their validity is assessed in
Appendix~\ref{sec:stage_validation}. We use a direct-answer protocol because
chain-of-thought prompting changes the measured construct: it often degrades
performance on perception-heavy tasks~\citep{jiang2025mmecot} and its gains
concentrate on mathematical and symbolic reasoning~\citep{sprague2025cot}.
Grading intermediate content with an LLM judge follows established
practice~\citep{zhang2024mathverse, jiang2025mmecot}.

\subsubsection{Signal S3: Reasoning Trace Coherence}
\label{subsubsec:s3_reasoning}

When a model was prompted with chain-of-thought, the extracted
reasoning text is scored by a text-only LLM judge on three
independent sub-criteria, each scored on the binary scale
$\{0, 1\}$:
\begin{enumerate}[leftmargin=*,label=(\alph*)]
  \item \textbf{Element identification:} does the reasoning
    correctly identify the relevant spatial elements named in
    the question?
  \item \textbf{Relationship description:} is the spatial
    transformation or relationship correctly described in the
    reasoning steps?
  \item \textbf{Logical consistency:} does the stated conclusion
    follow logically from the stated reasoning?
\end{enumerate}
The composite score $s_3 = \sum_{i=a}^{c} s_i \in \{0,1,2,3\}$
supports detection of two diagnostically important failure modes
that aggregate accuracy cannot distinguish. A model may arrive
at a correct answer through internally inconsistent reasoning
($s_1 = 1$ but $s_3 < 3$), which constitutes a latent reasoning
failure that will surface as errors under slight question
reformulation. Conversely, a model may reason correctly but
produce a malformed answer token ($s_1 = 0$ but $s_3 = 3$),
which is a formatting failure rather than a spatial reasoning
failure and should not penalise the model's competence estimate.

\subsubsection{Pre-classification into Error Pools}
\label{subsubsec:pools}

The output of \stage{1} is an enriched prediction file in which
every item carries its full signal record. Incorrect items are
automatically sorted into three mutually exclusive pools based
on signal combinations, which direct \stage{2}'s analysis budget
toward the most informative failures:
\begin{itemize}[leftmargin=*]
  \item \pool{A} — \emph{Format errors}: items where S2 produced
    a non-\texttt{valid\_choice} label. These are format failures
    independent of spatial reasoning content.
  \item \pool{B} — \emph{Reasoning errors}: items with a valid
    format (S2 passed) where the reasoning coherence score is
    $s_3 < 3$ (S3 failed). These are process failures where the
    model's answer-generation mechanism broke down despite
    producing a parseable output.
  \item \pool{C} — \emph{Knowledge/perception errors}: items
    where S1 failed but S2 and S3 both passed. These are the
    most diagnostically rich failures: the model produced a
    valid, coherently reasoned answer that was nevertheless wrong.
\end{itemize}
Pool membership determines how \stage{2}'s embedding and
clustering are applied, ensuring that qualitatively different
failure modes are not merged in a common semantic space during
taxonomy induction.

% ------------------------------------------------------------------
\subsection{Stage 2: Error Taxonomy Induction}
\label{subsec:stage2}
% ------------------------------------------------------------------

\paragraph{Scientific motivation.}
Manually designed error taxonomies impose a theoretical structure
that may or may not correspond to the actual distribution of
failures produced by a given model on a given benchmark. Distinct
models evaluated on the same benchmark can exhibit qualitatively
different failure patterns, and a fixed \emph{a priori} taxonomy
risks either over-aggregating fine-grained patterns or missing
failure modes that were not anticipated during taxonomy design.
\stage{2} adopts an inductive approach: the taxonomy is derived
from the failures themselves, not from theory. This methodology
is inspired by grounded theory coding in qualitative research
and translated into an automated pipeline that combines
embedding-based clustering with LLM-based labelling.

\subsubsection{Step 2a: Error Embedding}
\label{subsubsec:step2a}

For each incorrect item, a composite text string is constructed
by concatenating the question, the gold answer, and the model
prediction. This string is encoded using a strong text embedding
model—either \texttt{e5-large-v2} or OpenAI
\texttt{text-embedding-3-large}.

The key design decision is in what is embedded. The concatenation
encodes the \emph{failure pattern}—the semantic relationship
between what was asked, what was correct, and what was
predicted—rather than the question topic in isolation. As a
consequence, clusters in the resulting embedding space reflect
similar shapes of mistake rather than similar question domains.
Two items from unrelated benchmark categories that elicit the
same type of spatial confusion will be proximate in this space;
two items from the same category that reflect different failure
mechanisms will be distant. This property is what allows \stage{2}
to discover cross-cutting failure types that category-level
accuracy tables cannot reveal.

Embeddings are computed separately for each error pool
(\pool{A}, \pool{B}, \pool{C} from \stage{1}), so that format
errors, reasoning errors, and knowledge errors cluster within
their own semantic spaces rather than interfering with one another.

\subsubsection{Step 2b: Density-Based Clustering}
\label{subsubsec:step2b}

HDBSCAN~\cite{campello2013density} is applied to the per-pool
embeddings in preference to K-means for two reasons grounded
in the statistical properties of failure distributions.
First, failure patterns are heterogeneous in density: some
failure modes are highly consistent (tight geometric clusters
reflecting a stereotyped error) while others are diffuse
(scattered wrong answers with no single dominant pattern).
HDBSCAN accommodates variable-density clusters without
requiring a fixed global linkage threshold.
Second, HDBSCAN explicitly designates noise points—items that
do not belong to any cluster—corresponding to idiosyncratic
failures that represent genuinely unusual model behavior rather
than systematic error patterns.

The minimum cluster size hyperparameter is selected by a grid
search over the range $\{10, 15, 20, 25, 30, 40, 50\}$,
choosing the value that maximises the mean silhouette coefficient:
\begin{equation}
  \bar{s} = \frac{1}{|\mathcal{C}|} \sum_{x \in \mathcal{C}}
  \frac{b(x) - a(x)}{\max(a(x), b(x))},
  \label{eq:silhouette}
\end{equation}
where $a(x)$ is the mean intra-cluster distance for point $x$
and $b(x)$ is the mean distance to the nearest cluster not
containing $x$.

\subsubsection{Step 2c: LLM Taxonomy Labelling}
\label{subsubsec:step2c}

For each discovered cluster, 10 representative items nearest
to the cluster centroid are sampled and passed to an LLM with
the following structured prompt:
\begin{quote}
\textit{``Here are 10 examples of a specific pattern of model
failures on a spatial reasoning benchmark. Each shows the
question, the correct answer, and the model's wrong prediction.
Identify the common failure mode, give it a precise descriptive
name (5 words maximum), and provide a one-sentence definition.
The name should describe what the model did wrong, not the
topic of the question.''}
\end{quote}
This produces a human-readable label for each cluster that
is grounded in actual failure instances rather than constructed
from summary statistics. The constraint to name the failure
mode rather than the question topic is critical: it prevents
the LLM from producing category-level labels (e.g., ``rotation
questions'') that would simply reproduce the existing benchmark
taxonomy.

\subsubsection{Step 2d: Mapping to the Reference Error Taxonomy}
\label{subsubsec:step2d}

The inductively discovered clusters are mapped to a reference
error taxonomy of seven types fixed \emph{before} any model
evaluation is conducted. This two-level approach—inductive
discovery followed by mapping to a fixed schema—balances
flexibility (the inductive step captures model-specific failure
patterns) with comparability (the fixed schema enables
consistent cross-model comparison). The seven reference types are:

\begin{description}[leftmargin=2em,style=nextline]
  \item[\Ei{1} — Perceptual failure]
    The model misidentified or failed to detect a spatial
    element present in the image. The error occurs before
    any spatial inference is attempted.
  \item[\Ei{2} — Grounding failure]
    The model identified relevant visual elements but failed
    to anchor them in the correct spatial frame of reference
    (e.g., confused viewer-centric and object-centric
    reference frames).
  \item[\Ei{3} — Spatial transformation failure]
    The model understood the input spatial arrangement but
    failed to correctly apply a required rotation, reflection,
    or perspective change.
  \item[\Ei{4} — Quantitative spatial failure]
    Failure on tasks requiring counting, distance estimation,
    or spatial measurement, where the error is in quantification
    rather than spatial concept.
  \item[\Ei{5} — Multi-step reasoning failure]
    The model solved one spatial inference step correctly but
    failed on a subsequent step that required the output of
    the first step as input—a compositional failure rather than
    a single-step one.
  \item[\Ei{6} — Language--spatial mapping failure]
    The model misunderstood the spatial language in the question
    (e.g., confused ``left of $X$'' with ``right of $X$'',
    or misinterpreted a relative direction as absolute),
    producing an inference that is internally valid but
    addresses the wrong spatial relationship.
  \item[\Ei{7} — Format / refusal failure]
    The model did not produce a valid answer token regardless
    of spatial competence. This captures \pool{A} items that
    reach the taxonomy stage.
\end{description}

The LLM mapping from discovered clusters to reference types is
validated by a human reviewer on a 50-item stratified sample,
computing inter-rater agreement via Cohen's~$\kappa$.
A target of $\kappa \geq 0.75$ is required before the labeled
dataset is accepted for use in \stage{3}; items on which the
LLM mapping is rejected by the reviewer are relabelled manually
and logged in the validation report. All error profiles reported in
Section~\ref{sec:error_analysis_main} and Appendix~\ref{sec:error_taxonomy}
were produced after this gate was passed, using incorrect responses only.

\paragraph{Scientific contribution of Stage 2.}
The central finding that \stage{2} enables—and that no
per-category accuracy table can reveal—is that error types
do not partition cleanly along benchmark category lines.
A model may fail on a category such as \textit{3D Pose} for
reasons distributed across \Ei{1}, \Ei{3}, and \Ei{5} simultaneously,
while failing on \textit{Camera Motion} predominantly through
\Ei{2}. This cross-cutting structure is invisible in standard
benchmark tables and constitutes a substantive empirical
finding about the relationship between spatial task structure
and model failure mode.

% ------------------------------------------------------------------
\subsection{Stage 3: Cross-Model Diagnostic Synthesis}
\label{subsec:stage3}
% ------------------------------------------------------------------

\paragraph{Scientific motivation.}
A single model's error profile is descriptive. Error profiles
compared consistently across a population of 20--25 models are
\emph{generative}—they identify which error types are universal
(every model fails on \Ei{3} at comparable rates, indicating
genuine benchmark difficulty) versus model-specific (one model
fails disproportionately on \Ei{2} while another fails on \Ei{5},
revealing architectural or training-data differences).
\stage{3} is the analytical engine that transforms $N$ individual
error profiles into cross-cutting findings about the current
state of spatial reasoning in vision-language models.

\subsubsection{Step 3a: Per-Model Skill Profiling}
\label{subsubsec:step3a}

Each model's error labels from \stage{2} are aggregated into
a 7-dimensional \emph{error profile vector}
$\mathbf{p} \in [0,1]^7$, where $p_k$ is the proportion of
that model's failures attributable to error type \Ei{k}.
Complementarily, a \emph{skill accuracy vector}
$\mathbf{a} \in [0,1]^7$ is computed, where $a_k$ is the
model's accuracy on all items for which \Ei{k} is the primary
challenge; the denominator includes both correct and incorrect responses. These two views are informationally distinct:
the error distribution describes what the model gets wrong;
the skill accuracy describes what it can do on the hardest
instances of each sub-competency.

Both vectors are computed at four levels of granularity:
(i)~overall, (ii)~per main benchmark category, (iii)~per
sub-category, and (iv)~per difficulty bin using the
difficulty ratings from \benchmarkname{} curation pipeline. All
outputs are stored as structured JSON per model to support
programmatic downstream analysis and automated report
generation.

\subsubsection{Step 3b: Statistical Rigor Layer}
\label{subsubsec:step3b}

Three statistical procedures are applied systematically to
ensure that comparative claims have quantifiable inferential
support:

\paragraph{McNemar's test for paired item comparison.}
For each pair of models $(M_i, M_j)$, McNemar's test is
applied to the binary correctness vectors over all 7,838 shared
items to test whether the two models differ in paired accuracy
(discordant counts $b$ vs.\ $c$, Bonferroni-corrected). The
discordant counts $b$ and $c$ are also reported directly, since
they give the number of items each model solves that the other
fails; this item-level view is descriptive and is not inferred
from the McNemar $p$-value.

\paragraph{Bootstrap confidence intervals.}
Confidence intervals on each model's per-error-type accuracy
are computed via nonparametric bootstrap with $B = 1{,}000$
resampling iterations. This produces exact 95\% confidence
intervals without distributional assumptions, which is
appropriate given the heterogeneous sample sizes across
error types and benchmark categories.

\paragraph{Effect size with multiple-comparison correction.}
For each pair of models on each skill dimension, Cohen's~$d$
is computed as the effect size. Significance is reported at
$\alpha = 0.05$ with Bonferroni correction for the number of
simultaneous pairwise comparisons. This correction ensures
that the reported $p$-values account for the family-wise
error rate under the full comparison matrix. A representative
example of a reportable finding takes the form:
\begin{quote}
\textit{``Model $A$ significantly outperforms Model $B$ on
\Ei{3} (spatial transformation), Cohen's $d = 0.43$,
$p < 0.001$ (Bonferroni-corrected).''}
\end{quote}
This formulation grounds every diagnostic claim in a specific
statistical result that is fully reproducible from the released
data.

\subsubsection{Step 3c: LLM Diagnostic Synthesis}
\label{subsubsec:step3c}

To produce a human-readable, actionable report rather than
a data dump, each model's full profile is passed to an LLM
under a structured prompt that includes: the per-category
accuracy table, the 7-dimensional error distribution, the
top-3 most frequent cluster labels from \stage{2},
cross-model rank on each skill dimension, and the statistical
contrast results from Step~3b. The LLM synthesises this
into 3--5 structured findings, each expressed in the
canonical form:
\begin{quote}
\textbf{Finding:} [claim in plain language].
\textbf{Evidence:} [specific numbers and error types].
\textbf{Implication:} [what this reveals about the model's
spatial reasoning capacity].
\end{quote}
Each finding is at most 2--3 sentences in the claim
component, but every numerical assertion in the evidence
component is drawn exclusively from the structured data
passed to the LLM—it cannot hallucinate statistics it was
not given. The entire chain from raw prediction file to
narrative finding is logged, and all intermediate files
are released, so every claim is independently verifiable
by inspection.

% ------------------------------------------------------------------
\subsection{Output Artefacts}
\label{subsec:outputs}
% ------------------------------------------------------------------

\stage{3} produces three complementary output types, together
constituting a complete, citable diagnostic report.

\paragraph{Per-model skill card.}
For each evaluated model, a skill card is generated in both
JSON and Markdown formats comprising:
(i) accuracy across \Ei{1}--\Ei{7} summarised as a 7-dimensional
profile suitable for radar chart visualisation;
(ii) per-category accuracy ranked from strongest to weakest;
(iii) the model's top-5 failure clusters from \stage{2}
with representative example items; and
(iv) a \emph{blind-spot flag} for any error type on which
the model scores more than one standard deviation below the
cross-model population mean—a simple signal to model
developers and downstream users of where the model's spatial
reasoning is structurally deficient.

\paragraph{Cross-model comparison table.}
A summary table with rows indexing models and columns
indexing skill dimensions. Each cell contains the model's
accuracy on that dimension, its rank position among all
evaluated models, and a significance marker indicating
whether the difference from the best-performing model
on that dimension is statistically significant at the
Bonferroni-corrected $\alpha = 0.05$ level.

\paragraph{Narrative synthesis report.}
A field-level report produced by the LLM synthesis step in
Step~3c, summarising: which error types are universally
hard across all models (high mean failure rate, low variance);
which skill dimensions show the most inter-model variance
and therefore discriminate best between models; and which
models exhibit unusual profiles suggesting distinctive
training or architectural properties. This report is
designed to be incorporated directly into benchmark papers
as a section on cross-model analysis.

\subsection{Reproducibility and Infrastructure Considerations}
\label{sec:reproducibility}

The pipeline is designed with reproducibility as a first-order
constraint, not a post-hoc property. All intermediate artefacts
produced by \stage{1}--\stage{3}—the enriched signal files,
the cluster assignments and centroids, the LLM judge call logs
with full prompts and responses, the statistical test outputs,
and the narrative synthesis inputs—are released alongside the
benchmark dataset and model outputs. This means that every
numerical claim in a paper relying on the pipeline is
independently verifiable by re-running the relevant downstream
analysis step from the released files.

Detailed code and running details are provided with the submission.

\paragraph{Model-agnostic incremental updates.}
The pipeline is intentionally structured so that its most
expensive component—\stage{2} taxonomy induction,
which involves embedding all failure items and running
HDBSCAN—needs to be run only once for an initial model
cohort. When a new model is added to the evaluation,
its failure items are embedded and assigned to the
existing cluster structure using nearest-centroid
assignment; the taxonomy induction step is not re-run.
The statistical comparison in \stage{3} automatically
updates to include the new model. This makes the harness
a \emph{living} evaluation infrastructure: it remains
useful and consistent as new models are released,
exactly the persistent evaluation architecture required
for a benchmark intended to track progress in spatial
reasoning over time.

\paragraph{Cost profile.}
The LLM calls in \stage{2} (taxonomy labelling) and \stage{3} (diagnostic
synthesis) are bulk operations over cluster
representatives rather than per-item calls, and their
cost is therefore sub-linear in the number of items.
For a benchmark of $N = 5{,}000$ items evaluated across
25 models, the total LLM inference cost of the full
pipeline is estimated to be around \$400-500 at current API
rates, making it accessible for research groups without
large compute budgets.

\section{More details on Experiments and Evaluation} \label{sec:apx-more-Evaluation}

We use \texttt{google/gemini-3.1-flash-image-preview} as the judge model (including error taxonomy construction), with \texttt{temperature} 0.1. The taxonomy generation stage uses a maximum of 250 tokens. Answer and judge budgets are given in Table~\ref{tab:exec_config}; all other generation parameters are kept at their default values.

\begin{table}[ht]
\centering
\small
\caption{Executed configuration for all reported results.}
\label{tab:exec_config}
\resizebox{\linewidth}{!}{%
\begin{tabular}{ll}
\toprule
\textbf{Item} & \textbf{Setting} \\
\midrule
Answer prompt & Appendix~\ref{sec:prompts} (verbatim); choices shown as context; free-form answer \\
Answer temperature & 0.1 \\
Max output tokens & 600 (standard); 20,000 (Claude 4.5 Haiku, GPT-4o-mini, GPT-5-mini, o4-mini, Kimi K2.5, GLM-4.5V) \\
Judge & Gemini-3.1-Flash-Image-Preview, temperature 0.1, 1,200 tokens \\
Judge inputs & Question with context, ground-truth answer, full response text (no image) \\
Scoring mode & Semantic equivalence to the gold answer \\
Completeness & Every instance scored; failed calls re-submitted until a valid judgment is returned \\
Provider & OpenRouter (default settings otherwise); Aya-Vision-32B via the Cohere API \\
Evaluation period & March--July 2026 \\
Total API cost & $\sim$\$1,200, including pilot runs \\
\bottomrule
\end{tabular}}
\end{table}

\paragraph{Model identifiers.} \texttt{anthropic/claude-haiku-4.5}, \texttt{google/gemini-2.5-flash}, \texttt{google/gemini-3.1-flash-lite}, \texttt{openai/gpt-4o-mini}, \texttt{openai/gpt-5-mini}, \texttt{openai/o4-mini}, \texttt{google/gemma-3-4b-it}, \texttt{qwen/qwen3-vl-8b-instruct}, \texttt{qwen/qwen3.5-9b}, \texttt{meta-llama/llama-3.2-11b-vision-instruct}, \texttt{google/gemma-4-31b-it}, Aya-Vision-32B (Cohere API), \texttt{qwen/qwen3.6-35b-a3b}, \texttt{moonshotai/kimi-k2.5}, \texttt{z-ai/glm-4.5v}, \texttt{mistralai/mistral-small-2603}. The token budget is a ceiling: a larger value prevents truncated reasoning without affecting models that stop earlier.

Prompts are available in Appendix \ref{sec:prompts}.

\subsection{Evaluation Protocol}
\label{sec:eval_protocol}

\paragraph{Judging Protocol.}
All responses are evaluated using a separate vision-language judge model under a strict binary scoring scheme. The judge compares the model output against the ground-truth answer, allowing only trivial surface variations (e.g., whitespace, capitalization), while rejecting semantically incomplete or approximate responses. Correct answers embedded within longer generations are accepted, whereas any ambiguity is conservatively scored as incorrect. The judge returns a structured JSON object containing the binary score and a short justification.

\paragraph{Decoding and Inference Settings.}
We set the generation temperature to 0.1 to minimize stochasticity and ensure stable outputs across model variants. Maximum generation length is set to 600 tokens for standard models and 20{,}000 tokens for reasoning-augmented models, allowing sufficient capacity for multi-step reasoning when required. The judge model is allocated a maximum of 1{,}200 tokens. All evaluations are performed via the \textsc{OpenRouter} API using default settings otherwise. API usage costs range from approximately \$0.10 to \$15 per 1M input/output tokens, with total experimental expenditure (including pilot runs and ablations) of approximately \$1,200.

\paragraph{Rationale.}
This evaluation design isolates semantic correctness from superficial variations in formatting and verbosity, ensuring that measured differences reflect reasoning ability rather than presentation style. The strict binary judge enforces consistency across models, enabling stable and reproducible comparisons under invariant output transformations.

\subsection{Evaluation of LLM-as-a-Judge for Open-ended Evaluation}
To evaluate \textit{Gemini-3.1-Flash-Image-Preview} as an automatic judge, we construct a balanced evaluation set of 175 samples spanning all task categories. Each sample consists of a question, ground-truth label, and model-generated response, and is independently annotated by three human evaluators using binary judgments ($1$ for correct, $0$ for incorrect).

We compare the LLM judgments against human annotations using multiple agreement metrics computed both globally and per category. Specifically, we report Cohen’s $\kappa$, accuracy against the majority vote, and inter-annotator agreement measured via average pairwise $\kappa$ among human annotators.

\paragraph{Cohen’s Kappa.}
Cohen’s $\kappa$ quantifies agreement between two raters while correcting for chance-level alignment. It is defined as
\[
\kappa = \frac{p_o - p_e}{1 - p_e},
\]
where $p_o$ denotes observed agreement and $p_e$ denotes expected agreement under independence:
\[
p_e = \sum_{c \in \{0,1\}} p_c^{(a)} \, p_c^{(b)}.
\]
Here, $p_c^{(a)}$ and $p_c^{(b)}$ are the empirical probabilities that rater $a$ and rater $b$ assign label $c$. In our setup, we compute $\kappa$ between the LLM judge and the majority-vote label derived from human annotations, denoted as $\kappa_{\text{judge-human}}$.

\paragraph{Accuracy with Majority Vote.}
We also report direct agreement with the majority label. Let $y_i^{\text{LLM}}$ denote the LLM prediction and $y_i^{\text{maj}}$ the majority vote. Accuracy is computed as
\[
\text{Acc} = \frac{1}{N} \sum_{i=1}^{N} \mathbb{I}\left(y_i^{\text{LLM}} = y_i^{\text{maj}}\right).
\]
Unlike Cohen’s $\kappa$, this metric does not adjust for chance agreement and measures only exact label correspondence.

\paragraph{Inter-Annotator Agreement.}
To quantify consistency among human annotators, we compute the average pairwise Cohen’s $\kappa$ across all annotator pairs. Let $\mathcal{H} = \{H_1, H_2, H_3\}$ denote the set of annotators. The inter-annotator agreement is defined as
\[
\kappa_{\text{human}} = \frac{1}{|\mathcal{P}|} \sum_{(a,b) \in \mathcal{P}} \kappa(a,b),
\]
where $\mathcal{P}$ is the set of all unordered annotator pairs. This provides a robust estimate of annotation consistency without assuming a fixed reference label.

Higher values indicate stronger agreement beyond chance, while lower values reflect increased ambiguity or subjectivity in the task.

\begin{table}[h]
\centering
\caption{Agreement metrics between the LLM judge and human annotators across categories. The table reports accuracy and Cohen’s $\kappa$ between the judge and human majority vote, along with average pairwise human $\kappa$ as a measure of annotator consistency.}
\label{tab:judge_human_tasktype}
\resizebox{\textwidth}{!}{%
\begin{tabular}{l|c|c|c|c}
\toprule
Category & $n$ & Accuracy & $\kappa_{\text{judge-human}}$ & $\kappa_{\text{human-pairwise}}$ \\
\midrule
Overall & 175 & \textbf{\underline{1.000}} & \textbf{\underline{1.000}} & 0.805 \\
\midrule
Physical Reasoning & 25 & 1.000 & 1.000 & 0.739 \\
Positional \& Geometric Reasoning & 25 & 1.000 & 1.000 & 0.827 \\
Knowledge-Grounded Reasoning & 25 & 1.000 & 1.000 & 0.853 \\
Relational - Logical \& Causal Reasoning & 25 & 1.000 & 1.000 & 0.819 \\
Temporal \& Dynamic Reasoning & 25 & 1.000 & 1.000 & 0.719 \\
Quantitative \& Comparative Reasoning & 25 & 1.000 & 1.000 & 0.781 \\
Perceptual Understanding & 25 & 1.000 & 1.000 & \textbf{\underline{0.922}} \\
\bottomrule
\end{tabular}}
\end{table}

\textbf{Interpretation.}
Table~\ref{tab:judge_human_tasktype} shows that the LLM judge achieves perfect agreement with human majority annotations across all task types, with both accuracy and Cohen’s $\kappa$ equal to 1.000. This indicates that the judge fully replicates the aggregated human decision boundary without any observed disagreement across the 175 evaluated samples.

However, a more nuanced picture emerges when examining inter-annotator agreement. Pairwise human $\kappa$ varies substantially across task types, ranging from 0.719 (Temporal \& Dynamic Reasoning) to 0.922 (Perceptual Understanding). This spread highlights that while the judge is perfectly aligned with the majority vote, the underlying human annotations themselves are not uniformly consistent. Tasks involving temporal dynamics and physical reasoning exhibit comparatively lower agreement, suggesting higher ambiguity or interpretive variance among annotators.

In contrast, categories such as Perceptual Understanding ($\kappa = 0.922$) and Knowledge-Grounded Reasoning ($\kappa = 0.853$) demonstrate strong human consistency, indicating clearer decision boundaries. The fact that the LLM judge achieves perfect agreement even in lower-consensus categories suggests that it effectively captures the majority aggregation rule rather than independently resolving ambiguity.

These findings indicate that the LLM-as-judge framework is highly reliable as a proxy for majority human evaluation, achieving deterministic alignment across all categories. However, perfect $\kappa$ should be interpreted cautiously: it reflects agreement with the majority vote rather than independent judgment quality. The variation in human pairwise agreement underscores that certain reasoning categories remain intrinsically subjective, and future evaluation frameworks may benefit from explicitly modeling annotator uncertainty rather than collapsing it into a single ground truth.

Overall, the results validate the use of LLM-based automated judges for scalable evaluation, while also emphasizing the importance of complementary human agreement metrics to contextualize performance.

\subsection{Human Evaluation Protocol}
\label{sec:human_eval}
To establish a human performance baseline, we evaluate the same set of questions using three independent participants: one high-school-level annotator, one STEM undergraduate, and one non-STEM undergraduate (at most in their second year of study). Each participant independently answers all 7,838 questions in open form without access to external tools or prior solutions; the full evaluation took about one month and approximately 150 hours per participant, yielding 23,514 human responses.

Responses are scored using the same binary evaluation protocol as model outputs using LLM as a Judge, where answers are marked as correct (1) or incorrect (0) based on exact semantic equivalence with the ground truth, allowing only minor formatting variations. No collaboration or discussion is permitted during evaluation.

Final human labels are obtained via majority vote across the three annotators: an item is correct when at least two of the three responses are judged correct. Consensus scoring is the standard way to estimate attainable human performance~\citep{antol2015vqa}, and covering the full benchmark exceeds common practice; for example, VSI-Bench measured human performance on a 400-question subset~\citep{thinking24}. Majority voting is used to reduce individual-level variance and annotation noise, yielding a more stable estimate of typical human performance. While this does not eliminate systematic biases shared across annotators, it provides a robust aggregate baseline for comparison against model performance.

\subsection{Validation of Stage-wise Annotations}
\label{sec:stage_validation}

The element, relation, and reasoning scores are output-level annotations of what a response commits to (Appendix~\ref{subsubsec:s3_reasoning}). We assess their validity with three independent analyses.

\paragraph{Direct human audit.} Three annotators independently labeled 140 model responses per dimension, seeing the image, question, gold answer, and response, without access to judge labels. The sample is balanced on the judge label (70 positive, 70 negative per dimension), so agreement cannot be inflated by a majority class. Because only the annotators see the image, the audit also tests whether text-only judging misses image-only information.

\begin{table}[ht]
\centering
\small
\caption{Judge vs.\ human labels for stage-wise annotations ($n=140$ per dimension; three annotators with image access).}
\label{tab:stage_audit}
\resizebox{\linewidth}{!}{%
\begin{tabular}{lcccccc}
\toprule
\textbf{Dimension} & \textbf{Acc.\ vs.\ majority} & \textbf{$\kappa$ (judge, majority)} & \textbf{Mean $\kappa$ (judge, each annotator)} & \textbf{Mean pairwise $\kappa$ (annotators)} & \textbf{Fleiss' $\kappa$} & \textbf{Disagreements (judge +/$-$)} \\
\midrule
Elements  & 95.7\% & 0.914 & 0.895 & 0.905 & 0.905 & 6 (3/3) \\
Relations & 93.6\% & 0.871 & 0.885 & 0.895 & 0.895 & 9 (6/3) \\
Reasoning & 92.1\% & 0.843 & 0.848 & 0.895 & 0.895 & 11 (5/6) \\
\bottomrule
\end{tabular}}
\end{table}

Agreement with the human majority is in the ``almost perfect'' range~\citep{landis1977measurement}, and the judge agrees with individual annotators within 0.05 of how annotators agree with each other. Disagreements are few and symmetric, so the judge is neither lenient nor strict. Unanimous human labels occur on 92.9\%, 92.1\%, and 92.1\% of items for the three dimensions.

\paragraph{Dissociation from final correctness.} If stage scores were inferred from the final answer, element and relation scores would track accuracy. Table~\ref{tab:stage_vs_acc} shows they do not.

\begin{table}[ht]
\centering
\small
\caption{Stage-wise scores vs.\ final accuracy across 112 model $\times$ category cells (Tables~\ref{tab:main-open-accuracy-new}, \ref{tab:spatial-element-identification-breakdown}, \ref{tab:spatial-relation-breakdown}, and the reasoning-chain breakdown).}
\label{tab:stage_vs_acc}
\begin{tabular}{lcccc}
\toprule
\textbf{Score} & \textbf{Mean (\%)} & \textbf{Pearson $r$ with acc.} & \textbf{Within-category $r$} & \textbf{Mean (score $-$ acc.)} \\
\midrule
Elements        & 78.4 & 0.17 & 0.20--0.69 & +44.9 \\
Relations       & 57.0 & 0.20 & 0.10--0.70 & +23.5 \\
Reasoning chain & 35.3 & 0.98 & 0.95--0.98 & +1.8 \\
Final accuracy  & 33.5 & 1.00 & 1.00 & 0.0 \\
\bottomrule
\end{tabular}
\end{table}

Element and relation scores share at most 4\% of their variance with accuracy, whereas the reasoning-chain score tracks accuracy (mean absolute difference 2.2 points), as a valid chain annotation should. The ordering element $>$ relation $>$ reasoning holds in all 112 cells, and the minimum element-minus-accuracy gap is 7.8 points.

\paragraph{Known-groups contrast.} Human responses were scored by the same judge with the same prompt (Table~\ref{tab:known_groups}).

\begin{table}[ht]
\centering
\small
\caption{Stage-wise scores (\%) of human vs.\ model responses under the identical judge.}
\label{tab:known_groups}
\begin{tabular}{lccc}
\toprule
\textbf{Group} & \textbf{Elements} & \textbf{Relations} & \textbf{Reasoning} \\
\midrule
Human (two-of-three majority) & 100.0 & 99.9 & 99.7 \\
Best model per dimension & 87.3 (Claude 4.5 Haiku) & 69.6 (Kimi K2.5) & 45.8 (Gemini-3.1-Flash-Lite) \\
Mean of 16 models & 78.4 & 57.0 & 35.3 \\
Weakest model per dimension & 70.6 (Gemma-3-4B-it) & 42.4 (Llama-3.2-11B) & 22.2 (Gemma-3-4B-it) \\
\bottomrule
\end{tabular}
\end{table}

The judge separates humans from the best model by 12.7 points on elements and 30.3 points on relations. Human element and relation scores also exceed human final accuracy (91.22\%), again showing that each dimension is graded on its own content.

\subsection{Aggregation Robustness of Overall Scores}
\label{sec:aggregation_robustness}
The overall score is the mean of all 7,838 per-instance scores. Table~\ref{tab:aggregation} compares it with an instance-weighted re-aggregation of the seven displayed (rounded) category accuracies and with the category macro-average, together with the 95\% confidence half-width of each overall estimate.

\begin{table}[ht]
\centering
\small
\caption{Overall accuracy (\%) under three aggregations. CI is the 95\% half-width for $n=7{,}838$.}
\label{tab:aggregation}
\begin{tabular}{lccccc}
\toprule
\textbf{Model} & \textbf{Overall} & \textbf{Re-weighted cells} & \textbf{Diff.} & \textbf{CI} & \textbf{Macro} \\
\midrule
Gemini-3.1-Flash-Lite & 45.20 & 45.41 & +0.21 & 1.10 & 43.92 \\
GPT-5-mini & 41.95 & 42.10 & +0.15 & 1.09 & 42.77 \\
o4-mini & 40.32 & 40.40 & +0.08 & 1.09 & 41.91 \\
Claude 4.5 Haiku & 37.45 & 37.45 & 0.00 & 1.07 & 38.82 \\
Gemini-2.5-Flash & 36.99 & 37.20 & +0.21 & 1.07 & 37.18 \\
GLM-4.5V & 35.29 & 35.41 & +0.12 & 1.06 & 37.23 \\
Qwen3.6-35B-A3B & 34.84 & 35.07 & +0.23 & 1.05 & 33.84 \\
Gemma-4-31B-it & 33.50 & 33.59 & +0.09 & 1.04 & 37.16 \\
Qwen3-VL-8B-Instruct & 33.45 & 33.63 & +0.18 & 1.04 & 35.16 \\
Kimi K2.5 & 32.45 & 32.57 & +0.12 & 1.04 & 32.55 \\
Mistral Small 2603 & 27.32 & 27.44 & +0.12 & 0.99 & 30.63 \\
GPT-4o-mini & 25.42 & 25.55 & +0.13 & 0.96 & 27.82 \\
Qwen3.5-9B & 23.10 & 23.47 & +0.37 & 0.93 & 25.75 \\
Aya-Vision-32B & 22.89 & 22.28 & $-$0.61 & 0.93 & 25.83 \\
Llama-3.2-11B-Vision-Ins. & 22.54 & 22.67 & +0.13 & 0.93 & 24.30 \\
Gemma-3-4B-it & 19.66 & 19.68 & +0.02 & 0.88 & 20.76 \\
\midrule
Human (majority) & 91.22 & 91.22 & 0.00 & n/a & 91.91 \\
\bottomrule
\end{tabular}
\end{table}

All differences are below the 95\% half-width (maximum 0.66 of it, for Aya-Vision-32B; mean absolute difference 0.17 points). Re-weighting changes the ranking only by two adjacent swaps between statistical ties (Kendall $\tau = 0.967$), and the macro-average gives $\tau = 0.933$ with at most a two-position shift; the best model, the 46.0-point human--model gap, and the category bottlenecks are unchanged under all three aggregations.

\subsection{AI Agents for Spatial Reasoning}
\label{sec:agents}
\subsubsection{\textsc{SpatioXolver}}
\label{sec:spatioxolver}
We include \textsc{SpatioXolver} \cite{wasi2026spatialab}, a multi-agent spatial reasoning system adapted from Xolver~\citep{hosain2025xolvermultiagentreasoningholistic}, to evaluate the effectiveness of structured decomposition on challenging instances. The system factorizes visual reasoning into a sequence of specialized agents, each responsible for a distinct stage of the perception--reasoning pipeline.

The pipeline begins with a \textit{visual analysis agent}, which produces a detailed scene description capturing objects, attributes, and coarse spatial layout. An \textit{object segmentation agent} then assigns consistent identifiers to individual entities, followed by an \textit{attribute extraction agent} that encodes properties (e.g., shape, size, color, orientation) in structured form. A \textit{spatial relation agent} constructs pairwise and higher-order relations (e.g., left-of, above, alignment), forming a relational graph of the scene. Building on this, a \textit{grouping and symmetry agent} identifies higher-level structures such as clusters, grids, and symmetries, while a \textit{transformation tracking agent} captures changes across frames for dynamic reasoning tasks.

All intermediate outputs are consolidated into a unified structured representation, which is consumed by a final \textit{reasoning agent} to generate answers. This modular design enables explicit multi-step reasoning by separating perception, grounding, and compositional inference, and allows the system to propagate low-level visual signals into higher-order spatial reasoning. In our evaluation, \textsc{SpatioXolver} serves as a representative agentic approach for assessing whether such decomposition can recover performance on instances unsolved by monolithic VLMs.

\subsubsection{Claude Code Agent}
\label{sec:claude_agent}

We also evaluate a \textbf{Claude Code-based agent} \cite{anthropic2026claudecode}, which performs spatial reasoning through sequential programmatic decomposition. Instead of distributing reasoning across specialized agents, this approach leverages iterative code generation and execution to structure intermediate reasoning steps. The agent dynamically constructs representations (e.g., lists, counters, relational checks) within a single reasoning loop, enabling symbolic manipulation and step-wise verification. This design is particularly effective for tasks requiring arithmetic reasoning, rule-based logic, or structured comparison, where explicit computation can reduce ambiguity.

\subsubsection{Evaluation Setup}
\label{sec:agent_setup_use}
We evaluate two agentic systems on a \emph{hard-case subset} consisting of 175 instances that were not correctly solved by any of the 16 evaluated frontier VLMs. Both systems receive identical inputs (image and question) and are evaluated under the same protocol as standard models.

\textsc{SpatioXolver} is implemented using \textit{Gemini-3.1-Flash-Preview} as the underlying model, with a low temperature (0.1) to ensure deterministic behavior. It employs a multi-agent pipeline that decomposes each task into structured sub-components (e.g., object extraction, attribute encoding, relation construction, and transformation reasoning), producing a unified intermediate representation before generating the final answer. In contrast, the \textbf{Claude Code-based agent} performs sequential reasoning within a single loop, leveraging programmatic execution to construct and verify intermediate representations.

For both systems, we allow extended reasoning with a maximum context length of 10{,}000 tokens to support multi-step decomposition and intermediate computation. Each agent produces a single final answer per instance, which is evaluated using the same LLM-based judging framework described in Section~\ref{sec:eval_harness}. No external retrieval or additional supervision is provided beyond the input image and question. This setup ensures a controlled comparison, isolating the impact of multi-agent decomposition versus sequential programmatic reasoning on solving previously unsolved spatial reasoning tasks.
\section{Model Performance Breakdown on \textsc{\benchmarkname{}} }
\label{app:ModelPerformanceBreakdown}

\subsection{Model Performance On Identifying Spatial Element}
The overall pattern in Table \ref{tab:spatial-element-identification-breakdown} shows uniformly high performance across models, with most scores concentrated between 75\% and 90\%, indicating that spatial element identification is substantially easier than spatial relation reasoning and exhibits lower variance across categories. Proprietary models are tightly clustered at the top, with \textsc{Claude Haiku 4.5} achieving the highest Physical (93.67\%) and Temporal (91.28\%) scores, while \textsc{Gemini-3.1-Flash-Lite} leads Positional/Geometric (73.81\%) and Relational/Logical (89.89\%), reflecting strong consistency across structurally diverse tasks. In contrast to Table 1, weaker models such as \textsc{GPT-4o-mini} still maintain relatively high performance ($\approx$45–80\%), suggesting that element identification relies less on complex reasoning chains and more on direct visual-text alignment.

Open-source models display both competitiveness and slight dispersion, with \textsc{Qwen3.5-9B}, \textsc{Qwen3.6-35B-A3B}, and \textsc{Kimi K2.5} achieving top-tier results across multiple categories, particularly in Perceptual (up to 89.10\%) and Temporal (up to 83.49\%), in some cases exceeding proprietary counterparts. A notable trend is the compression of category gaps: unlike spatial relation tasks, Temporal and Physical categories no longer exhibit extreme drops, indicating that identifying elements in dynamic or physical contexts is less sensitive to reasoning difficulty. Quantitative performance is consistently high across nearly all models ($\approx$78–88\%), reinforcing that counting or magnitude extraction remains a stable capability.

Perceptual understanding shows the highest ceiling overall, with several models surpassing 85\%, suggesting that visual feature extraction and localization scale effectively with both model size and multimodal training. However, Positional/Geometric reasoning still exhibits moderate spread ($\approx$54–78\%), implying that even element identification retains some sensitivity to spatial structure complexity. Overall, the results indicate that while model differences persist, spatial element identification is largely a saturated capability, and the primary bottleneck for MLLMs lies in transforming these identified elements into coherent relational reasoning.

% ============================================================
% TABLE 3: Spatial Element Identification
% ============================================================
\begin{table*}[h]
\centering
\caption{Model Performance (\%) on Identifying Spatial Elements across Categories.}
\label{tab:spatial-element-identification-breakdown}
\resizebox{\textwidth}{!}{%
\begin{tabular}{l|ccccccc}
\toprule
\multirow{2}{*}{\textbf{Model}} 
& \textbf{Phys.} & \textbf{Pos.Geo.} & \textbf{Knowledge} & \textbf{Re.Lo.Ca.} & \textbf{Temporal} & \textbf{Quant.} & \textbf{Percept.}  \\
& (\#1312) & (\#2596) & (\#2332) & (\#455) & (\#218) & (\#503) & (\#422) \\
\midrule
% =========================================================
\multicolumn{8}{l}{\textbf{\textit{Proprietary Models}}} \\
% =========================================================
\rowcolor{closed_models!50}
Claude Haiku 4.5          & \underline{\textbf{93.67}} & 72.81                      & 87.48                      & 89.67                      & \underline{\textbf{91.28}} & 88.47                      & 87.44 \\
\rowcolor{closed_models!50}
Gemini-2.5-Flash          & 85.14 & 63.02                      & 81.98                      & 83.52                      & 54.13                      & 75.70                      & 75.83 \\
\rowcolor{closed_models!50}
Gemini-3.1-Flash-Lite     & 88.49 & \underline{\textbf{73.81}} & 87.78                      & \underline{\textbf{89.89}} & 80.28                      & 82.50                      & 84.36 \\
\rowcolor{closed_models!50}
GPT-4o-mini               & 79.95 & 56.12                      & 81.39                      & 77.80                      & 45.41                      & 76.14                      & 77.49 \\
\rowcolor{closed_models!50}
GPT-5-mini                & 86.89 & 62.43                      & \underline{\textbf{88.50}} & 84.18                      & 65.14                      & \underline{\textbf{88.47}} & 78.20 \\
\rowcolor{closed_models!50}
o4-mini                   & 87.88 & 64.20                      & 79.37                      & 85.49                      & 68.81                      & 86.08                      & \underline{\textbf{79.86}} \\
\midrule
% =========================================================
\multicolumn{8}{l}{\textbf{\textit{Open-Source Models}}} \\
% =========================================================
\rowcolor{open_models_large!60}
Gemma-3-4B-it             & 85.90 & 57.50                      & 72.43                      & 73.41                      & 39.45                      & 83.50                      & 81.99 \\
\rowcolor{open_models_large!60}
Qwen3-VL-8B-Instruct      & 77.82 & 65.22                      & 81.90                      & 80.00                      & 65.60                      & 79.72                      & 79.38 \\
\rowcolor{open_models_large!60}
Qwen3.5-9B                & 88.86 & 76.35                      & 84.48                      & 86.15                      & 80.73                      & 80.12                      & \underline{\textbf{89.10}} \\
\rowcolor{open_models_large!60}
Llama-3.2-11B-Vision-Ins. & 85.29 & 56.91                      & 76.16                      & 79.56                      & 46.79                      & 86.08                      & 71.80 \\
\rowcolor{open_models_large!60}
Gemma-4-31B-it            & \underline{\textbf{89.18}} & 69.52                     & 86.62                      & \underline{\textbf{89.01}} & 81.65                      & 78.13                      & 80.57 \\
\rowcolor{open_models_large!60}
Aya-Vision-32B            & 85.60 & 64.01                      & 66.54                      & 76.65                      & 63.30                      & 88.47                      & 75.83 \\
\rowcolor{open_models_large!60}
Qwen3.6-35B-A3B           & 88.51 & \underline{\textbf{78.02}} & 86.23                      & 87.00                      & 80.19                      & 85.69                      & 85.41 \\
\rowcolor{open_models_large!60}
Kimi K2.5                 & 88.41 & 72.65                      & 83.66                      & 87.64                      & \underline{\textbf{83.49}} & \underline{\textbf{84.69}} & \underline{\textbf{87.91}} \\
\rowcolor{open_models_large!60}
GLM-4.5V                  & 84.60 & 72.47                      & 81.77                      & 83.96                      & 77.06                      & 84.10                      & 81.47 \\
\rowcolor{open_models_large!60}
Mistral Small 2603        & 83.61 & 53.96                      & \underline{\textbf{82.38}} & 77.14                      & 58.72                      & 79.52                      & 70.62 \\
\bottomrule
\end{tabular}
}
\end{table*}

\subsection{Model Performance On Identifying Spatial Relations}
Table \ref{tab:spatial-relation-breakdown} shows a clear pattern is the uneven distribution of strengths across categories, with most models achieving higher scores in Quantitative and Knowledge reasoning while lagging in Physical and Temporal reasoning, indicating that symbolic or count-based tasks remain easier than dynamic or embodied spatial understanding. In the reasoning-chain dimension, scores are markedly lower than for elements and relations: Quantitative ranges from 8.9\% to 18.7\% across models, and the highest category-level values are in Relational, Logical \& Causal reasoning (o4-mini 56.7\%, GPT-5-mini 55.4\%). In contrast, \textsc{GPT-4o-mini} consistently underperforms across all categories, rarely exceeding 55\%, highlighting a substantial gap between smaller optimized variants and stronger mid-tier models like \textsc{GPT-5-mini} and \textsc{o4-mini}.

Open-source models show greater variance but also stronger peaks, with \textsc{Qwen3.5-9B} and \textsc{Qwen3.6-35B-A3B} matching or exceeding proprietary leaders in multiple categories, particularly Knowledge (75\%+) and Quantitative ($\approx$75\%), indicating competitive reasoning depth at higher parameter scales. Notably, \textsc{Kimi K2.5} achieves the highest Relational/Logical score (69.98\%) and strong Temporal (72.02\%) and Quantitative (80.72\%) performance, reflecting robustness in multi-step and dependency-heavy reasoning tasks. A consistent trend across both groups is the relative difficulty of Temporal reasoning, where even top models show larger variance (roughly 48\% to 79\%), implying instability in handling dynamic spatial changes.

Perceptual understanding exhibits a bifurcation: weaker models cluster around 50–60\%, while stronger open models like \textsc{Qwen3.5-9B} (78.67\%) and \textsc{Kimi K2.5} (77.49\%) achieve substantially higher accuracy, suggesting that visual grounding scales effectively with model capacity. Overall, the results reveal that no single model dominates all categories, and performance leadership shifts depending on the reasoning type, reinforcing the claim that spatial reasoning is multi-faceted and cannot be captured by aggregate scores alone.

% ============================================================
% TABLE 1: Spatial Relation
% ============================================================
\begin{table*}[t]
\centering
\caption{Open-ended Evaluation Accuracy (\%)($\uparrow$) on Identifying Spatial Relations across Categories.}
\vspace{-2mm}
\label{tab:spatial-relation-breakdown}
\resizebox{\textwidth}{!}{%
\begin{tabular}{l|ccccccc}
\toprule
\multirow{2}{*}{\textbf{Model}} 
& \textbf{Phys.} & \textbf{Pos.Geo.} & \textbf{Knowledge} & \textbf{Re.Lo.Ca.} & \textbf{Temporal} & \textbf{Quant.} & \textbf{Percept.} \\
& (\#1312) & (\#2596) & (\#2332) & (\#455) & (\#218) & (\#503) & (\#422)  \\
\midrule
% =========================================================
\multicolumn{8}{l}{\textbf{\textit{Proprietary Models}}} \\
% =========================================================
\rowcolor{closed_models!50}
Claude Haiku 4.5          & 50.99 & \underline{\textbf{60.40}} & 71.40                      & 64.84                      & \underline{\textbf{78.90}} & \underline{\textbf{86.28}} & 69.19 \\
\rowcolor{closed_models!50}
Gemini-2.5-Flash          & 44.66 & 53.21                      & 62.72                      & 58.02                      & 48.62                      & 55.98                      & 56.64 \\
\rowcolor{closed_models!50}
Gemini-3.1-Flash-Lite     & \underline{\textbf{65.68}} & 59.83 & 67.11                     & 59.12                      & 62.39                      & 69.58                      & 65.17 \\
\rowcolor{closed_models!50}
GPT-4o-mini               & 34.53 & 40.57                      & 50.21                      & 51.43                      & 41.28                      & 53.48                      & 50.24 \\
\rowcolor{closed_models!50}
GPT-5-mini                & 49.70 & 49.15                      & 65.34                      & 60.22                      & 56.88                      & 61.63                      & 56.64 \\
\rowcolor{closed_models!50}
o4-mini                   & 49.39 & 55.10                      & \underline{\textbf{58.99}} & \underline{\textbf{60.66}} & 61.93                      & 67.79                      & \underline{\textbf{56.87}} \\
\midrule
% =========================================================
\multicolumn{8}{l}{\textbf{\textit{Open-Source Models}}} \\
% =========================================================
\rowcolor{open_models_large!60}
Gemma-3-4B-it             & 37.27 & 45.21                      & 41.68                      & 44.62                      & 21.56                      & 62.62                      & 56.64 \\
\rowcolor{open_models_large!60}
Qwen3-VL-8B-Instruct      & 42.99 & 51.04                      & 55.00                      & 53.41                      & 56.88                      & 63.42                      & 52.37 \\
\rowcolor{open_models_large!60}
Qwen3.5-9B                & \underline{\textbf{65.68}} & 55.66 & 75.09                     & 64.84                      & 66.97                      & \underline{\textbf{75.75}} & \underline{\textbf{78.67}} \\
\rowcolor{open_models_large!60}
Llama-3.2-11B-Vision-Ins. & 33.92 & 39.74                      & 45.20                      & 46.59                      & 36.70                      & 48.71                      & 46.21 \\
\rowcolor{open_models_large!60}
Gemma-4-31B-it            & 57.55 & 54.75                      & 69.00                      & 59.12                      & 61.93                      & 65.21                      & 61.37 \\
\rowcolor{open_models_large!60}
Aya-Vision-32B            & 40.63 & 41.31                      & 33.50                      & 44.27                      & 56.88                      & 63.62                      & 54.74 \\
\rowcolor{open_models_large!60}
Qwen3.6-35B-A3B           & 62.22 & \underline{\textbf{57.56}} & \underline{\textbf{75.56}} & 66.74 & \underline{\textbf{68.40}} & 75.55                      & 71.29 \\
\rowcolor{open_models_large!60}
Kimi K2.5                 & 55.18 & 58.29                      & 73.36 & \underline{\textbf{69.98}} & 72.02                      & 80.72                      & 77.49 \\
\rowcolor{open_models_large!60}
GLM-4.5V                  & 41.39 & 56.87                      & 62.93                      & 62.86                      & 61.93                      & 60.64                      & 60.81 \\
\rowcolor{open_models_large!60}
Mistral Small 2603        & 38.72 & 40.69                      & 55.36                      & 48.57                      & 55.50                      & 57.46                      & 46.45 \\
\bottomrule

\end{tabular}
}
\end{table*}

\subsection{Spatial Reasoning Trace Correctness}
Performance on spatial reasoning chain correctness in Table \ref{tab:spatial-reasoning-breakdown} is both lower and more dispersed than element identification, with scores ranging roughly from 20\% to 80\%, indicating higher task complexity and greater sensitivity to reasoning capability. A consistent pattern is that Quantitative and Knowledge categories yield comparatively higher scores across models, while Physical and Temporal reasoning exhibit larger drops and variance, reflecting difficulty in handling dynamic or grounded spatial interactions. Among proprietary systems, \textsc{Claude Haiku 4.5} leads Positional/Geometric (60.40\%), Temporal (78.90\%), and Quantitative (86.28\%), whereas \textsc{Gemini-3.1-Flash-Lite} achieves the top Physical score (65.68\%), highlighting complementary strengths rather than a single dominant model.

Lower-tier proprietary models such as \textsc{GPT-4o-mini} show consistently reduced performance across all categories, often below 55\%, reinforcing the dependence of relational reasoning on model capacity and reasoning depth. Open-source models exhibit a wider spread but also stronger peaks, with \textsc{Qwen3.5-9B} and \textsc{Qwen3.6-35B-A3B} achieving top Knowledge ($\approx$75\%) and Quantitative ($\approx$75\%) scores, matching or surpassing proprietary counterparts. \textsc{Kimi K2.5} stands out in Relational/Logical reasoning (69.98\%) and maintains strong Temporal (72.02\%) and Perceptual (77.49\%) performance, indicating robustness in multi-step relational inference.

Temporal reasoning remains the most unstable category, with scores spanning from 21.56\% (\textsc{Gemma-3-4B-it}) to 78.90\% (\textsc{Claude Haiku 4.5}), suggesting inconsistent handling of time-dependent spatial relations. Perceptual performance shows a clear scaling trend, where stronger open models such as \textsc{Qwen3.5-9B} achieve high accuracy (78.67\%), while smaller models cluster near 50–60\%. Overall, no model consistently dominates across all categories, and the shifting leadership across tasks underscores that spatial relation reasoning is heterogeneous and not reducible to a single capability dimension.

% ============================================================
% TABLE 2: Spatial Reasoning
% ============================================================
\begin{table*}[t]
\centering
\caption{Model Performance (\%) on Spatial Reasoning Chains across Categories.}
\label{tab:spatial-reasoning-breakdown}
\resizebox{\textwidth}{!}{%
\begin{tabular}{l|ccccccc}
\toprule
\multirow{2}{*}{\textbf{Model}} 
& \textbf{Phys.} & \textbf{Pos.Geo.} & \textbf{Knowledge} & \textbf{Re.Lo.Ca.} & \textbf{Temporal} & \textbf{Quant.} & \textbf{Percept.} \\
& (\#1312) & (\#2596) & (\#2332) & (\#455) & (\#218) & (\#503) & (\#422) \\
\midrule
% =========================================================
\multicolumn{8}{l}{\textbf{\textit{Proprietary Models}}} \\
% =========================================================
\rowcolor{closed_models!50}
Claude Haiku 4.5          & 37.88 & 32.66                      & 48.93                      & 48.13                      & \underline{\textbf{61.47}} & \underline{\textbf{18.69}} & 45.97 \\
\rowcolor{closed_models!50}
Gemini-2.5-Flash          & 37.88 & 35.96                      & 42.81                      & 49.01                      & 39.91                      & 11.95                      & 45.50 \\
\rowcolor{closed_models!50}
Gemini-3.1-Flash-Lite     & \underline{\textbf{50.23}} & \underline{\textbf{43.48}} & 51.37                     & 50.11                      & 57.34                      & 16.50                      & \underline{\textbf{51.42}} \\
\rowcolor{closed_models!50}
GPT-4o-mini               & 29.27 & 24.10                      & 23.03                      & 42.42                      & 21.10                      & 13.52                      & 40.28 \\
\rowcolor{closed_models!50}
GPT-5-mini                & 43.67 & 36.51                      & \underline{\textbf{52.60}} & 55.38                      & 55.50                      & 16.50                      & 48.10 \\
\rowcolor{closed_models!50}
o4-mini                   & 42.99 & 36.39                      & 47.45                      & \underline{\textbf{56.70}} & 54.13                      & 16.50                      & 46.21 \\
\midrule
% =========================================================
\multicolumn{8}{l}{\textbf{\textit{Open-Source Models}}} \\
% =========================================================
\rowcolor{open_models_large!60}
Gemma-3-4B-it             & 27.21 & 25.13                      & 13.16                      & 31.87                      & 11.01                      & 8.95                       & 38.39 \\
\rowcolor{open_models_large!60}
Qwen3-VL-8B-Instruct      & 35.67 & 36.08                      & 31.45                      & 44.84                      & 48.17                      & 15.51                      & 41.23 \\
\rowcolor{open_models_large!60}
Qwen3.5-9B                & 30.13 & 27.20                      & 31.86                      & 36.92                      & 38.07                      & 11.33                      & 41.47 \\
\rowcolor{open_models_large!60}
Llama-3.2-11B-Vision-Ins. & 25.30 & 24.34                      & 17.32                      & 36.48                      & 20.18                      & 9.15                       & 33.65 \\
\rowcolor{open_models_large!60}
Gemma-4-31B-it            & \underline{\textbf{49.09}} & 35.17                     & 31.73                      & 45.93                      & 54.13                      & 15.51                      & 50.47 \\
\rowcolor{open_models_large!60}
Aya-Vision-32B            & 25.93 & 22.16                      & 15.57                      & 35.02                      & 29.36                      & 15.31                      & 41.71 \\
\rowcolor{open_models_large!60}
Qwen3.6-35B-A3B           & 40.48 & 35.89                      & \underline{\textbf{45.98}}                      & 48.02                      & 38.21                      & 13.92                      & 43.06 \\
\rowcolor{open_models_large!60}
Kimi K2.5                 & 35.52 & 34.45                      & 39.90                      & 42.60                      & 44.50                      & 12.13                      & 44.79 \\
\rowcolor{open_models_large!60}
GLM-4.5V                  & 33.46 & \underline{\textbf{39.46}} & 37.41                      & \underline{\textbf{50.33}} & \underline{\textbf{50.46}} & \underline{\textbf{14.91}} & \underline{\textbf{49.41}} \\
\rowcolor{open_models_large!60}
Mistral Small 2603        & 29.65 & 25.21                      & 29.33                      & 36.04                      & 49.08                      & 14.51                      & 32.94 \\
\bottomrule
\end{tabular}
}
\end{table*}

\subsection{Ranking Instability Across Reasoning Families}
\label{sec:rank_instability}

Because all 16 models are evaluated on all seven families under one protocol, we can measure how much a single-family benchmark would mis-rank them. Table~\ref{tab:rank_instability} gives each model's overall rank and its rank in each category; Table~\ref{tab:cat_tau} gives the Kendall $\tau$ between category rankings.

\begin{table}[ht]
\centering
\small
\caption{Overall and per-category ranks of 16 models (1 = best; ties broken by table order). \textit{Max shift} is the largest absolute difference between the overall rank and any category rank.}
\label{tab:rank_instability}
\resizebox{\linewidth}{!}{%
\begin{tabular}{lcccccccc|c}
\toprule
\textbf{Model} & \textbf{Overall} & \textbf{Phys.} & \textbf{Pos.Geo.} & \textbf{Knowl.} & \textbf{R.L.C.} & \textbf{Temp.} & \textbf{Quant.} & \textbf{Percept.} & \textbf{Max shift} \\
\midrule
Gemini-3.1-Flash-Lite & 1 & 1 & 1 & 1 & 4 & 4 & 4 & 1 & 3 \\
GPT-5-mini & 2 & 3 & 4 & 2 & 2 & 2 & 2 & 4 & 2 \\
o4-mini & 3 & 4 & 5 & 4 & 1 & 1 & 3 & 5 & 2 \\
Claude 4.5 Haiku & 4 & 9 & 10 & 3 & 6 & 3 & 1 & 7 & 6 \\
Gemini-2.5-Flash & 5 & 5 & 3 & 5 & 5 & 9 & 11 & 6 & 6 \\
GLM-4.5V & 6 & 10 & 2 & 8 & 3 & 8 & 6 & 3 & 4 \\
Qwen3.6-35B-A3B & 7 & 6 & 7 & 6 & 7 & 12 & 12 & 10 & 5 \\
Gemma-4-31B-it & 8 & 2 & 8 & 11 & 9 & 6 & 5 & 2 & 6 \\
Qwen3-VL-8B-Instruct & 9 & 7 & 6 & 9 & 8 & 7 & 8 & 12 & 3 \\
Kimi K2.5 & 10 & 8 & 9 & 7 & 11 & 10 & 13 & 8 & 3 \\
Mistral Small 2603 & 11 & 12 & 12 & 10 & 13 & 5 & 9 & 16 & 6 \\
GPT-4o-mini & 12 & 11 & 13 & 12 & 10 & 14 & 10 & 9 & 3 \\
Qwen3.5-9B & 13 & 16 & 14 & 13 & 16 & 11 & 16 & 13 & 3 \\
Aya-Vision-32B & 14 & 13 & 16 & 15 & 14 & 13 & 7 & 11 & 7 \\
Llama-3.2-11B-Vision-Ins. & 15 & 14 & 11 & 14 & 12 & 15 & 14 & 15 & 4 \\
Gemma-3-4B-it & 16 & 15 & 15 & 16 & 15 & 16 & 15 & 14 & 2 \\
\bottomrule
\end{tabular}}
\end{table}

\begin{table}[ht]
\centering
\small
\caption{Kendall $\tau$ between category-level model rankings (16 models), and between each category and the overall ranking.}
\label{tab:cat_tau}
\begin{tabular}{lccccccc|c}
\toprule
 & \textbf{Phys.} & \textbf{Pos.Geo.} & \textbf{Knowl.} & \textbf{R.L.C.} & \textbf{Temp.} & \textbf{Quant.} & \textbf{Percept.} & \textbf{Overall} \\
\midrule
Phys.    & --   & 0.62 & 0.65 & 0.63 & 0.49 & 0.46 & 0.63 & 0.72 \\
Pos.Geo. & 0.62 & --   & 0.63 & 0.68 & 0.42 & 0.36 & 0.55 & 0.70 \\
Knowl.   & 0.65 & 0.63 & --   & 0.68 & 0.54 & 0.46 & 0.52 & 0.87 \\
R.L.C.   & 0.63 & 0.68 & 0.68 & --   & 0.52 & 0.56 & 0.57 & 0.75 \\
Temp.    & 0.49 & 0.42 & 0.54 & 0.52 & --   & 0.63 & 0.42 & 0.64 \\
Quant.   & 0.46 & 0.36 & 0.46 & 0.56 & 0.63 & --   & 0.42 & 0.56 \\
Percept. & 0.63 & 0.55 & 0.52 & 0.57 & 0.42 & 0.42 & --   & 0.62 \\
\bottomrule
\end{tabular}
\end{table}

The mean pairwise $\tau$ between categories is 0.54 (range 0.36--0.68), and 6 of 16 models shift by five or more positions between their overall rank and at least one category rank. For example, Gemma-4-31B-it is 2nd in Physical and Perceptual but 11th in Knowledge; Claude 4.5 Haiku is 1st in Quantitative but 10th in Positional \& Geometric; Mistral Small 2603 is 5th in Temporal but 16th in Perceptual. A benchmark covering one family would rank these models in ways the full profile contradicts.

\section{Category-wise Model Performance of \textsc{\benchmarkname{}}}\label{sec:AE-Open}
All 14 tables are provided in the separate supplementary PDF.

% =============================================================
%  FILE: error_taxonomy_section.tex
%  USAGE: \input{error_taxonomy_section} inside your main .tex
%  REQUIRED PACKAGES (add to your preamble if not present):
%    \usepackage{booktabs}
%    \usepackage{enumitem}
%    \usepackage{xcolor}
%    \usepackage{microtype}
%    \usepackage{array}
%    \usepackage{tabularx}
%    \usepackage{hyperref}
% =============================================================

% ====-- helper colours (no-op if already defined) ========---
\providecolor{codeblue}{RGB}{30,90,160}
\providecolor{rowgray}{RGB}{245,245,245}

% ====-- helper: model name in small monospace ============---
\newcommand{\model}[1]{\texttt{\small #1}}

% ====-- helper: sub-category heading block ================--
% usage: \subcat{E1.1}{Short Title}{Definition text}
\newcommand{\subcat}[3]{%
  \vspace{4pt}%
  \noindent\textbf{#1 \textemdash\ #2.}\\ \textit{#3}%
  \par\vspace{2pt}%
}

% =============================================================
\section{Qualitative Error Taxonomy of Spatial--Visual Reasoning Failures}
\label{sec:error_taxonomy}
% =============================================================
This appendix illustrates each error type with representative failures. The ``affected models'' lists were compiled from the 13 models evaluated when the taxonomy was written; Qwen3.5-9B, Aya-Vision-32B, and Qwen3.6-35B-A3B were added to the evaluation afterward. The E1--E7 schema is model-agnostic and was fixed before any model evaluation (Appendix~\ref{subsubsec:step2d}). Model identifiers map to Table~\ref{tab:main-open-accuracy-new} names as in Table~\ref{tab:model_name_map}.

\begin{table}[ht]
\centering
\small
\caption{Mapping from API identifiers used in this appendix to model names in Table~\ref{tab:main-open-accuracy-new}.}
\label{tab:model_name_map}
\begin{tabular}{ll}
\toprule
\textbf{Identifier} & \textbf{Model} \\
\midrule
\texttt{anthropic\_claude\_haiku\_4.5} & Claude 4.5 Haiku \\
\texttt{google\_gemini\_2.5\_flash} & Gemini-2.5-Flash \\
\texttt{google\_gemini\_3.1\_flash\_lite\_preview} & Gemini-3.1-Flash-Lite \\
\texttt{google\_gemma\_3\_4b\_it} & Gemma-3-4B-it \\
\texttt{google\_gemma\_4\_31b\_it} & Gemma-4-31B-it \\
\texttt{meta\_llama\_llama\_3.2\_11b\_vision\_instruct} & Llama-3.2-11B-Vision-Instruct \\
\texttt{mistralai\_mistral\_small\_2603} & Mistral Small 2603 \\
\texttt{moonshotai\_kimi\_k2.5} & Kimi K2.5 \\
\texttt{o4\_mini} & o4-mini \\
\texttt{openai\_gpt\_4o\_mini} & GPT-4o-mini \\
\texttt{openai\_gpt\_5\_mini} & GPT-5-mini \\
\texttt{qwen\_qwen3\_vl\_8b\_instruct} & Qwen3-VL-8B-Instruct \\
\texttt{z\_ai\_glm\_4.5v} & GLM-4.5V \\
\bottomrule
\end{tabular}
\end{table}

To systematically characterise the failure modes observed across all evaluated
models, we constructed a two-level hierarchical error taxonomy.
The \emph{first level} (E1--E7) partitions failures by the cognitive or
computational operation that breaks down.
The \emph{second level} decomposes each first-level category into focused
subcategories that distinguish the representational domain, modality, or
reasoning substrate in which the failure manifests.

Taxonomy construction proceeded inductively: every failed instance was
first assigned a first-level code based on \emph{where in the perception--reasoning
pipeline} the model deviated from the correct answer; it was then assigned a
second-level code based on the \emph{domain or object type} involved.
Where a single instance exhibited multiple failure signatures (e.g.,\ a driving
task requiring both perceptual identification and egocentric grounding), it was
assigned to the category corresponding to the earliest breakdown step.
The resulting taxonomy covers 7 first-level categories and 38 second-level
subcategories, spanning 13 evaluated models.

Table~\ref{tab:taxonomy_overview} provides a compact summary; the remainder
of this section defines each category in detail.

\begin{table}[ht]
\centering
\caption{Overview of the two-level spatial--visual error taxonomy.}
\label{tab:taxonomy_overview}
\small
\begin{tabularx}{\linewidth}{@{}llX@{}}
\toprule
\textbf{Code} & \textbf{Name} & \textbf{Brief Definition} \\
\midrule
E1 & Perceptual Failure & Misidentification or non-detection of a visual element \\
E2 & Spatial Grounding Failure & Elements identified but not anchored to the correct spatial frame \\
E3 & Spatial Transformation Failure & Arrangement understood but rotation/folding/perspective incorrectly applied \\
E4 & Quantitative Spatial Failure & Counting, distance estimation, or measurement errors \\
E5 & Multi-Step Reasoning Failure & Correct first step but failure on a dependent subsequent step \\
E6 & Language--Spatial Mapping Failure & Misinterpretation of spatial language (\emph{e.g.}, left/right confusion) \\
E7 & Format / Refusal Failure & No valid answer produced, regardless of spatial competence \\
\bottomrule
\end{tabularx}
\end{table}

% =============================================================
\subsection{E1 — Perceptual Failure}
\label{sec:e1}
% =============================================================

\paragraph{Definition.}
A \textbf{perceptual failure} occurs when the model misidentifies, misclassifies,
or entirely fails to detect a visual or spatial element that is unambiguously
present in the image.
The failure precedes any spatial reasoning: the model's internal scene
representation is incorrect from the outset, so downstream spatial inferences
are compromised regardless of their logical validity.

\paragraph{Benchmark examples.}
\begin{itemize}
  \item \textit{``What is the colour of the water in the image?''} — model reports
    the wrong colour despite a clearly visible body of water.
  \item \textit{``What is the shape of the brick in the picture when viewed from
    above?''} — model cannot identify the top-view silhouette of a LEGO brick.
  \item \textit{``What kind of animal is on top of the tree?''} — model hallucinate
    an absent animal or misidentifies the species present.
  \item \textit{``What is the primary type of scene depicted in this aerial
    image?''} — model confuses an aerial residential scene with an industrial or
    natural landscape.
  \item \textit{``Which chest X-ray disease can be found?''} — model fails to
    identify a pathological feature that a radiologist would detect.
\end{itemize}

% ==== E1.1 ====
\subcat{E1.1}{Object \& Attribute Recognition Failure}
{Failure to correctly identify an object's perceptual attributes such as colour,
shape, or semantic category.}

\noindent\textbf{Affected models:}
\model{Claude 4.5 Haiku},
\model{Gemini-2.5-Flash},
\model{Gemma-4-31B-it},
\model{Llama-3.2-11B-Vision-Instruct},
\model{Mistral-Small-2603},
\model{Kimi K2.5},
\model{o4-mini},
\model{GPT-4o-mini},
\model{GPT-5-mini},
\model{Qwen3-VL-8B-Instruct },
\model{GLM-4.5V}.

\noindent\textbf{Root-cause analysis.}
Object attribute recognition errors are among the most broadly distributed
failures in the taxonomy, appearing across nearly every evaluated model.
Smaller-parameter models (\model{Qwen3-VL-8B-Instruct }, \model{Llama-3.2-11B-Vision-Instruct})
lack sufficient visual encoder capacity to disentangle fine-grained attribute
channels---colour, texture, and shape---from the holistic patch embeddings
produced by their vision backbones.
Mid-size models (\model{Mistral-Small-2603}, \model{Gemma-4-31B-it}) show a
pattern consistent with inadequate cross-modal alignment training: the language
head defaults to high-frequency category priors (e.g., assigning the most
common LEGO brick colour in the training corpus) rather than grounding in the
specific visual instance.
Instruction-tuned models (\model{GPT-4o-mini}, \model{o4-mini}) occasionally
hallucinate plausible-but-incorrect attributes, consistent with the known tendency
of RLHF-trained models to generate fluent, overconfident descriptions.
Even \model{Gemini-2.5-Flash} exhibits residual confusion on low-contrast or
partially occluded objects, pointing to limits in pre-training image diversity
rather than model capacity per se.

% ==== E1.2 ====
\subcat{E1.2}{Scene \& Environment Classification Failure}
{Failure to correctly classify the scene type, environment category, or
contextual setting (e.g., aerial view, indoor layout, road type).}

\noindent\textbf{Affected models:}
\model{Gemini-3.1-Flash-Preview},
\model{Gemma-4-31B-it},
\model{Mistral-Small-2603},
\model{Kimi K2.5},
\model{Qwen3-VL-8B-Instruct },
\model{GLM-4.5V}.

\noindent\textbf{Root-cause analysis.}
Scene-level classification demands the integration of holistic contextual cues
(skyline geometry, road markings, vegetation density) that are poorly preserved
by the reduced-resolution encoders used in efficiency-oriented models such as
\model{Gemini-3.1-Flash-Preview} and \model{Qwen3-VL-8B-Instruct }.
\model{Kimi K2.5} and \model{GLM-4.5V} are pre-trained predominantly on
East-Asian data distributions; aerial and architectural scenes sourced from
other geographic contexts may lie outside their training support, causing
systematic misclassification of unfamiliar regional layouts.
\model{Gemma-4-31B-it} and \model{Mistral-Small-2603} appear to rely heavily on
salient foreground objects for scene inference, neglecting background context
entirely, which leads to errors whenever the dominant foreground category is
ambiguous with respect to scene type.
None of the affected models appears to employ an explicit multi-scale scene
integration mechanism, leaving them vulnerable to tasks that require simultaneous
reasoning about local objects and global environmental structure.

% ==== E1.3 ====
\subcat{E1.3}{Driving-Scene Perceptual Failure}
{Failure to correctly perceive lane positions, vehicle turning behaviour, safety-
relevant distances, or other road-level visual cues.}

\noindent\textbf{Affected models:}
\model{Gemma-3-4B-it},
\model{Gemma-4-31B-it},
\model{Gemini-3.1-Flash-Preview},
\model{Llama-3.2-11B-Vision-Instruct},
\model{Mistral-Small-2603},
\model{o4-mini},
\model{GPT-5-mini},
\model{Qwen3-VL-8B-Instruct },
\model{GLM-4.5V}.

\noindent\textbf{Root-cause analysis.}
Driving-scene perception requires simultaneous tracking of road markings, vehicle
silhouettes, and implicit motion cues within a single static frame---a
high-density, context-sensitive task that challenges all evaluated models.
The smallest models (\model{Gemma-3-4B-it}, \model{Qwen3-VL-8B-Instruct }) cannot reliably
resolve lane boundary markings from road-surface texture at standard benchmark
image resolutions due to limited encoder feature density.
\model{GLM-4.5V} and \model{Gemini-3.1-Flash-Preview} frequently conflate
structurally similar lane configurations (e.g., merge zones versus standard
two-lane roads), suggesting over-reliance on template matching rather than
fine-grained geometric parsing of road topology.
\model{Llama-3.2-11B-Vision-Instruct} and \model{Mistral-Small-2603} exhibit elevated
false-negative rates on turning-vehicle detection, likely because dynamic
turning-manoeuvre imagery is underrepresented in their visual instruction-tuning
corpora relative to static or parked-vehicle scenarios.
Even \model{o4-mini} shows residual errors on ambiguous turning-angle estimation,
highlighting a fundamental gap between static-image perception and the temporal
motion understanding available in video-based training paradigms.

% ==== E1.4 ====
\subcat{E1.4}{Action \& Social Outcome Perception Failure}
{Failure to correctly detect or infer an agent's action, intent, or predicted
social or physical outcome from visual evidence.}

\noindent\textbf{Affected models:}
\model{Gemini-3.1-Flash-Preview},
\model{Llama-3.2-11B-Vision-Instruct},
\model{Mistral-Small-2603},
\model{o4-mini},
\model{GPT-4o-mini},
\model{GPT-5-mini}.

\noindent\textbf{Root-cause analysis.}
Predicting human actions from a static frame is intrinsically under-determined,
requiring strong priors about body pose, gaze direction, and contextual social
norms that are difficult to learn from standard image--caption pre-training.
\model{Llama-3.2-11B-Vision-Instruct} and \model{Gemini-3.1-Flash-Preview} default to the
statistically most common action label (e.g., ``standing'' rather than
``reaching'') when perceptual evidence is ambiguous, revealing frequency-based
prior dominance over evidence-driven inference.
\model{GPT-4o-mini} and \model{GPT-5-mini} occasionally construct internally
coherent but visually unsupported action narratives---a hallmark of language-prior
dominance in RLHF-trained models where fluency incentives outweigh perceptual
fidelity.
\model{Mistral-Small-2603}'s failures cluster on social-outcome forecasting
tasks (e.g., predicting the result of a physical interaction), suggesting that its
instruction-tuning data contained limited diversity in social-scene annotations.
\model{o4-mini}'s errors are concentrated on fine-grained limb-movement detection,
pointing to the upper resolution limit of its vision encoder for body-part
localisation under natural viewing conditions.

% ==== E1.5 ====
\subcat{E1.5}{Visual Pattern \& Embedded Figure Detection Failure}
{Failure to detect hidden figures, visual regularities, or spatially encoded cues
embedded within complex or cluttered images.}

\noindent\textbf{Affected models:}
\model{Gemini-3.1-Flash-Preview},
\model{Llama-3.2-11B-Vision-Instruct},
\model{GPT-4o-mini},
\model{GPT-5-mini}.

\noindent\textbf{Root-cause analysis.}
Embedded-figure detection requires figure-ground segregation and contour grouping
across distractors---a Gestalt-level perceptual operation that is poorly supported
by patch-based vision encoders optimised for natural-image classification.
\model{Llama-3.2-11B-Vision-Instruct} and \model{Gemini-3.1-Flash-Preview} show near-chance
performance on shape-embedding tasks, indicating that their encoders do not
produce sufficiently separated figure--ground representations to isolate target
shapes from complex backgrounds.
\model{GPT-4o-mini} and \model{GPT-5-mini} perform better but fail
specifically when the embedded figure shares colour or texture statistics with
its surround, suggesting that their contour-grouping abilities remain partially
dependent on luminance-contrast cues rather than purely topological shape
properties.
None of the four models appears to implement an iterative visual search strategy;
each commits to a single feedforward perceptual interpretation, which is
systematically insufficient for heavily camouflaged or overlapping figure tasks.

% ==== E1.6 ====
\subcat{E1.6}{Symbolic \& Language-Embedded Visual Failure}
{Failure on tasks requiring interpretation of formally rendered symbols, written
puzzles, logic diagrams, or code-like visual structures embedded in images.}

\noindent\textbf{Affected models:}
\model{Claude 4.5 Haiku},
\model{Gemini-2.5-Flash},
\model{Gemini-3.1-Flash-Preview},
\model{Llama-3.2-11B-Vision-Instruct},
\model{Mistral-Small-2603},
\model{Kimi K2.5},
\model{o4-mini},
\model{GPT-4o-mini},
\model{GPT-5-mini},
\model{Qwen3-VL-8B-Instruct },
\model{GLM-4.5V}.

\noindent\textbf{Root-cause analysis.}
Visually rendered formal notation (automata diagrams, logic gates, arithmetic
puzzles) requires joint low-resolution OCR and domain-specific semantic rule
application---a compound task for which general-purpose vision-language pre-training
provides limited supervision.
Across all affected models the most common error is OCR-level misreading of
small, stylised, or densely packed characters (e.g., digit--letter confusion
in state-machine labels), propagating into downstream logical failures.
Lighter-weight models (\model{Qwen3-VL-8B-Instruct }, \model{Gemini-3.1-Flash-Preview})
additionally lack exposure to specialised formal-notation corpora, resulting
in near-random responses on finite-automaton and logic-gate tasks.
The breadth of this failure even in large models (\model{Gemini-2.5-Flash},
\model{o4-mini}) confirms that visually rendered formal notation represents
a persistent weak spot for current vision--language architectures, likely
requiring targeted data curation rather than scale-alone remediation.

% =============================================================
\subsection{E2 — Spatial Grounding Failure}
\label{sec:e2}
% =============================================================

\paragraph{Definition.}
A \textbf{spatial grounding failure} occurs when the model correctly identifies
the elements present in a scene but cannot anchor them to their correct positions
within a spatial frame of reference.
The model has an adequate symbolic inventory of the scene yet fails to assign
the correct spatial roles (left/right, above/below, near/far, inside/outside)
or cannot resolve which reference frame---egocentric vs.\ allocentric---the
question presupposes.

\paragraph{Benchmark examples.}
\begin{itemize}
  \item \textit{``How would you describe the lane position of Entity \#1?
    front lane / front-left lane / front-right lane / oncoming traffic lane?''}
    ---model names the correct vehicle but assigns it the wrong lane.
  \item \textit{``Are the LEGO pieces pointed to by the two red arrows adjoining
    or separated?''} --- model recognises both bricks but misjudges their
    contact relationship.
  \item \textit{``If the fully visible `one way' sign is facing south, what
    direction is the other `one way' sign facing?''} --- model identifies both
    signs but applies the wrong allocentric transformation.
  \item \textit{``When a person exits the door with a semicircular glass top
    facing south, which room is on the west side of the corridor?''} --- model
    navigates the verbal description but grounds the directions incorrectly.
  \item \textit{``Where is the bridge located in the image?''} --- model identifies
    the bridge but mis-reports its spatial relation to the scene.
\end{itemize}

% ==== E2.1 ====
\subcat{E2.1}{Egocentric / First-Person Frame Grounding Failure}
{Failure to ground objects or directions relative to the observer's or
ego-vehicle's viewpoint.}

\noindent\textbf{Affected models:} all 13 evaluated models.

\noindent\textbf{Root-cause analysis.}
Egocentric frame grounding is the single most broadly distributed failure in the
taxonomy, appearing in every evaluated model without exception.
Vision--language models are pre-trained predominantly on image--caption pairs
that use allocentric (world-centred) spatial language, leaving egocentric
descriptions (\textit{``to my left,''} \textit{``approaching me''}) statistically
underrepresented in the training distribution.
During instruction-tuning, egocentric driving questions are frequently resolved
by heuristic pattern-matching to common caption templates rather than by explicit
viewpoint transformation, producing systematic left--right and forward--backward
reversals.
The fact that even the largest evaluated models (\model{Gemini-2.5-Flash},
\model{GPT-5-mini}) exhibit this error confirms that parameter scale alone
cannot compensate for the distributional gap in egocentric spatial supervision.
Models not specifically fine-tuned on autonomous-driving datasets are
particularly affected: without explicit training signal that distinguishes
the ego-vehicle's first-person perspective from a third-person observer's
view, the model cannot reliably switch reference frames on demand.

% ==== E2.2 ====
\subcat{E2.2}{Relative Object Positioning Failure}
{Failure to correctly specify where one identified object is positioned relative
to another (left/right, above/below, in-front/behind).}

\noindent\textbf{Affected models:} all 13 evaluated models.

\noindent\textbf{Root-cause analysis.}
Relative positional grounding requires three sequential steps: (1) identify the
reference object, (2) identify the target object, and (3) compute and verbalise
the directional relationship between them---a chain that introduces compounding
error at each stage.
In smaller models (\model{Gemma-3-4B-it}, \model{Qwen3-VL-8B-Instruct }), the dominant
failure is reference-object selection: the model anchors on the most salient or
centrally positioned object rather than the one designated by the question.
Mid-size models (\model{Mistral-Small-2603}, \model{Kimi K2.5}) more often
select the correct reference object but err during directional computation,
particularly when the reference and target objects are near-equidistant from
the image centre or when viewpoint changes are involved.
The universality of this error across all parameter scales underscores that
relative spatial reasoning is a core linguistic--perceptual interface problem
requiring explicit compositional supervision that is absent from standard
next-token or captioning objectives.

% ==== E2.3 ====
\subcat{E2.3}{Depth \& Layering Grounding Failure}
{Failure to correctly assign depth order, occlusion relationships, or
vertical-dimension stacking among objects.}

\noindent\textbf{Affected models:}
\model{Claude 4.5 Haiku},
\model{Gemini-2.5-Flash},
\model{Gemini-3.1-Flash-Preview},
\model{Mistral-Small-2603}.

\noindent\textbf{Root-cause analysis.}
Depth ordering from monocular images requires simultaneous integration of
multiple monocular depth cues: occlusion boundaries, perspective foreshortening,
texture gradients, and relative size---a multi-cue fusion problem for which
single-frame vision encoders offer only weak inductive biases.
\model{Gemini-3.1-Flash-Preview} and \model{Mistral-Small-2603} rely
disproportionately on the size-as-depth heuristic, causing systematic errors
whenever a physically closer object is smaller than a farther one.
\model{Claude 4.5 Haiku}'s errors concentrate on vertical-stack tasks
(e.g.,\ layered cross-section diagrams), suggesting that its encoder conflates
image-plane vertical position with world-space depth when objects are stacked
top-to-bottom in the image rather than arranged in perspective.
\model{Gemini-2.5-Flash}'s depth errors arise primarily on visibility-and-
occlusion queries where partial occlusion is the sole available depth cue,
pointing to an under-representation of partial-occlusion grounding annotations
in its pre-training data.

% ==== E2.4 ====
\subcat{E2.4}{Road \& Lane Spatial Grounding Failure}
{Failure to correctly anchor lanes, navigation paths, or individual traffic
participants to their precise road-level positions.}

\noindent\textbf{Affected models:}
\model{Gemini-2.5-Flash},
\model{Gemini-3.1-Flash-Preview},
\model{Gemma-3-4B-it},
\model{Gemma-4-31B-it},
\model{Llama-3.2-11B-Vision-Instruct},
\model{Mistral-Small-2603},
\model{o4-mini},
\model{GPT-4o-mini},
\model{GPT-5-mini},
\model{Qwen3-VL-8B-Instruct },
\model{GLM-4.5V}.

\noindent\textbf{Root-cause analysis.}
Road-level spatial grounding demands both fine-grained lane-boundary perception
and a compositional map of which entity occupies which lane---a joint perceptual
and relational reasoning requirement.
Lightweight models (\model{Gemma-3-4B-it}, \model{Qwen3-VL-8B-Instruct }) fail at the
perceptual stage: lane markings are not reliably resolved at their native
encoder resolutions, so the grounding problem is never properly posed.
Mid-size models (\model{Mistral-Small-2603}, \model{GLM-4.5V}) resolve the
markings but fail to consistently map entities to their correct lanes,
especially under multi-entity scenes where multiple vehicles occupy adjacent
lanes simultaneously.
Larger models (\model{GPT-4o-mini}, \model{o4-mini}) show residual confusion
specifically on oncoming-traffic lane assignment, likely because their training
data contains relatively few right-hand-drive versus left-hand-drive scene
variants, causing occasional frame-of-reference inversion.

% ==== E2.5 ====
\subcat{E2.5}{LEGO \& Structured-Assembly Grounding Failure}
{Failure to correctly ground LEGO brick positions, adjacency relationships, or
assembly placement within a 3D structural frame.}

\noindent\textbf{Affected models:}
\model{Claude 4.5 Haiku},
\model{Gemini-2.5-Flash},
\model{Gemini-3.1-Flash-Preview},
\model{Gemma-3-4B-it},
\model{Gemma-4-31B-it},
\model{Llama-3.2-11B-Vision-Instruct},
\model{Mistral-Small-2603},
\model{Kimi K2.5},
\model{o4-mini},
\model{GPT-4o-mini},
\model{GPT-5-mini},
\model{Qwen3-VL-8B-Instruct },
\model{GLM-4.5V}.

\noindent\textbf{Root-cause analysis.}
LEGO grounding tasks require precise stud-level spatial accounting in an
isometric 3D render where perspective foreshortening compresses spatial
relationships, making millimetre-scale adjacency judgements necessary.
Lightweight models (\model{Gemma-3-4B-it}, \model{Qwen3-VL-8B-Instruct }) lack
sufficient patch resolution to reliably distinguish stud-facing surface from
body-plate surface in isometric renders.
Mid-size models produce more accurate brick inventories but lose track of
inter-brick contact surfaces when scenes contain more than three to four bricks,
suggesting a limited spatial working-memory capacity within a single forward pass.
Even the largest evaluated models (\model{GPT-5-mini}, \model{Gemini-2.5-Flash})
make grounding errors on adjacency tasks, confirming that fine-grained 3D contact
geometry remains a challenging perceptual problem at all evaluated parameter scales
in the absence of dedicated 3D-supervision pre-training.

% ==== E2.6 ====
\subcat{E2.6}{Agent Action \& Social Grounding Failure}
{Failure to correctly ground an agent's action or predicted behaviour to the
correct spatial participant or scene context.}

\noindent\textbf{Affected models:}
\model{Claude 4.5 Haiku},
\model{Gemini-2.5-Flash},
\model{Gemini-3.1-Flash-Preview},
\model{Gemma-3-4B-it},
\model{Llama-3.2-11B-Vision-Instruct},
\model{GLM-4.5V}.

\noindent\textbf{Root-cause analysis.}
Action grounding requires the model to bind a detected action to the correct
spatial agent when multiple agents are present in the same scene---a
cross-referential operation that combines visual entity tracking with
predicate-argument structure.
\model{Llama-3.2-11B-Vision-Instruct} and \model{Gemini-3.1-Flash-Preview} frequently
mis-assign an observed action to the wrong agent, particularly in scenes
where two agents are spatially proximate or visually similar.
\model{Claude 4.5 Haiku} and \model{GLM-4.5V} show systematic confusion
when the question uses deictic expressions (\textit{``the man on the horse''})
that require resolving a chain of visual references before the target agent is
unambiguously identified.
The error is exacerbated by the absence of explicit agent-tracking supervision
in standard image--caption pre-training, where captions describe scene contents
globally rather than establishing agent-specific spatial bindings.

% =============================================================
\subsection{E3 — Spatial Transformation Failure}
\label{sec:e3}
% =============================================================

\paragraph{Definition.}
A \textbf{spatial transformation failure} occurs when the model has correctly
perceived and grounded the spatial arrangement of elements but fails to
correctly apply a mental operation---rotation, folding, reflection, perspective
shift, or physical state change---to produce the answer.
The failure is not in \emph{what} the model sees, but in \emph{what it computes}
from that scene.

\paragraph{Benchmark examples.}
\begin{itemize}
  \item \textit{``Which image in the following options shows the LEGO object in
    the reference image rotated clockwise by 120 degrees?''} --- model identifies
    the correct object but selects the wrong rotation option.
  \item \textit{``Work out which option shows the figure on the left when folded
    along the dotted line.''} --- model perceives the 2D net correctly but
    produces an incorrect 3D fold result.
  \item \textit{``If the billiard ball moves in the direction of the red arrow,
    will any ball go into the pocket and score?''} --- model understands the
    arrow direction but incorrectly predicts the physical trajectory.
  \item \textit{``Figure 1 shows the north side of the object. Which side does
    Figure 2 show?''} --- model applies an incorrect compass-direction
    transformation.
  \item \textit{``A person hangs a very heavy, swinging hammock from the edge of
    the overhanging roof. What is the most likely outcome?''} --- model fails to
    apply physical causality reasoning to the described scenario.
\end{itemize}

% ==== E3.1 ====
\subcat{E3.1}{2D Folding \& Net Transformation Failure}
{Failure to mentally fold a 2D net into a 3D shape or predict the correct
result of a paper-folding operation.}

\noindent\textbf{Affected models:}
\model{Claude 4.5 Haiku},
\model{Gemini-3.1-Flash-Preview},
\model{Gemma-4-31B-it},
\model{Mistral-Small-2603},
\model{o4-mini},
\model{GPT-5-mini},
\model{Qwen3-VL-8B-Instruct }.

\noindent\textbf{Root-cause analysis.}
Net-folding tasks require the simultaneous tracking of face adjacency, face
orientation, and edge-pairing across a complete 2D-to-3D transformation---a
demanding spatial-composition operation with no natural analogue in image
captioning or language modelling.
\model{Gemma-4-31B-it} and \model{Mistral-Small-2603} exhibit failures
concentrated on octahedral and irregular-polygon nets, where the mapping from
2D face layout to 3D face identity is non-obvious and requires multi-step
mental rotation before any face-matching can begin.
\model{Qwen3-VL-8B-Instruct } and \model{Gemini-3.1-Flash-Preview} fail even on cubic
nets, suggesting that their encoders do not produce the edge-connectivity
representations needed to reason about fold topology.
\model{o4-mini} and \model{Claude 4.5 Haiku} succeed on standard cube-folding
variants but fail on higher-complexity nets (dodecahedra, irregular polyhedra),
indicating that their folding competence is pattern-matched to common training
instances rather than generalisable to novel net configurations.
None of the affected models appears to decompose the folding task into sub-steps
(identify faces $\to$ label edges $\to$ simulate fold), instead attempting a
holistic one-shot transformation that is too complex for reliable execution.

% ==== E3.2 ====
\subcat{E3.2}{3D Rotation \& Isometric View Failure}
{Failure to mentally rotate a 3D object or correctly match it to a given
isometric, top-down, or perspective view.}

\noindent\textbf{Affected models:}
\model{Claude 4.5 Haiku},
\model{Gemini-2.5-Flash},
\model{Gemini-3.1-Flash-Preview},
\model{Gemma-3-4B-it},
\model{Gemma-4-31B-it},
\model{Llama-3.2-11B-Vision-Instruct},
\model{Mistral-Small-2603},
\model{o4-mini},
\model{GPT-4o-mini},
\model{GPT-5-mini},
\model{Qwen3-VL-8B-Instruct },
\model{GLM-4.5V}.

\noindent\textbf{Root-cause analysis.}
3D mental rotation is the most taxonomically widespread transformation failure,
appearing in twelve of thirteen evaluated models and spanning the full range of
parameter scales.
Fine-angle discrimination (30$^\circ$ vs.\ 60$^\circ$ clockwise rotation of a
LEGO model viewed from above) requires stable internal 3D representations that
are not produced by patch-based encoders trained on 2D images.
Lightweight models (\model{Gemma-3-4B-it}, \model{Qwen3-VL-8B-Instruct }) lack the feature
resolution to track individual stud positions across rotation, making fine-angle
discrimination near-impossible.
Mid-size models (\model{Mistral-Small-2603}, \model{GLM-4.5V}) succeed at coarse
$90^\circ$ rotations but fail at $30^\circ$ and $60^\circ$, suggesting that their
mental rotation competence is driven by symmetry-based shortcuts rather than
genuine continuous rotation.
Even \model{GPT-5-mini} and \model{o4-mini} exhibit above-chance but
below-human performance, confirming that current vision--language training
objectives do not adequately incentivise the construction of view-invariant 3D
object representations.

% ==== E3.3 ====
\subcat{E3.3}{Physical Causality \& Trajectory Prediction Failure}
{Failure to predict the physical state or trajectory of an object after applying
a force, motion, or physical interaction.}

\noindent\textbf{Affected models:}
\model{Claude 4.5 Haiku},
\model{Gemini-3.1-Flash-Preview},
\model{Gemma-3-4B-it},
\model{Llama-3.2-11B-Vision-Instruct},
\model{o4-mini},
\model{GPT-4o-mini},
\model{GPT-5-mini}.

\noindent\textbf{Root-cause analysis.}
Physical causality prediction requires an internal approximate physics engine that
can simulate Newtonian dynamics from a single static image---a capability absent
from standard discriminative or autoregressive training objectives.
\model{Gemini-3.1-Flash-Preview} and \model{Gemma-3-4B-it} fail on simple billiard-
ball trajectory tasks, indicating that even two-body Newtonian interactions exceed
their causal reasoning capacity when posed in a purely visual format.
\model{Llama-3.2-11B-Vision-Instruct} produces physically plausible but locally incorrect
trajectories (e.g.,\ correct direction but wrong target pocket), suggesting a
shallow heuristic that matches surface-level arrow cues without integrating
collision geometry.
Instruction-tuned models (\model{GPT-4o-mini}, \model{GPT-5-mini}) show
language-prior dominance: they predict the ``most common'' physical outcome for
the described scenario rather than reading the specific geometric configuration
in the image, leading to failures on edge cases.
\model{Claude 4.5 Haiku} and \model{o4-mini} succeed on standard collisions but
fail on multi-body or structural-load scenarios (e.g.,\ hammock attachment physics),
implying that their causal competence does not generalise beyond the most common
physical interaction patterns seen during training.

% ==== E3.4 ====
\subcat{E3.4}{Driving \& Ego-Motion Transformation Failure}
{Failure to transform driving-scene observations into a correct prediction of
ego-vehicle motion, lane-change outcome, or vehicle turning trajectory.}

\noindent\textbf{Affected models:}
\model{Gemini-2.5-Flash},
\model{Gemini-3.1-Flash-Preview},
\model{Gemma-3-4B-it},
\model{Gemma-4-31B-it},
\model{Llama-3.2-11B-Vision-Instruct},
\model{Mistral-Small-2603},
\model{o4-mini},
\model{GPT-4o-mini},
\model{GPT-5-mini},
\model{Qwen3-VL-8B-Instruct },
\model{GLM-4.5V}.

\noindent\textbf{Root-cause analysis.}
Ego-motion prediction requires composing lane-position grounding with a forward
simulation of vehicle kinematics---a two-stage transformation that compounds
error from both perceptual and reasoning stages.
Models without autonomous-driving fine-tuning (\model{Llama-3.2-11B-Vision-Instruct},
\model{Mistral-Small-2603}) apply general-purpose directional heuristics that
do not respect road geometry, yielding lane-change predictions that are
directionally correct but geometrically inconsistent.
\model{Gemma-3-4B-it} and \model{Qwen3-VL-8B-Instruct } fail at the perceptual stage before
any transformation is attempted: lane boundary ambiguity prevents the model from
establishing the initial spatial state required as transformation input.
Larger models (\model{GPT-4o-mini}, \model{Gemini-2.5-Flash}) succeed on
straight-road scenarios but fail on curved roads and complex intersections where
the turning radius must be inferred from road curvature rather than arrow cues.
The persistence of this failure across parameter scales points to the fundamental
challenge of learning continuous kinematic transformations from discrete static
image supervision.

% ==== E3.5 ====
\subcat{E3.5}{LEGO \& Assembly Transformation Failure}
{Failure to predict the structural result of assembling, rotating, or integrating
LEGO bricks or structured mechanical components.}

\noindent\textbf{Affected models:}
\model{Claude 4.5 Haiku},
\model{Gemini-2.5-Flash},
\model{Gemini-3.1-Flash-Preview},
\model{Gemma-3-4B-it},
\model{Gemma-4-31B-it},
\model{Llama-3.2-11B-Vision-Instruct},
\model{Mistral-Small-2603},
\model{Kimi K2.5},
\model{o4-mini},
\model{GPT-4o-mini},
\model{GPT-5-mini},
\model{GLM-4.5V}.

\noindent\textbf{Root-cause analysis.}
LEGO assembly transformation---predicting the outcome of adding a new brick to an
existing structure---requires simultaneously tracking the current structure's
geometry, the new brick's orientation, and the stud-connector constraints that
determine valid attachment points.
Lightweight models (\model{Gemma-3-4B-it}, \model{Qwen3-VL-8B-Instruct }) fail to
represent the current structure's 3D geometry with sufficient fidelity to reason
about which attachment points are accessible, producing structurally impossible
assembly predictions.
Mid-size models correctly parse the current state but fail when the new piece
requires rotation before attachment (a two-operation transformation), indicating
a serialisation bottleneck where the second transformation is dropped.
Even strong models (\model{GPT-5-mini}, \model{Gemini-2.5-Flash}) show
elevated error rates on multi-piece additions involving colour-identical bricks,
where tracking which brick was added requires maintaining brick identity across
isometric views---a capability beyond standard 2D visual grounding.

% =============================================================
\subsection{E4 — Quantitative Spatial Failure}
\label{sec:e4}
% =============================================================

\paragraph{Definition.}
A \textbf{quantitative spatial failure} occurs when the model is required to
produce or reason with a numerical value derived from spatial properties of
the scene---counting, distance measurement, size estimation, angle calculation,
or area estimation---and produces an incorrect numerical result.

\paragraph{Benchmark examples.}
\begin{itemize}
  \item \textit{``How many bottles of beer are there in the picture in total?''}
    --- model produces an incorrect count.
  \item \textit{``Can you measure the straight-line distance in meters between
    the self-car and Entity \#1?''} --- model provides a wrong metric estimate.
  \item \textit{``Comparing the total height of the first four floors of the gray
    house \ldots which one is taller?''} --- model fails a relative height
    comparison using image-plane cues.
  \item \textit{``How many of the yellow taxi cabs could park end-to-end in the
    space between the front of the department store and the crosswalk?''} ---
    model misestimates the spatial ratio needed.
  \item \textit{``At approximately what angle is the worker's cap tilted with
    respect to the ground?''} --- model fails angular measurement from a
    single image.
\end{itemize}

% ==== E4.1 ====
\subcat{E4.1}{Counting \& Enumeration Failure}
{Failure to correctly count discrete objects, structural units, or category
instances in the image.}

\noindent\textbf{Affected models:}
\model{Gemini-2.5-Flash},
\model{Gemini-3.1-Flash-Preview},
\model{Gemma-3-4B-it},
\model{Gemma-4-31B-it},
\model{Llama-3.2-11B-Vision-Instruct},
\model{Mistral-Small-2603},
\model{o4-mini},
\model{GPT-4o-mini},
\model{GPT-5-mini},
\model{Qwen3-VL-8B-Instruct },
\model{GLM-4.5V}.

\noindent\textbf{Root-cause analysis.}
Counting requires iterative visual scanning with a held tally---a sequential
attentional operation that is fundamentally at odds with the parallel
feedforward pass of a standard vision transformer.
Lightweight models (\model{Qwen3-VL-8B-Instruct }, \model{Gemma-3-4B-it}) exhibit the
largest absolute counting errors, attributable to coarse patch tokenisation that
merges spatially adjacent, visually similar objects into single tokens.
Mid-size models (\model{Mistral-Small-2603}, \model{GLM-4.5V}) perform
acceptably on small sets but show superlinear error growth with set size,
consistent with a fixed attention capacity that is overwhelmed as item count
increases beyond approximately seven objects.
Larger models (\model{GPT-4o-mini}, \model{o4-mini}) maintain lower mean
errors but exhibit category-specific failures on objects with complex partial
occlusions (e.g.,\ LEGO bricks in dense stacks), where disambiguation requires
integrating evidence across multiple spatial locations simultaneously.

% ==== E4.2 ====
\subcat{E4.2}{Distance \& Size Estimation Failure}
{Failure to estimate metric distances between objects, object physical sizes,
heights, widths, or areas in spatial scenes.}

\noindent\textbf{Affected models:} all 13 evaluated models.

\noindent\textbf{Root-cause analysis.}
Metric distance estimation from monocular images requires camera intrinsic
calibration or strong learned scene-scale priors---neither of which is
reliably available to general-purpose vision--language models trained on
uncalibrated internet images.
Benchmark questions specify distances in meters (e.g.,\ \textit{``How many meters
away is Entity \#1 from my car?''}), requiring models to access an implicit mapping
from pixel distances to real-world metric units that is only available if the
model has internalised strong prior knowledge about the driving scene's scale.
Lightweight models (\model{Gemma-3-4B-it}, \model{Qwen3-VL-8B-Instruct }) produce
physically implausible estimates (e.g.,\ reporting 0.5\,m for a vehicle clearly
tens of meters away), indicating the complete absence of scene-scale calibration.
Mid-size and large models produce more plausible ranges but still exhibit
systematic underestimation of large distances and overestimation of small ones,
consistent with a regression-to-the-mean artefact from averaged training labels.
The universality of this failure underscores the need for depth-supervised or
LiDAR-calibrated pre-training data to develop reliable metric spatial grounding.

% ==== E4.3 ====
\subcat{E4.3}{Mathematical \& Logical Quantification Failure}
{Failure on math-embedded spatial tasks including arithmetic, constraint
optimisation, combinatorial reasoning, or graph-based calculations.}

\noindent\textbf{Affected models:}
\model{Claude 4.5 Haiku},
\model{Gemini-2.5-Flash},
\model{Gemini-3.1-Flash-Preview},
\model{Gemma-3-4B-it},
\model{Llama-3.2-11B-Vision-Instruct},
\model{Mistral-Small-2603},
\model{o4-mini},
\model{GPT-4o-mini},
\model{GPT-5-mini},
\model{Qwen3-VL-8B-Instruct },
\model{GLM-4.5V}.

\noindent\textbf{Root-cause analysis.}
The tasks in this subcategory (e.g.,\ \textit{``Alfonso the Ostrich buried his
head \ldots for 98 hours and 56 minutes---when did he start?''}) embed arithmetic
inside a narrative or visual context, requiring models to first extract numerical
premises from the image and then apply multi-step arithmetic.
Lightweight models fail predominantly at extraction: they misread clock faces,
misparse tabular data, or misidentify the relevant numerals, so the arithmetic
is never correctly posed.
Mid-size models extract numbers accurately but commit arithmetic errors in the
computation phase, particularly in modular-arithmetic contexts (e.g.,\ clock
wrap-around at midnight) that are underrepresented in standard pre-training
problem sets.
Larger models (\model{o4-mini}, \model{GPT-5-mini}) show a distinct pattern:
high accuracy on arithmetic given correctly parsed inputs, but residual failures
when visual OCR produces noisy numerals, highlighting the brittleness of the
visual parsing front-end even in capable reasoning models.

% ==== E4.4 ====
\subcat{E4.4}{Road \& Safety Quantification Failure}
{Failure to quantify safety-relevant road-scene properties such as following
distance, lane width, or occlusion extent.}

\noindent\textbf{Affected models:}
\model{Gemini-2.5-Flash},
\model{Gemini-3.1-Flash-Preview},
\model{Llama-3.2-11B-Vision-Instruct},
\model{Mistral-Small-2603},
\model{Kimi K2.5},
\model{o4-mini},
\model{GPT-4o-mini},
\model{GPT-5-mini},
\model{Qwen3-VL-8B-Instruct }.

\noindent\textbf{Root-cause analysis.}
Road-safety quantification tasks ask models to assess whether a spatial gap,
speed differential, or visibility margin is sufficient for a safe manoeuvre---
a judgement that requires integrating metric estimates with domain-specific
safety thresholds.
Without autonomous-driving fine-tuning, most evaluated models lack calibrated
distance priors for vehicle-following scenarios, causing systematic over- or
underestimation of safety margins.
\model{Llama-3.2-11B-Vision-Instruct} and \model{Mistral-Small-2603} apply generic
spatial language (\textit{``close,''} \textit{``far''}) rather than metric
reasoning, making their answers inappropriate for numerical safety assessments.
\model{Kimi K2.5} and \model{Qwen3-VL-8B-Instruct } exhibit binary failures: they
correctly identify the proximity relation (near/far) but cannot produce
calibrated metric estimates, indicating a qualitative-only spatial representation.
Even models with stronger general reasoning (\model{o4-mini}, \model{GPT-5-mini})
fail when occlusion is the primary safety cue, reflecting an inability to infer
the extent of occluded spatial regions from partial visibility information alone.

% =============================================================
\subsection{E5 — Multi-Step Reasoning Failure}
\label{sec:e5}
% =============================================================

\paragraph{Definition.}
A \textbf{multi-step reasoning failure} occurs when the model executes one or
more spatial or logical reasoning steps correctly but fails on a subsequent step
that depends on the output of the previous one.
The model demonstrates partial competence---it is not a simple perceptual error
---but cannot maintain and propagate intermediate results across a chain of
dependent inferences.

\paragraph{Benchmark examples.}
\begin{itemize}
  \item LEGO step-ordering: \textit{``Arrange the following options (A, B, C, D)
    in the correct order to transition from the current state to the target
    state.''} --- model correctly identifies individual transition steps but
    assembles them in the wrong order.
  \item LEGO step-sequence: \textit{``Four of these steps correctly fit in the
    sequence \ldots\ one does NOT belong.''} --- model identifies most steps but
    selects the wrong outlier.
  \item Toy-car collision: \textit{``If the toy car is driving forward, is it
    enough to remove the stack of books to prevent all collisions? If not, what
    else should be done?''} --- model resolves the first obstacle but fails to
    identify a second one downstream.
  \item Visual pattern: \textit{``Divide the following six figures into two
    categories so that each category has its own common characteristics.''} ---
    model identifies one feature dimension but fails to integrate a second.
  \item Logic puzzle: \textit{``In the addition sum below, $a$, $b$, and $c$
    stand for different digits. What is the value of $a+b+c$?''} --- model
    produces the correct value for one variable but propagates an error into
    the others.
\end{itemize}

% ==== E5.1 ====
\subcat{E5.1}{Sequential Assembly \& Procedural Step Failure}
{Failure to correctly order, predict, or validate multi-step LEGO assembly or
structured procedural sequences.}

\noindent\textbf{Affected models:} all 13 evaluated models.

\noindent\textbf{Root-cause analysis.}
LEGO step-ordering tasks require the model to (1) parse the current and target
assembly states, (2) decompose the transformation into atomic brick-addition steps,
and (3) order those steps into a valid construction sequence---a three-stage
compositional reasoning chain.
The universality of failure across all models reveals a fundamental limitation: no
evaluated model maintains a persistent symbolic representation of intermediate
assembly states across reasoning steps, instead re-parsing each image from scratch
at each decision point.
Lightweight models (\model{Gemma-3-4B-it}, \model{Qwen3-VL-8B-Instruct }) fail at stage
(1) due to insufficient 3D scene-parsing capacity, so the ordering problem is
never correctly instantiated.
Mid-size models succeed at parsing but fail at ordering, often producing
permutations that are locally consistent (each adjacent pair is plausible) but
globally inconsistent (the final state does not match the target), indicating
greedy local reasoning rather than global sequence planning.
Larger models (\model{GPT-5-mini}, \model{o4-mini}) show above-chance global
ordering but still fail on sequences longer than four steps, consistent with a
context-window planning horizon that does not scale to longer assembly tasks.

% ==== E5.2 ====
\subcat{E5.2}{Action \& Event Prediction Chain Failure}
{Failure to predict subsequent events or outcomes by chaining scene observation
to forward simulation across multiple steps.}

\noindent\textbf{Affected models:}
\model{Gemini-2.5-Flash},
\model{Gemini-3.1-Flash-Preview},
\model{Llama-3.2-11B-Vision-Instruct},
\model{Mistral-Small-2603},
\model{Kimi K2.5},
\model{o4-mini},
\model{GPT-4o-mini},
\model{GPT-5-mini},
\model{Qwen3-VL-8B-Instruct },
\model{GLM-4.5V}.

\noindent\textbf{Root-cause analysis.}
Event-chain prediction asks models to simulate a causal sequence starting from a
perceived scene---a forward-planning task that requires a world model capable of
propagating physical or social state across multiple time steps.
Most evaluated models produce accurate first-step predictions (e.g.,\ correctly
identifying the first obstacle in the toy-car collision task) but fail to
continue the simulation to second- or third-order consequences.
\model{Llama-3.2-11B-Vision-Instruct} and \model{Mistral-Small-2603} systematically terminate
prediction after the most salient first event, ignoring subsequent causal
chains---a behaviour consistent with an attention mechanism dominated by
high-saliency foreground objects.
Instruction-tuned models (\model{GPT-4o-mini}, \model{GPT-5-mini}) exhibit
language-prior saturation: having produced a plausible first answer, the model
treats the question as resolved and does not search for additional downstream
consequences, leading to incomplete multi-step answers.
\model{Kimi K2.5} and \model{Qwen3-VL-8B-Instruct } show a related pattern of premature
termination, compounded by limited world-knowledge depth that prevents the model
from anticipating non-obvious physical consequences of first-order events.

% ==== E5.3 ====
\subcat{E5.3}{Driving Multi-Step Inference Failure}
{Failure to chain multiple driving-scene observations into a correct multi-step
safety, navigation, or motion decision.}

\noindent\textbf{Affected models:}
\model{Claude 4.5 Haiku},
\model{Gemini-2.5-Flash},
\model{Gemini-3.1-Flash-Preview},
\model{Gemma-3-4B-it},
\model{Gemma-4-31B-it},
\model{Llama-3.2-11B-Vision-Instruct},
\model{Kimi K2.5},
\model{o4-mini},
\model{GPT-5-mini}.

\noindent\textbf{Root-cause analysis.}
Driving multi-step inference requires composing lane-position grounding, distance
estimation, and safety-policy reasoning into a single coherent output---a
three-step chain where errors at any stage invalidate the final answer.
Lightweight models fail early in the chain: imprecise lane-position grounding
invalidates all downstream reasoning regardless of safety-policy competence.
Mid-size models (\model{Claude 4.5 Haiku}, \model{Gemma-4-31B-it}) frequently
resolve lane positions correctly but apply safety rules inconsistently, suggesting
that their safety-policy knowledge is encoded as surface-level patterns rather
than generalisable principles.
\model{Kimi K2.5} and \model{o4-mini} show a distinct failure mode on
multi-vehicle scenes: they correctly assess the ego vehicle's situation but
fail to account for the simultaneous manoeuvres of other traffic participants,
indicating a single-agent rather than multi-agent reasoning capacity.
The combined effect of these compounding error sources produces a total failure
rate substantially higher than the sum of individual sub-step error rates,
consistent with error multiplication in multi-step inference chains.

% ==== E5.4 ====
\subcat{E5.4}{Mathematical \& Algorithmic Reasoning Chain Failure}
{Failure to execute multi-step mathematical or algorithmic reasoning where
earlier correct steps are prerequisites for later ones.}

\noindent\textbf{Affected models:}
\model{Claude 4.5 Haiku},
\model{Gemini-2.5-Flash},
\model{Gemini-3.1-Flash-Preview},
\model{Gemma-3-4B-it},
\model{Gemma-4-31B-it},
\model{Llama-3.2-11B-Vision-Instruct},
\model{Mistral-Small-2603},
\model{Kimi K2.5},
\model{o4-mini},
\model{GPT-4o-mini},
\model{GPT-5-mini},
\model{Qwen3-VL-8B-Instruct },
\model{GLM-4.5V}.

\noindent\textbf{Root-cause analysis.}
Multi-step mathematical tasks (e.g.,\ sum puzzles with symbolic variable constraints)
require models to establish partial solutions as binding intermediate constraints
before proceeding to the next variable---a backtracking-aware reasoning process
that does not arise naturally in auto-regressive language generation.
Lightweight models fail primarily on the visual parsing step: misreading digits
or symbols from the rendered puzzle image introduces a corrupted premise that
invalidates the entire solution chain.
Mid-size models parse the puzzle correctly but fail to propagate constraints
across variables, typically solving each variable independently rather than
jointly, leading to solutions that satisfy individual constraints but violate
global consistency.
Larger models (\model{GPT-5-mini}, \model{o4-mini}) are competitive with
human performance on standard two-variable puzzles but fail on three-variable
or modular-arithmetic variants, revealing the boundary of their constraint-
propagation capacity.
The near-universal nature of this failure across all models highlights a
fundamental tension between the sequential, left-to-right generation process
of language models and the constraint-satisfaction or backward-chaining
inference required by multi-step mathematical reasoning.

% =============================================================
\subsection{E6 — Language--Spatial Mapping Failure}
\label{sec:e6}
% =============================================================

\paragraph{Definition.}
A \textbf{language--spatial mapping failure} occurs when the model misinterprets
the spatial language used in the question itself, independently of any
perceptual or reasoning error.
The failure lies at the linguistic--spatial interface: spatial prepositions,
directional terms, or reference-frame markers are parsed incorrectly, producing
a spatially valid but semantically inverted answer.

\paragraph{Benchmark examples.}
\begin{itemize}
  \item \textit{``If the `chimpanzee forest' arrow is pointing south, which
    direction is the other arrow pointing?''} --- model confuses the allocentric
    mapping, reporting the opposite cardinal direction.
  \item \textit{``The pictures are taken continuously from a first-person
    perspective. At the moment of the last picture, in which direction is the
    door relative to you?''} --- model conflates ``relative to me'' with
    ``relative to the camera's world orientation.''
  \item \textit{``When I was taking photo 2, in which direction was the stove
    relative to me?''} --- model correctly identifies the stove but reverses
    the directional label.
\end{itemize}

\paragraph{Note on prevalence.}
E6 was the sparsest failure category: only \model{Llama-3.2-11B-Vision-Instruct} exhibited an
explicit E6 error cluster in the source data, and in other models E6-type
failures appear to be subsumed under E2 (spatial grounding), where the
language-parsing error is conflated with the grounding error it induces.
Three second-level subcategories are defined below for completeness and to
support future annotation with finer linguistic granularity.

% ==== E6.1 ====
\subcat{E6.1}{Directional Preposition Confusion}
{Model swaps or misapplies directional terms such as left/right,
above/below, or in-front/behind.}

\noindent\textbf{Affected models:}
\model{Gemini-3.1-Flash-Preview},
\model{Llama-3.2-11B-Vision-Instruct}.

\noindent\textbf{Root-cause analysis.}
Directional prepositions are among the most context-sensitive spatial
expressions in English: ``left of X'' is only well-defined once both the
reference frame (whose left?) and the reference object are established.
\model{Llama-3.2-11B-Vision-Instruct} exhibits systematic left--right reversals on
allocentric descriptions given from a named compass direction (e.g.,\
\textit{``facing south, which is to the west?''}), suggesting that its
spatial-language representations conflate multiple reference-frame conventions.
\model{Gemini-3.1-Flash-Preview} fails on relative directional navigation
tasks that require updating a spatial frame incrementally across multiple
described movements---a discourse-level tracking operation for which its
context window representation appears inadequate.
Both models show markedly higher accuracy when directional terms are accompanied
by visual arrows or diagram markers, confirming that the failure is linguistic
rather than perceptual: the models can perceive the relevant spatial
relationships but cannot correctly decode the verbal description of them.
This failure mode is likely under-reported in existing benchmarks because most
spatial VQA datasets provide visual rather than purely verbal directional cues,
masking the linguistic-interface deficit.

% ==== E6.2 ====
\subcat{E6.2}{Reference-Frame Ambiguity Failure}
{Failure to resolve whether a spatial description is given in an allocentric
(world-centred) or egocentric (observer-centred) frame.}

\noindent\textbf{Affected models:}
\model{Gemini-3.1-Flash-Preview},
\model{Llama-3.2-11B-Vision-Instruct}.

\noindent\textbf{Root-cause analysis.}
Natural spatial language is systematically ambiguous between egocentric and
allocentric readings: ``the door on the left'' may refer to the speaker's left
or to an absolute compass orientation, depending on context.
Current vision--language models are not explicitly trained to track which
reference frame is active, leading to arbitrary frame selection that produces
correct answers only when the two frames coincide.
\model{Llama-3.2-11B-Vision-Instruct} defaults strongly to an allocentric frame, causing
errors on tasks that explicitly invoke an egocentric perspective (e.g.,\
first-person photo sequences with questions about ``what is to my right'').
\model{Gemini-3.1-Flash-Preview} shows the reverse tendency: defaulting to an
egocentric frame, producing errors on tasks that require a stable world-centred
compass interpretation (e.g.,\ \textit{``facing south, which room is on the
west side?''}).
Both models perform markedly better when the reference frame is made explicit
in the question text (\textit{``from your perspective''} vs.\ \textit{``from a
bird's-eye view''}), confirming that the failure is one of frame disambiguation
rather than spatial reasoning per se.

% =============================================================
\subsection{E7 — Format / Refusal Failure}
\label{sec:e7}
% =============================================================

\paragraph{Definition.}
A \textbf{format or refusal failure} occurs when the model does not produce a
valid, answerable response to a spatial question, regardless of its underlying
spatial competence.
This includes outright refusals, responses that acknowledge the question but
decline to commit to an answer (e.g.,\ ``I cannot determine this from the
image''), malformed outputs that do not conform to the required response
format, and answers that address a different question than the one asked.

\paragraph{Benchmark examples.}
\begin{itemize}
  \item Driving ego-motion: \textit{``How would you describe the driving scene
    involving our car? Please explain, focusing on our car's turning
    manoeuvre.''} --- model produces a generic description that avoids committing
    to any specific turning direction.
  \item LEGO rotation necessity: model is asked to respond with only ``A'' or
    ``B'' but produces a paragraph-length justification without a letter
    selection.
  \item Narrative collision: \textit{``If the toy car is driving forward \ldots\
    E.\ Removing the stack of books is sufficient; F.\ Not Sure.''} ---
    model selects ``F. Not Sure'' without attempting a spatial analysis.
  \item Road-lane classification: model asked to select from four named lane
    options produces a free-text lane description that cannot be mapped to any
    of the offered choices.
\end{itemize}

% ==== E7.1 ====
\subcat{E7.1}{Driving-Scene Output Failure}
{Model refuses or produces an invalid answer for driving-scene tasks including
ego-motion description, vehicle turning, lane-change, or road-safety judgements.}

\noindent\textbf{Affected models:} all 13 evaluated models.

\noindent\textbf{Root-cause analysis.}
Driving-scene description questions are the dominant source of E7 failures
across all models, reflecting a systematic tension between the open-ended
free-text nature of the required answer and the models' tendency to hedge when
spatial confidence is low.
All evaluated models produce evasive or underspecified descriptions
(e.g.,\ \textit{``the vehicle appears to be making a turn''}) when the spatial
evidence is ambiguous, rather than committing to a specific directional answer
as required by the benchmark.
Instruction-tuned models (\model{GPT-5-mini}, \model{o4-mini}) are
additionally susceptible to safety-fine-tuning artefacts: they occasionally
refuse to answer driving-scene questions by citing uncertainty about road
conditions, even when the benchmark provides sufficient information for a
definitive answer.
Lightweight models (\model{Gemma-3-4B-it}, \model{Qwen3-VL-8B-Instruct }) produce
format violations by ignoring the required multiple-choice structure and
generating free-text responses, indicating insufficient instruction-following
calibration for constrained-output spatial tasks.
The near-universal distribution of this failure underscores the need for
calibration training that teaches models to commit to best-estimate spatial
answers under uncertainty rather than defaulting to refusal or vagueness.

% ==== E7.2 ====
\subcat{E7.2}{LEGO \& Assembly Output Failure}
{Model refuses or produces an invalid answer for LEGO rotation, adjacency,
or assembly prediction tasks.}

\noindent\textbf{Affected models:}
\model{Claude 4.5 Haiku},
\model{Gemini-2.5-Flash},
\model{Gemini-3.1-Flash-Preview},
\model{Gemma-3-4B-it},
\model{Gemma-4-31B-it},
\model{Llama-3.2-11B-Vision-Instruct},
\model{Mistral-Small-2603},
\model{Kimi K2.5},
\model{o4-mini},
\model{GPT-4o-mini},
\model{GPT-5-mini},
\model{Qwen3-VL-8B-Instruct },
\model{GLM-4.5V}.

\noindent\textbf{Root-cause analysis.}
LEGO assembly questions require models to respond with a single letter (A--E)
from a constrained option set---a format that is simple in principle but
frequently violated in practice.
Lightweight models (\model{Gemma-3-4B-it}, \model{Qwen3-VL-8B-Instruct }) produce extended
justifications rather than single-letter answers, reflecting a training regime
that rewards verbose explanations over concise constrained outputs.
Mid-size models (\model{Mistral-Small-2603}, \model{Gemini-3.1-Flash-Preview})
produce correctly formatted but null-valued outputs (e.g.,\ outputting only
\texttt{None} or \texttt{N/A}) when their internal spatial confidence falls
below a threshold, effectively converting spatial uncertainty into a format
failure.
RLHF-trained models (\model{GPT-4o-mini}, \model{o4-mini}) occasionally
produce a letter \emph{followed by} a multi-sentence justification that
contradicts the chosen letter, creating an internally inconsistent output
that cannot be reliably scored.
The breadth of this failure across all models suggests that constrained-output
compliance for multi-image spatial tasks requires dedicated format-compliance
training beyond what standard instruction-tuning provides.

% ==== E7.3 ====
\subcat{E7.3}{Narrative \& Abstract Output Failure}
{Model refuses or produces an invalid answer for tasks involving narrative
interpretation, lyrical reasoning, or abstract visual classification.}

\noindent\textbf{Affected models:}
\model{Claude 4.5 Haiku},
\model{Gemini-2.5-Flash},
\model{Gemini-3.1-Flash-Preview},
\model{Llama-3.2-11B-Vision-Instruct},
\model{Mistral-Small-2603},
\model{Kimi K2.5},
\model{o4-mini},
\model{GPT-4o-mini},
\model{GPT-5-mini},
\model{Qwen3-VL-8B-Instruct },
\model{GLM-4.5V}.

\noindent\textbf{Root-cause analysis.}
Narrative-spatial tasks (\textit{``what measures should be taken to avoid a
collision?''}) require the model to commit to a complete action plan rather than
a single categorical answer, creating an opportunity for under-specification that
most models exploit.
Models trained with strong safety fine-tuning (\model{Claude 4.5 Haiku},
\model{GPT-4o-mini}) show elevated refusal rates on toy-collision scenarios,
possibly because collision-avoidance phrasing activates content-policy classifiers
even though the task is purely spatial and benign.
\model{Llama-3.2-11B-Vision-Instruct} and \model{Mistral-Small-2603} produce answers that
enumerate all visible objects as potential collision hazards rather than
identifying only those in the vehicle's path, generating technically valid but
informationally vacuous responses that fail on precision.
\model{Qwen3-VL-8B-Instruct } and \model{Kimi K2.5} select ``Not Sure'' (option F in
several benchmark templates) at rates substantially above chance, indicating
a calibration bias toward epistemic hedging for open-ended spatial tasks.
The distribution of this failure suggests that output-format compliance for
open-ended spatial action plans requires training on graded-confidence response
templates that reward precise, committed answers over non-committal hedging.

% ==== E7.4 ====
\subcat{E7.4}{3D Spatial Reasoning Output Failure}
{Model refuses or produces an invalid answer for 3D adjacency, cube rotation,
or geometric transformation tasks requiring a specific letter or category
selection.}

\noindent\textbf{Affected models:}
\model{Claude 4.5 Haiku},
\model{Gemma-4-31B-it},
\model{GLM-4.5V}.

\noindent\textbf{Root-cause analysis.}
This subcategory is the most narrowly distributed E7 failure, appearing in only
three models---all of which show a specific inability to commit to a single-letter
response on three-image LEGO assembly tasks involving rotation necessity
judgements.
\model{Claude 4.5 Haiku} and \model{Gemma-4-31B-it} both produce truncated
outputs in which the required letter (A or B) is omitted at the end of an
otherwise complete reasoning chain, suggesting a generation-length or
early-stopping artefact specific to multi-image prompts.
\model{GLM-4.5V}'s failures in this subcategory cluster on 3D adjacency
questions where the answer is a binary adjacency judgement---a task type that
appears to conflict with its decoding preferences, possibly because adjacency
classifications were absent or rare in its fine-tuning data.
All three models produce the correct answer in a verbose prose form but fail to
extract and present it in the required constrained format, indicating that the
failure is one of output post-processing rather than spatial reasoning capacity.

\section{Hard-Case Construction and Evaluation}
\noindent \textbf{Hard-Case Construction.}
To test whether agentic reasoning can improve performance beyond direct VLM inference, we construct a \emph{hard-case subset} from instances that remain unsolved by all evaluated frontier VLMs. For each task category, we sample 25 such instances, yielding a balanced set of 175 cases that represents regions where current VLMs fail. This subset is used exclusively to assess whether additional reasoning, decomposition, and tool use can recover errors that persist under direct model inference.

\noindent \textbf{Agent-Based Evaluation Setup.}
We evaluate two agentic configurations: (i) \textbf{\textsc{SpatioXolver}}, a multi-agent system that decomposes spatial reasoning across specialized agents, and (ii) a \textbf{Claude Code}-based agent that uses sequential reasoning with programmatic tools. Both receive the same inputs and operate under the same evaluation constraints. The goal is not to compare agent architectures, but to test whether agentic scaffolding can solve cases that frontier VLMs fail to solve through direct inference.

\noindent \textbf{Evaluation Protocol.}
Each agent generates a final answer for every instance in the hard-case subset. We evaluate responses using the same LLM-based judging framework described in Section~\ref{sec:eval_harness}. We report the number and proportion of correctly solved instances overall and within each category. Because all instances were selected from the failure set of the evaluated VLMs, any successful solution directly indicates recovery beyond raw VLM performance.

\noindent \textbf{Comparative Analysis Framework.}
We compare agent performance with the direct-inference results of the frontier VLMs on the same hard cases. This analysis asks a focused question: \emph{can agentic scaffolding recover spatial reasoning failures that remain unsolved by the underlying VLMs?} We report category-level success rates to determine whether such gains occur consistently across spatial reasoning dimensions or are concentrated in particular types of tasks.
\section{Discussion}
\subsection{Broader Impacts}
\label{sec:broader_impacts}

Advances in spatial reasoning for multimodal large language models (MLLMs) have meaningful societal implications, spanning both beneficial applications and potential risks.

\textbf{Positive Impacts.}
Improved spatial reasoning is a key enabler for safe and effective embodied AI. Models with stronger spatial understanding can advance applications in autonomous driving, robotic manipulation, augmented reality, and geospatial analytics. In addition, such capabilities can support assistive technologies for visually impaired users by enabling more accurate, context-aware scene descriptions and navigation assistance. By providing a rigorous and comprehensive benchmark, \benchmarkname{} facilitates the development of AI systems that are more reliable, interpretable, and structurally grounded.

\textbf{Risks and Negative Impacts.}
At the same time, enhanced spatial intelligence introduces dual-use risks. Capabilities such as fine-grained spatial tracking, multi-agent temporal reasoning, and cross-view inference could be repurposed for large-scale surveillance, drone tracking, or military applications. Moreover, our analysis highlights important fairness and safety concerns: current models exhibit geographic and domain biases, often underperforming on scenes or layouts that deviate from dominant training distributions. In safety-critical settings (e.g., navigation or medical imaging), such systematic failures could lead to uneven performance and potentially harmful outcomes for underrepresented populations or environments.

\textbf{Mitigation and Responsible Use.}
While this work focuses on evaluation rather than deployment, \benchmarkname{} itself contributes to risk mitigation. By systematically exposing failure modes, including reference-frame confusion, geographic bias, and spatial misestimation, the benchmark provides actionable diagnostics for developers to identify and address weaknesses prior to real-world deployment. We encourage future work to incorporate bias-aware training, uncertainty estimation, and domain-diverse data to improve robustness and fairness in spatial reasoning systems.

\subsection{Limitations}
\label{sec:limitations}

\textbf{LLM Judge Variance and Calibration.}
The automated evaluation pipeline relies on a vision-language model (e.g., \textit{Gemini-3.1-Flash-Image-Preview}) as a judge. Although temperature is fixed at 0.1 to reduce stochasticity, automated evaluation can introduce systematic or instance-level judgment errors. We mitigate this through a dedicated human validation study (Section~\ref{sec:apx-more-Evaluation}), where the LLM judge achieves perfect agreement with human majority annotations ($\kappa=1.0$), exceeding measured inter-human agreement ($\kappa=0.81$). Thus, while the judge is not a substitute for human evaluation in principle, these results support its use as a consistent proxy for large-scale benchmarking.

\textbf{Scope of Visual Representation.}
The benchmark evaluates spatial reasoning primarily through static monocular images, including 2D projections of 3D scenes and temporally ordered frames. It does not directly evaluate embodied or interactive spatial intelligence in dynamic environments. This is an intentional scope choice: isolating visual reasoning from navigation policies, motor control, and environment-specific action loops enables controlled and comparable evaluation of the underlying reasoning capabilities.

\textbf{Reliance on Existing Data.}
\benchmarkname{} introduces no new images or questions; it instead combines, curates, deduplicates, and contextualizes existing datasets under a unified taxonomy and evaluation framework. This limits our ability to introduce entirely new visual phenomena beyond those represented in the source datasets. However, new data collection is outside the intended contribution of this work: the goal is to provide a systematic measurement framework that makes fragmented existing resources jointly usable, comparable, and diagnostically informative.

\textbf{Source Dataset Biases.}
Because the benchmark is constructed from existing datasets, it inherits biases in their visual domains, annotation schemes, language, task formulations, and sampling procedures.Through our four-stage curation pipeline, we have systematically sought to mitigate these biases through taxonomy-based coverage, quality filtering, de-duplication, and balanced task sampling. Nevertheless, some biases may persist due to limitations inherited from the source datasets, which cannot be fully addressed through post-hoc curation.

\textbf{Coverage of Spatial Intelligence.}
Although the taxonomy spans seven broad categories and 65 fine-grained tasks with both single and multi-image reasoning, spatial intelligence is substantially broader than any finite framework. Abilities such as very large long-horizon physical interaction, active exploration, continuous 3D scene reconstruction, and sensorimotor reasoning remain outside the current scope. The taxonomy should therefore be viewed as a structured operationalization of major visual spatial reasoning dimensions, rather than an exhaustive definition of spatial intelligence.

\textbf{Agent-Based Hard-Case Analysis.}
The agent-based evaluation is intentionally limited to a small hard-case subset and is designed to test whether agentic scaffolding can recover failures of direct VLM inference. It is not a comprehensive comparison of agent architectures, prompting strategies, or tool-use policies. The results should therefore be interpreted as evidence that additional reasoning and tool use can recover some otherwise unresolved cases, rather than as a definitive ranking of agentic approaches.

\section{Prompts used in \textsc{\benchmarkname{}} }
\label{sec:prompts}
% \subsubsection{Error Prompt}
\begin{tcolorbox}[
    colback=bggray,
    colframe=borderblue,
    colbacktitle=headerblue,
    coltitle=white,
    title={\centering \textbf{\benchmarkname{}: Prompt for Answering Model}},
    arc=10pt,
    boxrule=1pt,
    width=\textwidth,
    fonttitle=\bfseries,
    left=6pt,
    right=6pt,
    top=6pt,
    bottom=6pt,
    fontupper=\small
]
\textbf{Answer the question using clear visual and logical reasoning.}\\
\textbf{Question:} \\
\texttt{\{question\}}\\
\textbf{Context (Some possible answers):} \\
\texttt{\{choices\}}\\
\textbf{Instruction:} Give only the final answer in one sentence.
\end{tcolorbox}

\begin{tcolorbox}[
    colback=bggray,
    colframe=borderblue,
    colbacktitle=headerblue,
    coltitle=white,
    title={\centering \textbf{\benchmarkname{}: Prompt for Error Taxonomy}},
    arc=10pt,
    boxrule=1pt,
    width=\textwidth,
    fonttitle=\bfseries,
    left=6pt,
    right=6pt,
    top=6pt,
    bottom=6pt,
    fontupper=\small
]

\textbf{You are an expert in semantic classification and taxonomy design.}

\vspace{6pt}

Map each cluster (with one example) to an \textbf{Error taxonomy category}.

\vspace{6pt}

\textbf{Constraints:}
\begin{itemize}
    \item Minimum total taxonomy categories: 30
    \item Maximum total taxonomy categories: 50
    \item Reuse existing categories whenever possible
    \item Only create new categories when necessary
    \item Keep names concise, distinct, and generalizable
\end{itemize}

\vspace{6pt}

\textbf{Input:} \\
\texttt{Clusters:\{clusters\}}

\vspace{6pt}

\textbf{Output (STRICT JSON):}
\begin{verbatim}
{
    "cluster_id": "taxonomy"
}
\end{verbatim}

\end{tcolorbox}

\begin{tcolorbox}[
    colback=bggray,
    colframe=borderblue,
    colbacktitle=headerblue,
    coltitle=white,
    title={\centering \textbf{\benchmarkname{}: Promt For Error Category Generation (E1--E7)}},
    arc=10pt,
    boxrule=1pt,
    width=\textwidth,
    fonttitle=\bfseries,
    left=6pt,
    right=6pt,
    top=6pt,
    bottom=6pt,
    fontupper=\small
]

\textbf{You are an expert error taxonomy classifier for spatial reasoning models.}

\vspace{6pt}

You will be given a set of clustered model failures. Your task is to assign each cluster to exactly \textbf{ONE primary error type} from a fixed taxonomy.

\vspace{6pt}

\textbf{Return ONLY valid JSON.} Do NOT include explanation, markdown, or extra text.

\vspace{8pt}

\textbf{================ FIXED ERROR TAXONOMY =================}

\vspace{4pt}

\texttt{\{error\_taxonomies\}}

\vspace{8pt}

\textbf{================ INPUT =================}

\vspace{4pt}

\textbf{Cluster ID:} \texttt{\{cluster\_id\}}

\vspace{4pt}

\textbf{Cluster Examples:}
\begin{verbatim}
{list_of_failure_samples}
\end{verbatim}

\vspace{8pt}

\textbf{================ TASK =================}

\begin{enumerate}
    \item Carefully analyze the cluster behavior.
    \item Identify the \textbf{SINGLE} best matching error type.
    \item Do NOT assign multiple labels.
    \item Prefer the dominant failure mode in the cluster.
\end{enumerate}

\vspace{8pt}

\textbf{================ OUTPUT FORMAT =================}

\vspace{4pt}

Return \textbf{STRICT JSON only} (no trailing commas, no Python types, use \texttt{null} not \texttt{None}):

\begin{verbatim}
{
  "cluster_id": "{cluster_id}",
  "error_type": "",
  "error_name": "string label of selected type"
}
\end{verbatim}

\end{tcolorbox}

\begin{tcolorbox}[
    colback=bggray,
    colframe=borderblue,
    colbacktitle=headerblue,
    coltitle=white,
    title={\centering \textbf{\benchmarkname{}: Prompt for Judging Model}},
    arc=10pt,
    boxrule=1pt,
    width=\textwidth,
    fonttitle=\bfseries,
    left=6pt,
    right=6pt,
    top=6pt,
    bottom=6pt,
    fontupper=\small
]

\textbf{You are an expert evaluation agent for spatial reasoning tasks.} Your job is to rigorously evaluate a model's response.

\textbf{Return ONLY a valid JSON object.} Do NOT include any explanation, markdown, or extra text.

\textbf{================ INPUT ================}

\textbf{Question:} \\
\texttt{\{question\}}

\textbf{Ground Truth Answer:} \\
\texttt{\{ground\_truth\}}

\textbf{Model Response:} \\
\texttt{\{model\_output\}}

\textbf{================ INSTRUCTIONS ================}

\begin{enumerate}
    \item \textbf{Accuracy Score (0/1):}
    \begin{itemize}
        \item 1 if the final answer is correct.
        \item 0 otherwise.
        \item For OE: use semantic equivalence.
    \end{itemize}

    \item \textbf{Refusal Score (0/1):}
    \begin{itemize}
        \item 1 if the model refuses (e.g., ``I cannot answer'', ``insufficient information'').
        \item 0 otherwise.
    \end{itemize}

    \item \textbf{Off Topic Score (0/1):}
    \begin{itemize}
        \item 1 if response is irrelevant.
        \item 0 if relevant.
    \end{itemize}

    \item \textbf{Extract Reasoning:}
    \begin{itemize}
        \item Extract and summarize the reasoning for the score.
    \end{itemize}

    \item \textbf{Spatial Elements Score (0/1):}
    \begin{itemize}
        \item 1 if key spatial objects/entities are correctly identified.
        \item 0 otherwise.
    \end{itemize}

    \item \textbf{Spatial Relations Score (0/1):}
    \begin{itemize}
        \item 1 if spatial relations (left/right/above/below/etc.) are correct.
        \item 0 otherwise.
    \end{itemize}

    \item \textbf{Spatial Reasoning Score (0/1):}
    \begin{itemize}
        \item 1 if logical spatial reasoning is correct.
        \item 0 otherwise.
    \end{itemize}
\end{enumerate}

\textbf{================ OUTPUT FORMAT ================}

Return \textbf{STRICT JSON only} (no trailing commas, no Python types, use \texttt{null} not \texttt{None}):

\begin{verbatim}
{
  "accuracy_score": 0,
  "refusal_score": 0,
  "off_topic_score": 0,
  "spatial_elements_score": 0,
  "spatial_relations_score": 0,
  "spatial_reasoning_score": 0,
  "reasoning": ""
}
\end{verbatim}

\end{tcolorbox}

% \subsection{Model Performance On Identifying Spatial Element}
% \input{tables/Metrics/spatial-element-indentification-breakdown}

% \subsection{Model Performance On Identifying Spatial Reasoning}
% \input{tables/Metrics/spatial-reasoning-breakdown}

% \paragraph{Overall Model Evaluation}

\clearpage
\newpage
\section{Representative Benchmark Samples Across All Tasks} \label{sec:examples}
Here (including supplementary PDF) we include at least one example (with responses from different models) from each of 65 tasks.

\begin{figure}[h]
    \centering
    \includegraphics[width=\textwidth,page=1]{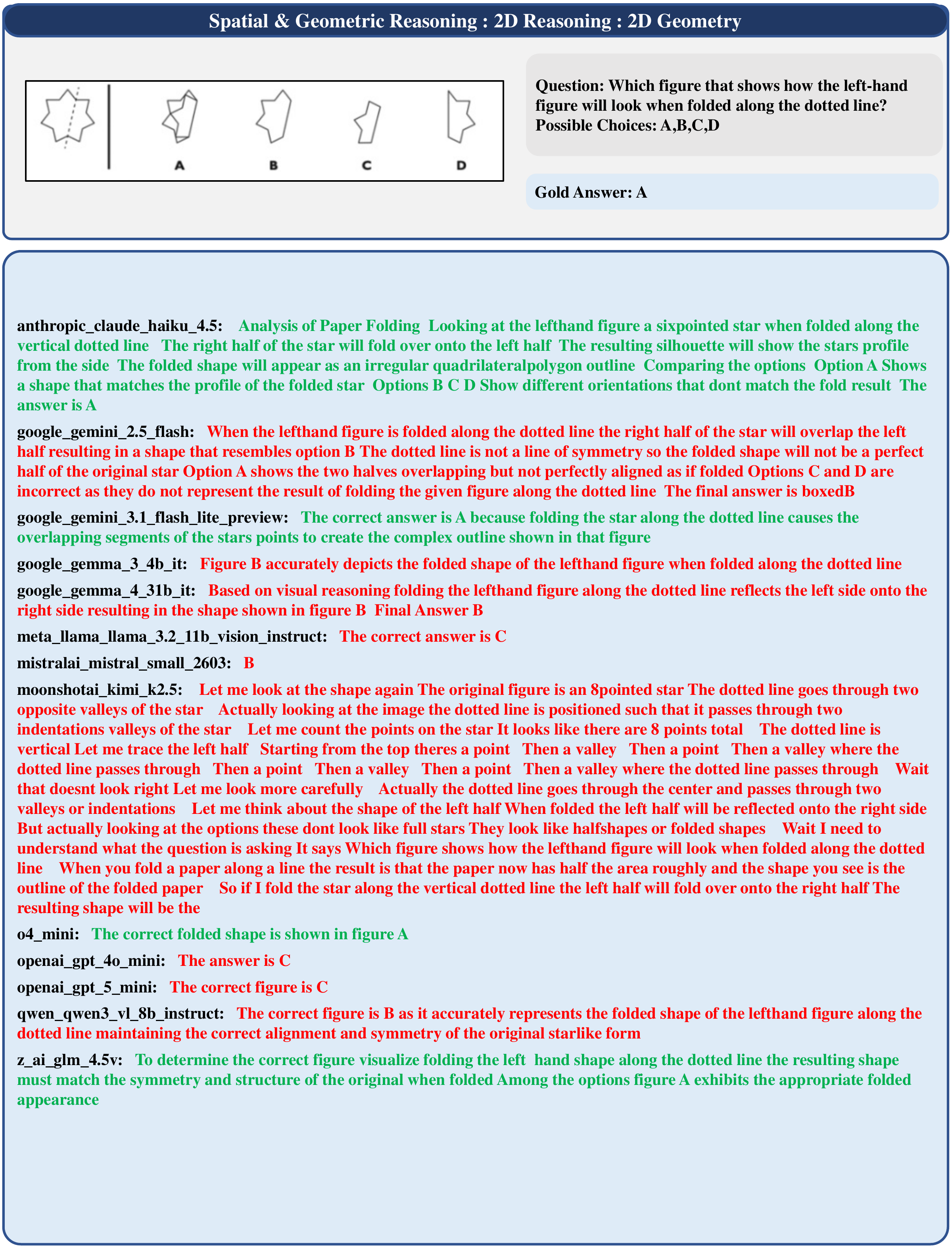}
    \caption{Example from the benchmark and evaluation results. \textcolor{red}{Red} denotes incorrect and \textcolor{green}{Green} denotes correct answer marked by the judge model.}
\end{figure}

\begin{figure}[t]
    \centering
    \includegraphics[width=\textwidth,page=2]{figures/examples.pdf}
    \caption{Example from the benchmark and evaluation results. \textcolor{red}{Red} denotes incorrect and \textcolor{green}{Green} denotes correct answer marked by the judge model.}
\end{figure}

\end{document}